\pdfoutput=1
\documentclass{article}
\usepackage{iclr2027_conference,times}

\usepackage{amsmath,amsfonts,bm}

\def\eqref#1{equation~\ref{#1}}

\def\1{\bm{1}}

\DeclareMathAlphabet{\mathsfit}{\encodingdefault}{\sfdefault}{m}{sl}
\SetMathAlphabet{\mathsfit}{bold}{\encodingdefault}{\sfdefault}{bx}{n}

\usepackage{hyperref}
\usepackage{url}
\usepackage{graphicx}
\usepackage{booktabs}
\usepackage{multirow}
\usepackage{amsmath,amssymb}
\usepackage{xcolor}
\usepackage{subcaption}
\usepackage{siunitx}
\usepackage{microtype}
\usepackage{enumitem}
\usepackage{qualrow}
\usepackage{adjustbox}
\usepackage{placeins}      %
\usepackage{colortbl}      %
\graphicspath{{figs/}}
\renewcommand{\floatpagefraction}{0.45}

\newcommand{\dmrdMitMean}{34.16}
\newcommand{\nrdMitMean}{27.35}

\newcommand{\framesPerSeq}{64}
\newcommand{\trainableM}{12.7}
\newcommand{\totalM}{62.1}

\newcommand{\aiSparkShare}{98--110}
\newcommand{\aiEupeShare}{91--105}
\newcommand{\aiSupMitShare}{64--65}
\newcommand{\aiSupNbShare}{36--61}

\newcommand{\revEqGapMitFirst}{1.89}
\newcommand{\revEqGapMitLast}{0.31}

\newcommand{\revMultMitLo}{10}
\newcommand{\revMultMitHi}{13}

\newcommand{\revScrEnvAllMitSteps}{90,000}

\newcommand{\revEqGapWarmFirst}{1.45}
\newcommand{\revEqGapWarmLast}{0.21}

\newcommand{\revMultWarmLo}{4}
\newcommand{\revMultWarmHi}{6}

\newcommand{\revEqGapColdFirst}{1.50}
\newcommand{\revEqGapColdLast}{0.22}

\newcommand{\revMultColdLo}{4}
\newcommand{\revMultColdHi}{8}

\newcommand{\revFtEnvAllSteps}{7,500}

\newcommand{\revFtEnvAllHours}{8.9}

\newcommand{\revLawRmsMax}{0.09}

\newcommand{\revLongScrGainOneTwentyToTwoFortyMit}{+0.04}

\newcommand{\revLongScrGainOneTwentyToTwoFortyWarm}{+0.08}

\newcommand{\revLongScrGainOneTwentyToTwoFortyCold}{+0.01}

\newcommand{\revCostIsoPsnrLo}{31}
\newcommand{\revCostIsoPsnrHi}{45}
\newcommand{\revCostIsoPsnrNeg}{below 4\,spp}
\newcommand{\revCostIsoLoneLo}{50}
\newcommand{\revCostIsoLoneHi}{61}

\newcommand{\revCostIsoLpipsLo}{58}
\newcommand{\revCostIsoLpipsHi}{81}

\newcommand{\revCostMargPsnrLo}{37}
\newcommand{\revCostMargPsnrHi}{46}

\newcommand{\revCostMargLoneLo}{51}
\newcommand{\revCostMargLoneHi}{67}

\newcommand{\revCostMargLpipsLo}{70}
\newcommand{\revCostMargLpipsHi}{83}

\newcommand{\revRmScrGapLo}{0.18}
\newcommand{\revRmScrGapHi}{0.24}
\newcommand{\revRmFvvdpNote}{ FVVDP: FovVideoVDP (JOD) on the lossless display frames.}

\newcommand{\errRmColdCells}{24}

\newcommand{\errRmColdSWon}{10}

\newcommand{\errRmColdSWorstHigh}{15}
\newcommand{\lpfNbShipXLo}{0.68}
\newcommand{\lpfNbShipXHi}{0.87}

\newcommand{\lpfRmShipXLo}{0.81}
\newcommand{\lpfRmShipXHi}{0.84}

\newcommand{\lpfAbwinXLo}{0.85}
\newcommand{\lpfAbwinXHi}{1.05}

\newcommand{\revLoraGapMitLo}{0.07}
\newcommand{\revLoraGapMitHi}{0.19}

\newcommand{\revSMitMean}{39.20}   %
\newcommand{\revSWarmMean}{31.75}   %
\newcommand{\revSColdMean}{30.14}   %
\newcommand{\revScrMitMean}{38.93}   %
\newcommand{\revScrGapMit}{0.27}   %
\newcommand{\revScrGapWarm}{0.03}   %
\newcommand{\revScrGapCold}{0.05}   %
\newcommand{\revSMitMinMargin}{+0.37}   %
\newcommand{\revSMitMaxMargin}{+1.25}   %
\newcommand{\revEnvMitMean}{38.32}   %
\newcommand{\revEnvWarmMean}{29.77}   %
\newcommand{\revEnvColdMean}{29.08}   %
\newcommand{\revSTpsnrLeadLo}{1.7}   %
\newcommand{\revSTpsnrLeadHi}{2.0}   %
\newcommand{\revSFvvdpLeadLo}{0.35}   %
\newcommand{\revSFvvdpLeadHi}{0.55}   %
\newcommand{\revToneLostCells}{51}   %
\newcommand{\revTtwoLostCells}{15}   %
\newcommand{\revSavePsnrLo}{31}   %
\newcommand{\revSavePsnrHi}{45}   %
\newcommand{\revSaveLoneLo}{50}   %
\newcommand{\revSaveLoneHi}{61}   %
\newcommand{\revSaveLpipsLo}{58}   %
\newcommand{\revSaveLpipsHi}{81}   %
\newcommand{\revLatS}{199}   %
\newcommand{\revFpsS}{5}   %
\newcommand{\revLatTtwo}{56}   %
\newcommand{\revFpsTtwo}{18}   %
\newcommand{\revLatL}{624}   %
\newcommand{\revDmrdRatio}{94}   %
\newcommand{\revSWonCells}{107}   %
\newcommand{\revSNppdMseLo}{23}   %
\newcommand{\revSNppdMseHi}{39}   %
\newcommand{\revDbarTone}{-0.22}   %
\newcommand{\revDbarTtwo}{+0.21}   %
\newcommand{\revDbarS}{+0.89}   %
\newcommand{\revDbarB}{+0.98}   %
\newcommand{\revDbarL}{+1.03}   %
\newcommand{\revSPaysFrom}{4}   %
\newcommand{\revTtwoGapS}{0.7}   %
\newcommand{\revLCaptionNote}{}   %
\newcommand{\revAfortyHAllS}{37}   %
\definecolor{swblue}{HTML}{2A6FC9}   %
\newcommand{\swRmThreePsnrMin}{6}
\newcommand{\swRmThreePsnrMax}{7}
\newcommand{\swMitPsnrMin}{29}
\newcommand{\swMitPsnrMax}{38}
\newcommand{\swMitPsnrAllRungs}{26}

\newcommand{\swMitLoneFiveTwelve}{21}
\newcommand{\swMitLpipsFiveTwelve}{23}
\newcommand{\swRmPsnrMin}{1}
\newcommand{\swRmPsnrMax}{5}

\newcommand{\svPsnrNoBanLo}{19}
\newcommand{\svPsnrNoBanHi}{42}
\newcommand{\svPsnrNoTopLo}{12}
\newcommand{\svPsnrNoTopHi}{37}
\newcommand{\svPsnrSampNoTopLo}{27}
\newcommand{\svPsnrSampNoTopHi}{44}

\newcommand{\svPsnrBenLo}{31}
\newcommand{\svPsnrBenHi}{37}

\newcommand{\svLoneNoBanLo}{35}
\newcommand{\svLoneNoBanHi}{54}
\newcommand{\svLoneNoTopLo}{23}
\newcommand{\svLoneNoTopHi}{49}
\newcommand{\svLoneSampNoTopLo}{51}
\newcommand{\svLoneSampNoTopHi}{62}

\newcommand{\svLoneBenLo}{21}
\newcommand{\svLoneBenHi}{30}

\newcommand{\svLpipsNoBanLo}{38}
\newcommand{\svLpipsNoBanHi}{79}
\newcommand{\svLpipsNoTopLo}{25}
\newcommand{\svLpipsNoTopHi}{74}
\newcommand{\svLpipsSampNoTopLo}{58}
\newcommand{\svLpipsSampNoTopHi}{81}

\newcommand{\svLpipsBenLo}{24}
\newcommand{\svLpipsBenHi}{34}

\newcommand{\svLoneNeverMax}{18}
\newcommand{\svLpipsNeverMax}{14}

\newcommand{\cleanNoisyPsnr}{35.7}

\newcommand{\bvMseFTFour}{33}
\newcommand{\bvVGeoFour}{1.02}
\newcommand{\bvBGeoFour}{1.10}

\newcommand{\bvMseFTSixtyFour}{36}
\newcommand{\bvVGeoSixtyFour}{1.08}
\newcommand{\bvBGeoSixtyFour}{1.07}

\newcommand{\bvN}{38}

\newcommand{\koStZeroLo}{2.2}

\newcommand{\koStOneHi}{7.7}

\newcommand{\koStTwoLo}{6.4}
\newcommand{\koStTwoHi}{14.9}

\newcommand{\koStThreeHi}{0.5}

\newcommand{\koMinEffRank}{75}

\newcommand{\aovAclAnDelta}{$-$0.03}
\newcommand{\aovAclAnAbove}{60}

\newcommand{\aovAclRoDelta}{$-$0.77}
\newcommand{\aovAclRoLoneChange}{9}
\newcommand{\aovAclRoEnvMargin}{+0.12}
\newcommand{\aovAclRoLoneVsEnv}{17}

\newcommand{\aovAclRoLoneMarginFiveTwelve}{6}

\newcommand{\aovAclNormalDelta}{$-$0.22}
\newcommand{\aovAclAlbedoDelta}{$-$0.42}

\newcommand{\aovAclSppFiveTwelve}{$-$0.13}

\newcommand{\aovAclRoMarginOne}{$-$0.40}

\newcommand{\aovNbRoEnv}{$-$0.75}

\newcommand{\method}{DEYES}
\newcommand{\deyes}[3]{\textsc{DEYES-#1-up#2-}\textit{#3}}
\newcommand{\deyesstack}[4][0pt]{{\fontsize{5.2}{6}\selectfont\hspace*{-#1}\deyes{#2}{#3}{#4}\hspace*{#1}}}   %
\newcommand{\dS}{\deyes{S}{4}{FT}}          %
\newcommand{\dT}{\deyes{T}{2}{FT}}          %
\newcommand{\dScr}{\deyes{S}{4}{scratch}}   %
\newcommand{\dFTs}{\textsc{DEYES-}\textit{FT}}          %
\newcommand{\dScrs}{\textsc{DEYES-}\textit{scratch}}
\newcommand{\mits}{\textsc{Mitsuba}}
\newcommand{\nbw}{\textsc{NB-warm}}
\newcommand{\nbc}{\textsc{NB-cold}}
\newcommand{\rmw}{\textsc{RM-warm}}   %
\newcommand{\rmc}{\textsc{RM-cold}}
\newcommand{\best}[1]{\textbf{#1}}
\newcommand{\second}[1]{\underline{#1}}

\title{\vspace*{-0.95cm}\raisebox{-2.6pt}{\includegraphics[width=0.21\textwidth]{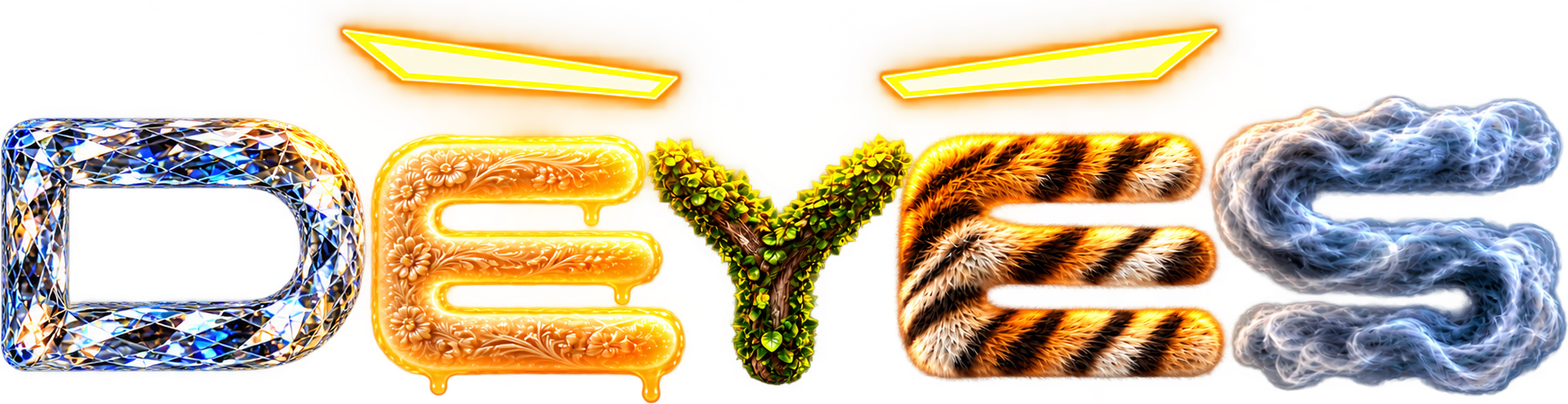}}\hspace{0.3em}Denoise Everything You Ever Saw:\\ Pretrained Visual Priors for\\ Spatiotemporal Monte Carlo Denoising\vspace{-11.5pt}}
\hypersetup{pdftitle={DEYES: Denoise Everything You Ever Saw: Pretrained Visual Priors for Spatiotemporal Monte Carlo Denoising}}

\author{Vaibhav Vavilala \\
University of Illinois Urbana-Champaign
\And
D. A. Forsyth \\
University of Illinois Urbana-Champaign}
\iclrfinalcopy
\begin{document}
\maketitle
\vspace{-0.29in}   %

\begin{abstract}
Physically based rendering produces much of the synthetic data that vision models train on, and Monte Carlo sampling sets its cost. A denoiser must reconstruct unbounded linear HDR radiance corrupted by heavy-tailed noise, a problem unlike photographic restoration. We ask whether visual representations learned from photographs transfer to Monte Carlo denoising. \method{} reads the features of a pretrained DINOv3 ConvNeXt encoder out as a multi-scale kernel pyramid that filters linear radiance with non-negative weights. Fine-tuned only on the open Noisebase corpus, it beats OIDN~2.5 and OptiX~9.1 on PSNR at every sample count from 1 to 512 on 39 scenes from an unseen renderer (Mitsuba~3), and beats OIDN, OptiX and NPPD on all temporal metrics on Noisebase video. Fine-tuned for \revFtEnvAllSteps{} steps (about \revFtEnvAllHours{} A40-hours), it already beats the best of OIDN, OptiX and NPPD on PSNR and $\mathcal{L}_1$ at every sample count on \mits{}, \nbw{} and \nbc{}. With one eighth of the training data, \method{} beats all baselines on mean PSNR on the same three sets. Controls credit much of the gain to the prior: at equal training steps, fine-tuning from DINOv3 beats training from scratch on every evaluation set. A ConvNeXt pretrained by masked reconstruction on ImageNet-1k recovers nearly all of DINOv3's gain, while DINOv3's weights with their structure shuffled recover none of it. What transfers is therefore a generic pretrained visual prior, not something specific to DINOv3. Measured end to end over the 39 \mits{} scenes, \method{} saves over half of the total render-plus-denoise time needed to reach the best baseline's $\mathcal{L}_1$ and LPIPS (\revSaveLoneLo--\revSaveLpipsHi\%), and \revSavePsnrLo--\revSavePsnrHi\% to reach its PSNR, over a wide range of quality targets. Deployed in INT8, two variants run at about \revFpsS{} and \revFpsTtwo{} frames per second at $1920{\times}1024$ on one A40. Project page: \url{https://deyes-denoise.pages.dev}.
\end{abstract}

\section{Introduction}
\label{sec:intro}
\begin{figure}[t]
\centering
\includegraphics[width=\textwidth]{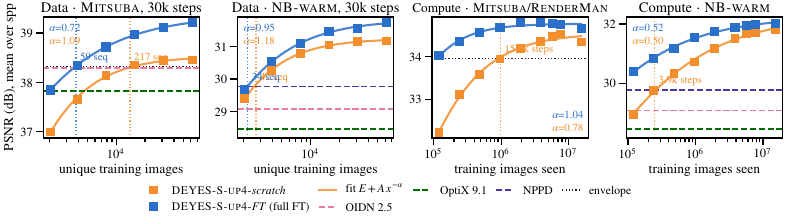}\par\vspace{-5pt}
\qualheader{ctx,input,oidn,optix,nppd,scratch,deyes,ref}\par
\qualbegin{ctx,input,oidn,optix,nppd,scratch,deyes,ref}%
\qualcell{\includegraphics[width=\qualw]{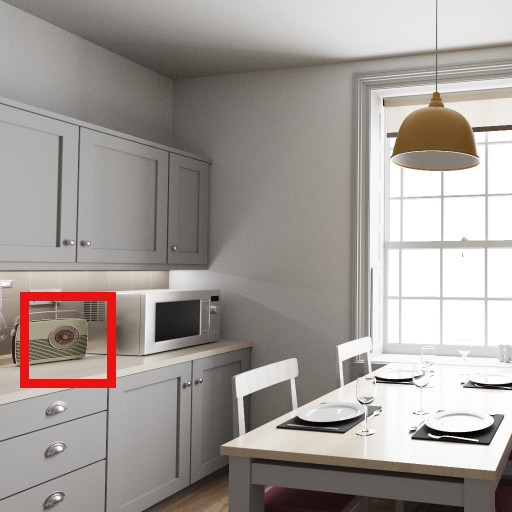}}{kitchen$^\dagger$, 2\,spp}\qualsep
\qualcell{\includegraphics[width=\qualw]{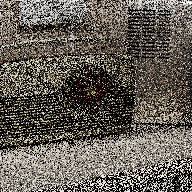}}{9.34}\qualsep
\qualcell{\includegraphics[width=\qualw]{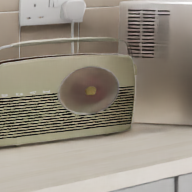}}{25.06}\qualsep
\qualcell{\includegraphics[width=\qualw]{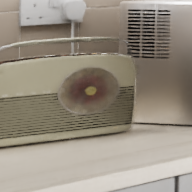}}{23.71}\qualsep
\qualcell{\includegraphics[width=\qualw]{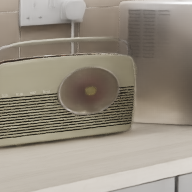}}{24.50}\qualsep
\qualcell{\includegraphics[width=\qualw]{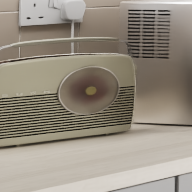}}{28.88}\qualsep
\qualcell{\includegraphics[width=\qualw]{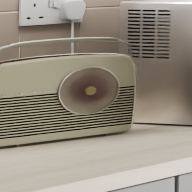}}{\textbf{29.21}}\qualsep
\qualcell{\includegraphics[width=\qualw]{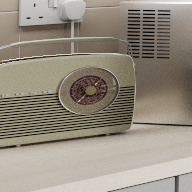}}{PSNR}\par
\caption{\textbf{Top: the pretrained prior leads at every data and compute budget.} Mean PSNR over sample counts. Left pair (data): the full fine-tune \dS{} (filled blue squares) and the same network from scratch (orange squares) against unique training images at a fixed schedule. Right pair (compute): the same two networks against training images seen over complete schedules, fitted with $E + A\,x^{-\alpha}$; its left panel is the mean of the held-out \mits{} and \rmw{} curves, its right panel \nbw{}. Dashed horizontals: production baselines; dotted black: their envelope (on \nbw{} it is NPPD's line); dotted verticals: where a measured curve crosses it. \textbf{Bottom:} an \nbw{} kitchen frame at 2\,spp, the reference (crop in red) and each method's crop with crop PSNR (best in bold); \textsc{DEYES-}\textit{FT} $=$ \dS, \textsc{DEYES-}\textit{scratch} $=$ \dScr.%
}
\label{fig:teaser}
\end{figure}

Much of modern machine learning trains on rendered images. About half of the seventeen training datasets of VGGT are rendered~\citep{wang2025vggt}; the Depth Anything~V2 teacher is trained on 595K synthetic images and no labeled real ones~\citep{yang2024depthanythingv2}; Marigold trains only on Hypersim and Virtual KITTI~\citep{ke2024marigold,roberts2021hypersim,cabon2020vkitti2} and CoTracker on Kubric~\citep{karaev2024cotracker,greff2022kubric}; rendered supervision made learned optical flow practical~\citep{dosovitskiy2015flownet,mayer2016flyingthings3d} and underlies embodied AI~\citep{savva2019habitat,deitke2022procthor}. Rendered imagery supplies these models' training inputs, and for image-to-image tasks their targets, so the fidelity and cost of physically based rendering shape what they learn from.

Monte Carlo (MC) rendering is also a reconstruction problem. A renderer evaluates a finite number of stochastic light paths per pixel (samples per pixel, spp) and a denoiser turns the noisy estimate into the frame. Production path tracers ship learned denoisers~\citep{afra2019oidn,nvidia_optixdenoiser,pixar_renderman_denoiser,dahlberg2019mldenoising}, and real-time ray tracing at one or two samples per pixel depends on denoising~\citep{schied2017svgf}. Samples are the dominant cost of such data: Hypersim's 77,400 images took 231 vCPU-years to render~\citep{roberts2021hypersim}, and a denoiser that reaches a given quality from fewer samples lowers the sampling part of that cost. \method{} targets this offline, production setting and interactive previews, not real-time rendering.

Render noise is not the noise the image-restoration literature models. A one-sample pixel is a single stochastic path: its distribution is heavy-tailed (a rare path through a small bright light produces a \emph{firefly} thousands of times brighter than its neighbors), a frame spans five decades of linear radiance, the noise level is \emph{known} per pixel (the sample count), and the renderer supplies noise-free geometry (depth, normals, albedo) beside the noisy radiance. Kernel-predicting denoisers~\citep{bako2017kpcn} therefore do not regress colors; they predict per-pixel filter weights over neighboring input values, so the output is assembled from rendered radiance, and the network's job is to decide \emph{where} to average. Video adds a second difficulty: at a few samples per frame the only route to a stable image is to reuse previous frames, which must be reprojected through motion vectors, discarded where surfaces are newly revealed, and blended without ghosting~\citep{schied2017svgf,balint2023nppd}.

This paper asks a representation-learning question inside that loop: \emph{can representations learned from photographs transfer into the reconstruction of noisy HDR light transport?} The transfer crosses domain (sRGB photographs to linear HDR radiance with heavy-tailed noise) and task (recognition to reconstruction). We test it with the ConvNeXt encoders of DINOv3~\citep{simeoni2025dinov3}, the latest of the DINO family~\citep{caron2021dino,oquab2023dinov2}: they are distilled from a 7B-parameter teacher trained without labels on 1.7 billion curated display-referred images, none of them linear radiance with Monte Carlo noise, so whatever they contribute to denoising has crossed exactly the gap the question names; and as convolutional networks they run at any resolution, as per-pixel reconstruction requires. We answer with controlled data and compute ladders: at a fixed step budget they show whether the prior changes how well added data is used, and over complete schedules of 1,875 to 240,000 steps, how much training it saves and whether the from-scratch network catches up.

\method{} (\emph{Denoise Everything You Ever Saw}) is the test bed: a kernel-predicting denoiser whose features come from such an encoder (Section~\ref{sec:method}). \method{} performs strongly across renderers and light-transport effects although it is fine-tuned only on a small open dataset, Noisebase; despite this limited compute and data it also beats the RenderMan denoiser with temporal history on PSNR at 2--8\,spp (Figure~\ref{fig:errred_rm}). The DINOv3 initialization, careful architecture choices, heavy data augmentation and training optimization together account for the gain (Appendix~\ref{app:whynppd}). \method{} pays homage to REYES (\emph{Renders Everything You Ever Saw}), Pixar's rendering architecture~\citep{cook1987reyes}. Models are named \method-\emph{size}-up\emph{k}-\emph{trunk}: encoder T/S/B/L, input upsampling factor $k$, trunk fully fine-tuned (\textit{FT}), frozen with LoRA (\textit{LoRA}) or not pretrained (\textit{scratch}). The default model is \dS{} and the interactive model \dT{}; \dScr{} is the default model's network trained from scratch for 120,000 steps, four times as long (Appendix~\ref{app:recipe}). Where only the initialization differs, we write \dFTs{} and \dScrs{}. Our contributions:
\begin{itemize}[leftmargin=1.2em,itemsep=1pt,topsep=2pt]
\item \textbf{\method{} beats production and published MC denoisers at matched sample count.} Trained only on Falcor frames, the default model beats the best of OIDN~2.5 and OptiX~9.1 at all ten sample counts from 1 to 512\,spp on 39 scenes rendered with Mitsuba, an unseen renderer; given the noisy radiance alone, without the albedo and normals OIDN and OptiX receive, \method{} still exceeds their best on mean PSNR and has lower $\mathcal{L}_1$ at every sample count (Table~\ref{tab:aov}). On Noisebase video with temporal history (\nbw), it also beats OIDN, OptiX and NPPD on all three temporal metrics at every sample count (Table~\ref{tab:results}, Appendix~\ref{app:tables}). Measured end to end and aggregated over the 39 \mits{} scenes, \textbf{\method{} saves over half of the render-plus-denoise time needed to reach the best baseline's $\mathcal{L}_1$ and LPIPS} over a wide range of quality targets (Figure~\ref{fig:pareto}; per scene: Appendix~\ref{app:savings_robust}).
\item \textbf{It is compute-efficient.} The default model trains for 30,000 steps, about \revAfortyHAllS{} hours on one A40 (Table~\ref{tab:a40_train}), but a complete \revFtEnvAllSteps{}-step schedule of the same recipe, about \revFtEnvAllHours{} A40-hours, already beats the best of OIDN, OptiX and NPPD on PSNR and $\mathcal{L}_1$ at every sample count on \mits{}, \nbw{} and its single-frame counterpart \nbc{} (Figure~\ref{fig:teaser}). 
\item \textbf{Controlled ladders isolate what the prior adds, with benefits across renderers.} Trained on Noisebase, \method{} generalizes across renderers (Mitsuba and RenderMan), operates in single-frame or temporal mode, and degrades gracefully when inputs (like sample count or albedo) are withheld (Section~\ref{sec:aov}). The same architecture trained from scratch beats the production \emph{envelope} (the best of OIDN and OptiX at each sample count) but still trails the default model in PSNR on every protocol: by \revScrGapMit\,dB on \mits{}, \revRmScrGapLo--\revRmScrGapHi\,dB per sample count on \rmw{}, and \revScrGapWarm--\revScrGapCold\,dB on Noisebase, the latter within run-to-run noise (Section~\ref{sec:scaling}). More than one pretraining initialization transfers to Monte Carlo denoising (Figure~\ref{fig:init}).
\end{itemize}

\section{Related work}
\label{sec:related}

\paragraph{Monte Carlo denoising.} Feature-guided filters that use the renderer's auxiliary buffers~\citep{rousselle2013robust,Bitterli2016NFOR}, some with learned filter parameters~\citep{kalantari2015mlfilter}, gave way to learned kernel prediction: KPCN~\citep{bako2017kpcn} and its production successors~\citep{vogels2018denoising,dahlberg2019mldenoising} predict per-pixel weights over neighboring pixel values instead of regressing colors; production denoisers also condition on up to seven neighboring frames~\citep{vogels2018denoising,zhang2026rana}. NPPD~\citep{balint2023nppd} extends this to a multi-scale partitioning pyramid with learned upsampling and temporal reprojection, and released the Noisebase corpus we train on. We adopt its pyramid with a wider finest kernel and a learned strength gate. We replace its from-scratch U-Net with a pretrained encoder and a small auxiliary tower for the inputs that the encoder's RGB stem cannot take (Section~\ref{sec:method}).\par The production baselines are OIDN~\citep{afra2019oidn} and the OptiX denoiser~\citep{nvidia_optixdenoiser}, the latter based on \citet{chaitanya2017interactive}; NRD~\citep{nvidia_nrd} targets real-time budgets and SVGF~\citep{schied2017svgf} introduced the variance-guided spatiotemporal filtering that real-time denoisers build on. AFGSA~\citep{yu2021afgsa} uses buffer-guided attention and Denoising Mamba~\citep{zhu2025mamba} a lower-memory state-space scan; StatER~\citep{sakai2025stater} and its predecessor StatMC~\citep{sakai2024statmc} are training-free estimators on per-pixel sample statistics, and DSCombiner~\citep{zhou2025dscombiner} shrinks paired biased and unbiased renders toward a prior. Noise2Noise training~\citep{lehtinen2018noise2noise,tinits2025nn2n} removes the clean reference and learned quadrature~\citep{lu2026nqr} replaces the per-pixel average itself; both are orthogonal to the denoiser. DMRD~\citep{vavilala2025dmrd} conditions a pretrained pixel-space diffusion model on the noisy render and is the closest use of a large image prior, at about \revDmrdRatio$\times$ our inference cost. We compare against OIDN, OptiX, NPPD, NRD, StatER and DMRD.

\paragraph{Pretrained encoders and parameter-efficient adaptation.} DINO~\citep{caron2021dino}, DINOv2~\citep{oquab2023dinov2} and DINOv3~\citep{simeoni2025dinov3} learn general visual features without labels; DINOv3's ConvNeXt~\citep{liu2022convnext} distillations are fully convolutional, which lets a model trained on crops run on full frames. LoRA~\citep{hu2022lora}, DoRA~\citep{liu2024dora} and rsLoRA~\citep{kalajdzievski2023rslora} adapt frozen weights through low-rank updates; Marigold~V2~\citep{pavlovic2026marigoldv2} trains low-rank adapters on a frozen generative transformer with rendered data only. REPA~\citep{yu2025repa} aligns a diffusion transformer's hidden states with a pretrained DINOv2 encoder's features and trains several times faster. \citet{he2019rethinking} found that training from scratch catches up with ImageNet pretraining on detection given enough steps, and \citet{raghu2019transfusion} that matching the pretrained weights' statistics recovers much of its speed-up; we test both on reconstruction far from the pretraining distribution. We adapt a \emph{recognition} encoder with no restoration objective and measure what its prior adds.

\paragraph{Scaling laws.} Power-law dependence of loss on data and compute is established for language and vision~\citep{hestness2017scaling,kaplan2020scaling,hoffmann2022chinchilla,zhai2022scaling}, and \citet{abnar2022transfer} study how pretraining changes downstream scaling. We use the same $E + A x^{-\alpha}$ form, each compute point a complete schedule, for reconstruction on a held-out renderer.

\section{Method}
\label{sec:method}

\begin{figure}[t]
\centering
\includegraphics[width=\linewidth,trim=0 11bp 0 0,clip]{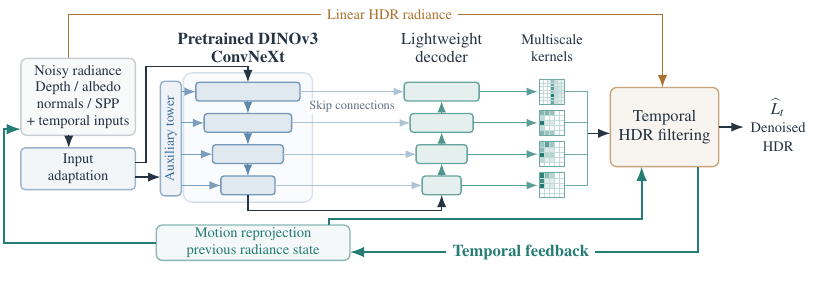}%
\caption{\textbf{\method{} overview.} A learned $4{\times}$ upsampler, which offsets the $4{\times}$ downsampling of the ConvNeXt stem, maps the noisy radiance, buffers and temporal inputs (Table~\ref{tab:inputs}) to the $\mu$-law radiance for the pretrained DINOv3 ConvNeXt stem and to an auxiliary tower that conditions the encoder stages. A lightweight decoder predicts multi-scale kernels that a partitioning pyramid applies to the \emph{linear} radiance, blended with the motion-reprojected previous output. With 1/8 of the training data, \method{} beats OIDN, OptiX and NPPD on mean PSNR; the default and interactive models run at \revFpsS{} and \revFpsTtwo{} frames per second, respectively (INT8, $1920{\times}1024$, one A40).%
}
\label{fig:arch}
\end{figure}

\method{} is a kernel-predicting denoiser whose feature extractor is a pretrained image encoder (Figure~\ref{fig:arch}). Every operator is local except one per-frame scalar, the mean used to normalize the input radiance, so a model trained on $256^2$ windows runs on a $1920{\times}1024$ frame in a single pass without tiling. The output is produced by filtering linear radiance with predicted non-negative kernels. Two components are central to the question of Section~\ref{sec:intro}: the pretrained trunk, which carries the photographic representation, and the readout of its features as kernels on linear radiance, which keeps the output filtered rendered radiance however far the input is from the trunk's training images. The other components are engineering choices that raise quality or speed. A learned upsampler feeds the trunk at a higher resolution to offset the $4{\times}$ downsampling of the ConvNeXt stem. An auxiliary tower carries the inputs that the pretrained RGB stem cannot take. On video, a temporal window of neighboring frames is filtered by temporal kernels, with a noise-correlation cue against streaks (Appendices~\ref{app:inputs} and~\ref{app:whynppd}). Heavy data augmentation helps on renderers the model never saw (Appendices~\ref{app:aug} and~\ref{app:whynppd}). Custom CUDA kernels and INT8 deployment make inference fast (Appendix~\ref{app:latency}).

\paragraph{Input.} The network needs the noise level, the renderer's geometry buffers and the history of previous frames; its radiance must also be brought into a range that a trunk trained on display images can read. The current frame contributes its noisy linear radiance $x_t$, normalized by a mean $\bar{x}_t$ over pixels and channels and compressed by a $\mu$-law, $\tilde{x}_t = \mathrm{clip}\big(2\,\ln(1{+}\mu x_t/\bar{x}_t)/\ln(1{+}\mu) - 1,\, -1,\, 3\big)$ with $\mu{=}16$; depth as $\log(1{+}1/z)$, shading normal and diffuse albedo; and a \emph{sample-count plane}, a constant channel $2\log_2(\min(s,s_{\max}))/\log_2 512 - 1$ for $s$ samples per pixel that tells the network the noise level. The history is warped to frame $t$ along the renderer's motion vectors (reprojection $\mathcal{M}$, bilinear) and enters as two radiance buffers, an SVGF-style~\citep{schied2017svgf} accumulation of past noisy radiance, $A_t = \rho\, m_g\, \mathcal{M}(A_{t-1}) + (1 - \rho\, m_g)\, x_t$ with $\rho{=}0.5$, and the previous frame's temporally blended radiance $\hat{x}_{t-1}$ (Appendix~\ref{app:inputs}), together with the previous frame's depth, normal and albedo. The geometric-validity mask $m_g$, itself an input, marks where that history can be trusted: it is the fraction of each pixel's bilinear footprint that lands inside the previous frame, zeroed where the warped depth differs from the current one by more than 5\% or the normals' cosine is below 0.8, so the accumulation restarts at disocclusions. The mean $\bar{x}_t$ is taken jointly over $x_t$ and the two history buffers, and an uncompressed log-radiance channel keeps the range the $\mu$-law clips. The small, base and large models also see a $\pm$3-frame window: the three previous and three following frames, warped to frame $t$ by depth and camera motion, whose radiance the temporal kernels filter directly (Table~\ref{tab:inputs} lists every channel).

\paragraph{Upsampling the encoder input.} The encoder is the ConvNeXt trunk of DINOv3~\citep{simeoni2025dinov3} at one of the four sizes DINOv3 distills (tiny, small, base, large), with its global pooling and final normalization removed. A kernel must be predicted at every pixel, but the trunk's stride-4 stem places its finest features at a quarter of the frame resolution. We therefore upsample the trunk's input: an upsampling factor of 4 (\emph{up4}) puts the finest features back on the pixel grid, \emph{up2} at half of it, and \emph{up1} does not upsample. For up4, we feed the stem a $4{\times}$ upsampled input produced by a $3{\times}3$ convolution and pixel shuffle~\citep{shi2016pixelshuffle}, initialized to nearest-neighbor upsampling of every input channel; its first three output channels enter the stem (the stem's first convolution absorbs DINOv3's per-channel input normalization) and the others (33 of 36 for the up4 models; Table~\ref{tab:inputs}) enter an \emph{auxiliary tower}, a small convolutional branch beside the trunk (214K parameters in the default model) that carries the inputs the pretrained RGB stem cannot accept and whose outputs are added to the encoder stages. The four stage outputs then land at native strides $/1$, $/2$, $/4$ and $/8$; the decoder synthesizes $/16$ and $/32$ with two strided convolutions. For the small encoder, up2 costs $2.4{\times}$ and up4 $7.9{\times}$ the multiply-accumulates of up1 (26, 62 and 204 GMACs per $256^2$ input), and going from up1 to up2 adds 0.44\,dB on the \mits{} mean for the tiny encoder (Table~\ref{tab:results}). Tiny at up2, \dT{}, is our interactive model (about \revFpsTtwo{} frames per second at $1920{\times}1024$, for interactive preview) and trails the default model by \revTtwoGapS\,dB on the \mits{} mean (Table~\ref{tab:results}).

\paragraph{Adaptation.} The auxiliary tower, the upsampler (47K parameters) and a lightweight six-level decoder (1.79M) whose heads (1.96M) predict the pyramid's kernels at six scales (Appendix~\ref{app:arch}) are always trained. The default model \emph{fully fine-tunes} the trunk (\textit{FT}): every trunk weight is trained, at a tenth of the learning rate of the rest. The alternative is to freeze the trunk and train rank-64 LoRA weights~\citep{hu2022lora}. Full fine-tuning beats it at every schedule we trained, by \revLoraGapMitLo--\revLoraGapMitHi\,dB on the \mits{} mean (Table~\ref{tab:lora_acl}), so all other models fine-tune the trunk.

\paragraph{Partitioning pyramid.} A denoising filter must be wide in flat regions and narrow at edges, and for the transfer question its output should remain rendered radiance. Following NPPD~\citep{balint2023nppd}, the heads parameterize a partitioning pyramid: per-pixel weights split the temporally blended radiance $\hat{x}_t$ into six bands, band $i$ is filtered at $2^{-i}$ of the frame resolution with predicted per-pixel kernels ($7{\times}7$ taps at the finest level, $5{\times}5$ below), and the levels are recombined coarse to fine by a learned upsampling that conserves radiance. On video, temporal kernels splat each warped neighbor of the $\pm$3-frame window into the finest level, and the result is blended with the reprojected previous output. Given the predicted weights, the output is linear in radiance.

\paragraph{Sample-count conditioning and buffer dropout.} The noise level varies over orders of magnitude between 1 and 512\,spp, and renderers differ in the buffers they export, so one model must know the sample count yet not depend on any buffer. The sample-count plane is the explicit noise-level condition. During training, with probability 0.30 a uniformly random non-empty subset of \{depth, normal, albedo, sample-count plane\} is removed (buffers zeroed, the plane replaced by a learned ``unknown'' value), which trains the model to be robust to any of them being absent (Section~\ref{sec:aov}). One model therefore serves 1--512\,spp with or without any buffer, single frame or with temporal history.

\paragraph{Synthetic high-spp data.} Noisebase stores 32 samples per pixel, so higher sample counts are synthesized: a 32-spp row's residual is rescaled toward its reference $R$, $x_k = \max\big(0,\, R + (x_{32} - R)(32/k)^{0.4}\big)$ for $k \in \{64, \dots, 512\}$: the residual is scaled by $(32/k)^{0.4}$, so its variance falls as $(32/k)^{0.8}$ rather than as $32/k$ (the $1/k$ law), because the display-space error of real renders falls more slowly than $1/k$. Sample counts favor low counts, from 18\% of rows at 1\,spp to 2.5\% at 512\,spp; the 24\% of rows above 32\,spp are synthesized. Removing this augmentation leaves the model unchanged up to 32\,spp and costs 0.54\,dB at 512\,spp (Appendix~\ref{app:spp}); the from-scratch baseline uses it too.

\paragraph{Augmentation.} Beyond NPPD's flips and rotations~\citep{balint2023nppd}, buffer dropout and synthetic high-spp rows, we train with appearance and rendering-effect augmentations in the spirit of domain randomization~\citep{tobin2017domain}: a per-channel color tint~\citep[cf.][]{krizhevsky2012imagenet}, feathered CutMix~\citep{yun2019cutmix} between independent rows, pasted sun disks, normal flips, thin-lens depth of field~\citep{potmesil1981lens} and participating media whose auxiliary buffers are noisy in step with the radiance, color-correlated albedo noise, upward sample-count jitter, and, on consecutive-frame rows only, a noise lock that holds part of the first frame's noise fixed on screen (Table~\ref{tab:aug_acl}, Appendix~\ref{app:aug}).

\paragraph{Objective and training.}
\label{sec:training}
The loss is NPPD's single-frame objective~\citep{balint2023nppd}, $8\,\ell_{\mathrm{SMAPE}} + 0.1\,\ell_{\mathrm{perc}}$ on reference-mean-normalized linear radiance, where $\ell_{\mathrm{perc}}$ compares frozen three-layer perceptual features of $\log(1{+}x)$, with one extra SMAPE term on warm rows (Appendix~\ref{app:aug}). We do not use NPPD's temporal loss, and the history is detached (no backpropagation through time). We train at a global batch of 64, 32 consecutive-frame ``warm'' rows and 32 independent ``cold'' rows, with AdamW~\citep{loshchilov2019adamw} ($\beta_1{=}0.9$, $\beta_2{=}0.95$, $\epsilon{=}10^{-6}$, weight decay 0.01), peak learning rate $1.4{\times}10^{-3}$ (the trunk's multiplied by 0.1), 150 warm-up steps and cosine decay to zero~\citep{loshchilov2017sgdr}, gradient-norm clip 4, in bf16 autocast with fp32 master weights and pyramid, and evaluate an exponential moving average (decay 0.9999) of the trainable weights~\citep{polyak1992averaging}. The default model trains for 30,000 steps (Appendix~\ref{app:recipe}); the data ladder uses the same recipe at 30,000 steps on subsets of the corpus. All sizes share every other hyperparameter.

\paragraph{Scaling-law protocol.}
\label{sec:protocol}
To separate what the prior contributes from what more data or more training contributes, we vary one axis at a time, so every point is a finished run (Figure~\ref{fig:teaser}). \emph{Compute}: the same architecture from the pretrained trunk (\dFTs) and from random initialization (\dScrs), with an identical recipe (Appendix~\ref{app:recipe}), trained on the full corpus for complete cosine schedules over seven doublings from 1,875 to 240,000 steps. \emph{Data}: six nested subsets of the training sequences, from 32 to all 973, at a fixed 30,000-step schedule. For each corpus we average PSNR over its sample counts, convert it to the corresponding (geometric-mean) MSE, and fit $E + A x^{-\alpha}$ in log space; $\alpha$ is the rate.

\section{Experiments}
\label{sec:experiments}

\paragraph{Training data.} All models train on Noisebase~\citep{balint2023nppd}: 1024 Falcor~\citep{kallweit2022falcor} path-traced sequences of 64 frames, each frame stored as a $256^2$ window of a full-HD render at 32 samples per pixel. We hold out NPPD's 51 validation sequences and train on the remaining 973, NPPD's training split. The test sequences are full $1920{\times}1024$ frames.

\paragraph{Test protocols and metrics.} Each protocol is scored at a ladder of sample counts. Small capitals name a protocol; plain names refer to a corpus or renderer. \nbw{}: recurrent state carried through each Noisebase test sequence (1200 frames at 2/4/8\,spp, 280 at 32), and \method's window models also see frames $t{\pm}1..3$, while OptiX and NPPD use only their recurrent history; \nbc{}: every method runs \emph{single-frame}, with its state reset before every frame and no neighboring frames, so each frame is denoised from its inputs alone (no recurrent history, no motion-vector warping). \mits{}: 39 stills from public Mitsuba~3~\citep{jakob2022mitsuba3} scenes that no \method{} model was trained on, rendered by us at 1--512\,spp, with a reference averaged over 12--94 independent 1024-spp renders. \rmw{} and \rmc{}: to test temporal, cross-renderer behavior on difficult light transport, we authored eight animated scenes in Blender with open assets and rendered them with RenderMan~27.3 (XPU; 96 frames each, 2/4/8/32\,spp), featuring defocus (bokeh), participating media, refraction, subsurface scattering and motion blur; they keep per-sample buffers, so NPPD receives the per-sample input it expects. \rmw{} carries history and window as \nbw{} does; \rmc{}, like \nbc{}, uses neither (Figure~\ref{fig:teaser}; Appendix~\ref{app:renderman}). The metrics (PSNR, SSIM, MS-SSIM, LPIPS, SMAPE, $\mathcal{L}_1$, and temporal PSNR (tPSNR), FVVDP and temporal relative MAE (tRMAE) on the warm sequences) are defined in Appendix~\ref{app:metrics}.

\paragraph{Baselines.} Intel OIDN~2.5 (\texttt{rt\_hdr} with albedo and normal prefiltering) and NVIDIA OptiX~9.1 (AOV model; temporal on Noisebase) are the production denoisers; their best at each sample count, an oracle choice rather than one deployable method, is the \emph{envelope} every \mits{} claim is measured against; on Noisebase, the envelope also includes NPPD. All production denoisers are the latest releases as of 18~November~2026: OIDN~2.5, OptiX~9.1 and the RenderMan~27.3 denoiser. NPPD uses the authors' code and checkpoints for 2/4/8/32\,spp; on \mits{}, whose per-sample buffers we do not store, it receives pixel-mean buffers repeated to its checkpoint's sample count. DMRD is an author-supplied checkpoint trained on Noisebase, NRD~4.17 ReLAX runs with matched inputs, and StatER at its defaults. On RenderMan, Pixar's RenderMan denoiser~\citep{pixar_renderman_denoiser} runs in its cross-frame mode over 7 frames ($t{-}3$ to $t{+}3$) with motion vectors, the same temporal support as \method's window, and in its single-frame mode.

\subsection{Main comparison}
\label{sec:main}
\begin{table}[t]
\centering\scriptsize
\caption{\textbf{Main comparison.} Denoiser compute time per $1920{\times}1024$ frame on one A40 (\method{}: deployed INT8 network, Appendix~\ref{app:latency}), PSNR averaged over each protocol's sample counts (\mits{} 1--512, \nbw{} and \nbc{} 2--32\,spp), and temporal metrics on the lossless \nbw{} sequences at 2/8/32\,spp. Bold best, underlined second. $^\dagger$NPPD: best of its four checkpoints per sample count on \mits{} (pixel-mean inputs), matched checkpoint on Noisebase. Ranked before rounding.\revLCaptionNote}
\label{tab:results}
\resizebox{\textwidth}{!}{\setlength{\tabcolsep}{2.6pt}
\begin{tabular}{l|r|ccc|ccc|ccc|ccc}
\toprule
 & compute & \multicolumn{3}{c|}{PSNR $\uparrow$, mean over sample counts} & \multicolumn{3}{c|}{\nbw{} tPSNR $\uparrow$} & \multicolumn{3}{c|}{FVVDP $\uparrow$} & \multicolumn{3}{c}{tRMAE $\downarrow$} \\
 & ms & \mits{} & \nbw{} & \nbc{} & 2 & 8 & 32 & 2 & 8 & 32 & 2 & 8 & 32 \\
\midrule
OIDN 2.5 & 63 & 38.29 & 29.08 & 29.08 & 24.57 & 26.83 & 29.91 & 6.83 & 7.54 & 8.32 & 0.251 & 0.191 & 0.148 \\
OptiX 9.1 (temporal) & 15 & 37.82 & 28.46 & 28.23 & 24.54 & 26.54 & 29.25 & 6.97 & 7.65 & 8.33 & 0.222 & 0.184 & 0.149 \\
NPPD$^\dagger$ & 71/76/331/386 & 36.15 & 29.77 & 28.73 & 25.69 & 27.56 & 30.38 & 7.20 & 7.83 & 8.48 & 0.205 & 0.172 & 0.143 \\
\midrule
\dScr& 199 & 38.93 & 31.72 & 30.10 & 27.67 & 29.46 & 32.11 & 7.74 & 8.28 & \second{8.85} & \second{0.168} & \second{0.146} & 0.123 \\
\deyes{T}{1}{FT} & 35 & 38.09 & 30.11 & 29.18 & 25.77 & 27.76 & 30.58 & 7.25 & 7.88 & 8.53 & 0.202 & 0.170 & 0.139 \\
\dT{} (interactive) & 56 & 38.53 & 30.44 & 29.51 & 26.27 & 28.19 & 30.94 & 7.41 & 7.98 & 8.61 & 0.192 & 0.163 & 0.134 \\
\dS{} (default) & 199 & 39.20 & 31.75 & 30.14 & 27.64 & 29.46 & 32.11 & 7.75 & 8.28 & 8.84 & 0.171 & 0.148 & 0.123 \\
\deyes{B}{4}{FT} & 296 & \second{39.30} & \second{31.87} & \second{30.28} & \second{27.77} & \second{29.60} & \second{32.28} & \second{7.77} & \second{8.30} & 8.85 & 0.170 & 0.147 & \second{0.122} \\
\deyes{L}{4}{FT} & 624 & \best{39.35} & \best{31.91} & \best{30.32} & \best{27.82} & \best{29.64} & \best{32.31} & \best{7.79} & \best{8.31} & \best{8.86} & \best{0.168} & \best{0.146} & \best{0.122} \\
\bottomrule
\end{tabular}
}
\end{table}

\begin{figure}[t]
\centering
\qualheader{ctx,input,oidn,optix,nppd,dmrd,scratch,deyes,ref}\par
\qualbegin{ctx,input,oidn,optix,nppd,dmrd,scratch,deyes,ref}%
\qualcell{\includegraphics[width=\qualw]{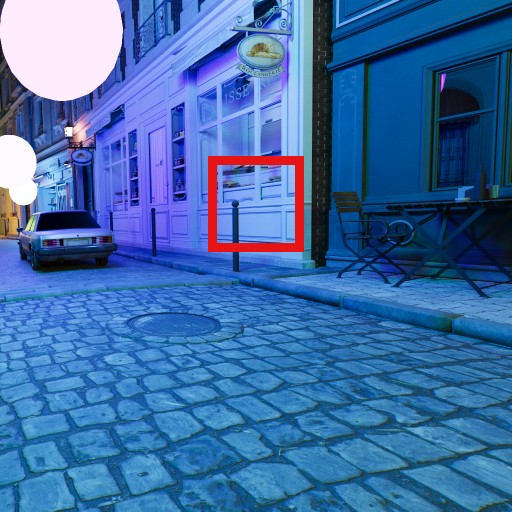}}{bistro1$^\dagger$, 2\,spp}\qualsep
\qualcell{\includegraphics[width=\qualw]{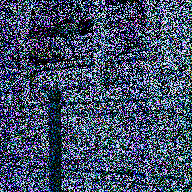}}{6.15}\qualsep
\qualcell{\includegraphics[width=\qualw]{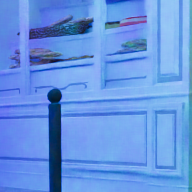}}{23.65}\qualsep
\qualcell{\includegraphics[width=\qualw]{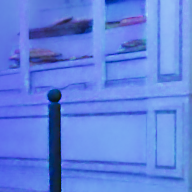}}{21.57}\qualsep
\qualcell{\includegraphics[width=\qualw]{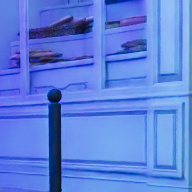}}{21.97}\qualsep
\qualcell{\includegraphics[width=\qualw]{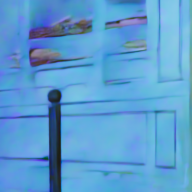}}{19.52}\qualsep
\qualcell{\includegraphics[width=\qualw]{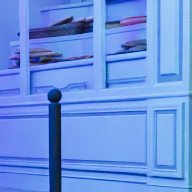}}{\textbf{28.64}}\qualsep
\qualcell{\includegraphics[width=\qualw]{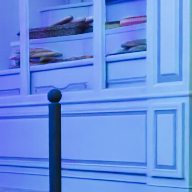}}{28.09}\qualsep
\qualcell{\includegraphics[width=\qualw]{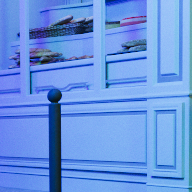}}{PSNR}\par\vspace{1pt}
\qualbegin{ctx,input,oidn,optix,nppd,dmrd,scratch,deyes,ref}%
\qualcell{\includegraphics[width=\qualw]{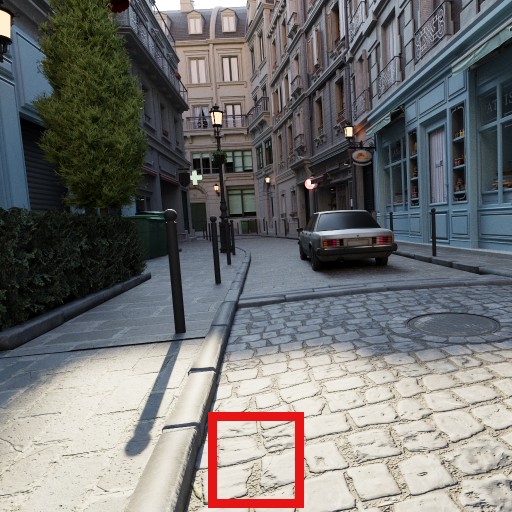}}{bistro1-day$^\dagger$, 2\,spp}\qualsep
\qualcell{\includegraphics[width=\qualw]{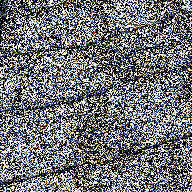}}{5.54}\qualsep
\qualcell{\includegraphics[width=\qualw]{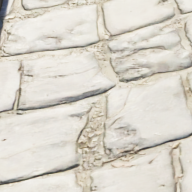}}{22.61}\qualsep
\qualcell{\includegraphics[width=\qualw]{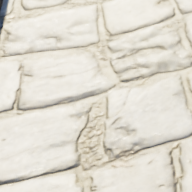}}{21.31}\qualsep
\qualcell{\includegraphics[width=\qualw]{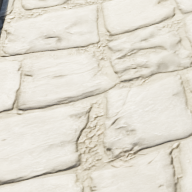}}{21.61}\qualsep
\qualcell{\includegraphics[width=\qualw]{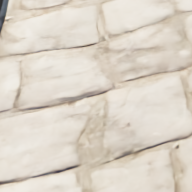}}{19.67}\qualsep
\qualcell{\includegraphics[width=\qualw]{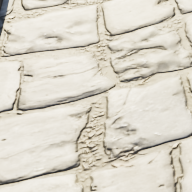}}{26.91}\qualsep
\qualcell{\includegraphics[width=\qualw]{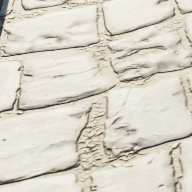}}{\textbf{27.42}}\qualsep
\qualcell{\includegraphics[width=\qualw]{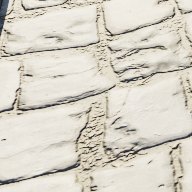}}{PSNR}\par\vspace{1pt}
\qualbegin{ctx,input,oidn,optix,nppd,dmrd,scratch,deyes,ref}%
\qualcell{\includegraphics[width=\qualw]{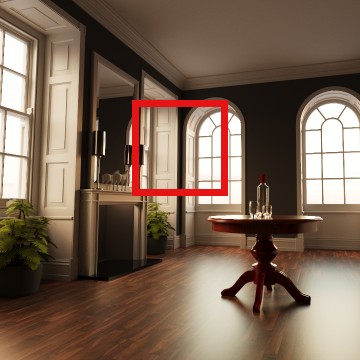}}{living-room, 2\,spp}\qualsep
\qualcell{\includegraphics[width=\qualw]{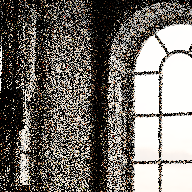}}{8.59}\qualsep
\qualcell{\includegraphics[width=\qualw]{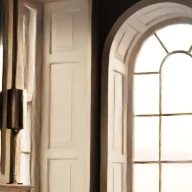}}{23.94}\qualsep
\qualcell{\includegraphics[width=\qualw]{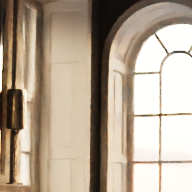}}{22.80}\qualsep
\qualcell{\includegraphics[width=\qualw]{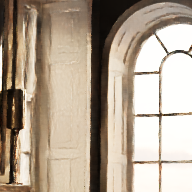}}{22.96}\qualsep
\qualcell{\includegraphics[width=\qualw]{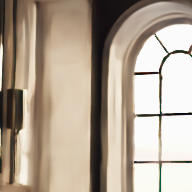}}{20.77}\qualsep
\qualcell{\includegraphics[width=\qualw]{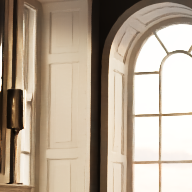}}{24.45}\qualsep
\qualcell{\includegraphics[width=\qualw]{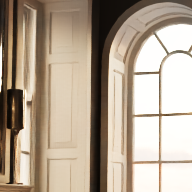}}{\textbf{25.39}}\qualsep
\qualcell{\includegraphics[width=\qualw]{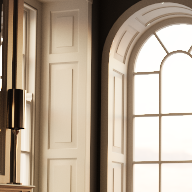}}{PSNR}\par
\caption{\textbf{Qualitative comparison.} Two \nbw{} frames with temporal history and one \mits{} scene, all at 2\,spp; crop PSNR under each crop, best in bold. \method{} keeps fine edges and texture, such as paving cracks and window frames, that OIDN and OptiX blur, without the smears and blotches of NPPD and DMRD. On the training renderer (top two rows), \dFTs{} and \dScrs{} are within 0.1\,dB on average (Table~\ref{tab:results}).}
\label{fig:qual}
\end{figure}

\textbf{\mits{}.} Across the ten sample counts the default model averages \revSMitMean\,dB against the envelope's \revEnvMitMean, DMRD's \dmrdMitMean{} and NRD's \nrdMitMean, and wins all ten, by $\revSMitMinMargin$ to $\revSMitMaxMargin$\,dB; each up4 size of the full fine-tune wins every sample count. Against the per-cell best of OIDN, OptiX and NPPD, \method{} wins \revSWonCells{} of 108 spatial (protocol, metric, sample count) cells and all 12 temporal ones (Figure~\ref{fig:errred}). The production denoisers are trained on proprietary data that may include public scenes such as ours; \method{} sees only Noisebase. Figure~\ref{fig:qual} shows crops; Appendix~\ref{app:perscene} counts wins per scene.\par\textbf{Noisebase.} \method{} averages \revSWarmMean\,dB on \nbw{} and \revSColdMean\,dB on \nbc{} against envelopes of \revEnvWarmMean{} and \revEnvColdMean, and leads NPPD by \revSTpsnrLeadLo--\revSTpsnrLeadHi\,dB tPSNR and \revSFvvdpLeadLo--\revSFvvdpLeadHi\,JOD FVVDP at every sample count (Table~\ref{tab:results}; Appendix Figure~\ref{fig:errred}). The interactive model is faster than NPPD (\revLatTtwo{} against 71--386\,ms) and beats it on every temporal metric at every sample count. \dScrs{} matches \dFTs{} on the \nbw{} temporal metrics, suggesting that temporal quality on the training renderer comes from the architecture, not pretraining (Table~\ref{tab:results}).\par\textbf{RenderMan.} With history, the default model beats OIDN, OptiX and NPPD on PSNR at every sample count, and Pixar's cross-frame RenderMan denoiser at 2--8\,spp (Appendix~\ref{app:renderman}).

\begin{figure}[t]
\centering
\includegraphics[width=\textwidth]{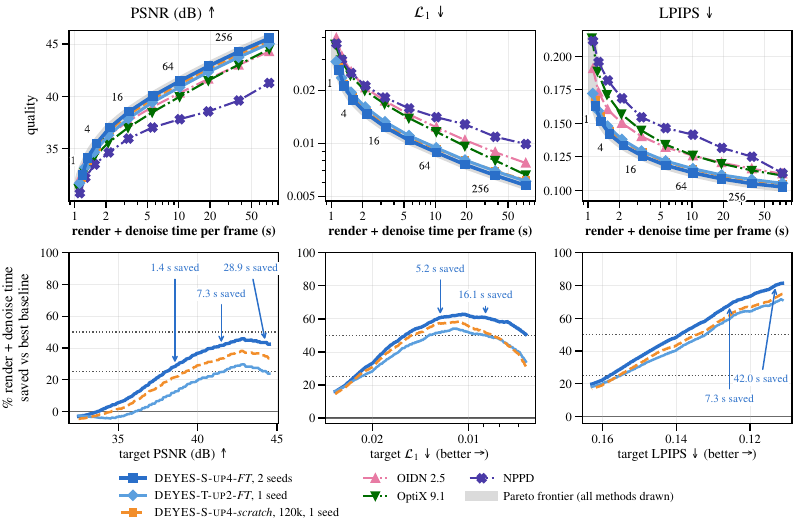}
\caption{\textbf{Time to quality on the held-out renderer.} Top: quality against measured \textbf{render $+$ denoise time} per frame on the 39 \mits{} scenes, each method's 1--512\,spp ladder, with the all-method Pareto frontier in gray. Bottom: render $+$ denoise time each \method{} model saves against the cheapest baseline (OIDN~2.5, OptiX~9.1 or NPPD) that reaches the same quality, per quality target; arrows give the seconds per frame \dS{} saves on average over the 39 scenes to reach the quality it has at 16, 64 and 256\,spp. Render time is each scene's measured path-tracing time at that sample count plus its scene load. Denoise time is compute time at each scene's resolution. Appendix Figure~\ref{fig:pareto_38} counts only the marginal sampling cost, more representative of video sequences that amortize fixed costs.}
\label{fig:pareto}
\end{figure}

\textbf{Cost.} Because a user controls the sample budget, Figure~\ref{fig:pareto} asks what that quality costs in wall clock, with render and denoise times both measured per scene. Aggregated over the 39 scenes, the default model alone reaches the best baseline's quality with \revSavePsnrLo--\revSavePsnrHi\% less time per frame from 32 to 512\,spp on PSNR, \revSaveLoneLo--\revSaveLoneHi\% on $\mathcal{L}_1$ and \revSaveLpipsLo--\revSaveLpipsHi\% on LPIPS. One scene, \emph{banner\_06}, accounts for 77\% of the mean per-sample render cost; without it the savings are \svPsnrNoBanLo--\svPsnrNoBanHi\%, \svLoneNoBanLo--\svLoneNoBanHi\% and \svLpipsNoBanLo--\svLpipsNoBanHi\%, and scene by scene, each against its best baseline, \method{} saves time on \svPsnrBenLo--\svPsnrBenHi{} of the 39 scenes on PSNR and \svLpipsBenLo--\svLpipsBenHi{} on LPIPS (Appendix~\ref{app:savings_robust}). At the lowest sample counts, \method's longer runtime cancels the render time it saves. Noisebase does not report per-frame render times, so there we compare at equal sample count against denoiser compute (Appendix~\ref{app:nbcost}): the default model removes \revSNppdMseLo--\revSNppdMseHi\% of NPPD's mean-squared error at every sample count of both protocols, and at \revLatS\,ms it is faster than NPPD's 8- and 32-spp checkpoints.

\subsection{Scaling: what the prior adds}
\label{sec:scaling}
Figure~\ref{fig:teaser} and Appendix~\ref{app:scaling} show the compute and data ladders on all three protocols. \textbf{Compute.} Both initializations are trained to completion at schedules from 1,875 to 240,000 steps (Figure~\ref{fig:rev_compute}). The fine-tune is ahead at every step count on each protocol, and the gap at equal steps shrinks monotonically: on \mits{} from \revEqGapMitFirst\,dB at 1,875 steps to \revEqGapMitLast\,dB at 240,000 (\nbw{} \revEqGapWarmFirst{} to \revEqGapWarmLast, \nbc{} \revEqGapColdFirst{} to \revEqGapColdLast). The fine-tune beats the envelope at every sample count of all three protocols from \revFtEnvAllSteps{} steps (about \revFtEnvAllHours{} A40-hours), scratch at every \mits{} sample count from \revScrEnvAllMitSteps{} steps. Scratch saturates by about 120,000 steps; at 240,000, eight times the default model's schedule, it still trails that 30,000-step model by 0.25\,dB on \mits{} and 0.5\,dB on RenderMan, while matching it on Noisebase within run-to-run noise, and the fine-tune stops at 30,000 steps because longer training costs RenderMan quality (Appendix~\ref{app:recipe}). Power laws $E + A\,x^{-\alpha}$ fit the \mits{} and Noisebase ladders to within \revLawRmsMax\,dB rms, but their asymptotes overlap or place scratch above the fine-tune, against the measured plateau (Appendix~\ref{app:scaling}), so we report measured gaps; every compute point is one seed, and two seeds differ by up to 0.13\,dB on a protocol mean.\par\textbf{Saturation point.} At its saturation point (120,000 steps, Appendix~\ref{app:recipe}), \dScrs{} reaches \revScrMitMean\,dB on the \mits{} mean and beats the production envelope (\revEnvMitMean\,dB). Pretraining still leads it on every protocol with a quarter of the training steps: by \revScrGapMit\,dB on \mits{} and \revRmScrGapLo--\revRmScrGapHi\,dB per sample count on \rmw{}, and within run-to-run noise on Noisebase (\revScrGapWarm\,dB on \nbw{}, \revScrGapCold\,dB on \nbc{}; Table~\ref{tab:results}).\par
\begin{figure}[t]
\centering
\includegraphics[width=\textwidth]{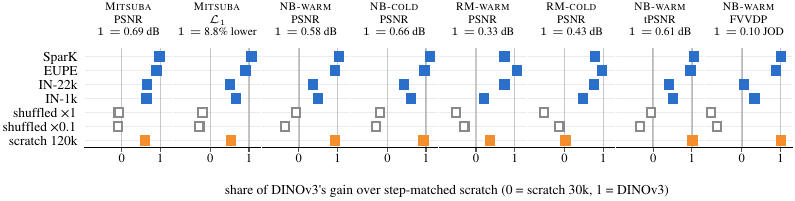}%
\caption{\textbf{The gain is not specific to DINOv3.} Share of DINOv3's gain over scratch that each ConvNeXt-S initialization recovers under the default model's recipe (full fine-tune, 30,000 steps; only the trunk initialization and its learning-rate multiplier change), per evaluation set and metric: 0 is the from-scratch network at the same 30,000 steps, 1 is the default model; one unit is given under each title ($\mathcal{L}_1$: share of the log geometric mean). Rows (Appendix~\ref{app:init}): SparK (masked reconstruction, ImageNet-1k), EUPE (distilled from expert encoders), supervised ImageNet-22k/1k, DINOv3 with shuffled weights (trunk learning rate $\times$1, $\times$0.1), and \dScrs{} (four times as long).}
\label{fig:init}
\end{figure}

\textbf{Other initializations.} At an identical recipe, a ConvNeXt pretrained by masked reconstruction on ImageNet-1k (SparK;~\citealp{tian2023spark}) recovers nearly all of DINOv3's gain over the step-matched scratch network (\aiSparkShare\% on \mits{} and Noisebase) and EUPE~\citep{zhu2026eupe} \aiEupeShare\%, while DINOv3's weights with their structure shuffled recover none of it. Supervised ImageNet training recovers part (\aiSupMitShare\% on \mits{}, \aiSupNbShare\% on Noisebase; Figure~\ref{fig:init}, Appendix~\ref{app:init}).

 \textbf{Data: pretraining leads at every data budget.} The data panels compare the full fine-tune and scratch at the same 30,000-step schedule on nested subsets of the corpus, from 32 sequences (3\%) to all of it. The fine-tune is ahead at every subset on every protocol. On Noisebase and RenderMan the gap grows with data: on \nbw{} from 0.26\,dB at 32 sequences to 0.58\,dB at 973, on \rmw{} from 0.16 to 0.40\,dB. On \mits{} it is U-shaped, 0.85\,dB at 32 sequences, 0.58\,dB at 122 and 0.76\,dB at 973, and from 32 to 973 sequences scratch gains slightly more than the fine-tune (1.46 against 1.37\,dB). At this step budget scratch has flattened by 486 sequences (doubling to 973 adds 0.01\,dB on \mits{}, against 0.11\,dB for the fine-tune). \textbf{Crossing points.} The fine-tune beats the envelope averaged over sample counts on all three protocols from 122 sequences (one eighth of the corpus) and the best of OIDN, OptiX and NPPD at every sample count on PSNR and $\mathcal{L}_1$ from 243 sequences; scratch needs 243 sequences for the averages. At 30,000 steps scratch does not win at every sample count even with the whole corpus (it trails on \mits{} PSNR at 1--4\,spp); from 90,000 steps it does.

\subsection{Capacity and buffer robustness}
\label{sec:capacity}
\textbf{Capacity.} At an identical recipe (Table~\ref{tab:results}), the mean margin over the \mits{} envelope rises $\revDbarS \to \revDbarB \to \revDbarL$\,dB from \dS{} through \deyes{B}{4}{FT} to \deyes{L}{4}{FT} while compute time grows from \revLatS{} to \revLatL\,ms per frame; the tiny models trade quality for speed (\dT{} $\revDbarTtwo$\,dB, \deyes{T}{1}{FT} $\revDbarTone$\,dB). At every schedule we ran, the full fine-tune (\textit{FT}) beat the frozen-trunk (\textit{LoRA}) model (Table~\ref{tab:lora_acl}).

\textbf{Buffers.}\label{sec:aov} We remove each input at test time (Table~\ref{tab:aov}, Appendix~\ref{app:aov}). With exactly the inputs OIDN and OptiX receive (albedo and normal; depth withheld, sample count unknown) the default model changes by \aovAclAnDelta\,dB and beats the envelope on all metrics at every sample count. With radiance alone it changes by \aovAclRoDelta\,dB in PSNR and +\aovAclRoLoneChange\% in $\mathcal{L}_1$ against all inputs, and still exceeds the envelope, whose methods receive albedo and normals: on mean PSNR (\aovAclRoEnvMargin\,dB; at every sample count from 16 to 512\,spp, \aovAclRoMarginOne\,dB at 1\,spp) and on $\mathcal{L}_1$ at each sample count (\aovAclRoLoneVsEnv\% lower on average, \aovAclRoLoneMarginFiveTwelve\% at 512\,spp). On \nbc{} radiance alone falls below that envelope (Appendix~\ref{app:aov}). 

\section{Discussion and limitations}
\label{sec:discussion}
\textbf{What the scaling studies show.} Within every data and training budget we ran, the pretrained initialization reaches better held-out quality than the same architecture from scratch. At a fixed step budget the gap grows with data on Noisebase and RenderMan. With the trunk fine-tuned, both models have the same function class, so the difference lies in initialization; the compute ladders show an advantage that shrinks with training and, on the held-out renderers, survives eight times the fine-tune's steps. The advantage is largest on the held-out renderer and small on the training renderer's temporal metrics, where the architecture and training optimization carry most of the lead over NPPD. The gain comes from lower bias at both 4 and 64\,spp, and from lower variance mainly at 64\,spp (Appendix~\ref{app:biasvar}). \textbf{Limitations.} \method{} is trained on one renderer's corpus; its window models are offline (they need the next three frames; the interactive model needs only past frames); training above 32\,spp uses synthesized noise; on RenderMan the cross-frame RenderMan denoiser still leads at 32\,spp; and most scaling points are a single seed. \textbf{Cost.} From \revSPaysFrom\,spp upward on \mits{}, the default model saves more render time than its denoising cost. The interactive model has higher mean PSNR than NPPD and OIDN on \mits{}, \nbw{} and \nbc{} (on \mits{} it trails OIDN at 1--4\,spp); per frame it costs less than both (\revLatTtwo\,ms against 71--386\,ms for NPPD and 63\,ms for OIDN).

\paragraph{Conclusion.} A pretrained recognition encoder, given the pixel grid and a kernel-predicting readout on linear radiance, beats the production denoisers on a renderer it never saw at every sample count, and reaches their quality with less render $+$ denoise time over a wide range of quality targets. Controlled ladders and alternative initializations show that recognition pretraining transfers to MC denoising.
\label{page:mainend}

\subsubsection*{Ethics statement}
This work uses publicly available scene assets and datasets and involves no human subjects or personal data. Better denoisers lower the cost of rendered imagery, including synthetic training data, which is the intended benefit; the same models also make synthetic imagery cheaper for any purpose.

\subsubsection*{Reproducibility statement}
Section~\ref{sec:method} and Appendices~\ref{app:arch}, \ref{app:recipe} and~\ref{app:aug} give every architectural and training hyperparameter; Appendix~\ref{app:metrics} specifies the metric pipeline, the reference policy, package versions and the timing protocol. The training corpus and the baselines are public. Code, trained models and the \mits{} evaluation set will be linked from the project page, \url{https://deyes-denoise.pages.dev}.

\subsubsection*{The use of large language models}
Large language models were used to draft and edit text, to write figure and table scripts, and to search the literature. All experiments, numbers, figures and claims were produced from the authors' data and verified by the authors, who take full responsibility for the content.

\clearpage%
\label{page:refs}
\bibliography{refs,refs_aug}

@String{Computer = "{IEEE} Computer" }

@inproceedings{liu2022convnext,
  author    = {Liu, Zhuang and Mao, Hanzi and Wu, Chao-Yuan and Feichtenhofer, Christoph and Darrell, Trevor and Xie, Saining},
  title     = {A {ConvNet} for the 2020s},
  booktitle = {Proceedings of the IEEE/CVF Conference on Computer Vision and Pattern Recognition (CVPR)},
  pages     = {11976--11986},
  year      = {2022}
}

@inproceedings{tian2023spark,
  author    = {Tian, Keyu and Jiang, Yi and Diao, Qishuo and Lin, Chen and Wang, Liwei and Yuan, Zehuan},
  title     = {Designing {BERT} for Convolutional Networks: Sparse and Hierarchical Masked Modeling},
  booktitle = {International Conference on Learning Representations (ICLR)},
  year      = {2023}
}

@article{arrighetti2017aces,
  title={The {Academy Color Encoding System (ACES)}: A Professional Color-Management Framework for Production, Post-Production and Archival of Still and Motion Pictures},
  author={Arrighetti, Walter},
  journal={Journal of Imaging},
  volume={3},
  number={4},
  pages={40},
  year={2017},
  publisher={MDPI},
  doi={10.3390/jimaging3040040}
}

@misc{kalajdzievski2023rslora,
  author = {Kalajdzievski, Damjan},
  title  = {A Rank Stabilization Scaling Factor for Fine-Tuning with {LoRA}},
  note   = {arXiv:2312.03732},
  year   = {2023}
}

@inproceedings{liu2024dora,
  author    = {Liu, Shih-Yang and Wang, Chien-Yi and Yin, Hongxu and Molchanov, Pavlo and Wang, Yu-Chiang Frank and Cheng, Kwang-Ting and Chen, Min-Hung},
  title     = {{DoRA}: Weight-Decomposed Low-Rank Adaptation},
  booktitle = {Proceedings of the 41st International Conference on Machine Learning (ICML)},
  series    = {PMLR},
  volume    = {235},
  pages     = {32100--32121},
  year      = {2024}
}

@article{Bitterli2016NFOR,
  author = {Bitterli, Benedikt and Rousselle, Fabrice and Moon, Bochang and Iglesias-Guiti{\'a}n, Jos{\'e} A. and Adler, David and Mitchell, Kenny and Jarosz, Wojciech and Nov{\'a}k, Jan},
  title = {Nonlinearly Weighted First-order Regression for Denoising Monte Carlo Renderings},
  journal = {Computer Graphics Forum (Proc. EGSR)},
  volume = {35},
  number = {4},
  year = {2016},
  pages = {107--117},
  doi = {10.1111/cgf.12954}
}

@misc{jakob2022mitsuba3,
  author       = {Jakob, Wenzel and Speierer, S{\'e}bastien and Roussel, Nicolas and Nimier-David, Merlin and Vicini, Delio and Zeltner, Tizian and Nicolet, Baptiste and Crespo, Miguel and Leroy, Vincent and Zhang, Ziyi},
  title        = {Mitsuba 3 Renderer},
  howpublished = {\url{https://mitsuba-renderer.org}},
  year         = {2022}
}

@misc{kallweit2022falcor,
  author       = {Kallweit, Simon and Clarberg, Petrik and Kolb, Craig and Davidovi{\v{c}}, Tom{\'a}{\v{s}} and Yao, Kai-Hwa and Foley, Theresa and He, Yong and Wu, Lifan and Chen, Lucy and Akenine-M{\"o}ller, Tomas and Wyman, Chris and Crassin, Cyril and Benty, Nir},
  title        = {The {Falcor} Rendering Framework},
  howpublished = {\url{https://github.com/NVIDIAGameWorks/Falcor}},
  year         = {2022}
}

@article{bako2017kpcn,
  author  = {Bako, Steve and Vogels, Thijs and McWilliams, Brian and Meyer, Mark and Nov{\'a}k, Jan and Harvill, Alex and Sen, Pradeep and DeRose, Tony and Rousselle, Fabrice},
  title   = {Kernel-Predicting Convolutional Networks for Denoising {Monte Carlo} Renderings},
  journal = {ACM Transactions on Graphics (Proc. SIGGRAPH)},
  volume  = {36},
  number  = {4},
  pages   = {97:1--97:14},
  doi     = {10.1145/3072959.3073708},
  year    = {2017}
}

@article{vogels2018denoising,
  author  = {Vogels, Thijs and Rousselle, Fabrice and McWilliams, Brian and R{\"o}thlin, Gerhard and Harvill, Alex and Adler, David and Meyer, Mark and Nov{\'a}k, Jan},
  title   = {Denoising with Kernel Prediction and Asymmetric Loss Functions},
  journal = {ACM Transactions on Graphics (Proc. SIGGRAPH)},
  volume  = {37},
  number  = {4},
  pages   = {124:1--124:15},
  doi     = {10.1145/3197517.3201388},
  year    = {2018}
}

@inproceedings{dahlberg2019mldenoising,
  author    = {Dahlberg, Henrik and Adler, David and Newlin, Jeremy},
  title     = {Machine-Learning Denoising in Feature Film Production},
  booktitle = {ACM SIGGRAPH 2019 Talks},
  year      = {2019},
  doi       = {10.1145/3306307.3328150}
}

@article{chaitanya2017interactive,
  author  = {Chaitanya, Chakravarty R. Alla and Kaplanyan, Anton S. and Schied, Christoph and Salvi, Marco and Lefohn, Aaron and Nowrouzezahrai, Derek and Aila, Timo},
  title   = {Interactive Reconstruction of {Monte Carlo} Image Sequences Using a Recurrent Denoising Autoencoder},
  journal = {ACM Transactions on Graphics (Proc. SIGGRAPH)},
  volume  = {36},
  number  = {4},
  pages   = {98:1--98:12},
  year    = {2017},
  doi     = {10.1145/3072959.3073601}
}

@misc{nvidia_optixdenoiser,
  author       = {{NVIDIA}},
  title        = {{NVIDIA OptiX} {AI}-Accelerated Denoiser},
  howpublished = {\url{https://developer.nvidia.com/optix-denoiser}},
  note         = {OptiX 9.1},
  year         = {2025}
}

@misc{afra2019oidn,
  author       = {{\'A}fra, Attila T.},
  title        = {Intel {Open Image Denoise}},
  howpublished = {\url{https://www.openimagedenoise.org}},
  note         = {Version 2.5},
  year         = {2026}
}

@inproceedings{balint2023nppd,
  author    = {B{\'a}lint, Martin and Wolski, Krzysztof and Myszkowski, Karol and Seidel, Hans-Peter and Mantiuk, Rafa{\l}},
  title     = {Neural Partitioning Pyramids for Denoising {Monte Carlo} Renderings},
  booktitle = {ACM SIGGRAPH 2023 Conference Proceedings},
  articleno = {60},
  pages     = {60:1--60:11},
  year      = {2023},
  doi       = {10.1145/3588432.3591562}
}

@article{yu2021afgsa,
  author  = {Yu, Jiaqi and Nie, Yongwei and Long, Chengjiang and Xu, Wenju and Zhang, Qing and Li, Guiqing},
  title   = {{Monte Carlo} Denoising via Auxiliary Feature Guided Self-Attention},
  journal = {ACM Transactions on Graphics (Proc. SIGGRAPH Asia)},
  volume  = {40},
  number  = {6},
  articleno = {273},
  note      = {Article 273},
  year    = {2021},
  doi     = {10.1145/3478513.3480565}
}

@inproceedings{vavilala2025dmrd,
  author    = {Vavilala, Vaibhav and Vasanth, Rahul and Forsyth, David},
  title     = {Denoising {Monte Carlo} Renders with Diffusion Models},
  booktitle = {International Conference on 3D Vision (3DV)},
  pages     = {835--844},
  year      = {2025}
}

@inproceedings{lehtinen2018noise2noise,
  author    = {Lehtinen, Jaakko and Munkberg, Jacob and Hasselgren, Jon and Laine, Samuli and Karras, Tero and Aittala, Miika and Aila, Timo},
  title     = {{Noise2Noise}: Learning Image Restoration without Clean Data},
  booktitle = {International Conference on Machine Learning (ICML)},
  series    = {PMLR},
  volume    = {80},
  pages     = {2965--2974},
  year      = {2018}
}

@inproceedings{tinits2025nn2n,
  author    = {Tinits, Andrew and Mann, Stephen},
  title     = {Nonlinear {Noise2Noise} for Efficient {Monte Carlo} Denoiser Training},
  booktitle = {SIGGRAPH Asia 2025 Conference Papers},
  articleno = {49},
  note      = {Article 49},
  year      = {2025},
  doi       = {10.1145/3757377.3763931}
}

@inproceedings{sakai2025stater,
  author    = {Sakai, Hiroyuki and Freude, Christian and Wimmer, Michael and Hahn, David},
  title     = {Statistical Error Reduction for {Monte Carlo} Rendering},
  booktitle = {SIGGRAPH Asia 2025 Conference Papers},
  pages     = {50:1--50:12},
  year      = {2025},
  doi       = {10.1145/3757377.3763995}
}

@inproceedings{sakai2024statmc,
  author    = {Sakai, Hiroyuki and Freude, Christian and Auzinger, Thomas and Hahn, David and Wimmer, Michael},
  title     = {A Statistical Approach to {Monte Carlo} Denoising},
  booktitle = {SIGGRAPH Asia 2024 Conference Papers},
  pages     = {68:1--68:11},
  year      = {2024},
  doi       = {10.1145/3680528.3687591}
}

@article{zhou2025dscombiner,
  author    = {Zhou, Chenxi and Xu, Keheng and Guo, Mufan and Yu, Xianhao and Fan, Zhimin and Feng, Guihuan and Guo, Yanwen and Guo, Jie},
  title     = {{DSCombiner}: Double Shrinkage for Combining Biased and Unbiased {Monte Carlo} Renderings},
  journal   = {ACM Transactions on Graphics (Proc. SIGGRAPH Asia)},
  volume    = {44},
  number    = {6},
  articleno = {203},
  note      = {Article 203},
  year      = {2025},
  doi       = {10.1145/3763315}
}

@article{zhu2025mamba,
  author    = {Zhu, Rui and Yu, Jiajing and Zhao, Tongzhou},
  title     = {Efficient {Monte Carlo} Denoising via State-Space Model with Low {GPU} Memory Overhead},
  journal   = {The Visual Computer},
  volume    = {41},
  number    = {14},
  pages     = {11909--11925},
  year      = {2025},
  doi       = {10.1007/s00371-025-04134-x}
}

@article{lu2026nqr,
  author    = {Lu, Haolin and Wu, Liwen and Wang, Zimo and Li, Tzu-Mao and Ramamoorthi, Ravi},
  title     = {Neural Quadrature Rule and Autoregressive Adaptive Sampling},
  journal   = {ACM Transactions on Graphics (Proc. SIGGRAPH)},
  volume    = {45},
  number    = {4},
  articleno = {528},
  note      = {Article 528},
  year      = {2026},
  doi       = {10.1145/3811318}
}

@inproceedings{schied2017svgf,
  author    = {Schied, Christoph and Kaplanyan, Anton and Wyman, Chris and Patney, Anjul and Chaitanya, Chakravarty R. Alla and Burgess, John and Liu, Shiqiu and Dachsbacher, Carsten and Lefohn, Aaron and Salvi, Marco},
  title     = {Spatiotemporal Variance-Guided Filtering: Real-Time Reconstruction for Path-Traced Global Illumination},
  booktitle = {Proceedings of High Performance Graphics (HPG)},
  pages     = {2:1--2:12},
  doi       = {10.1145/3105762.3105770},
  year      = {2017}
}

@misc{nvidia_nrd,
  author       = {{NVIDIA}},
  title        = {{NVIDIA} Real-Time Denoisers ({NRD})},
  howpublished = {\url{https://github.com/NVIDIA-RTX/NRD}},
  note         = {Version 4.17},
  year         = {2020}
}

@inproceedings{dosovitskiy2015flownet,
  author    = {Dosovitskiy, Alexey and Fischer, Philipp and Ilg, Eddy and H{\"a}usser, Philip and Haz{\i}rba{\c{s}}, Caner and Golkov, Vladimir and van der Smagt, Patrick and Cremers, Daniel and Brox, Thomas},
  title     = {{FlowNet}: Learning Optical Flow with Convolutional Networks},
  booktitle = {IEEE International Conference on Computer Vision (ICCV)},
  year      = {2015}
}

@inproceedings{mayer2016flyingthings3d,
  author    = {Mayer, Nikolaus and Ilg, Eddy and H{\"a}usser, Philip and Fischer, Philipp and Cremers, Daniel and Dosovitskiy, Alexey and Brox, Thomas},
  title     = {A Large Dataset to Train Convolutional Networks for Disparity, Optical Flow, and Scene Flow Estimation},
  booktitle = {IEEE Conference on Computer Vision and Pattern Recognition (CVPR)},
  year      = {2016}
}

@inproceedings{roberts2021hypersim,
  author    = {Roberts, Mike and Ramapuram, Jason and Ranjan, Anurag and Kumar, Atulit and Bautista, Miguel Angel and Paczan, Nathan and Webb, Russ and Susskind, Joshua M.},
  title     = {Hypersim: A Photorealistic Synthetic Dataset for Holistic Indoor Scene Understanding},
  booktitle = {IEEE/CVF International Conference on Computer Vision (ICCV)},
  year      = {2021}
}

@inproceedings{greff2022kubric,
  author    = {Greff, Klaus and Belletti, Francois and Beyer, Lucas and Doersch, Carl and Du, Yilun and Duckworth, Daniel and Fleet, David J. and Gnanapragasam, Dan and Golemo, Florian and Herrmann, Charles and Kipf, Thomas and Kundu, Abhijit and Lagun, Dmitry and Laradji, Issam and Liu, Hsueh-Ti (Derek) and Meyer, Henning and Miao, Yishu and Nowrouzezahrai, Derek and Oztireli, Cengiz and Pot, Etienne and Radwan, Noha and Rebain, Daniel and Sabour, Sara and Sajjadi, Mehdi S. M. and Sela, Matan and Sitzmann, Vincent and Stone, Austin and Sun, Deqing and Vora, Suhani and Wang, Ziyu and Wu, Tianhao and Yi, Kwang Moo and Zhong, Fangcheng and Tagliasacchi, Andrea},
  title     = {Kubric: A Scalable Dataset Generator},
  booktitle = {IEEE/CVF Conference on Computer Vision and Pattern Recognition (CVPR)},
  year      = {2022}
}

@inproceedings{wang2025vggt,
  author    = {Wang, Jianyuan and Chen, Minghao and Karaev, Nikita and Vedaldi, Andrea and Rupprecht, Christian and Novotny, David},
  title     = {{VGGT}: Visual Geometry Grounded Transformer},
  booktitle = {IEEE/CVF Conference on Computer Vision and Pattern Recognition (CVPR)},
  year      = {2025}
}

@inproceedings{yang2024depthanythingv2,
  author    = {Yang, Lihe and Kang, Bingyi and Huang, Zilong and Zhao, Zhen and Xu, Xiaogang and Feng, Jiashi and Zhao, Hengshuang},
  title     = {{Depth Anything V2}},
  booktitle = {Advances in Neural Information Processing Systems (NeurIPS)},
  year      = {2024}
}

@article{pavlovic2026marigoldv2,
  author    = {Pavlovic, Igor and Wandel, Thiemo and Obukhov, Anton and Bartolomei, Luca and Davydov, Andrey and Tosi, Fabio and Poggi, Matteo and S{\"u}sstrunk, Sabine and Dai, Dengxin},
  title     = {Marigold {V2}: Revisiting Diffusion Transformers for Monocular Depth Estimation},
  journal   = {ACM Transactions on Graphics (Proc. SIGGRAPH Asia)},
  volume    = {45},
  number    = {6},
  note      = {To appear; arXiv:2609.08084},
  year      = {2026}
}

@inproceedings{ke2024marigold,
  author    = {Ke, Bingxin and Obukhov, Anton and Huang, Shengyu and Metzger, Nando and Daudt, Rodrigo Caye and Schindler, Konrad},
  title     = {Repurposing Diffusion-Based Image Generators for Monocular Depth Estimation},
  booktitle = {IEEE/CVF Conference on Computer Vision and Pattern Recognition (CVPR)},
  year      = {2024}
}

@inproceedings{karaev2024cotracker,
  author    = {Karaev, Nikita and Rocco, Ignacio and Graham, Benjamin and Neverova, Natalia and Vedaldi, Andrea and Rupprecht, Christian},
  title     = {{CoTracker}: It Is Better to Track Together},
  booktitle = {European Conference on Computer Vision (ECCV)},
  year      = {2024}
}

@inproceedings{tobin2017domain,
  author    = {Tobin, Josh and Fong, Rachel and Ray, Alex and Schneider, Jonas and Zaremba, Wojciech and Abbeel, Pieter},
  title     = {Domain Randomization for Transferring Deep Neural Networks from Simulation to the Real World},
  booktitle = {IEEE/RSJ International Conference on Intelligent Robots and Systems (IROS)},
  year      = {2017}
}

@inproceedings{savva2019habitat,
  author    = {Savva, Manolis and Kadian, Abhishek and Maksymets, Oleksandr and Zhao, Yili and Wijmans, Erik and Jain, Bhavana and Straub, Julian and Liu, Jia and Koltun, Vladlen and Malik, Jitendra and Parikh, Devi and Batra, Dhruv},
  title     = {Habitat: A Platform for Embodied {AI} Research},
  booktitle = {IEEE/CVF International Conference on Computer Vision (ICCV)},
  year      = {2019}
}

@inproceedings{deitke2022procthor,
  author    = {Deitke, Matt and VanderBilt, Eli and Herrasti, Alvaro and Weihs, Luca and Ehsani, Kiana and Salvador, Jordi and Han, Winson and Kolve, Eric and Kembhavi, Aniruddha and Mottaghi, Roozbeh},
  title     = {{ProcTHOR}: Large-Scale Embodied {AI} Using Procedural Generation},
  booktitle = {Advances in Neural Information Processing Systems (NeurIPS)},
  volume    = {35},
  pages     = {5982--5994},
  year      = {2022}
}

@inproceedings{caron2021dino,
  author    = {Caron, Mathilde and Touvron, Hugo and Misra, Ishan and J{\'e}gou, Herv{\'e} and Mairal, Julien and Bojanowski, Piotr and Joulin, Armand},
  title     = {Emerging Properties in Self-Supervised Vision Transformers},
  booktitle = {IEEE/CVF International Conference on Computer Vision (ICCV)},
  year      = {2021}
}

@article{oquab2023dinov2,
  author  = {Oquab, Maxime and Darcet, Timoth{\'e}e and Moutakanni, Th{\'e}o and Vo, Huy and Szafraniec, Marc and Khalidov, Vasil and Fernandez, Pierre and Haziza, Daniel and Massa, Francisco and El-Nouby, Alaaeldin and Assran, Mahmoud and Ballas, Nicolas and Galuba, Wojciech and Howes, Russell and Huang, Po-Yao and Li, Shang-Wen and Misra, Ishan and Rabbat, Michael and Sharma, Vasu and Synnaeve, Gabriel and Xu, Hu and J{\'e}gou, Herv{\'e} and Mairal, Julien and Labatut, Patrick and Joulin, Armand and Bojanowski, Piotr},
  title   = {{DINOv2}: Learning Robust Visual Features without Supervision},
  journal = {Transactions on Machine Learning Research},
  year    = {2024},
  note    = {arXiv:2304.07193, 2023}
}

@article{simeoni2025dinov3,
  author = {Sim{\'e}oni, Oriane and Vo, Huy V. and Seitzer, Maximilian and Baldassarre, Federico and Oquab, Maxime and Jose, Cijo and Khalidov, Vasil and Szafraniec, Marc and Yi, Seungeun and Ramamonjisoa, Micha{\"e}l and Massa, Francisco and Haziza, Daniel and Wehrstedt, Luca and Wang, Jianyuan and Darcet, Timoth{\'e}e and Moutakanni, Th{\'e}o and Sentana, Leonel and Roberts, Claire and Vedaldi, Andrea and Tolan, Jamie and Brandt, John and Couprie, Camille and Mairal, Julien and J{\'e}gou, Herv{\'e} and Labatut, Patrick and Bojanowski, Piotr},
  title  = {{DINOv3}},
  journal = {Transactions on Machine Learning Research},
  note   = {arXiv:2508.10104},
  year   = {2026}
}

@inproceedings{hu2022lora,
  author    = {Hu, Edward J. and Shen, Yelong and Wallis, Phillip and Allen-Zhu, Zeyuan and Li, Yuanzhi and Wang, Shean and Wang, Lu and Chen, Weizhu},
  title     = {{LoRA}: Low-Rank Adaptation of Large Language Models},
  booktitle = {International Conference on Learning Representations (ICLR)},
  year      = {2022}
}

@misc{hestness2017scaling,
  author = {Hestness, Joel and Narang, Sharan and Ardalani, Newsha and Diamos, Gregory and Jun, Heewoo and Kianinejad, Hassan and Patwary, Md. Mostofa Ali and Yang, Yang and Zhou, Yanqi},
  title  = {Deep Learning Scaling Is Predictable, Empirically},
  note   = {arXiv:1712.00409},
  year   = {2017}
}

@misc{kaplan2020scaling,
  author = {Kaplan, Jared and McCandlish, Sam and Henighan, Tom and Brown, Tom B. and Chess, Benjamin and Child, Rewon and Gray, Scott and Radford, Alec and Wu, Jeffrey and Amodei, Dario},
  title  = {Scaling Laws for Neural Language Models},
  note   = {arXiv:2001.08361},
  year   = {2020}
}

@inproceedings{hoffmann2022chinchilla,
  author    = {Hoffmann, Jordan and Borgeaud, Sebastian and Mensch, Arthur and Buchatskaya, Elena and Cai, Trevor and Rutherford, Eliza and de Las Casas, Diego and Hendricks, Lisa Anne and Welbl, Johannes and Clark, Aidan and Hennigan, Tom and Noland, Eric and Millican, Katie and van den Driessche, George and Damoc, Bogdan and Guy, Aurelia and Osindero, Simon and Simonyan, Karen and Elsen, Erich and Vinyals, Oriol and Rae, Jack W. and Sifre, Laurent},
  title     = {Training Compute-Optimal Large Language Models},
  booktitle = {Advances in Neural Information Processing Systems (NeurIPS)},
  volume    = {35},
  pages     = {30016--30030},
  year      = {2022}
}

@inproceedings{zhai2022scaling,
  author    = {Zhai, Xiaohua and Kolesnikov, Alexander and Houlsby, Neil and Beyer, Lucas},
  title     = {Scaling Vision Transformers},
  booktitle = {IEEE/CVF Conference on Computer Vision and Pattern Recognition (CVPR)},
  year      = {2022}
}

@inproceedings{abnar2022transfer,
  author    = {Abnar, Samira and Dehghani, Mostafa and Neyshabur, Behnam and Sedghi, Hanie},
  title     = {Exploring the Limits of Large Scale Pre-training},
  booktitle = {International Conference on Learning Representations (ICLR)},
  year      = {2022}
}

@inproceedings{zhang2018lpips,
  author    = {Zhang, Richard and Isola, Phillip and Efros, Alexei A. and Shechtman, Eli and Wang, Oliver},
  title     = {The Unreasonable Effectiveness of Deep Features as a Perceptual Metric},
  booktitle = {IEEE Conference on Computer Vision and Pattern Recognition (CVPR)},
  pages     = {586--595},
  doi       = {10.1109/CVPR.2018.00068},
  year      = {2018}
}

@inproceedings{wang2003msssim,
  author    = {Wang, Zhou and Simoncelli, Eero P. and Bovik, Alan C.},
  title     = {Multiscale Structural Similarity for Image Quality Assessment},
  booktitle = {Thirty-Seventh Asilomar Conference on Signals, Systems \& Computers},
  volume    = {2},
  pages     = {1398--1402},
  doi       = {10.1109/ACSSC.2003.1292216},
  year      = {2003}
}

@article{mantiuk2021fovvideovdp,
  title={{FovVideoVDP}: A Visible Difference Predictor for Wide Field-of-View Video},
  author={Mantiuk, Rafa{\l} K. and Denes, Gyorgy and Chapiro, Alexandre and Kaplanyan, Anton and Rufo, Gizem and Bachy, Romain and Lian, Trisha and Patney, Anjul},
  journal={ACM Transactions on Graphics},
  volume={40}, number={4}, pages={49:1--49:19}, year={2021}, doi={10.1145/3450626.3459831}
}

@article{wang2004ssim,
  author  = {Wang, Zhou and Bovik, Alan C. and Sheikh, Hamid R. and Simoncelli, Eero P.},
  title   = {Image Quality Assessment: From Error Visibility to Structural Similarity},
  journal = {IEEE Transactions on Image Processing},
  volume  = {13}, number = {4}, pages = {600--612}, year = {2004},
  doi     = {10.1109/TIP.2003.819861}
}

@inproceedings{shi2016pixelshuffle,
  author    = {Shi, Wenzhe and Caballero, Jose and Husz{\'a}r, Ferenc and Totz, Johannes and Aitken, Andrew P. and Bishop, Rob and Rueckert, Daniel and Wang, Zehan},
  title     = {Real-Time Single Image and Video Super-Resolution Using an Efficient Sub-Pixel Convolutional Neural Network},
  booktitle = {IEEE Conference on Computer Vision and Pattern Recognition (CVPR)},
  pages     = {1874--1883}, year = {2016},
  doi       = {10.1109/CVPR.2016.207}
}

@inproceedings{loshchilov2019adamw,
  author    = {Loshchilov, Ilya and Hutter, Frank},
  title     = {Decoupled Weight Decay Regularization},
  booktitle = {International Conference on Learning Representations (ICLR)},
  year      = {2019}
}

@inproceedings{loshchilov2017sgdr,
  author    = {Loshchilov, Ilya and Hutter, Frank},
  title     = {{SGDR}: Stochastic Gradient Descent with Warm Restarts},
  booktitle = {International Conference on Learning Representations (ICLR)},
  year      = {2017}
}

@article{polyak1992averaging,
  author  = {Polyak, Boris T. and Juditsky, Anatoli B.},
  title   = {Acceleration of Stochastic Approximation by Averaging},
  journal = {SIAM Journal on Control and Optimization},
  volume  = {30}, number = {4}, pages = {838--855}, year = {1992},
  doi     = {10.1137/0330046}
}

@misc{cabon2020vkitti2,
  author = {Cabon, Yohann and Murray, Naila and Humenberger, Martin},
  title  = {Virtual {KITTI} 2},
  note   = {arXiv:2001.10773}, year = {2020}
}

@article{kalantari2015mlfilter,
  author  = {Kalantari, Nima Khademi and Bako, Steve and Sen, Pradeep},
  title   = {A Machine Learning Approach for Filtering {Monte Carlo} Noise},
  journal = {ACM Transactions on Graphics (Proc. SIGGRAPH)},
  volume  = {34}, number = {4}, pages = {122:1--122:12}, year = {2015},
  doi     = {10.1145/2766977}
}

@inproceedings{cook1987reyes,
  title     = {The {Reyes} Image Rendering Architecture},
  author    = {Cook, Robert L. and Carpenter, Loren and Catmull, Edwin},
  booktitle = {Computer Graphics (Proceedings of SIGGRAPH)},
  volume    = {21},
  number    = {4},
  pages     = {95--102},
  year      = {1987},
  doi       = {10.1145/37402.37414}
}

@article{rousselle2013robust,
  author  = {Rousselle, Fabrice and Manzi, Marco and Zwicker, Matthias},
  title   = {Robust Denoising using Feature and Color Information},
  journal = {Computer Graphics Forum (Proc. Pacific Graphics)},
  volume  = {32},
  number  = {7},
  pages   = {121--130},
  year    = {2013},
  doi     = {10.1111/cgf.12219}
}

@misc{pixar_renderman_denoiser,
  author       = {{Pixar Animation Studios}},
  title        = {{RenderMan} Denoiser},
  howpublished = {\url{https://renderman.atlassian.net/wiki/spaces/REN27/pages/542232528/Denoiser}},
  note         = {Machine-learning denoiser from Disney Research, shipped since RenderMan 25; we use the version shipped with RenderMan 27.3},
  year         = {2023}
}

@misc{zhu2026eupe,
  title         = {Efficient Universal Perception Encoder},
  author        = {Zhu, Chenchen and Suri, Saksham and Jose, Cijo and Oquab, Maxime and Szafraniec, Marc and Wen, Wei and Xiong, Yunyang and Labatut, Patrick and Bojanowski, Piotr and Krishnamoorthi, Raghuraman and Chandra, Vikas},
  year          = {2026},
  eprint        = {2603.22387},
  archivePrefix = {arXiv},
  primaryClass  = {cs.CV},
  note          = {arXiv:2603.22387},
  url           = {https://arxiv.org/abs/2603.22387}
}

@inproceedings{yu2025repa,
  author    = {Yu, Sihyun and Kwak, Sangkyung and Jang, Huiwon and Jeong, Jongheon and Huang, Jonathan and Shin, Jinwoo and Xie, Saining},
  title     = {Representation Alignment for Generation: Training Diffusion Transformers Is Easier Than You Think},
  booktitle = {International Conference on Learning Representations (ICLR)},
  year      = {2025}
}

@inproceedings{he2019rethinking,
  author    = {He, Kaiming and Girshick, Ross and Doll{\'a}r, Piotr},
  title     = {Rethinking {ImageNet} Pre-training},
  booktitle = {IEEE/CVF International Conference on Computer Vision (ICCV)},
  year      = {2019}
}

@inproceedings{raghu2019transfusion,
  author    = {Raghu, Maithra and Zhang, Chiyuan and Kleinberg, Jon and Bengio, Samy},
  title     = {Transfusion: Understanding Transfer Learning for Medical Imaging},
  booktitle = {Advances in Neural Information Processing Systems (NeurIPS)},
  year      = {2019}
}

@inproceedings{zhang2026rana,
  author    = {Zhang, Xianyao and R{\"o}thlin, Gerhard and Aydin, Tun{\c{c}} Ozan and Salehi, Farnood and Papas, Marios},
  title     = {Ragged Neighborhood Attention for Spatiotemporal Neural Denoising of Deep {Monte Carlo} Renderings},
  booktitle = {ACM SIGGRAPH 2026},
  year      = {2026}
}

@inproceedings{yun2019cutmix,
  author    = {Yun, Sangdoo and Han, Dongyoon and Oh, Seong Joon and Chun, Sanghyuk and Choe, Junsuk and Yoo, Youngjoon},
  title     = {{CutMix}: Regularization Strategy to Train Strong Classifiers with Localizable Features},
  booktitle = {IEEE/CVF International Conference on Computer Vision (ICCV)},
  pages     = {6023--6032},
  year      = {2019}
}

@inproceedings{krizhevsky2012imagenet,
  author    = {Krizhevsky, Alex and Sutskever, Ilya and Hinton, Geoffrey E.},
  title     = {{ImageNet} Classification with Deep Convolutional Neural Networks},
  booktitle = {Advances in Neural Information Processing Systems (NeurIPS)},
  pages     = {1097--1105},
  year      = {2012}
}

@article{potmesil1981lens,
  author    = {Potmesil, Michael and Chakravarty, Indranil},
  title     = {A Lens and Aperture Camera Model for Synthetic Image Generation},
  journal   = {Computer Graphics (Proceedings of SIGGRAPH)},
  volume    = {15},
  number    = {3},
  pages     = {297--305},
  year      = {1981}
}
\bibliographystyle{iclr2027_conference}

\clearpage
\appendix
\label{page:supp}
\section{Architecture, input channels and the temporal window}
\label{app:inputs}\label{app:arch}
Table~\ref{tab:inputs} accounts for every input channel. All of them pass through the learned upsampler (up2 and up4) and the two native-resolution bypass blocks; the first three, the $\mu$-law radiance, enter the pretrained stem and all others the auxiliary tower. The $\pm$3-frame window does not add its 66 channels to the input: a per-pixel two-layer $1{\times}1$ network (67 inputs, the window's 66 and the noise-correlation cue, 32 hidden units, GELU) compresses them to eight channels, so the up4 models take 36 channels (3 to the stem, 33 to the tower) and the tiny models 27 (3 and 24). The noise-correlation cue is one channel in $[-1,1]$: the local ($7{\times}7$) correlation between the albedo-demodulated high-pass of frame $t$'s radiance and that of frames $t{\pm}1$ at the same \emph{screen} pixel, masked by the window's validity, so it is near one where noise is fixed on screen and zero on cold frames. The temporal kernels read the neighbors' warped linear radiance directly, as values to filter rather than as network input.

\begin{table}[!htbp]\centering\scriptsize
\caption{\textbf{Input channels}, in input order. Stem: the pretrained DINOv3 stem; tower: the auxiliary tower (both after the learned upsampler; every channel also reaches the two bypass blocks); fuser: the window's per-pixel compression network; TK: the temporal-kernel splat at pyramid level 0. T: \deyes{T}{1}{FT} and \dT{}; S/B/L: the up4 models. Every channel beyond the first 18 enters through zero-initialized weights.}
\label{tab:inputs}
\setlength{\tabcolsep}{3pt}
\begin{tabular}{p{0.42\textwidth}cp{0.19\textwidth}cc}
\toprule
channel group & ch. & enters & T & S/B/L \\
\midrule
noisy radiance $x_t$, $\mu$-law (Section~\ref{sec:method}) & 3 & stem & \checkmark & \checkmark \\
depth $\log(1{+}1/z)$; shading normal; diffuse albedo & 1+3+3 & tower & \checkmark & \checkmark \\
accumulated radiance $A_t$; reprojected previous output $\hat{x}_{t-1}$ & 3+3 & tower & \checkmark & \checkmark \\
accumulator validity mask, $m_g$ (Section~\ref{sec:method}) & 1 & tower & \checkmark & \checkmark \\
sample-count plane, $s$ clamped at $s_{\max}{=}128$ (Section~\ref{sec:method}) & 1 & tower & \checkmark & \checkmark \\
\midrule
previous frame's depth, normal, albedo, reprojected & 1+3+3 & tower & \checkmark & \checkmark \\
$m_g$ again, as a separate input slice & 1 & tower & \checkmark & \checkmark \\
log-radiance $\log_2(\text{luma}/\text{mean})/8$, unclipped & 1 & tower & \checkmark & \checkmark \\
window: fuser output & 8 & tower & -- & \checkmark \\
noise-correlation cue & 1 & tower; fuser & -- & \checkmark \\
\midrule
\emph{total network input} & & & 27 & 36 \\
\midrule
\multicolumn{5}{l}{\emph{read outside the network input: compressed by the fuser into the window channels above, or filtered by the temporal kernels}} \\
window, per neighbor $t{+}k$, $k \in \{\pm1,\pm2,\pm3\}$: radiance ($\mu$-law by frame $t$'s mean), log-depth, normal (rotated to frame $t$'s camera), albedo, validity & 6$\times$11 & fuser & -- & \checkmark \\
window, per neighbor: warped linear radiance $\times$ validity & 6$\times$3 & TK (filtered) & -- & \checkmark \\
\bottomrule
\end{tabular}
\end{table}

\paragraph{Temporal window.} Conditioning on neighboring frames is standard in production denoisers~\citep{vogels2018denoising,zhang2026rana}. On video, for the up4 models, the three previous and three following frames are reprojected to frame $t$ by depth and camera; their 66 channels (11 per frame: radiance, depth, normal, albedo and a validity mask) and the noise-correlation cue (Table~\ref{tab:inputs}) are compressed by a learned per-pixel layer into eight of the input channels, and a temporal-kernel head predicts, per neighbor and pixel, a $5{\times}5$ kernel and a mixing weight that splat that neighbor's linear radiance into the finest pyramid level before the blend with the previous output, so each output pixel draws on the radiance of frames $t{-}3$ to $t{+}3$. On the warm protocol the frame at $t{-}3$ is therefore denoised with frames $t{-}6..t$: the window adds a three-frame delay, so the small, base and large models are offline denoisers; the tiny models have no window and are causal. The window stack (window fuser, temporal kernels and noise cue) costs 10.5\,GMACs per $256^2$ input at every size (5\% of \dS's 219), and its effect is isolated in Appendix~\ref{app:whynppd}.

\paragraph{Decoder and heads.} The decoder turns the trunk's features into kernel parameters at the six scales of the partitioning pyramid. A six-level top-down decoder (widths 32--192, ConvNeXt blocks with per-pixel LayerNorm) fuses the encoder taps by addition through $1{\times}1$ laterals, so it is independent of trunk width and the four sizes differ only in the lateral shapes. Levels $/1$ and $/2$ also receive the raw input channels through two small bypass blocks. Each level ends in a three-layer $3{\times}3$ head.

\paragraph{Partitioning pyramid.} Following NPPD~\citep{balint2023nppd}, the heads' outputs parameterize a partitioning pyramid of small non-negative kernels at six scales, applied to linear radiance (Section~\ref{sec:method}). Below, $\sigma$ is the logistic function, and every blend ($\lambda$, $\beta$, $g$), strength ($\gamma$), logit ($z$, $\zeta$, $f$) and band weight ($\pi$) is a per-pixel map that the heads predict anew per frame: each coarser level's head predicts that level's kernel and upsampling logits, a separate temporal-kernel head predicts the logits and weights of Eq.~\ref{eq:tk}, and the finest level's head predicts all the others.

\emph{Reprojection.} A buffer $h$ of frame $t{-}1$ is brought to frame $t$ by $\mathcal{M}(h)(p) = h\big(p + v_t(p)\big)$, where $v_t(p)$ is the renderer's screen-space motion vector from pixel $p$ to the position of its surface point in frame $t{-}1$ (the mean over the pixel's samples), $h$ is interpolated bilinearly, and values outside the frame are zero. The coverage mask $m = \mathcal{M}(\mathbf{1}) \in [0,1]$ is the fraction of a pixel's bilinear footprint that lands inside the previous frame; the pyramid's history blends use it, and the geometric-validity mask $m_g$ of Section~\ref{sec:method} multiplies it by the depth and normal tests.

\emph{Splat.} For an image $b$ and kernel logits $z$ with $n{\times}n$ taps per pixel, $n$ odd,
\begin{equation}
\mathcal{S}_{z}(b)(p) = \sum_{q:\; p-q \in \mathcal{N}_n} w_q(p - q)\, b(q), \qquad w_q = \mathrm{softmax}\big(z_q\big),
\label{eq:splat}
\end{equation}
with offsets $\mathcal{N}_n = \{-\tfrac{n-1}{2},\dots,\tfrac{n-1}{2}\}^2$, where the softmax runs over the $n^2$ logits $z_q$ predicted at the \emph{source} pixel $q$. Eq.~\ref{eq:splat} is a scatter: every source pixel distributes its value to its neighbors with non-negative weights that sum to one, which conserves radiance away from the frame border; the weights an output pixel receives need not sum to one, so an output is not a weighted average of its inputs and can exceed their local maximum.

\emph{Bands and levels.} The current frame's radiance is first blended with its reprojected predecessor (NPPD's input accumulation), $\hat{x}_t = \lambda \odot \mathcal{M}(\hat{x}_{t-1}) + (1-\lambda) \odot x_t$ with $\lambda = m\,\sigma(\cdot)$. A softmax over $K{=}6$ logits gives band weights $\pi_0,\dots,\pi_5$ with $\sum_i \pi_i = 1$, and band $i$ is filtered at $2^{-i}$ of the frame resolution:
\begin{equation}
d^{(i)} = \mathcal{S}_{z^{(i)}}\big(D_i(\pi_i \odot \hat{x}_t)\big), \qquad D_i(b)(p) = 4^{-i} \!\!\sum_{o \in \{0,\dots,2^i-1\}^2} \!\! b\big(2^i p + o\big),
\label{eq:bands}
\end{equation}
where $D_i$ averages $2^i{\times}2^i$ blocks, and the kernels have $7{\times}7$ taps at level 0 and $5{\times}5$ below. The levels are recombined coarse to fine, $r^{(5)} = d^{(5)}$ and $r^{(i)} = d^{(i)} + U_{\zeta^{(i+1)}}\big(r^{(i+1)}\big)$ for $i = 4, \dots, 0$, with the learned $2{\times}$ upsampling
\begin{equation}
U_{\zeta}(r)(p) = 4 \!\!\sum_{j:\; p - 2j \in \{-1,0,1,2\}^2} \!\! u_j(p - 2j)\, r(j), \qquad u_j = \mathrm{softmax}\big(\zeta_j\big),
\label{eq:up}
\end{equation}
in which each coarse pixel $j$ spreads its value over the $4{\times}4$ block of finer pixels centered on its $2{\times}2$ block, with 16 softmax weights predicted at $j$ by the coarser level's head; the factor four conserves its radiance, since a coarse value is the mean of four finer pixels.

\emph{Temporal kernels.} For the models with the $\pm$3-frame window (small, base and large), the noisy radiance of each neighbor frame $t{+}k$, $k \in \{\pm1, \pm2, \pm3\}$, is warped to frame $t$ by its depth and the camera motion ($\mathcal{W}_k$, bilinear) with a validity mask $v_k \in [0,1]$ (inside the frame and consistent in depth and normal), and splatted into the finest level:
\begin{equation}
\tilde{r} = r^{(0)} + \gamma \odot \sum_{k} a_k \odot \Big( \mathcal{S}_{z_k}\big(v_k \odot \mathcal{W}_k(x_{t+k})\big) - r^{(0)} \Big),
\label{eq:tk}
\end{equation}
with $5{\times}5$ kernels per neighbor, frame weights $(a_\mathrm{cur}, a_{-3}, \dots, a_{3}) = \mathrm{softmax}(0, f_{-3}, \dots, f_{3})$ whose logits $f_k$ are set to $-\infty$ where $v_k = 0$ (the fixed logit 0 is the current frame's share, $a_\mathrm{cur}$), and an unconstrained strength $\gamma$ initialized at zero. Without the window, $\tilde{r} = r^{(0)}$.

\emph{Output.} The output blends $\tilde{r}$ with the splatted, reprojected previous output, gated against $\hat{x}_t$,
\begin{equation}
y_t = \hat{x}_t + g \odot \Big( \beta \odot \mathcal{S}_{z^{\mathrm{prev}}}\big(\mathcal{M}(y_{t-1})\big) + (1-\beta) \odot \tilde{r} - \hat{x}_t \Big), \qquad \beta = m\,\sigma(\cdot), \quad g = \sigma(\cdot),
\label{eq:output}
\end{equation}
where $z^{\mathrm{prev}}$ are further $5{\times}5$ kernel logits, $\beta$ is a temporal blend and $g$ a strength gate; $\lambda$ and $\beta$ vanish where the history is invalid ($m = 0$). A fixed gate changes this filter in very bright regions, as described next. The kernel weights of Eqs.~\ref{eq:splat}--\ref{eq:up} and the blends $\lambda$, $\beta$ and $g$ are non-negative, and given the predicted weights the output is linear in radiance. The recurrence is detached (no backpropagation through time); a consecutive-frame sampler carries state across optimizer steps.
\paragraph{Very bright regions.} The pyramid averages neighboring pixels. Next to a sun disk, which can be more than $10^5$ times brighter than the frame mean, even a small misplaced filter weight smears light into the surroundings or dims the disk, and the $\mu$-law input cannot warn the network, because it clips at 18 times the frame mean. A fixed rule therefore switches the filter off in such regions. With $L(q)$ the channel mean of $\hat{x}_t$ at pixel $q$, $\bar{L}$ its mean over the frame and $\mathcal{N}_3(p)$ the $3{\times}3$ neighborhood of $p$,
\begin{equation}
\ell(p) = \min_{q \in \mathcal{N}_3(p)} \log_2 \frac{L(q)}{\bar{L}}, \qquad \eta(p) = \mathrm{clip}\Big(\frac{\ell(p) - \log_2 18}{4},\, 0,\, 1\Big).
\label{eq:gate}
\end{equation}
The gate $\eta$ is 0 up to 18 times the frame mean and 1 from 288 times, four doublings later. As it opens, the band weights move to the finest level, $\pi \leftarrow (1-\eta)\,\pi + \eta\, e_0$ ($e_0$ selects level 0), the level-0 kernels move to their center tap, $w^{(0)} \leftarrow (1-\eta)\, w^{(0)} + \eta\, \delta$, and $\gamma$ and $\beta$ are multiplied by $1-\eta$. The minimum keeps isolated fireflies, whose neighbors are dark, filtered. The threshold follows from the $\mu$-law clip; the $3{\times}3$ size and the ramp were set by hand and not swept.

The gate is a safeguard: in development, one of three training seeds dimmed a synthetic sun cut by the image edge, and applying the gate to that model corrected it. The released models are trained with the gate but depend on it little: switching it off at inference still keeps 99\% of the sun's brightness and changes mean PSNR by at most 0.01\,dB on every protocol, except for the interactive model on \nbw{}, which loses 0.04\,dB. We did not train without it.

\renewcommand{\floatpagefraction}{0.8}\renewcommand{\bottomfraction}{0.8}\setcounter{topnumber}{4}\setcounter{bottomnumber}{3}\setcounter{totalnumber}{6}
\makeatletter\setlength{\@fptop}{0pt}\setlength{\@fpsep}{12pt plus 4pt}\setlength{\@fpbot}{0pt plus 1fil}\makeatother

\section{Kernel footprints}
\label{sec:supp_mechanism}\label{app:sizes}

\begin{figure}[!ht]\centering
\includegraphics[width=\textwidth]{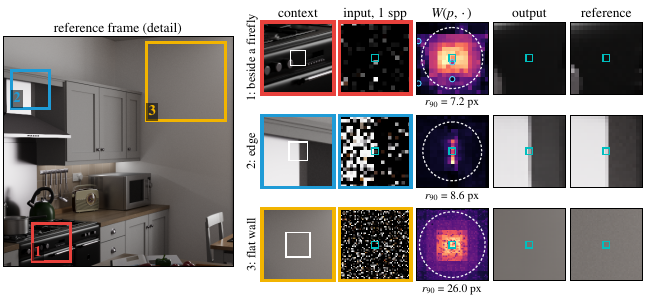}
\caption{%
\textbf{Which input pixels \dS{} averages to produce one output pixel} (\emph{kitchen}, 1\,spp). Each row follows one output pixel $p$ (cyan square) in one of the three regions boxed on the left. The map $W(p,\cdot)$ shows how much each input pixel contributes to $p$ (square-root color scale); the dashed circle, of radius $r_{90}$, holds 90\% of that weight. \textbf{Beside a firefly} the kernel stays compact and all but ignores the brightest sample, which is 940$\times$ the local reference and gets 0.4\% of the peak weight (blue circles: samples above 10$\times$ the local reference). \textbf{On an edge}, 76\% of the weight lies in a 3-pixel strip along the edge. \textbf{On a flat wall} the kernel spreads wide. \textbf{How $W$ is computed.} The network never outputs $W$: it splits the input into six bands, averages each down to its own resolution, filters it there with small predicted kernels, and upsamples and adds the results from coarse to fine. With the predicted weights held fixed, the output is a weighted sum of the input pixels, $y(p)=\sum_q W(p,q)\,x(q)$, so $W(p,q)=\partial y(p)/\partial x(q)$, and one backward pass from $p$ gives the exact weight of every input pixel at once. A forward pass would show the effect of only one input pixel $q$ at a time.}
\label{fig:supp_footprints}\end{figure}

Figure~\ref{fig:supp_footprints} shows which input pixels \dS{} averages to form one output pixel.

\section{Metrics, references and latency}
\label{app:metrics}
\paragraph{Metrics.} PSNR, SSIM~\citep{wang2004ssim} and MS-SSIM~\citep{wang2003msssim} (\texttt{piq}~0.8.0, \texttt{data\_range}=1) and LPIPS~\citep{zhang2018lpips} (VGG, \texttt{torchmetrics}~1.8.2) are computed in floating point on frames tonemapped with the ACES curve~\citep{arrighetti2017aces} (Hill's RRT+ODT fit), gamma 2.2 and clamped to $[0,1]$. $\mathcal{L}_1$ is the mean absolute error of linear radiance, and SMAPE is the mean of $|y - R| / (|y| + |R| + 10^{-2})$ over pixels and channels, for output $y$ and reference $R$; SMAPE is scale-relative and therefore usable on unbounded HDR values, but it is not a perceptual metric. Temporal metrics are computed on lossless 8-bit WebP exports of the tonemapped warm sequences, scaled to $[0,1]$, with Noisebase's implementation. With $\Delta y_t = y_t - y_{t-1}$ and $\Delta R_t = R_t - R_{t-1}$, tPSNR is the mean over $t \ge 1$ of $10\log_{10}\!\big(1/\mathrm{MSE}(\Delta y_t, \Delta R_t)\big)$, and tRMAE the mean over $t \ge 1$ of $\tfrac{1}{3}\,\mathrm{mean}\big(|\Delta y_t - \Delta R_t| / (|\Delta R_t| + 10^{-2})\big)$, the inner mean over pixels and channels (the factor $\tfrac{1}{3}$ is Noisebase's). FVVDP is FovVideoVDP~v1.2 (\texttt{pyfvvdp}~1.2.0), non-foveated, on each whole sequence at 30 frames per second with the \texttt{standard\_fhd} display model: a 24-inch $1920{\times}1080$ sRGB display with 200\,cd/m$^2$ peak luminance and 1000:1 contrast, under 250\,lux ambient light, viewed from 0.6\,m. Per-sequence scores are averaged with weights proportional to frame count.

\paragraph{OIDN settings.} We run OIDN as Intel documents: its albedo filter first denoises the albedo and its normal filter the normals, and the radiance is then denoised with these clean buffers as guides, all at the highest quality setting. These are three separate networks, 11.5M parameters in total.

\paragraph{OptiX on very bright pixels.} OptiX dims extreme highlights. On \emph{bistro1-day}, whose opening frames contain the sun, the reference and OIDN peak near $9.7{\times}10^{5}$ and OptiX near $2{\times}10^{4}$, so its $\mathcal{L}_1$ on such a frame is 21.8 against about 0.2 for OIDN. The metrics on linear radiance ($\mathcal{L}_1$ and SMAPE) therefore penalize OptiX heavily on these few frames, while the tonemapped metrics barely change.

\paragraph{DMRD's HDR clamp.} DMRD clamps linear radiance at $e^{2.2}{-}1\approx 8.02$ on input and output; like every method, it is scored against the unclamped reference. The clamp dominates its $\mathcal{L}_1$: on the six interior scenes with more than 1\% of reference pixels above 8.02 its $\mathcal{L}_1$ is 8--27$\times$ OIDN's, against 1.5--2.5$\times$ on the 29 scenes with under 0.1\%.
\paragraph{Aggregation.} \mits{} numbers are means over the 39 scenes per sample count. Means over sample counts are arithmetic for PSNR, which corresponds to a geometric mean of MSE, and geometric means of the error ($1{-}$SSIM, $1{-}$MS-SSIM, LPIPS, SMAPE, $\mathcal{L}_1$) otherwise. Noisebase numbers are frame-pooled means over the test sequences. Each row scores all frames.
\paragraph{Reference policy.} Each \mits{} scene's reference is the mean of $n$ independent 1024-spp renders, with $n$ between 12 and 94 chosen per scene for convergence within a render budget. The scene \emph{volumetric-caustic} is excluded from every aggregate because the unidirectional path tracer we render with cannot sample its caustic beam, so its reference is wrong. Normals are the un-flipped shading normals in camera space (forward, right and up axes), the convention the Noisebase world-space normals are converted to.
\paragraph{Single-frame input on \mits{}.} \mits{} stills carry no motion vectors, so \method{} scores each exactly as a history-free training frame: the radiance is normalized by the mean, the accumulation and previous-output channels are zero, and $\lambda$ and $\beta$ are masked.

\paragraph{Run-to-run noise.} We trained the default model and the 30,000-step from-scratch network twice each, with different seeds. The two runs differ by at most 0.05\,dB on the \mits{} mean and at most 0.13\,dB on the mean of any protocol; we call this run-to-run noise. The from-scratch network at 120,000 steps is a single run.

\paragraph{Envelope.} The envelope (Section~\ref{sec:experiments}) is taken separately for each protocol, metric and sample count; Figure~\ref{fig:errred} shows which method sets it. DMRD, NRD and StatER never do. Production denoisers are evaluated as released; we cannot rule out that their training data include Noisebase or \mits{} scenes.

\begin{table}[!t]\centering\scriptsize
\caption{\textbf{Inference cost} per $1920{\times}1024$ frame on one A40 (median of 50 frames; 10 for DMRD). Warm and cold: compute time with and without history; p90: 90th percentile of the warm time; transfers: host--device copies; total: compute plus transfers. \method{} is timed as deployed (INT8), NPPD compiled in bf16 and DMRD compiled in fp16. DMRD's parameters are a frozen 461.1M U-Net and a trained 220.6M ControlNet; the other networks are trained in full. \deyes{T}{1}{FT} has nearly three times OIDN's parameters but a third of its GMACs because most of its parameters work at 1/16 and 1/32 of the frame resolution, whereas OIDN's three U-Nets do much of their work near full resolution. A dash marks a mode the method does not have; n/a: closed source (OptiX) or not a network (NRD, StatER).}
\label{tab:latency_full}
\resizebox{\textwidth}{!}{\setlength{\tabcolsep}{2.4pt}
\begin{tabular}{lrrrrrrrr}
\toprule
method & warm ms & p90 & cold ms & transfers ms & total ms & peak GB & GMACs & params M \\
\midrule
\multicolumn{9}{l}{\emph{\method{}, deployed: QAT INT8 TensorRT, a few layers fp16, custom CUDA kernels}} \\
\deyes{T}{1}{FT} & 35.2 & 35.6 & 35.0 & 6.2 & 41.5 & 4.2 & 622 & 31.7 \\
\dT{} (interactive) & 55.5 & 55.9 & 55.1 & 6.2 & 61.7 & 4.4 & 1230 & 31.8 \\
\dS{} (default) & 198.6 & 199.4 & 186.2 & 6.2 & 204.8 & 9.1 & 6574 & 53.7 \\
\deyes{B}{4}{FT} & 295.9 & 297.0 & 275.5 & 6.2 & 302.1 & 10.0 & 10770 & 91.9 \\
\deyes{L}{4}{FT} & 624.1 & 625.4 & 602.4 & 6.2 & 630.3 & 12.0 & 22713 & 200.7 \\
\midrule
NPPD small\_2 (compiled) & 70.5 & 70.7 & 70.5 & 8.5 & 79.1 & 3.3 & 1366 & 15.6 \\
NPPD small\_4 (compiled) & 75.9 & 76.0 & 75.9 & 15.5 & 91.4 & 3.7 & 1375 & 15.6 \\
NPPD large\_8 (compiled) & 331.1 & 332.1 & 331.1 & 29.8 & 360.9 & 8.5 & 4020 & 33.4 \\
NPPD large\_32 (compiled) & 386.0 & 387.2 & 386.0 & 114.6 & 500.6 & 11.8 & 4131 & 33.4 \\
OIDN 2.5 (prefiltered) & 63.2 & 63.3 & 63.2 & 10.6 & 73.9 & 0.7 & 1814 & 11.5 \\
OptiX 9.1 (AOV) & 11.4 & 11.4 & 11.4 & 52.7 & 64.1 & 0.6 & n/a & n/a \\
OptiX 9.1 (temporal AOV) & 15.2 & 15.3 & 14.8 & 54.8 & 70.0 & 0.9 & n/a & n/a \\
NRD 4.17 (ReLAX) & 3.2 & 3.2 & -- & 99.8 & 102.9 & 0.1 & n/a & 0.0 \\
DMRD (author checkpoint, fp16, compiled) & -- & -- & 18618.8 & 117.9 & 18736.8 & 9.9 & 557968 & 681.7 \\
StatER (MCL) & -- & -- & 340.3 & 16.7 & 357.0 & 1.5 & n/a & 0.0 \\
\bottomrule
\end{tabular}
}
\end{table}

\begin{table}[!htb]\centering\scriptsize
\caption{\textbf{Encoder initialization.} \dS{} with only the trunk's initialization and learning rate changed, trained for 30,000 steps; every metric is averaged over the protocol's sample counts. Gain recovered: the PSNR gain over the 30,000-step scratch network, divided by DINOv3's. DINOv3 and scratch (30k) are means of two seeds, with half their range in gray; the other rows are one run. Bold best, underlined second among the five pretrained trunks. $^\dagger$Elements permuted at random within each weight tensor. $^\ast$Four times the steps of the other rows.}
\label{tab:init}
{\small (a) \mits{}, Noisebase and temporal metrics}\par\smallskip
\begin{adjustbox}{max width=\textwidth}\setlength{\tabcolsep}{3pt}
\begin{tabular}{lc|ccc|cc|c|cc}
\toprule
 & & \multicolumn{3}{c|}{\mits{}} & \multicolumn{2}{c|}{\nbw{}} & \multicolumn{1}{c|}{\nbc{}} & \multicolumn{2}{c}{temporal (\nbw{})} \\
initialization & trunk LR & PSNR$\uparrow$ & $\mathcal{L}_1{\times}10^2\downarrow$ & LPIPS$\downarrow$ & PSNR$\uparrow$ & LPIPS$\downarrow$ & PSNR$\uparrow$ & tPSNR$\uparrow$ & FVVDP$\uparrow$ \\
\midrule
DINOv3 (LVD-1689M, self-sup.) & $\times$0.1 & \best{39.20} & \best{1.16} & \best{0.125} & \second{31.75} & \second{0.257} & \second{30.14} & \second{29.44} & \second{8.227} \\[-2pt]
 & & {\tiny\textcolor{gray}{$\pm$0.01}} & {\tiny\textcolor{gray}{$\pm$0.00}} & {\tiny\textcolor{gray}{$\pm$0.000}} & {\tiny\textcolor{gray}{$\pm$0.01}} & {\tiny\textcolor{gray}{$\pm$0.001}} & {\tiny\textcolor{gray}{$\pm$0.00}} & {\tiny\textcolor{gray}{$\pm$0.01}} & {\tiny\textcolor{gray}{$\pm$0.000}} \\
\midrule
SparK (IN-1k, masked rec.) & $\times$0.1 & \second{39.19} & \best{1.16} & \best{0.125} & \best{31.77} & \best{0.255} & \best{30.20} & \best{29.48} & \best{8.228} \\
EUPE (distilled, multi-teacher) & $\times$0.6 & 39.14 & \second{1.17} & \best{0.125} & 31.71 & \second{0.257} & 30.11 & 29.42 & 8.216 \\
IN-22k, labels & $\times$0.1 & 38.96 & 1.22 & \second{0.127} & 31.38 & 0.266 & 29.77 & 29.09 & 8.137 \\
IN-1k, labels & $\times$0.3 & 38.96 & 1.20 & \second{0.127} & 31.45 & 0.260 & 29.88 & 29.15 & 8.163 \\
\midrule
DINOv3, shuffled$^\dagger$ & $\times$1.0 & 38.46 & 1.30 & 0.133 & 31.13 & 0.268 & 29.36 & 28.80 & 8.056 \\
DINOv3, shuffled$^\dagger$ & $\times$0.1 & 38.45 & 1.31 & 0.132 & 30.97 & 0.271 & 29.29 & 28.62 & 8.071 \\
\midrule
scratch, 30k steps & -- & 38.52 & 1.28 & 0.131 & 31.17 & 0.263 & 29.48 & 28.83 & 8.132 \\[-2pt]
 & & {\tiny\textcolor{gray}{$\pm$0.02}} & {\tiny\textcolor{gray}{$\pm$0.01}} & {\tiny\textcolor{gray}{$\pm$0.000}} & {\tiny\textcolor{gray}{$\pm$0.03}} & {\tiny\textcolor{gray}{$\pm$0.001}} & {\tiny\textcolor{gray}{$\pm$0.07}} & {\tiny\textcolor{gray}{$\pm$0.04}} & {\tiny\textcolor{gray}{$\pm$0.002}} \\
\dScr{} (scratch, 120k steps)$^\ast$ & -- & 38.93 & 1.21 & 0.128 & 31.72 & 0.251 & 30.10 & 29.45 & 8.228 \\
\bottomrule
\end{tabular}
\end{adjustbox}
\par\medskip
{\small (b) RenderMan and the share of DINOv3's gain recovered}\par\smallskip
\begin{adjustbox}{max width=\textwidth}\setlength{\tabcolsep}{3pt}
\begin{tabular}{lc|cc|cc|ccccc}
\toprule
 & & \multicolumn{2}{c|}{\rmw{}} & \multicolumn{2}{c|}{\rmc{}} & \multicolumn{5}{c}{gain recovered (PSNR)} \\
initialization & trunk LR & PSNR$\uparrow$ & LPIPS$\downarrow$ & PSNR$\uparrow$ & LPIPS$\downarrow$ & \mits{} & \nbw{} & \nbc{} & \rmw{} & \rmc{} \\
\midrule
DINOv3 (LVD-1689M, self-sup.) & $\times$0.1 & \second{30.34} & \second{0.190} & \best{29.50} & \second{0.193} & -- & -- & -- & -- & -- \\[-2pt]
 & & {\tiny\textcolor{gray}{$\pm$0.03}} & {\tiny\textcolor{gray}{$\pm$0.001}} & {\tiny\textcolor{gray}{$\pm$0.04}} & {\tiny\textcolor{gray}{$\pm$0.000}} & & & & & \\
\midrule
SparK (IN-1k, masked rec.) & $\times$0.1 & 30.25 & \second{0.190} & 29.41 & \second{0.193} & 0.98 & 1.04 & 1.10 & 0.74 & 0.78 \\
EUPE (distilled, multi-teacher) & $\times$0.6 & \best{30.35} & 0.193 & \second{29.49} & \second{0.193} & 0.91 & 0.94 & 0.95 & 1.05 & 0.97 \\
IN-22k, labels & $\times$0.1 & 30.25 & 0.191 & 29.39 & \second{0.193} & 0.65 & 0.36 & 0.43 & 0.74 & 0.76 \\
IN-1k, labels & $\times$0.3 & 30.07 & \best{0.186} & 29.27 & \best{0.192} & 0.64 & 0.49 & 0.61 & 0.20 & 0.48 \\
\midrule
DINOv3, shuffled$^\dagger$ & $\times$1.0 & 29.83 & 0.185 & 28.83 & 0.192 & $-$0.08 & $-$0.07 & $-$0.19 & $-$0.52 & $-$0.54 \\
DINOv3, shuffled$^\dagger$ & $\times$0.1 & 29.90 & 0.192 & 29.01 & 0.195 & $-$0.10 & $-$0.35 & $-$0.30 & $-$0.30 & $-$0.14 \\
\midrule
scratch, 30k steps & -- & 30.00 & 0.182 & 29.07 & 0.192 & -- & -- & -- & -- & -- \\[-2pt]
 & & {\tiny\textcolor{gray}{$\pm$0.01}} & {\tiny\textcolor{gray}{$\pm$0.001}} & {\tiny\textcolor{gray}{$\pm$0.00}} & {\tiny\textcolor{gray}{$\pm$0.003}} & & & & & \\
\dScr{} (scratch, 120k steps)$^\ast$ & -- & 30.12 & 0.186 & 29.08 & 0.195 & 0.60 & 0.94 & 0.93 & 0.36 & 0.03 \\
\bottomrule
\end{tabular}
\end{adjustbox}
\end{table}

\paragraph{Compute time.}\label{app:latency} Every latency in the main text and figures is \emph{compute time}: all work on the GPU, without host--device transfers, as the median over the timed frames (Table~\ref{tab:latency_full}). For \method{} it includes the temporal preparation (7.6\,ms with history, 4.6\,ms without), because NPPD's step also contains a reprojection. OIDN's time covers its three networks (the denoiser and the albedo and normal prefilters), and DMRD's its whole sampler. Compiled with TensorRT in fp16 instead, NPPD's 2- and 4-spp checkpoints take 58.8 and 64.2\,ms, still slower than the interactive model (\revLatTtwo\,ms), and its larger ones get slower. NRD is timed at the GPU's boost clock in its default configuration; the diffuse-only configuration we score takes 1.6\,ms. On \mits{} every method is timed at each scene's resolution. Each deployed \method{} network matches its PyTorch model to within 0.015\,dB per protocol; all quality numbers are the PyTorch models'.

\section{Which pretraining? Encoder initialization}
\label{app:init}

Table~\ref{tab:init} and Figure~\ref{fig:init} replace the DINOv3 trunk of \dS{} by other ConvNeXt-S initializations and keep the rest of the recipe, which was tuned for DINOv3. Only the trunk's learning-rate multiplier is set per initialization, from short probes. We use the EUPE weights under Meta's FAIR Noncommercial Research License.

\textbf{Pretraining without class labels recovers most or all of the gain.} SparK~\citep{tian2023spark}, masked reconstruction on ImageNet-1k, ties DINOv3 on \mits{} and Noisebase and trails it by 0.09\,dB on RenderMan, all within run-to-run noise. EUPE~\citep{zhu2026eupe}, distilled from several expert encoders, recovers \aiEupeShare\%. \textbf{Supervised classification recovers only part of it:} \aiSupMitShare\% on \mits{} and \aiSupNbShare\% on Noisebase. SparK and the IN-1k classifier saw the same images, so the pretraining objective matters, not only the data. Randomly permuting the elements of every DINOv3 tensor keeps the weight statistics but destroys what was learned, and it recovers none of the gain at either learning rate.

\section{Training recipe: pretrained and from scratch}
\label{app:recipe}
Table~\ref{tab:recipe} lists the settings of the fine-tune and of the from-scratch network. Both use the same augmentations and regularizers. \textbf{Training length.} We train each network until doubling its steps gains less than 0.1\,dB averaged over the five protocols, about the run-to-run noise. That is 30,000 steps for the fine-tune (60,000 adds only 0.03\,dB, and RenderMan quality falls) and 120,000 for scratch (240,000 loses 0.05\,dB). \textbf{Frozen trunk (\textit{LoRA}).} These models (scores in Table~\ref{tab:lora_acl}) keep the pretrained trunk frozen and train rank-64 LoRA factors on both pointwise convolutions of every ConvNeXt block, plus the LayerNorm affines: $\trainableM$M of $\totalM$M parameters for the small model. The factors are folded into the trunk after training, so size and latency are those of the fine-tuned network.

\begin{table}[!htbp]\centering\scriptsize
\caption{\textbf{Training recipe}, \dS{} against \dScr{}, the same network with the DINOv3 initialization removed.}
\label{tab:recipe}
\setlength{\tabcolsep}{3pt}
\begin{tabular}{p{0.2\textwidth}p{0.38\textwidth}p{0.36\textwidth}}
\toprule
 & \dS & \dScr \\
\midrule
initialization & DINOv3 ConvNeXt-S trunk & random (ConvNeXt default) \\
trainable & every parameter & every parameter \\
peak learning rate & $1.4{\times}10^{-3}$; trunk $\times 0.1$ & $1.4{\times}10^{-3}$, every parameter \\
schedule & cosine, 150 warm-up steps & same \\
horizon & 30,000 steps & 120,000 steps \\
optimizer & AdamW, $\beta{=}(0.9, 0.95)$, $\epsilon{=}10^{-6}$, weight decay 0.01 & same \\
gradient clip & 4 & 4 \\
weight averaging & EMA, decay 0.9999 & same \\
batch & 64: 32 warm rows (consecutive frames), 32 cold & same \\
loss & $8\,\ell_{\mathrm{SMAPE}} + 0.1\,\ell_{\mathrm{perc}}$, plus SMAPE on warm-row pixels moving 0.25--8\,px per frame & same \\
data & 973 Noisebase sequences (NPPD's training split) & same \\
\midrule
inputs & Section~\ref{sec:method}, plus the previous frame's buffers with a geometric-validity mask, a log-radiance channel, and the $\pm$3-frame window with temporal kernels and noise cue & same \\
geometric augmentation & one of the 8 flips/rotations, drawn per cold row and once per 64-frame chunk for warm rows; normal flips & same \\
photometric augmentation & color tint, feathered CutMix (cold rows), sun-disk paste (cold rows), thin-lens depth of field, participating media, color-correlated albedo noise, noise lock (warm rows); Table~\ref{tab:aug_acl} & same \\
sample-count mix & 1--32\,spp ramp; synthetic high-spp rows (residual scaled by $(32/k)^{0.4}$, i.e.\ variance exponent 0.8; 24\% of rows), upward sample-count jitter, plane clamped at 128 & same \\
buffer dropout & $p{=}0.30$, uniform over the 15 subsets of depth, normal, albedo, sample-count plane & same \\
\bottomrule
\end{tabular}
\end{table}

\section{Training augmentations}
\label{app:aug}
\begin{table}[!tbp]
\centering
\caption{\textbf{Training augmentations.} $p$: probability per row; in parentheses, the rate realized in training where it differs. Warm rows are 64-frame chunks and cold rows independent frames, 32 of each per batch; ``chunk'': drawn once per chunk; ``frame'': drawn afresh every frame. The reference always stays the exact target of the modified row. $^a$Tint and CutMix are capped together, which scales both to 0.45. $^b$CutMix needs another row with the same sample count.}
\label{tab:aug_acl}
\scriptsize
\setlength{\tabcolsep}{3pt}
\begin{tabular}{@{}p{0.19\linewidth}p{0.49\linewidth}p{0.13\linewidth}p{0.11\linewidth}@{}}
\toprule
augmentation & what it does & $p$ & rows \\
\midrule
flip / rotation & one of the 8 flips/rotations of the crop; buffers, motion and camera basis transformed together & 1 & both (chunk) \\
\arrayrulecolor{black!20}\specialrule{0.3pt}{1pt}{1pt}\arrayrulecolor{black}
buffer dropout & removes a uniformly drawn subset of \{depth, normal, albedo, sample-count plane\} & 0.30 & both (chunk) \\
\arrayrulecolor{black!20}\specialrule{0.3pt}{1pt}{1pt}\arrayrulecolor{black}
synthetic high spp & a 32-spp row's residual is scaled by $(32/k)^{0.4}$ (variance $\propto (32/k)^{0.8}$), $k \in \{64,\dots,512\}$ & 0.85 of 32-spp rows (0.24) & both (chunk) \\
\midrule
sample-count jitter (upward) & the sample-count plane reports $s \cdot 2^{U(0,3)}$ (then clamped at 128): the input is noisier than labeled & 0.5 & both (frame) \\
\arrayrulecolor{black!20}\specialrule{0.3pt}{1pt}{1pt}\arrayrulecolor{black}
color tint & per-channel gain $2^{0.5 z}$ (zero-mean $z$) on radiance, reference and albedo & 0.5 (0.45)$^a$ & both (chunk) \\
\arrayrulecolor{black!20}\specialrule{0.3pt}{1pt}{1pt}\arrayrulecolor{black}
CutMix (feathered) & pastes a rectangle (25--50\,\% of the crop) of another same-spp row, every buffer and the reference, with a Gaussian-feathered edge ($\sigma{=}4$\,px) & 0.5 (0.37)$^{a,b}$ & cold \\
\arrayrulecolor{black!20}\specialrule{0.3pt}{1pt}{1pt}\arrayrulecolor{black}
sun-disk paste & 1--3 HDR disks ($10^{3\text{--}6}\times$ the crop mean, radius 2--12\,px) with binomial pixel coverage and emitter buffers; half straddle the crop edge & 0.1 & cold \\
\arrayrulecolor{black!20}\specialrule{0.3pt}{1pt}{1pt}\arrayrulecolor{black}
normal flip & turns back-facing normals toward the camera & 0.05 & both (chunk) \\
\arrayrulecolor{black!20}\specialrule{0.3pt}{1pt}{1pt}\arrayrulecolor{black}
thin-lens depth of field & reference = aperture average; radiance and buffers carry one shared lens sample per pixel, so buffer noise tracks radiance noise & 0.075 & both (chunk) \\
\arrayrulecolor{black!20}\specialrule{0.3pt}{1pt}{1pt}\arrayrulecolor{black}
participating media & haze or emissive volume; a per-pixel binomial medium fraction mixes radiance and buffers together & 0.05 & both (chunk) \\
\arrayrulecolor{black!20}\specialrule{0.3pt}{1pt}{1pt}\arrayrulecolor{black}
color-correlated albedo noise & albedo $\times (1 + \gamma n)$, $n$ correlated with the row's radiance residual & 0.5 & both (frame) \\
\arrayrulecolor{black!20}\specialrule{0.3pt}{1pt}{1pt}\arrayrulecolor{black}
noise lock & keeps the chunk's first-frame noise at fixed screen pixels on a fraction $\rho \sim U(0.5,1)$ of pixels in later frames & 0.4 & warm \\
\bottomrule
\end{tabular}

\end{table}

Table~\ref{tab:aug_acl} lists the training augmentations. They imitate light-transport and camera effects that the training set lacks, such as depth of field, fog and sun disks. Half of each batch is \emph{warm} (32 chunks of 64 consecutive frames, which carry history and feed the $\pm$3-frame window) and half \emph{cold} (32 independent frames). A cold row redraws every augmentation at each step. A warm row draws once per chunk, so that neighboring frames show one consistent scene; only the per-pixel sampling noise is redrawn every frame. Exceptions are stated below. No \mits{} or RenderMan frame was used for training, but both guided recipe choices.

\paragraph{Color tint.} One random gain per color channel ($2^{0.5z}$, with $z$ normal and of zero mean over the channels) multiplies the radiance, reference and albedo without changing the overall brightness; albedo is clamped to $[0,1]$. The probabilities of tint and CutMix are capped together, so that at least 30\% of rows get neither.

\paragraph{CutMix (feathered).} We paste a rectangle from another cold row with the same sample count~\citep{yun2019cutmix} into every buffer, with a soft edge ($\sigma = 4$\,px). The reference is pasted too, so the target stays exact. If the 16-row micro-batch holds no such row, nothing is pasted (18\% of draws), which leaves 37\% of cold rows mixed. Warm rows are excluded, because the pasted depth would not match the recipient's cameras and the window would misalign it.

\paragraph{Synthetic bright spots (sun paste).} Real scenes contain small, very bright emitters such as the sun, which the $\mu$-law input compresses (Section~\ref{sec:method}). We paste one to three synthetic disks. Where a disk covers part of a pixel, the noisy input mixes in its radiance by a binomial draw over the row's $n$ samples, as an $n$-spp render would, and the reference takes the exact average. The auxiliary buffers there look as they do for an emitter (zero albedo and log-depth, one constant normal). Half of the disks straddle the crop edge, so that the network also sees cut-off suns.

\paragraph{Normal flip.} Back-facing normals are turned toward the camera, as some renderers do for two-sided surfaces.

\paragraph{Thin-lens depth of field.} We simulate defocus with a thin lens~\citep{potmesil1981lens}. The focus lies at a random quantile (0.05--0.6) of the row's inverse depth, and the blur size (90th-percentile circle of confusion) is log-uniform between 1 and 10\,px. The reference is the average over the aperture (48 taps). At each pixel the radiance and the auxiliary buffers share one random lens sample, scaled by $1/\sqrt{n}$ around that average, so their noise is correlated, as in a real render with defocus. Motion vectors stay at the lens center.

\paragraph{Synthetic fog and flames (participating media).} A smooth random density field is placed in front of the surface: gray haze that takes the blurred color of the scene (60\%), or a glowing, flame-like volume at 2--40 times the mean luminance (40\%). Its peak opacity is 0.25--0.9. At each pixel a binomial share of the $n$ samples hits the medium, and this share mixes radiance, albedo, normal and depth together, so the buffers are noisy in step with the radiance; the reference uses the expected share. The field is fixed to the crop and does not follow the motion vectors, which is an approximation.

\paragraph{Noise lock.} Some renderers reuse their per-pixel random sequences across frames, so part of the noise stays fixed on screen. The Noisebase test sequences do this, but the training sequences never do. A denoiser with history can mistake fixed noise for texture and smear it into slow-motion streaks (Figure~\ref{fig:streak_fix}). We therefore take the relative noise of a chunk's first frame and repeat it in all later frames, at a random 50--100\% of the \emph{screen} pixels. The reference is untouched. We pair this with an extra SMAPE loss term (Section~\ref{sec:training}) on pixels that move 0.25--8\,px per frame, the speeds at which the streaks appear. The noise lock is what prevents them; the loss term alone adds only a small gain (Table~\ref{tab:aug_loo}).

\begin{figure}[!htbp]
\centering
\includegraphics[width=\textwidth]{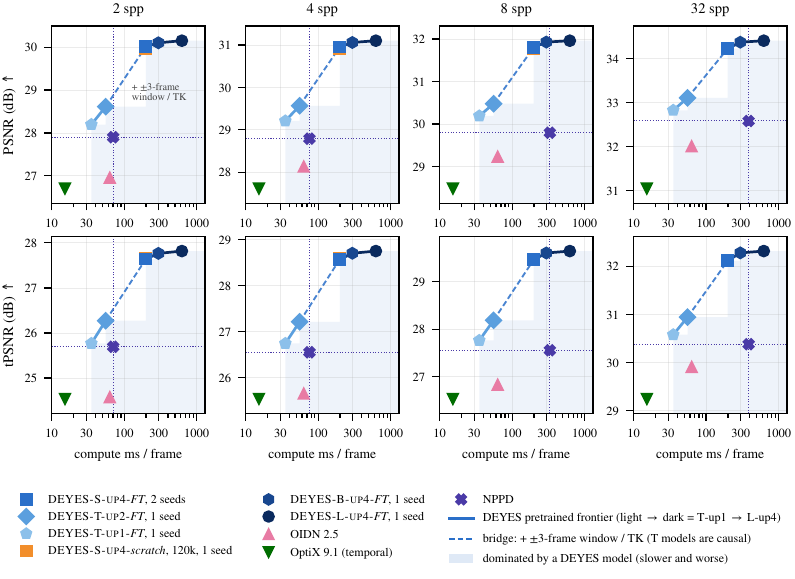}
\caption{\textbf{Quality against compute time on \nbw{}}, per $1920{\times}1024$ frame on one A40. Blue: our pretrained models, from the smallest (light) to the largest (dark); orange: the from-scratch network. Anything in the shaded area is both slower and worse than one of our models. The dashed step marks where the models gain the $\pm$3-frame window. Dotted lines: NPPD, with its checkpoint for each sample count. All our models beat every baseline on both metrics at every sample count, and all but the largest are faster than NPPD at 8 and 32\,spp. NRD, 3--16\,dB lower, is not drawn.}
\label{fig:nbwarm}
\end{figure}

\paragraph{Color-correlated albedo noise.} Production renderers average the albedo over the same samples as the radiance, so its noise falls on the same pixels, whereas Noisebase's albedo is nearly noise-free. We multiply the albedo by $1 + \gamma n$ and clamp it to $[0,1]$, where $n = \rho r + \sqrt{1-\rho^2}\,\tilde r$ mixes the relative radiance noise $r$ with a shifted copy $\tilde r$, $\gamma$ is log-uniform in $[0.05, 0.5]$ and $\rho$ uniform in $[0.5, 1]$. Half of the time only a random rectangle is affected. It is redrawn every frame, in warm rows too. It costs a little LPIPS but helps on RenderMan (Table~\ref{tab:aug_loo}).

\paragraph{Sample-count jitter.} Some renders, such as those with defocus or fog, are noisier than their sample count suggests and need stronger filtering. In training we therefore report up to $8\times$ the true count on half of the frames, which teaches the network not to rely on it too heavily. Evaluation always uses the true count.

\paragraph{Synthetic high spp.} To imitate a cleaner render with $k > 32$ samples, we scale the noise of a 32-spp row by $(32/k)^{0.4}$. We use 0.4 rather than the ideal 0.5 because the display-space error of real renders falls more slowly than theory predicts. In total 24\% of rows are synthesized.

\section{Noisebase at equal sample count}
\label{app:nbcost}
\begin{figure}[!htbp]
\centering
\includegraphics[width=\textwidth]{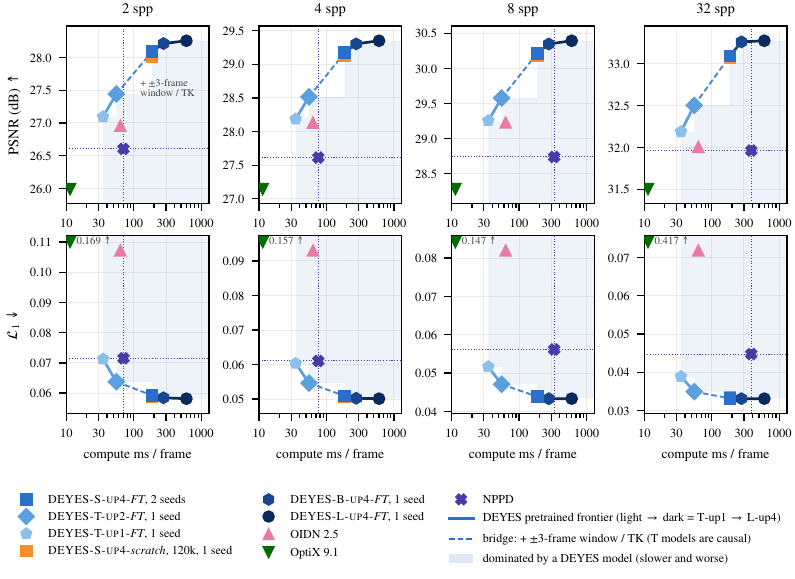}
\caption{\textbf{The same comparison on \nbc{}}, where every method sees a single frame without history or neighbors. Again, all our models beat every baseline in PSNR. StatER is far below the plotted range and is not drawn.}
\label{fig:nbcold}
\end{figure}

\begin{figure}[!tbp]
\centering
\includegraphics[width=\textwidth]{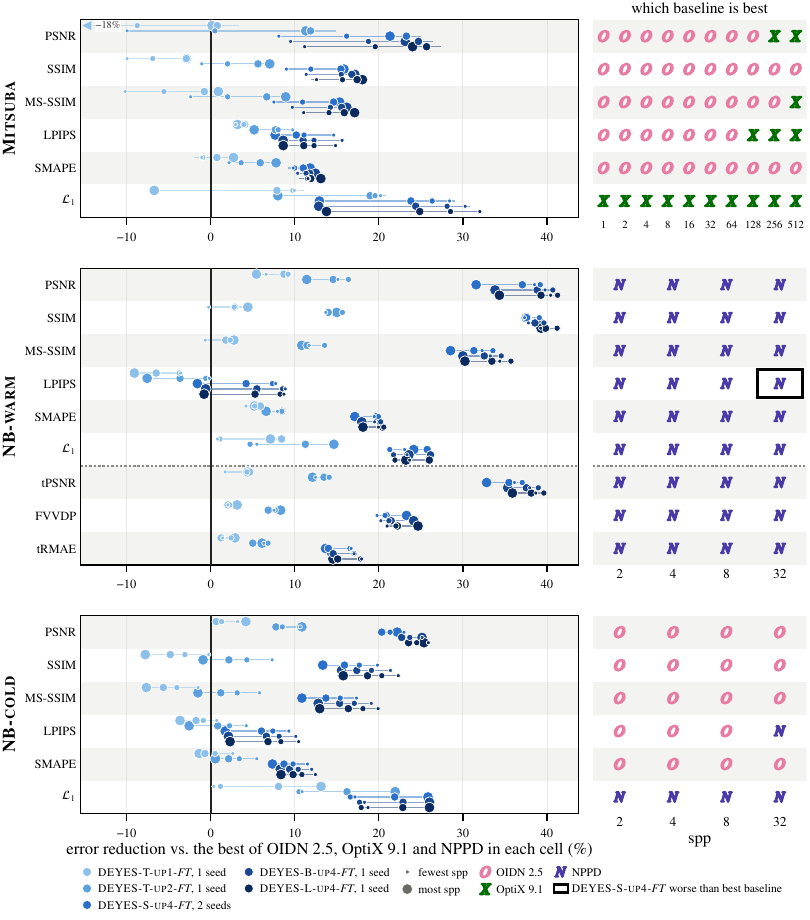}
\caption{\textbf{Error against the best baseline, cell by cell.} Left: how much less error each model makes than the best of OIDN~2.5, OptiX~9.1 and NPPD on that metric and sample count; right of zero, \method{} is better. Each lane is one model (top to bottom: up1, up2, small, base, large) and each dot one sample count, larger for more samples; arrowheads mark off-scale values. Right: which baseline is best (O OIDN, X OptiX, N NPPD). The default model wins \revSWonCells{} of the 108 spatial cells; the one it loses (black frame) is \nbw{} LPIPS at 32\,spp, which base and large lose too. \dT{} loses \revTtwoLostCells{}, on \mits{} at 1--4\,spp and on Noisebase, mostly LPIPS; \deyes{T}{1}{FT} loses \revToneLostCells{}, mostly \mits{} PSNR, SSIM and MS-SSIM. Every model wins all 12 temporal cells. Error means mean-squared error for PSNR and tPSNR, and the distance from a perfect score for SSIM, MS-SSIM and FVVDP.}
\label{fig:errred}
\end{figure}

Noisebase does not ship with render times, so we compare methods at equal sample counts and plot quality against the denoiser's compute time (Figures~\ref{fig:nbwarm} and~\ref{fig:nbcold}). Figure~\ref{fig:errred} then compares each model with the best baseline in every cell, on all three protocols.

\section{Buffer removal}
\label{app:aov}
Table~\ref{tab:aov} removes inputs from the default model at test time on \mits{}. \textbf{With only the inputs OIDN and OptiX receive} (albedo and normals), it changes by \aovAclAnDelta\,dB and still beats the envelope in all \aovAclAnAbove{} cells. \textbf{With radiance alone} it changes by \aovAclRoDelta\,dB. It still beats the envelope, whose methods do receive albedo and normals, on $\mathcal{L}_1$ at every sample count and on mean PSNR (\aovAclRoEnvMargin\,dB), though it trails on PSNR below 16\,spp. \textbf{Single inputs:} removing depth changes nothing, normals \aovAclNormalDelta\,dB and albedo \aovAclAlbedoDelta\,dB; the sample count matters most at 512\,spp (\aovAclSppFiveTwelve\,dB). \nbc{} (Table~\ref{tab:aov_nb}) shows the same pattern, except that radiance alone falls below the envelope (\aovNbRoEnv\,dB).

\begin{table}[!htbp]\centering\scriptsize
\caption{\textbf{Removing inputs at test time on \mits{}}: default model, two seeds, single-frame input. Top: PSNR of the baselines and their envelope, then the change in the default model's PSNR for each removed input. ``Albedo+normal only'' is what OIDN and OptiX receive. $\Delta$env and the margin rows give the difference to the envelope. Bottom: the same for $\mathcal{L}_1$, with absolute values $\times 10^{2}$ and changes in percent (negative: more error). $^\dagger$NPPD: best of its four checkpoints, pixel-mean inputs.}
\label{tab:aov}
\setlength{\tabcolsep}{2.8pt}
\begin{tabular}{lrrrrrrrrrrrr}
\toprule
\mits{} PSNR $\uparrow$ & 1 & 2 & 4 & 8 & 16 & 32 & 64 & 128 & 256 & 512 & mean$_{10}$ & $\Delta$env \\
\midrule
OIDN 2.5 & 32.14 & 33.60 & 34.93 & 36.29 & 37.64 & 39.00 & 40.34 & 41.68 & 43.01 & 44.29 & 38.29 & -0.03 \\
OptiX 9.1 & 31.21 & 32.77 & 34.14 & 35.58 & 37.02 & 38.48 & 39.98 & 41.52 & 43.03 & 44.52 & 37.82 & -0.49 \\
NPPD$^\dagger$ & 30.77 & 32.25 & 33.51 & 34.66 & 35.98 & 37.04 & 37.83 & 38.57 & 39.61 & 41.29 & 36.15 & -2.17 \\
envelope & 32.14 & 33.60 & 34.93 & 36.29 & 37.64 & 39.00 & 40.34 & 41.68 & 43.03 & 44.52 & 38.32 & \\
\midrule
\dS{}, all inputs & 32.51 & 34.11 & 35.51 & 37.06 & 38.57 & 40.05 & 41.49 & 42.90 & 44.28 & 45.56 & 39.20 & +0.89 \\
\midrule
$-$depth & +0.01 & +0.01 & +0.01 & +0.01 & +0.01 & +0.01 & +0.01 & +0.01 & +0.01 & +0.01 & +0.008 & +0.89 \\
$-$normal & -0.25 & -0.25 & -0.27 & -0.25 & -0.26 & -0.24 & -0.21 & -0.18 & -0.14 & -0.11 & -0.216 & +0.67 \\
$-$albedo & -0.23 & -0.32 & -0.37 & -0.42 & -0.47 & -0.49 & -0.49 & -0.48 & -0.46 & -0.44 & -0.418 & +0.47 \\
$-$depth $-$normal $-$albedo & -0.75 & -0.81 & -0.84 & -0.82 & -0.83 & -0.80 & -0.75 & -0.70 & -0.64 & -0.58 & -0.752 & +0.13 \\
albedo+normal only & -0.06 & -0.04 & -0.02 & -0.00 & +0.01 & +0.01 & +0.00 & -0.01 & -0.07 & -0.13 & -0.031 & +0.86 \\
$-$sample-count plane & -0.07 & -0.05 & -0.03 & -0.01 & +0.00 & +0.00 & -0.00 & -0.02 & -0.07 & -0.13 & -0.038 & +0.85 \\
radiance only & -0.77 & -0.82 & -0.85 & -0.82 & -0.83 & -0.80 & -0.74 & -0.69 & -0.67 & -0.68 & -0.768 & +0.12 \\
\midrule
margin: albedo+normal only $-$ env. & +0.31 & +0.47 & +0.56 & +0.77 & +0.94 & +1.06 & +1.15 & +1.21 & +1.18 & +0.91 & +0.86 & \\
margin: radiance only $-$ env. & -0.40 & -0.31 & -0.26 & -0.06 & +0.10 & +0.25 & +0.41 & +0.53 & +0.58 & +0.36 & +0.12 & \\
\midrule\midrule
\mits{} $\mathcal{L}_1$ $\downarrow$ & 1 & 2 & 4 & 8 & 16 & 32 & 64 & 128 & 256 & 512 & mean$_{10}$ & $\Delta$env \\
\midrule
OIDN 2.5 ($\times 10^{2}$) & 3.97 & 3.13 & 2.55 & 2.06 & 1.74 & 1.46 & 1.23 & 1.04 & 0.89 & 0.77 & 1.65 & -7\% \\
OptiX 9.1 ($\times 10^{2}$) & 3.65 & 2.98 & 2.43 & 2.00 & 1.67 & 1.39 & 1.16 & 0.96 & 0.80 & 0.66 & 1.53 & +0\% \\
NPPD$^\dagger$ ($\times 10^{2}$) & 3.68 & 2.99 & 2.51 & 2.12 & 1.82 & 1.58 & 1.41 & 1.28 & 1.09 & 0.99 & 1.78 & -16\% \\
envelope ($\times 10^{2}$) & 3.65 & 2.98 & 2.43 & 2.00 & 1.67 & 1.39 & 1.16 & 0.96 & 0.80 & 0.66 & 1.53 & \\
\midrule
\dS{}, all inputs ($\times 10^{2}$) & 2.61 & 2.11 & 1.75 & 1.47 & 1.23 & 1.04 & 0.89 & 0.76 & 0.66 & 0.58 & 1.16 & +24\% \\
\midrule
$-$depth & -0.1 & -0.0 & +0.1 & +0.1 & +0.2 & +0.3 & +0.3 & +0.2 & +0.2 & +0.2 & +0.1 & +24\% \\
$-$normal & -2.8 & -2.1 & -2.3 & -2.1 & -2.1 & -1.9 & -1.4 & -1.1 & -0.7 & -0.5 & -1.7 & +23\% \\
$-$albedo & -4.2 & -5.7 & -6.2 & -6.7 & -7.2 & -7.6 & -7.8 & -8.1 & -8.2 & -8.5 & -7.0 & +19\% \\
$-$depth $-$normal $-$albedo & -9.2 & -9.7 & -10.2 & -10.0 & -10.0 & -10.1 & -9.5 & -9.1 & -8.5 & -8.3 & -9.5 & +17\% \\
albedo+normal only & -0.8 & -0.6 & -0.2 & +0.0 & +0.2 & +0.3 & +0.3 & +0.2 & -0.2 & -0.8 & -0.1 & +24\% \\
$-$sample-count plane & -0.8 & -0.7 & -0.4 & -0.2 & +0.0 & +0.1 & +0.2 & +0.1 & -0.3 & -0.8 & -0.3 & +24\% \\
radiance only & -9.6 & -10.1 & -10.6 & -10.3 & -10.0 & -9.7 & -8.9 & -8.3 & -8.3 & -8.4 & -9.4 & +17\% \\
\midrule
margin: albedo+normal only vs.\ env. & +28\% & +29\% & +28\% & +26\% & +27\% & +26\% & +24\% & +22\% & +18\% & +12\% & +24\% & \\
margin: radiance only vs.\ env. & +22\% & +22\% & +20\% & +19\% & +19\% & +18\% & +17\% & +15\% & +11\% & +6\% & +17\% & \\
\bottomrule
\end{tabular}

\end{table}

\begin{table}[!htbp]\centering\scriptsize
\caption{\textbf{Removing inputs on \nbc{}} (one seed), as in Table~\ref{tab:aov}.}
\label{tab:aov_nb}
\setlength{\tabcolsep}{3.5pt}
\begin{tabular}{lrrrrrr}
\toprule
\nbc{} PSNR $\uparrow$ & 2 & 4 & 8 & 32 & mean$_4$ & $\Delta$env \\
\midrule
OIDN 2.5 & 26.95 & 28.13 & 29.23 & 32.00 & 29.08 & +0.00 \\
OptiX 9.1 & 25.99 & 27.15 & 28.29 & 31.51 & 28.23 & -0.84 \\
NPPD$^\dagger$ & 26.60 & 27.61 & 28.74 & 31.96 & 28.73 & -0.35 \\
envelope & 26.95 & 28.13 & 29.23 & 32.00 & 29.08 & \\
\midrule
\dS{}, all inputs & 28.08 & 29.17 & 30.22 & 33.09 & 30.14 & +1.06 \\
\midrule
$-$depth & -0.01 & -0.01 & -0.01 & -0.01 & -0.009 & +1.05 \\
$-$normal & -0.93 & -0.90 & -0.85 & -0.67 & -0.839 & +0.22 \\
$-$albedo & -0.87 & -0.90 & -0.91 & -0.70 & -0.847 & +0.22 \\
$-$depth $-$normal $-$albedo & -2.08 & -1.98 & -1.86 & -1.36 & -1.818 & -0.75 \\
albedo+normal only & -0.00 & +0.00 & -0.00 & -0.03 & -0.007 & +1.06 \\
$-$sample-count plane & -0.00 & +0.01 & +0.01 & -0.01 & -0.000 & +1.06 \\
radiance only & -2.06 & -1.96 & -1.85 & -1.37 & -1.810 & -0.75 \\
\midrule
margin: albedo+normal only $-$ env. & +1.13 & +1.05 & +0.99 & +1.06 & +1.06 & \\
margin: radiance only $-$ env. & -0.93 & -0.92 & -0.86 & -0.28 & -0.75 & \\
\bottomrule
\end{tabular}

\end{table}

\section{Which fine-tuned stages matter}
\label{app:knockout}
\begin{figure}[!htbp]
\centering
\includegraphics[width=\textwidth]{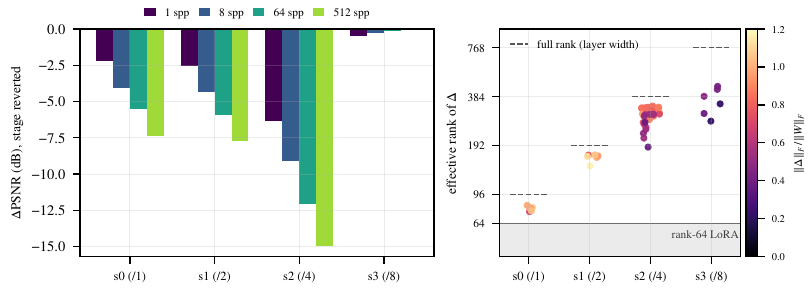}
\caption{\textbf{Where the default model depends on its fine-tuning.} Left: change in mean PSNR when one trunk stage is reset to its DINOv3 weights, at 1, 8, 64 and 512\,spp (ten \mits{} scenes, two seeds; native stride in parentheses). Right: effective rank of the fine-tuning update in each of the trunk's 72 pointwise layers (one seed), measured as the exponential of the entropy of its normalized singular values; color: size of the update relative to the pretrained weight. Dashed: the highest possible rank. Shaded: what a rank-64 LoRA update can reach.}
\label{fig:knockout_ft}
\end{figure}

How much does the network rely on the fine-tuning of each trunk stage? Figure~\ref{fig:knockout_ft} resets one stage at a time to its DINOv3 weights, keeps everything else, and re-scores ten \mits{} scenes. Resetting stage~2, which holds most of the trunk's parameters, hurts most (\koStTwoLo--\koStTwoHi\,dB). Stages 0 and 1 cost \koStZeroLo--\koStOneHi\,dB, and stage~3 at most \koStThreeHi\,dB. Except in stage~3, the loss grows with sample count. A likely reason is that a very noisy input needs wide averaging, where small mistakes in the filter weights hardly show, while an almost clean input needs narrow filters, where the same mistakes blur detail. The fine-tuning update itself is high-rank: in every layer its effective rank (at least \koMinEffRank) exceeds 64, the most that a rank-64 LoRA adapter can express.

\section{Where pretraining lowers the error: variance and bias}
\label{app:biasvar}
Does pretraining make the output more stable, or more accurate on average? We render \bvN{} of the 39 \mits{} scenes 16 times each with independent noise, at 4 and at 64\,spp, and denoise every render with the fine-tune and with the same network trained from scratch for 120,000 steps (one seed each, single frame); \emph{hair-curl} is left out because its random seeds cannot be controlled. The variance $V$ measures how much the 16 outputs differ from one another; the squared bias $B^2$ measures how far their average lies from the reference. For a pixel-channel $p$ with outputs $y_{r,p}$, $R = 16$,
\begin{equation}
m_p = \frac{1}{R}\sum_{r=1}^{R} T(y_{r,p}), \qquad V_p = \frac{1}{R-1}\sum_{r=1}^{R} \big(T(y_{r,p}) - m_p\big)^2, \qquad B^2_p = \big(m_p - T(\mathrm{ref}_p)\big)^2 - \frac{V_p}{R},
\label{eq:biasvar}
\end{equation}
where $T$ is the tone mapping under which PSNR is computed (ACES, $\gamma = 2.2$, clamped to $[0,1]$) and the last term removes the noise left in the mean $m_p$. We average both over all pixels and subtract from $B^2$ the reference's own noise, estimated from its independent renders; it cancels in every comparison between the two networks.

\begin{figure}[!b]\centering\includegraphics[width=\textwidth,height=0.76\textheight,keepaspectratio]{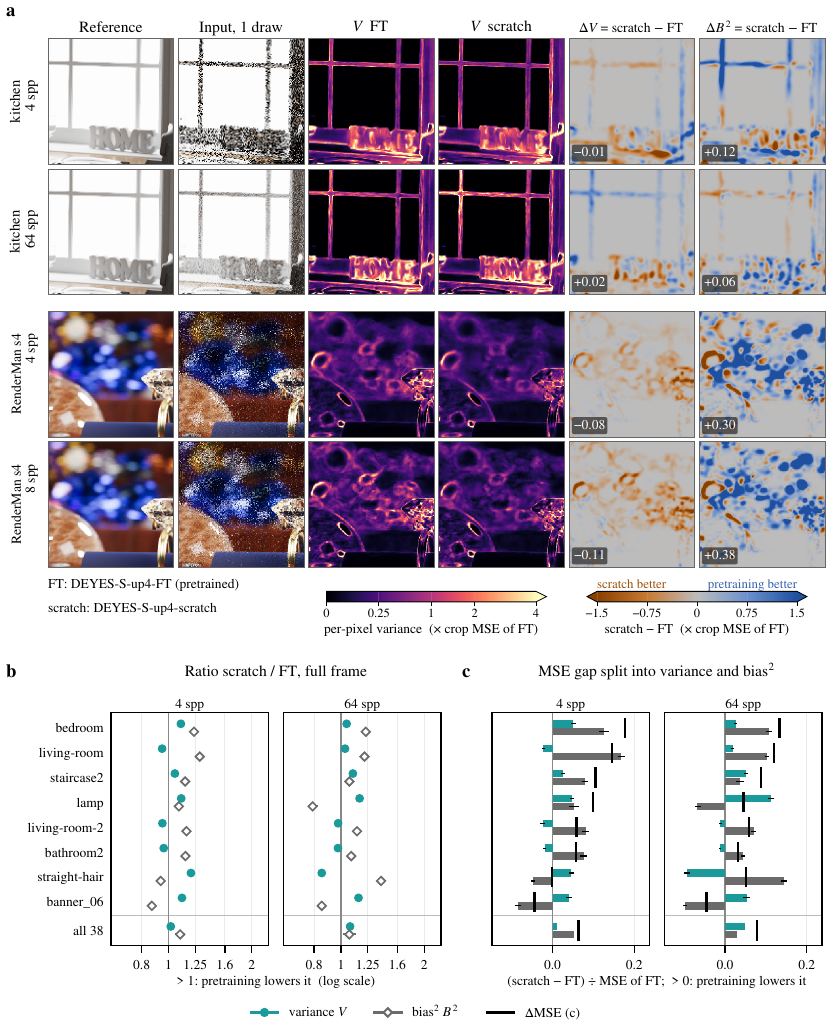}
\caption{\textbf{Where the from-scratch network's extra error comes from}, after 120,000 training steps. All differences are scratch minus fine-tune (FT), so blue areas, positive insets and bars to the right of zero favor pretraining. (a)~One \mits{} and one RenderMan scene, each from 16 independent renders. The RenderMan frame is denoised with its neighboring frames and a short history; its 8-spp row averages pairs of 4-spp renders. The crops were picked so that their gain is representative of the full frame. Maps are in units of the crop's FT mean-squared error, lightly smoothed for display; insets give the crop mean. (b)~Ratio of scratch to FT over the full frame, at 4\,spp (left) and 64\,spp (right), with 95\% bootstrap intervals; above 1, pretraining lowers that part. The eight scenes are evenly spaced in rank from the largest to the smallest gain; the last row averages all \bvN{}. (c)~The mean-squared-error gap at the same two sample counts, split into its two parts, relative to FT's error.}
\label{fig:biasvar}
\end{figure}

Pretraining lowers the mean-squared error in \bvMseFTFour{} of \bvN{} scenes at 4\,spp and in \bvMseFTSixtyFour{} at 64\,spp (Figure~\ref{fig:biasvar}). At 4\,spp most of the gain is lower bias: the from-scratch network has $\bvBGeoFour\times$ the squared bias of the fine-tune and nearly the same variance ($\bvVGeoFour\times$; geometric means). At 64\,spp both parts are lower with pretraining: the from-scratch network has $\bvVGeoSixtyFour\times$ the variance and $\bvBGeoSixtyFour\times$ the squared bias. Longer training from scratch mainly removes variance. On six of these scenes, going from 30,000 steps, the fine-tune's own schedule, to 120,000 lowers the variance ratio from 1.12 to 1.00 at 4\,spp and from 1.19 to 1.07 at 64\,spp; the squared-bias ratio stays at about 1.10 at 4\,spp and falls from 1.18 to 1.10 at 64\,spp.

\section{Temporal metrics}
\label{app:temporal}
Table~\ref{tab:temporal} scores \nbw{} with FVVDP~\citep{mantiuk2021fovvideovdp}, temporal PSNR (the PSNR of frame-to-frame differences) and temporal relative MAE. Every \method{} model beats every baseline on all three, and larger encoders score higher. Temporal PSNR and relative MAE do not see errors that stay constant over time, so read them beside the spatial PSNR of Table~\ref{tab:results}. NRD and DMRD have no lossless warm frames and are absent.

\begin{table}[!htbp]\centering\scriptsize
\caption{\textbf{Temporal metrics on \nbw{}}: FVVDP $\uparrow$ (JOD), temporal PSNR $\uparrow$ (dB) and temporal relative MAE $\downarrow$. Bold best, underlined second. $^\dagger$NPPD: the checkpoint matched to the sample count. $^\ast$\dScr{}: 120,000 steps.}
\label{tab:temporal}
\setlength{\tabcolsep}{3.5pt}
\begin{tabular}{lcccc|cccc|cccc}
\toprule
 & \multicolumn{4}{c|}{FVVDP $\uparrow$} & \multicolumn{4}{c|}{tPSNR $\uparrow$} & \multicolumn{4}{c}{tRMAE $\downarrow$} \\
spp & 2 & 4 & 8 & 32 & 2 & 4 & 8 & 32 & 2 & 4 & 8 & 32 \\
\midrule
OIDN 2.5 & 6.83 & 7.20 & 7.54 & 8.32 & 24.57 & 25.65 & 26.83 & 29.91 & 0.251 & 0.219 & 0.191 & 0.148 \\
OptiX 9.1 & 6.97 & 7.35 & 7.65 & 8.33 & 24.54 & 25.55 & 26.54 & 29.25 & 0.222 & 0.201 & 0.184 & 0.149 \\
NPPD$^\dagger$ & 7.20 & 7.52 & 7.83 & 8.48 & 25.69 & 26.55 & 27.56 & 30.38 & 0.205 & 0.190 & 0.172 & 0.143 \\
\midrule
\deyes{T}{1}{FT} & 7.25 & 7.58 & 7.88 & 8.53 & 25.77 & 26.74 & 27.76 & 30.58 & 0.202 & 0.186 & 0.170 & 0.139 \\
\dT & 7.41 & 7.71 & 7.98 & 8.61 & 26.27 & 27.21 & 28.19 & 30.94 & 0.192 & 0.177 & 0.163 & 0.134 \\
\dS & 7.75 & 8.04 & 8.28 & 8.84 & 27.64 & 28.56 & 29.46 & 32.11 & 0.171 & 0.159 & 0.148 & 0.123 \\
\dScr$^\ast$ & 7.74 & 8.03 & 8.28 & \second{8.85} & 27.67 & 28.58 & 29.46 & 32.11 & \second{0.168} & \second{0.157} & \second{0.146} & 0.123 \\
\deyes{B}{4}{FT} & \second{7.77} & \second{8.05} & \second{8.30} & 8.85 & \second{27.77} & \second{28.70} & \second{29.60} & \second{32.28} & 0.170 & 0.158 & 0.147 & \second{0.122} \\
\deyes{L}{4}{FT} & \best{7.79} & \best{8.07} & \best{8.31} & \best{8.86} & \best{27.82} & \best{28.75} & \best{29.64} & \best{32.31} & \best{0.168} & \best{0.156} & \best{0.146} & \best{0.122} \\
\bottomrule
\end{tabular}

\end{table}

\paragraph{Low-frequency flicker (LP4).}\label{app:lp4} What a viewer sees as flicker is mostly large blotches that brighten and darken from frame to frame. LP4 measures these. It takes the change of the output between consecutive frames after motion compensation, subtracts the same change of the reference, blurs the difference (Gaussian, $\sigma{=}4$\,px) and averages its magnitude over pixels with valid motion, in 8-bit luma values. Zero means that the output changes exactly as the reference does. LP4 does not count fine shimmer, errors that are constant over time, or newly revealed surfaces.

Table~\ref{tab:lp4} compares all methods. The models with the $\pm$3-frame window flicker less than every baseline on \nbw{} at every sample count (\dS{}: \lpfNbShipXLo--\lpfNbShipXHi$\times$ NPPD) and on \rmw{} at 2--8\,spp (\lpfRmShipXLo--\lpfRmShipXHi$\times$); at 32\,spp on \rmw{} the RenderMan denoiser flickers least. OIDN, which has no temporal state, flickers most. Pretraining is not the reason, since \dScr{} is lowest or second-lowest in every column. The window helps: without it, \dS{} rises to \lpfAbwinXLo--\lpfAbwinXHi$\times$ NPPD on \nbw{}. The two tiny models, which have no window, flicker more than NPPD.

\begin{table}[!htbp]\centering\scriptsize
\caption{\textbf{Low-frequency flicker (LP4 $\downarrow$, 8-bit values)} on \nbw{} and \rmw{}, averaged over sequences; in gray, the ratio to NPPD (geometric mean; below $1\times$: less flicker than NPPD). Bold lowest, underlined second. RenderMan scene s3 is left out, because its motion vectors are valid on only 24\% of its pixels. $^\dagger$NPPD: the checkpoint matched to the sample count. $^\ast$\dScr{}: 120,000 steps.}
\label{tab:lp4}
\setlength{\tabcolsep}{3pt}
\begin{tabular}{l|cccc|cccc}
\toprule
 & \multicolumn{4}{c|}{\nbw{} LP4 $\downarrow$} & \multicolumn{4}{c}{\rmw{} LP4 $\downarrow$} \\
spp & 2 & 4 & 8 & 32 & 2 & 4 & 8 & 32 \\
\midrule
OIDN 2.5 (single frame) & 2.937 & 2.271 & 1.708 & 1.017 & 3.485 & 2.733 & 2.123 & 1.254 \\[-2pt]
 & {\tiny\textcolor{gray}{2.65$\times$}} & {\tiny\textcolor{gray}{2.74$\times$}} & {\tiny\textcolor{gray}{2.53$\times$}} & {\tiny\textcolor{gray}{2.11$\times$}} & {\tiny\textcolor{gray}{1.76$\times$}} & {\tiny\textcolor{gray}{1.69$\times$}} & {\tiny\textcolor{gray}{1.55$\times$}} & {\tiny\textcolor{gray}{1.37$\times$}} \\
OptiX 9.1 (temporal) & 1.316 & 1.052 & 0.875 & 0.577 & 2.473 & 1.951 & 1.578 & 1.053 \\[-2pt]
 & {\tiny\textcolor{gray}{1.13$\times$}} & {\tiny\textcolor{gray}{1.22$\times$}} & {\tiny\textcolor{gray}{1.25$\times$}} & {\tiny\textcolor{gray}{1.21$\times$}} & {\tiny\textcolor{gray}{1.13$\times$}} & {\tiny\textcolor{gray}{1.10$\times$}} & {\tiny\textcolor{gray}{1.05$\times$}} & {\tiny\textcolor{gray}{1.06$\times$}} \\
NPPD$^\dagger$ & 1.120 & 0.854 & 0.689 & 0.475 & 2.096 & 1.728 & 1.479 & 0.960 \\
RenderMan denoiser (cross-frame) & -- & -- & -- & -- & 2.285 & 1.628 & 1.294 & \best{0.755} \\[-2pt]
 &  &  &  &  & {\tiny\textcolor{gray}{1.09$\times$}} & {\tiny\textcolor{gray}{0.94$\times$}} & {\tiny\textcolor{gray}{0.92$\times$}} & {\tiny\textcolor{gray}{0.78$\times$}} \\
\midrule
\deyes{T}{1}{FT} & 1.424 & 1.190 & 0.963 & 0.628 & 2.423 & 1.990 & 1.613 & 1.023 \\[-2pt]
 & {\tiny\textcolor{gray}{1.25$\times$}} & {\tiny\textcolor{gray}{1.40$\times$}} & {\tiny\textcolor{gray}{1.41$\times$}} & {\tiny\textcolor{gray}{1.31$\times$}} & {\tiny\textcolor{gray}{1.17$\times$}} & {\tiny\textcolor{gray}{1.19$\times$}} & {\tiny\textcolor{gray}{1.14$\times$}} & {\tiny\textcolor{gray}{1.09$\times$}} \\
\dT & 1.210 & 1.010 & 0.827 & 0.539 & 2.289 & 1.879 & 1.535 & 0.996 \\[-2pt]
 & {\tiny\textcolor{gray}{1.06$\times$}} & {\tiny\textcolor{gray}{1.19$\times$}} & {\tiny\textcolor{gray}{1.21$\times$}} & {\tiny\textcolor{gray}{1.13$\times$}} & {\tiny\textcolor{gray}{1.10$\times$}} & {\tiny\textcolor{gray}{1.11$\times$}} & {\tiny\textcolor{gray}{1.07$\times$}} & {\tiny\textcolor{gray}{1.05$\times$}} \\
\dS{} (two seeds) & 0.791 & 0.679 & 0.589 & 0.415 & 1.798 & 1.472 & \second{1.195} & 0.815 \\[-2pt]
 & {\tiny\textcolor{gray}{0.68$\times$}} & {\tiny\textcolor{gray}{0.79$\times$}} & {\tiny\textcolor{gray}{0.86$\times$}} & {\tiny\textcolor{gray}{0.87$\times$}} & {\tiny\textcolor{gray}{0.83$\times$}} & {\tiny\textcolor{gray}{0.84$\times$}} & {\tiny\textcolor{gray}{0.81$\times$}} & {\tiny\textcolor{gray}{0.85$\times$}} \\
\dScr{} (120,000 steps)$^\ast$ & \second{0.770} & \second{0.666} & \second{0.577} & \best{0.403} & \best{1.731} & \best{1.434} & \best{1.178} & \second{0.801} \\[-2pt]
 & {\tiny\textcolor{gray}{0.66$\times$}} & {\tiny\textcolor{gray}{0.78$\times$}} & {\tiny\textcolor{gray}{0.84$\times$}} & {\tiny\textcolor{gray}{0.85$\times$}} & {\tiny\textcolor{gray}{0.79$\times$}} & {\tiny\textcolor{gray}{0.81$\times$}} & {\tiny\textcolor{gray}{0.79$\times$}} & {\tiny\textcolor{gray}{0.83$\times$}} \\
\deyes{B}{4}{FT} & 0.780 & 0.669 & 0.580 & 0.409 & 1.813 & 1.473 & 1.202 & 0.810 \\[-2pt]
 & {\tiny\textcolor{gray}{0.67$\times$}} & {\tiny\textcolor{gray}{0.78$\times$}} & {\tiny\textcolor{gray}{0.84$\times$}} & {\tiny\textcolor{gray}{0.86$\times$}} & {\tiny\textcolor{gray}{0.84$\times$}} & {\tiny\textcolor{gray}{0.85$\times$}} & {\tiny\textcolor{gray}{0.83$\times$}} & {\tiny\textcolor{gray}{0.85$\times$}} \\
\deyes{L}{4}{FT} & \best{0.766} & \best{0.659} & \best{0.572} & \second{0.405} & \second{1.754} & \second{1.460} & 1.198 & 0.812 \\[-2pt]
 & {\tiny\textcolor{gray}{0.66$\times$}} & {\tiny\textcolor{gray}{0.76$\times$}} & {\tiny\textcolor{gray}{0.83$\times$}} & {\tiny\textcolor{gray}{0.85$\times$}} & {\tiny\textcolor{gray}{0.81$\times$}} & {\tiny\textcolor{gray}{0.84$\times$}} & {\tiny\textcolor{gray}{0.81$\times$}} & {\tiny\textcolor{gray}{0.84$\times$}} \\
\bottomrule
\end{tabular}

\end{table}

\section{Quality and cost against sample count}
\label{app:spp}
\begin{figure}[!htbp]\centering\includegraphics[width=\textwidth]{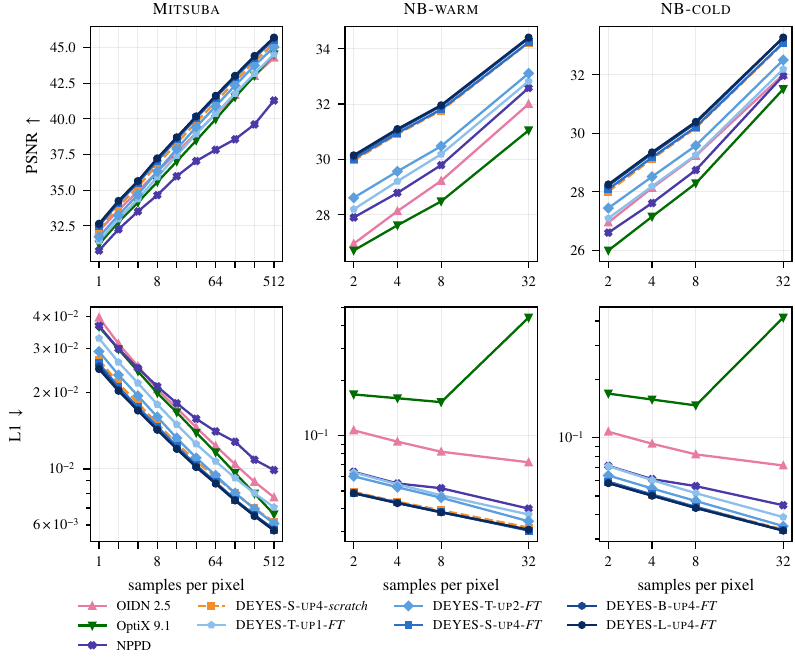}
\caption{\textbf{Quality against sample count} on the three protocols: PSNR (top) and $\mathcal{L}_1$ (bottom). Models and baselines as in Table~\ref{tab:main}.}\label{fig:spp}\end{figure}

Figure~\ref{fig:spp} plots every method against sample count. The three up4 models lie close together, ahead of all baselines at every point; the two tiny models lie below them and trail OIDN in \mits{} PSNR at the lowest sample counts. NPPD leads OIDN on \nbw{}, where it has history, but trails it on \nbc{} and \mits{}.

\begin{figure}[!htbp]\centering\includegraphics[width=\textwidth]{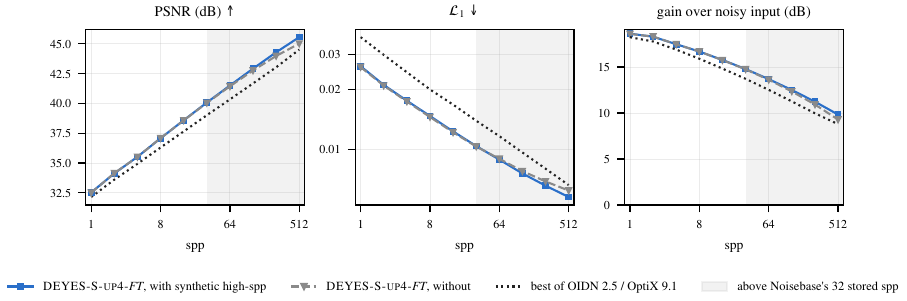}
\caption{\textbf{Effect of the synthetic high-spp training data}, \mits{}, 39 scenes. (a,\,b)~PSNR and $\mathcal{L}_1$ of \dS{} trained with and without it; dotted black: the best of OIDN~2.5 and OptiX~9.1. (c)~PSNR gain over the noisy input. Shaded: sample counts above the 32\,spp that Noisebase stores.}\label{fig:convergence}\end{figure}

\paragraph{Synthetic high-spp data.} Noisebase stores at most 32\,spp, so we synthesize cleaner training inputs (Section~\ref{sec:method}). Figure~\ref{fig:convergence} compares the default model with one trained without them (one seed). Up to 32\,spp the two agree; beyond that the model without them loses 0.07, 0.15, 0.31 and 0.54\,dB at 64, 128, 256 and 512\,spp. Noisebase and RenderMan scores do not change (Table~\ref{tab:aug_loo}). Clean images pass through almost unchanged (Table~\ref{tab:cleanin}).\label{app:cleanin}

\begin{table}[!htbp]\centering\scriptsize
\caption{\textbf{Denoisers leave clean images almost unchanged}, \mits{}, 39 scenes. \emph{Clean input:} each denoiser receives the ground truth itself (rendered at 12k--96k\,spp) as its input, and we compare its output with that same ground truth. PSNR and $\mathcal{L}_1$ therefore measure how much it altered an image that was already clean: the higher the PSNR, the smaller the change. \emph{512-spp render:} each denoiser receives a real 512-spp render instead, and its output is again compared with the ground truth. The render itself scores \cleanNoisyPsnr\,dB; every denoiser brings it 9--10\,dB closer to the ground truth.}
\label{tab:cleanin}
\setlength{\tabcolsep}{6pt}
\begin{tabular}{lccc}
\toprule
 & \multicolumn{2}{c}{clean input} & 512-spp render \\
method & PSNR $\uparrow$ & $\mathcal{L}_1{\times}10^3$ $\downarrow$ & PSNR $\uparrow$ \\
\midrule
input (not denoised) & -- & -- & 35.7 \\
\dS{} & 52.3 & 2.86 & 45.6 \\
\dScr{} & 51.3 & 3.33 & 45.3 \\
OIDN~2.5 & 51.6 & 3.82 & 44.3 \\
OptiX~9.1 & 52.9 & 2.65 & 44.5 \\
\bottomrule
\end{tabular}

\end{table}

\begin{figure}[!htb]\centering\includegraphics[width=\textwidth]{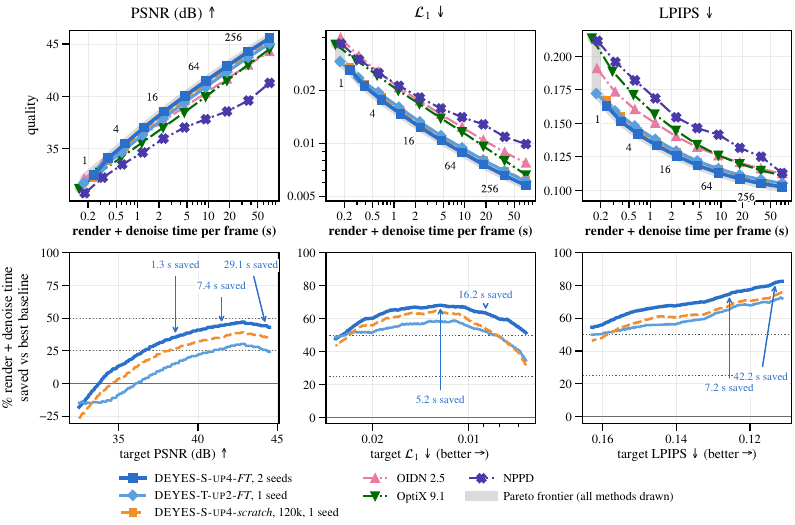}
\caption{\textbf{Figure~\ref{fig:pareto} on sampling cost only}, without scene loading and launch overhead, as in an animation.}\label{fig:pareto_38}\end{figure}

\paragraph{Does the saved rendering pay for the denoiser?} Figures~\ref{fig:pareto} and~\ref{fig:pareto_38} compare the total time to a given quality. Here, for each sample count, the target is the best quality that OIDN, OptiX or NPPD reaches there. We compare the shortest render-plus-denoise time in which each side reaches that target, interpolating quality between measured sample counts. A \emph{single still} pays for scene loading (0.87\,s on average) and launch overhead; \emph{sampling cost only} leaves these out, as in an animation that spreads them over many frames. Render times are measured per scene with Mitsuba~3 on one A40, and denoise times at each scene's resolution; writing files and one-off kernel compilation are excluded.

For a single still at 32--512\,spp, \method{} saves \revCostIsoPsnrLo--\revCostIsoPsnrHi\% of the time on PSNR, \revCostIsoLoneLo--\revCostIsoLoneHi\% on $\mathcal{L}_1$ and \revCostIsoLpipsLo--\revCostIsoLpipsHi\% on LPIPS; on sampling cost only, \revCostMargPsnrLo--\revCostMargPsnrHi\%, \revCostMargLoneLo--\revCostMargLoneHi\% and \revCostMargLpipsLo--\revCostMargLpipsHi\%. \method{} wins whenever the rendering it saves takes longer than its extra denoising time. With very few samples there is little rendering to save, so on PSNR the faster baselines win \revCostIsoPsnrNeg.

\paragraph{Robustness of the savings.}\label{app:savings_robust} Averages over scenes favor expensive ones: a single scene, \emph{banner\_06}, accounts for 77\% of the mean render cost per sample. Table~\ref{tab:savings_robust} therefore repeats the comparison without the most expensive scenes, and scene by scene. \textbf{Without the five most expensive scenes}, \method{} still saves \svPsnrSampNoTopLo--\svPsnrSampNoTopHi\% on PSNR, \svLoneSampNoTopLo--\svLoneSampNoTopHi\% on $\mathcal{L}_1$ and \svLpipsSampNoTopLo--\svLpipsSampNoTopHi\% on LPIPS on sampling cost; counting scene loading, which dominates the cheap scenes that remain, it saves \svPsnrNoTopLo--\svPsnrNoTopHi\%, \svLoneNoTopLo--\svLoneNoTopHi\% and \svLpipsNoTopLo--\svLpipsNoTopHi\%. \textbf{Scene by scene}, each against its own best baseline, it saves time on \svPsnrBenLo--\svPsnrBenHi{} of the 39 scenes on PSNR, \svLoneBenLo--\svLoneBenHi{} on $\mathcal{L}_1$ and \svLpipsBenLo--\svLpipsBenHi{} on LPIPS. The median scene saves less than the average suggests, because cheap scenes count as much as expensive ones. A scene where \method{} does not match the best baseline within 512\,spp counts as no saving. This happens most for the hardest target, the best baseline's quality at 512\,spp: \svLoneNeverMax{} scenes on $\mathcal{L}_1$ and \svLpipsNeverMax{} on LPIPS.

\begin{table}[!htbp]\centering\scriptsize
\caption{\textbf{Robustness of the savings}, \mits{}. Each cell is the range over the quality targets 32, 64, 128, 256 and 512\,spp. Left: render $+$ denoise time saved on the 39-scene average, and with the most expensive scenes left out. Right: each scene against its own best baseline.}
\label{tab:savings_robust}
\setlength{\tabcolsep}{4pt}
\begin{tabular}{l|cccc|cc}
\toprule
 & \multicolumn{4}{c|}{aggregate saving (\%), 32--512\,spp targets} & \multicolumn{2}{c}{per scene, vs.\ its best baseline} \\
 & all 39 & without \emph{banner\_06} & without top 5 & without top 5, sampling only & median saving (\%) & scenes saving \\
\midrule
PSNR & 31--45 & 19--42 & 12--37 & 27--44 & $+$8 to $+$25 & 31--37 \\
$\mathcal{L}_1$ & 50--61 & 35--54 & 23--49 & 51--62 & $+$4 to $+$11 & 21--30 \\
LPIPS & 58--81 & 38--79 & 25--74 & 58--81 & $+$19 to $+$38 & 24--34 \\
\bottomrule
\end{tabular}

\end{table}

\section{Per-scene results}
\label{app:perscene}

Averages can hide scenes where a method fails. Table~\ref{tab:scene_wins} therefore counts the scenes on which the default model beats \emph{every} baseline, a stricter test than comparing averages, because the best baseline is picked separately for each scene. On \mits{} it wins \swMitPsnrMin--\swMitPsnrMax{} of the 39 scenes in PSNR at each sample count, and \swMitPsnrAllRungs{} at all ten. Its $\mathcal{L}_1$ and LPIPS wins become fewer at high sample counts, down to \swMitLoneFiveTwelve{} and \swMitLpipsFiveTwelve{} of 39 at 512\,spp. On Noisebase it wins every sequence in PSNR, and on \nbw{} also in tPSNR and FVVDP. On \rmw{} it beats OIDN, OptiX and NPPD on \swRmThreePsnrMin--\swRmThreePsnrMax{} of 8 scenes, but all baselines including the RenderMan denoiser on only \swRmPsnrMin--\swRmPsnrMax. The project page shows every scene at full resolution, with its render cost and margins.

\begin{table}[h]
\centering\scriptsize
\caption{\textbf{Per-scene win counts}: scenes (\mits{}: 39; \rmw{}: 8) or sequences (Noisebase: 9, and 7 at 32\,spp) on which \dS{} (two seeds) is strictly better than every baseline. Baselines: OIDN, OptiX and NPPD, plus the RenderMan denoiser on \rmw{}. Darker: more scenes won; bold: all; --: not scored.}
\label{tab:scene_wins}
\setlength{\tabcolsep}{3.2pt}
\begin{tabular}{ll|cccccccccc}
\toprule
 & spp & 1 & 2 & 4 & 8 & 16 & 32 & 64 & 128 & 256 & 512 \\
\midrule
\multirow{3}{*}{\mits{}} & PSNR & \cellcolor{swblue!32}29/39 & \cellcolor{swblue!34}32/39 & \cellcolor{swblue!35}33/39 & \cellcolor{swblue!37}35/39 & \cellcolor{swblue!38}37/39 & \cellcolor{swblue!39}38/39 & \cellcolor{swblue!38}37/39 & \cellcolor{swblue!38}37/39 & \cellcolor{swblue!39}38/39 & \cellcolor{swblue!38}36/39 \\
 & $\mathcal{L}_1$ & \cellcolor{swblue!34}32/39 & \cellcolor{swblue!35}33/39 & \cellcolor{swblue!36}34/39 & \cellcolor{swblue!37}35/39 & \cellcolor{swblue!38}36/39 & \cellcolor{swblue!38}36/39 & \cellcolor{swblue!36}34/39 & \cellcolor{swblue!34}32/39 & \cellcolor{swblue!32}29/39 & \cellcolor{swblue!25}21/39 \\
 & LPIPS & \cellcolor{swblue!37}35/39 & \cellcolor{swblue!37}35/39 & \cellcolor{swblue!37}35/39 & \cellcolor{swblue!38}36/39 & \cellcolor{swblue!38}37/39 & \cellcolor{swblue!37}35/39 & \cellcolor{swblue!38}36/39 & \cellcolor{swblue!35}33/39 & \cellcolor{swblue!30}27/39 & \cellcolor{swblue!27}23/39 \\
\midrule
\multirow{4}{*}{\rmw{}} & PSNR & \textcolor{black!35}{--} & \cellcolor{swblue!28}5/8 & \cellcolor{swblue!20}3/8 & \cellcolor{swblue!24}4/8 & \textcolor{black!35}{--} & \cellcolor{swblue!12}1/8 & \textcolor{black!35}{--} & \textcolor{black!35}{--} & \textcolor{black!35}{--} & \textcolor{black!35}{--} \\
 & $\mathcal{L}_1$ & \textcolor{black!35}{--} & \cellcolor{swblue!28}5/8 & \cellcolor{swblue!20}3/8 & \cellcolor{swblue!24}4/8 & \textcolor{black!35}{--} & \cellcolor{swblue!12}1/8 & \textcolor{black!35}{--} & \textcolor{black!35}{--} & \textcolor{black!35}{--} & \textcolor{black!35}{--} \\
 & LPIPS & \textcolor{black!35}{--} & \cellcolor{swblue!28}5/8 & \cellcolor{swblue!20}3/8 & \cellcolor{swblue!24}4/8 & \textcolor{black!35}{--} & \cellcolor{swblue!12}1/8 & \textcolor{black!35}{--} & \textcolor{black!35}{--} & \textcolor{black!35}{--} & \textcolor{black!35}{--} \\
 & tPSNR & \textcolor{black!35}{--} & \cellcolor{swblue!32}6/8 & \cellcolor{swblue!20}3/8 & \cellcolor{swblue!28}5/8 & \textcolor{black!35}{--} & \cellcolor{swblue!12}1/8 & \textcolor{black!35}{--} & \textcolor{black!35}{--} & \textcolor{black!35}{--} & \textcolor{black!35}{--} \\
\midrule
\multirow{5}{*}{\nbw{}} & PSNR & \textcolor{black!35}{--} & \cellcolor{swblue!40}\textbf{9/9} & \cellcolor{swblue!40}\textbf{9/9} & \cellcolor{swblue!40}\textbf{9/9} & \textcolor{black!35}{--} & \cellcolor{swblue!40}\textbf{7/7} & \textcolor{black!35}{--} & \textcolor{black!35}{--} & \textcolor{black!35}{--} & \textcolor{black!35}{--} \\
 & $\mathcal{L}_1$ & \textcolor{black!35}{--} & \cellcolor{swblue!40}\textbf{9/9} & \cellcolor{swblue!40}\textbf{9/9} & \cellcolor{swblue!40}\textbf{9/9} & \textcolor{black!35}{--} & \cellcolor{swblue!40}\textbf{7/7} & \textcolor{black!35}{--} & \textcolor{black!35}{--} & \textcolor{black!35}{--} & \textcolor{black!35}{--} \\
 & LPIPS & \textcolor{black!35}{--} & \cellcolor{swblue!40}\textbf{9/9} & \cellcolor{swblue!33}7/9 & \cellcolor{swblue!26}5/9 & \textcolor{black!35}{--} & \cellcolor{swblue!22}3/7 & \textcolor{black!35}{--} & \textcolor{black!35}{--} & \textcolor{black!35}{--} & \textcolor{black!35}{--} \\
 & tPSNR & \textcolor{black!35}{--} & \cellcolor{swblue!40}\textbf{9/9} & \cellcolor{swblue!40}\textbf{9/9} & \cellcolor{swblue!40}\textbf{9/9} & \textcolor{black!35}{--} & \cellcolor{swblue!40}\textbf{7/7} & \textcolor{black!35}{--} & \textcolor{black!35}{--} & \textcolor{black!35}{--} & \textcolor{black!35}{--} \\
 & FVVDP & \textcolor{black!35}{--} & \cellcolor{swblue!40}\textbf{9/9} & \cellcolor{swblue!40}\textbf{9/9} & \cellcolor{swblue!40}\textbf{9/9} & \textcolor{black!35}{--} & \cellcolor{swblue!40}\textbf{7/7} & \textcolor{black!35}{--} & \textcolor{black!35}{--} & \textcolor{black!35}{--} & \textcolor{black!35}{--} \\
\midrule
\multirow{3}{*}{\nbc{}} & PSNR & \textcolor{black!35}{--} & \cellcolor{swblue!40}\textbf{9/9} & \cellcolor{swblue!40}\textbf{9/9} & \cellcolor{swblue!40}\textbf{9/9} & \textcolor{black!35}{--} & \cellcolor{swblue!40}\textbf{7/7} & \textcolor{black!35}{--} & \textcolor{black!35}{--} & \textcolor{black!35}{--} & \textcolor{black!35}{--} \\
 & $\mathcal{L}_1$ & \textcolor{black!35}{--} & \cellcolor{swblue!40}\textbf{9/9} & \cellcolor{swblue!36}8/9 & \cellcolor{swblue!36}8/9 & \textcolor{black!35}{--} & \cellcolor{swblue!40}\textbf{7/7} & \textcolor{black!35}{--} & \textcolor{black!35}{--} & \textcolor{black!35}{--} & \textcolor{black!35}{--} \\
 & LPIPS & \textcolor{black!35}{--} & \cellcolor{swblue!36}8/9 & \cellcolor{swblue!36}8/9 & \cellcolor{swblue!33}7/9 & \textcolor{black!35}{--} & \cellcolor{swblue!26}4/7 & \textcolor{black!35}{--} & \textcolor{black!35}{--} & \textcolor{black!35}{--} & \textcolor{black!35}{--} \\
\bottomrule
\end{tabular}

\end{table}

\section{Where we lose: failure cases}
\label{app:failures}
\begin{figure}[!tbp]\centering
\qualsetlabel{scratch}{{\tiny\textsc{DEYES-}\textit{scratch}}}\qualsetlabel{deyes}{{\tiny\textsc{DEYES-}\textit{FT}}}%
\qualheader{ctx,input,oidn,optix,nppd,dmrd,scratch,deyes,ref}\par
\qualbegin{ctx,input,oidn,optix,nppd,dmrd,scratch,deyes,ref}%
\qualcell{\includegraphics[width=\qualw]{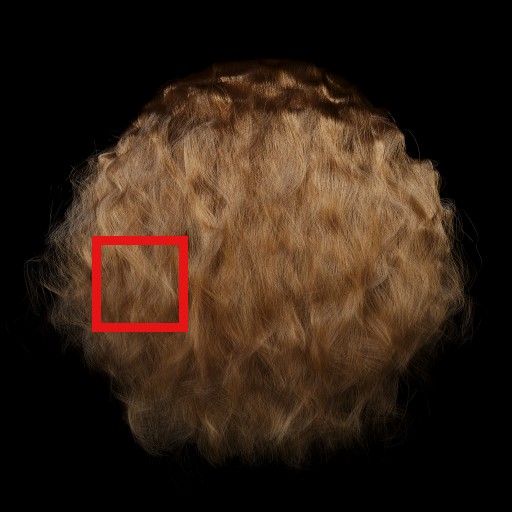}}{curly-hair, 1\,spp}\qualsep
\qualcell{\includegraphics[width=\qualw]{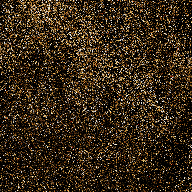}}{11.11}\qualsep
\qualcell{\includegraphics[width=\qualw]{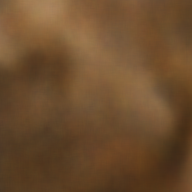}}{\textbf{25.54}}\qualsep
\qualcell{\includegraphics[width=\qualw]{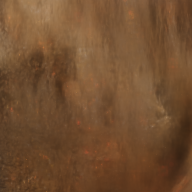}}{25.00}\qualsep
\qualcell{\includegraphics[width=\qualw]{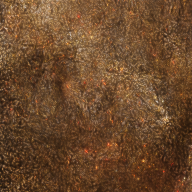}}{22.11}\qualsep
\qualcell{\includegraphics[width=\qualw]{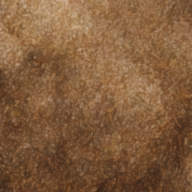}}{20.12}\qualsep
\qualcell{\includegraphics[width=\qualw]{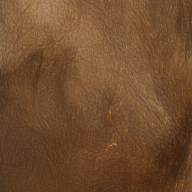}}{25.16}\qualsep
\qualcell{\includegraphics[width=\qualw]{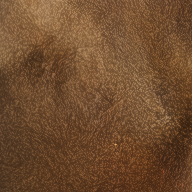}}{23.58}\qualsep
\qualcell{\includegraphics[width=\qualw]{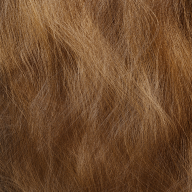}}{PSNR}\par\vspace{1pt}
\qualbegin{ctx,input,oidn,optix,nppd,dmrd,scratch,deyes,ref}%
\qualcell{\includegraphics[width=\qualw]{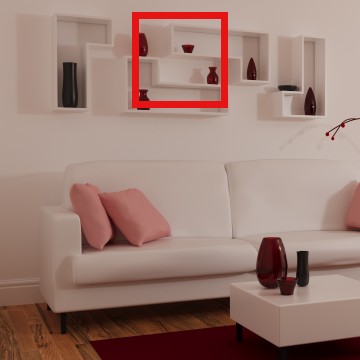}}{living-room-3, 2\,spp}\qualsep
\qualcell{\includegraphics[width=\qualw]{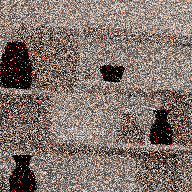}}{12.49}\qualsep
\qualcell{\includegraphics[width=\qualw]{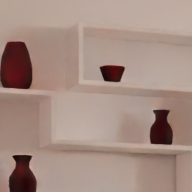}}{\textbf{30.52}}\qualsep
\qualcell{\includegraphics[width=\qualw]{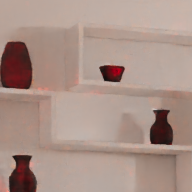}}{28.01}\qualsep
\qualcell{\includegraphics[width=\qualw]{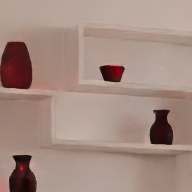}}{29.51}\qualsep
\qualcell{\includegraphics[width=\qualw]{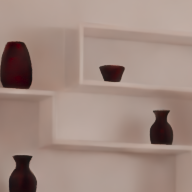}}{29.03}\qualsep
\qualcell{\includegraphics[width=\qualw]{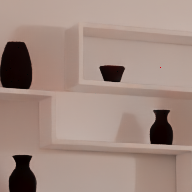}}{25.75}\qualsep
\qualcell{\includegraphics[width=\qualw]{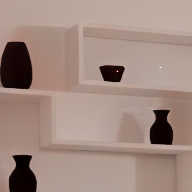}}{25.75}\qualsep
\qualcell{\includegraphics[width=\qualw]{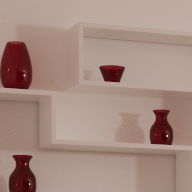}}{PSNR}\par\vspace{1pt}
\qualbegin{ctx,input,oidn,optix,nppd,dmrd,scratch,deyes,ref}%
\qualcell{\includegraphics[width=\qualw]{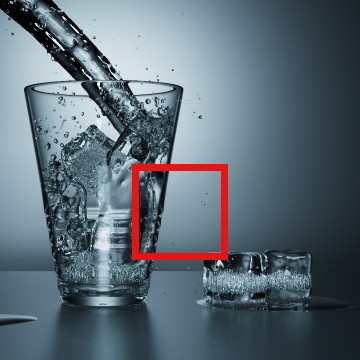}}{glass-of-water, 8\,spp}\qualsep
\qualcell{\includegraphics[width=\qualw]{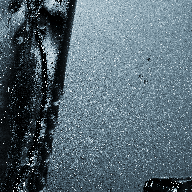}}{16.30}\qualsep
\qualcell{\includegraphics[width=\qualw]{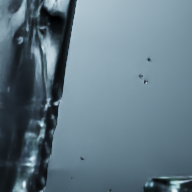}}{24.36}\qualsep
\qualcell{\includegraphics[width=\qualw]{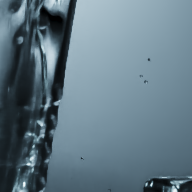}}{\textbf{24.75}}\qualsep
\qualcell{\includegraphics[width=\qualw]{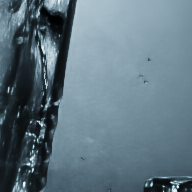}}{23.20}\qualsep
\qualcell{\includegraphics[width=\qualw]{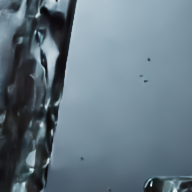}}{23.35}\qualsep
\qualcell{\includegraphics[width=\qualw]{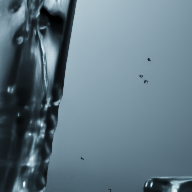}}{24.32}\qualsep
\qualcell{\includegraphics[width=\qualw]{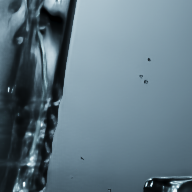}}{24.17}\qualsep
\qualcell{\includegraphics[width=\qualw]{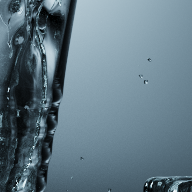}}{PSNR}\par\vspace{1pt}
\qualbegin{ctx,input,oidn,optix,nppd,dmrd,scratch,deyes,ref}%
\qualcell{\includegraphics[width=\qualw]{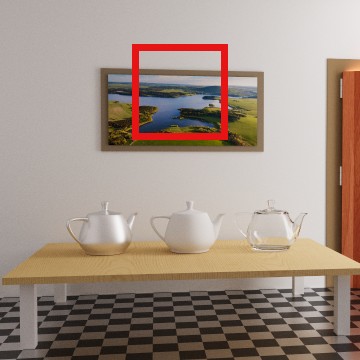}}{veach-ajar, 32\,spp}\qualsep
\qualcell{\includegraphics[width=\qualw]{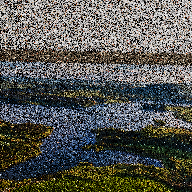}}{10.93}\qualsep
\qualcell{\includegraphics[width=\qualw]{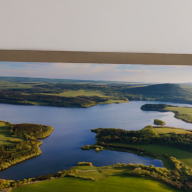}}{\textbf{35.37}}\qualsep
\qualcell{\includegraphics[width=\qualw]{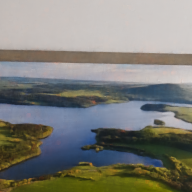}}{27.71}\qualsep
\qualcell{\includegraphics[width=\qualw]{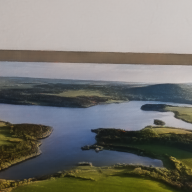}}{29.09}\qualsep
\qualcell{\includegraphics[width=\qualw]{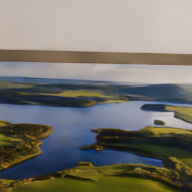}}{28.75}\qualsep
\qualcell{\includegraphics[width=\qualw]{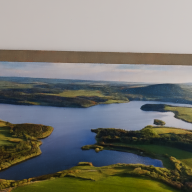}}{32.72}\qualsep
\qualcell{\includegraphics[width=\qualw]{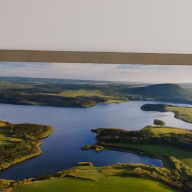}}{32.35}\qualsep
\qualcell{\includegraphics[width=\qualw]{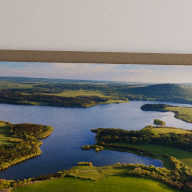}}{PSNR}\par\vspace{1pt}
\qualbegin{ctx,input,oidn,optix,nppd,dmrd,scratch,deyes,ref}%
\qualcell{\includegraphics[width=\qualw]{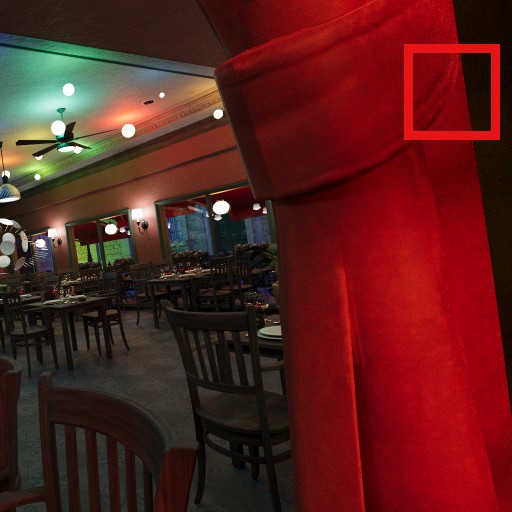}}{bistro3$^\ddagger$, 2\,spp}\qualsep
\qualcell{\includegraphics[width=\qualw]{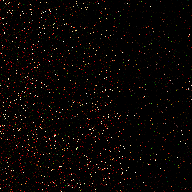}}{12.47}\qualsep
\qualcell{\includegraphics[width=\qualw]{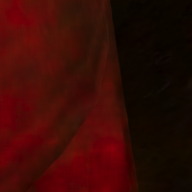}}{19.72}\qualsep
\qualcell{\includegraphics[width=\qualw]{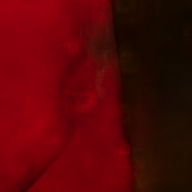}}{23.93}\qualsep
\qualcell{\includegraphics[width=\qualw]{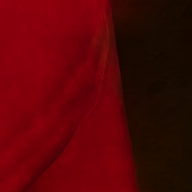}}{\textbf{25.86}}\qualsep
\qualcell{\includegraphics[width=\qualw]{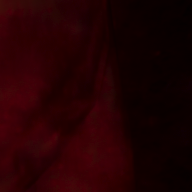}}{16.34}\qualsep
\qualcell{\includegraphics[width=\qualw]{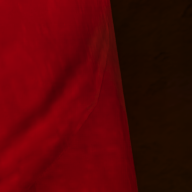}}{25.38}\qualsep
\qualcell{\includegraphics[width=\qualw]{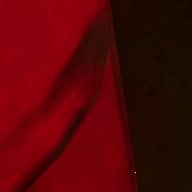}}{23.26}\qualsep
\qualcell{\includegraphics[width=\qualw]{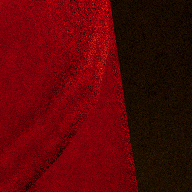}}{PSNR}\par\vspace{1pt}
\qualbegin{ctx,input,oidn,optix,nppd,dmrd,scratch,deyes,ref}%
\qualcell{\includegraphics[width=\qualw]{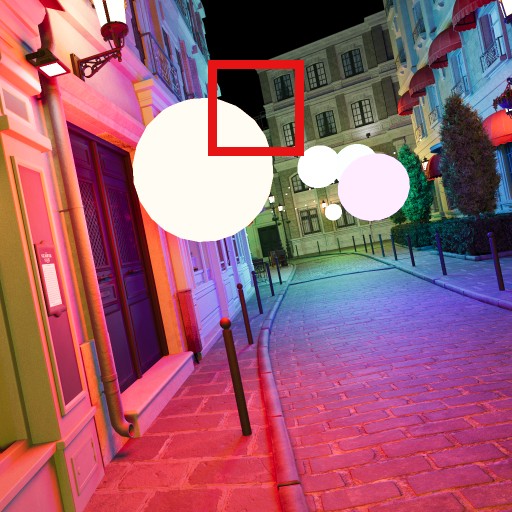}}{bistro2$^\dagger$, 2\,spp}\qualsep
\qualcell{\includegraphics[width=\qualw]{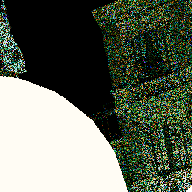}}{14.12}\qualsep
\qualcell{\includegraphics[width=\qualw]{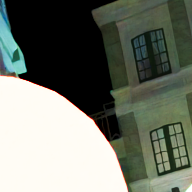}}{27.59}\qualsep
\qualcell{\includegraphics[width=\qualw]{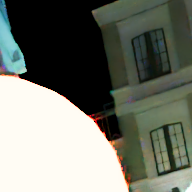}}{25.27}\qualsep
\qualcell{\includegraphics[width=\qualw]{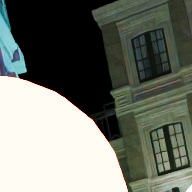}}{\textbf{29.85}}\qualsep
\qualcell{\includegraphics[width=\qualw]{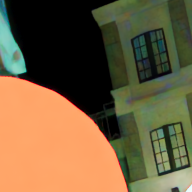}}{13.62}\qualsep
\qualcell{\includegraphics[width=\qualw]{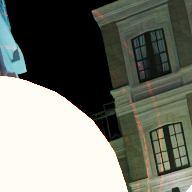}}{29.39}\qualsep
\qualcell{\includegraphics[width=\qualw]{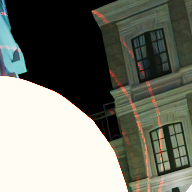}}{27.67}\qualsep
\qualcell{\includegraphics[width=\qualw]{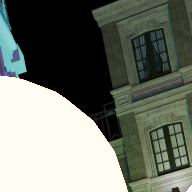}}{PSNR}\par\vspace{1pt}
\qualbegin{ctx,input,oidn,optix,nppd,dmrd,scratch,deyes,ref}%
\qualcell{\includegraphics[width=\qualw]{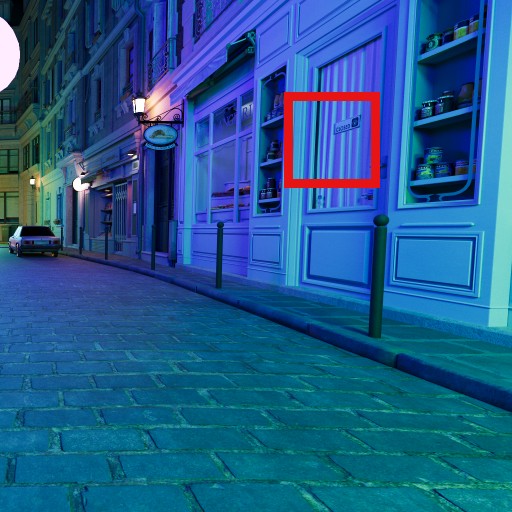}}{bistro1$^\ddagger$, 4\,spp}\qualsep
\qualcell{\includegraphics[width=\qualw]{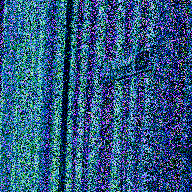}}{9.05}\qualsep
\qualcell{\includegraphics[width=\qualw]{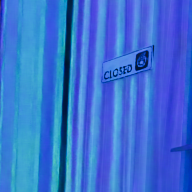}}{\textbf{26.23}}\qualsep
\qualcell{\includegraphics[width=\qualw]{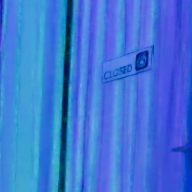}}{24.84}\qualsep
\qualcell{\includegraphics[width=\qualw]{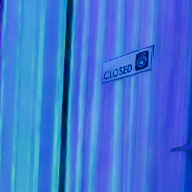}}{25.74}\qualsep
\qualcell{\includegraphics[width=\qualw]{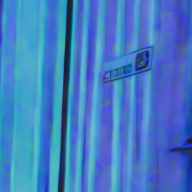}}{22.24}\qualsep
\qualcell{\includegraphics[width=\qualw]{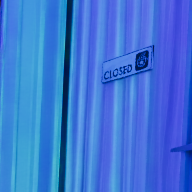}}{25.28}\qualsep
\qualcell{\includegraphics[width=\qualw]{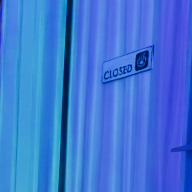}}{24.53}\qualsep
\qualcell{\includegraphics[width=\qualw]{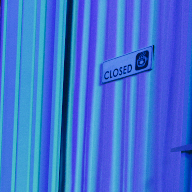}}{PSNR}\par\vspace{1pt}
\qualbegin{ctx,input,oidn,optix,nppd,dmrd,scratch,deyes,ref}%
\qualcell{\includegraphics[width=\qualw]{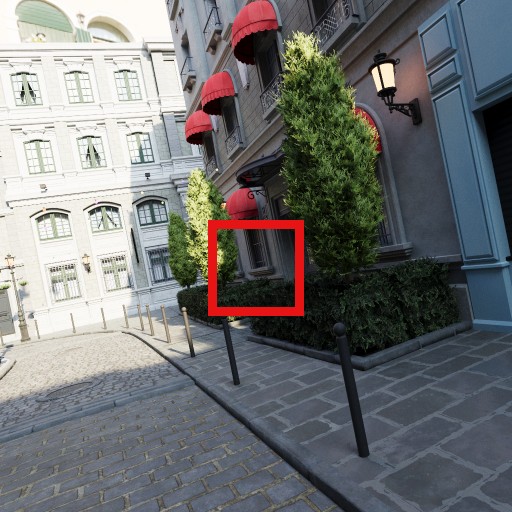}}{bistro2-day$^\dagger$, 8\,spp}\qualsep
\qualcell{\includegraphics[width=\qualw]{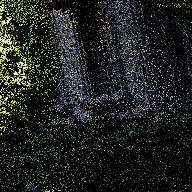}}{14.73}\qualsep
\qualcell{\includegraphics[width=\qualw]{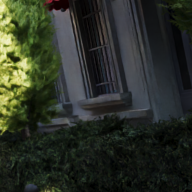}}{24.58}\qualsep
\qualcell{\includegraphics[width=\qualw]{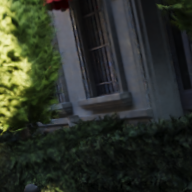}}{26.15}\qualsep
\qualcell{\includegraphics[width=\qualw]{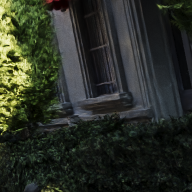}}{25.58}\qualsep
\qualcell{\includegraphics[width=\qualw]{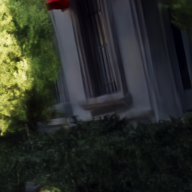}}{23.29}\qualsep
\qualcell{\includegraphics[width=\qualw]{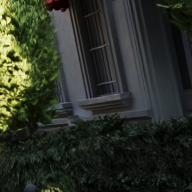}}{\textbf{26.44}}\qualsep
\qualcell{\includegraphics[width=\qualw]{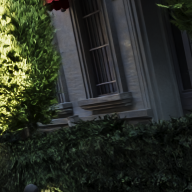}}{25.23}\qualsep
\qualcell{\includegraphics[width=\qualw]{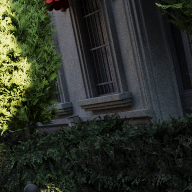}}{PSNR}\par
\qualsetlabel{scratch}{\textsc{DEYES-}\textit{scratch}}\qualsetlabel{deyes}{\textsc{DEYES-}\textit{FT}}%
\caption{\textbf{Failure cases on \mits{} and Noisebase:} the windows where the best baseline beats \method{} by the largest visible margin, at most one per scene, spread over sample counts (rows 1--4 \mits{}, rows 5--8 Noisebase). Row~2 (\emph{living-room-3}, 2\,spp): \method{} changes the color of the red glass vases. Row~6 (\emph{bistro2}, 2\,spp): \method{} introduces red streaks. Crop PSNR under each crop, best method in bold; $^\dagger$~Noisebase with temporal history; $^\ddagger$~Noisebase, single frame.}\label{fig:failures}\end{figure}

\begin{figure}[!tbp]\centering
\qualsetlabel{noisy}{Noisy}\qualsetlabel{optixt}{OptiX~9.1}\qualsetlabel{rm}{RenderMan}\qualsetlabel{scratch}{{\tiny\textsc{DEYES-}\textit{scratch}}}\qualsetlabel{deyes}{{\tiny\textsc{DEYES-}\textit{FT}}}%
\qualheader{ctx,noisy,oidn,optixt,nppd,rm,scratch,deyes,ref}\par
\qualbegin{ctx,noisy,oidn,optixt,nppd,rm,scratch,deyes,ref}%
\qualcell{\includegraphics[width=\qualw]{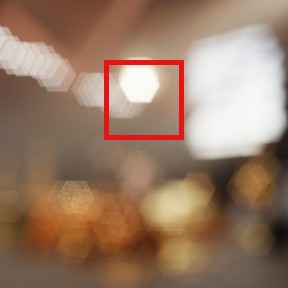}}{s2, f11, 2\,spp}\qualsep
\qualcell{\includegraphics[width=\qualw]{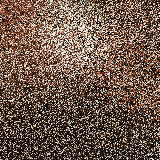}}{7.03}\qualsep
\qualcell{\includegraphics[width=\qualw]{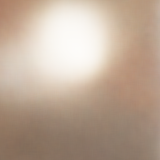}}{27.18}\qualsep
\qualcell{\includegraphics[width=\qualw]{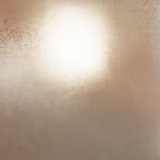}}{\textbf{27.60}}\qualsep
\qualcell{\includegraphics[width=\qualw]{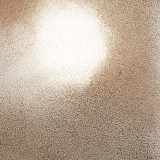}}{23.71}\qualsep
\qualcell{\includegraphics[width=\qualw]{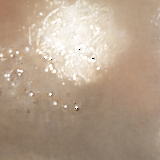}}{21.34}\qualsep
\qualcell{\includegraphics[width=\qualw]{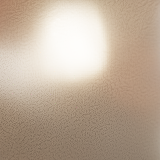}}{27.48}\qualsep
\qualcell{\includegraphics[width=\qualw]{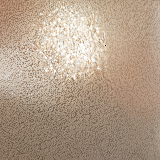}}{19.14}\qualsep
\qualcell{\includegraphics[width=\qualw]{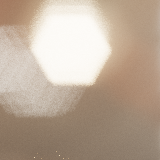}}{PSNR}\par\vspace{1pt}
\qualbegin{ctx,noisy,oidn,optixt,nppd,rm,scratch,deyes,ref}%
\qualcell{\includegraphics[width=\qualw]{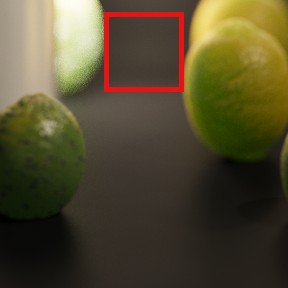}}{s3, f32, 2\,spp}\qualsep
\qualcell{\includegraphics[width=\qualw]{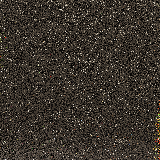}}{16.03}\qualsep
\qualcell{\includegraphics[width=\qualw]{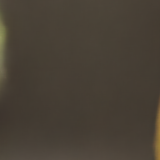}}{35.41}\qualsep
\qualcell{\includegraphics[width=\qualw]{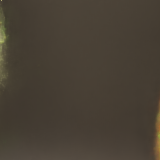}}{\textbf{35.93}}\qualsep
\qualcell{\includegraphics[width=\qualw]{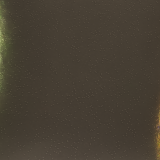}}{34.68}\qualsep
\qualcell{\includegraphics[width=\qualw]{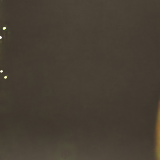}}{31.89}\qualsep
\qualcell{\includegraphics[width=\qualw]{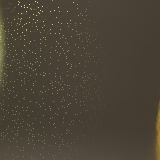}}{28.24}\qualsep
\qualcell{\includegraphics[width=\qualw]{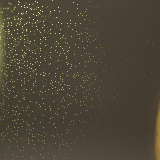}}{24.59}\qualsep
\qualcell{\includegraphics[width=\qualw]{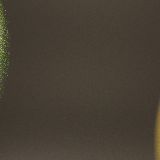}}{PSNR}\par\vspace{1pt}
\qualbegin{ctx,noisy,oidn,optixt,nppd,rm,scratch,deyes,ref}%
\qualcell{\includegraphics[width=\qualw]{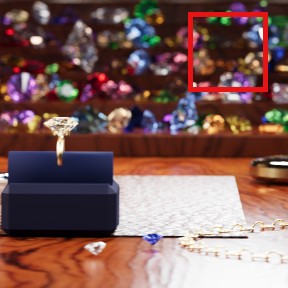}}{s4, f52, 4\,spp}\qualsep
\qualcell{\includegraphics[width=\qualw]{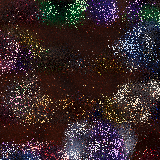}}{11.89}\qualsep
\qualcell{\includegraphics[width=\qualw]{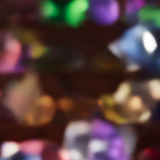}}{\textbf{22.94}}\qualsep
\qualcell{\includegraphics[width=\qualw]{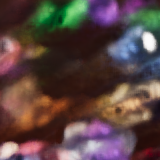}}{19.50}\qualsep
\qualcell{\includegraphics[width=\qualw]{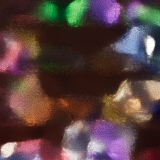}}{21.22}\qualsep
\qualcell{\includegraphics[width=\qualw]{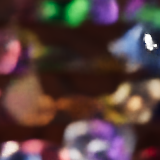}}{21.26}\qualsep
\qualcell{\includegraphics[width=\qualw]{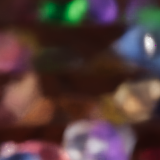}}{19.59}\qualsep
\qualcell{\includegraphics[width=\qualw]{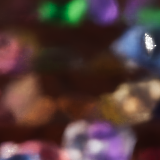}}{19.78}\qualsep
\qualcell{\includegraphics[width=\qualw]{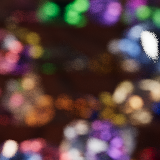}}{PSNR}\par\vspace{1pt}
\qualbegin{ctx,noisy,oidn,optixt,nppd,rm,scratch,deyes,ref}%
\qualcell{\includegraphics[width=\qualw]{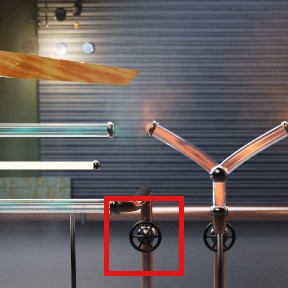}}{s8, f47, 4\,spp}\qualsep
\qualcell{\includegraphics[width=\qualw]{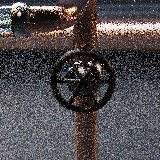}}{16.86}\qualsep
\qualcell{\includegraphics[width=\qualw]{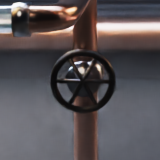}}{29.26}\qualsep
\qualcell{\includegraphics[width=\qualw]{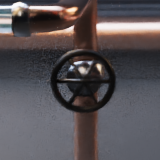}}{28.55}\qualsep
\qualcell{\includegraphics[width=\qualw]{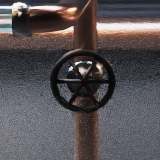}}{26.21}\qualsep
\qualcell{\includegraphics[width=\qualw]{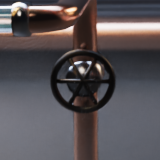}}{\textbf{32.12}}\qualsep
\qualcell{\includegraphics[width=\qualw]{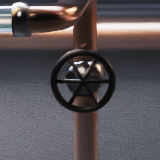}}{29.27}\qualsep
\qualcell{\includegraphics[width=\qualw]{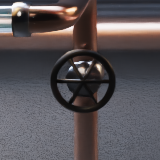}}{29.00}\qualsep
\qualcell{\includegraphics[width=\qualw]{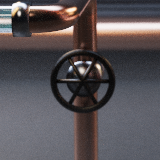}}{PSNR}\par\vspace{1pt}
\qualbegin{ctx,noisy,oidn,optixt,nppd,rm,scratch,deyes,ref}%
\qualcell{\includegraphics[width=\qualw]{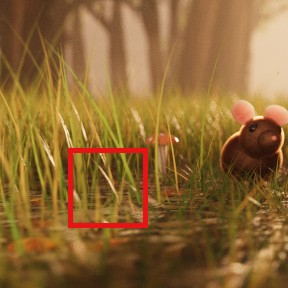}}{s6, f37, 8\,spp}\qualsep
\qualcell{\includegraphics[width=\qualw]{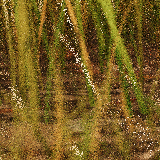}}{18.01}\qualsep
\qualcell{\includegraphics[width=\qualw]{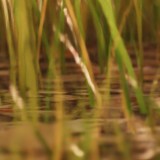}}{28.51}\qualsep
\qualcell{\includegraphics[width=\qualw]{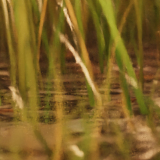}}{28.06}\qualsep
\qualcell{\includegraphics[width=\qualw]{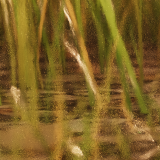}}{26.20}\qualsep
\qualcell{\includegraphics[width=\qualw]{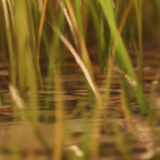}}{\textbf{29.33}}\qualsep
\qualcell{\includegraphics[width=\qualw]{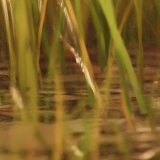}}{26.96}\qualsep
\qualcell{\includegraphics[width=\qualw]{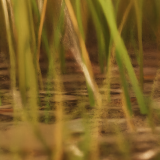}}{25.85}\qualsep
\qualcell{\includegraphics[width=\qualw]{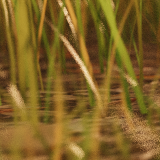}}{PSNR}\par\vspace{1pt}
\qualbegin{ctx,noisy,oidn,optixt,nppd,rm,scratch,deyes,ref}%
\qualcell{\includegraphics[width=\qualw]{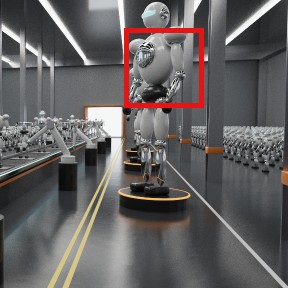}}{s7, f56, 8\,spp}\qualsep
\qualcell{\includegraphics[width=\qualw]{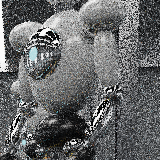}}{15.54}\qualsep
\qualcell{\includegraphics[width=\qualw]{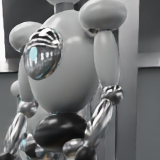}}{23.09}\qualsep
\qualcell{\includegraphics[width=\qualw]{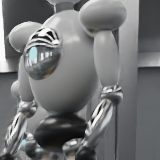}}{23.36}\qualsep
\qualcell{\includegraphics[width=\qualw]{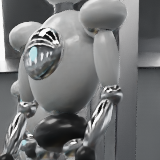}}{24.60}\qualsep
\qualcell{\includegraphics[width=\qualw]{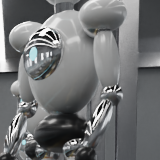}}{\textbf{26.48}}\qualsep
\qualcell{\includegraphics[width=\qualw]{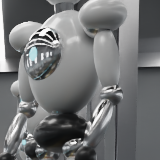}}{24.40}\qualsep
\qualcell{\includegraphics[width=\qualw]{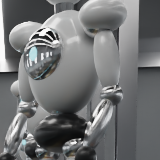}}{24.21}\qualsep
\qualcell{\includegraphics[width=\qualw]{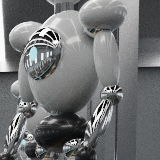}}{PSNR}\par\vspace{1pt}
\qualbegin{ctx,noisy,oidn,optixt,nppd,rm,scratch,deyes,ref}%
\qualcell{\includegraphics[width=\qualw]{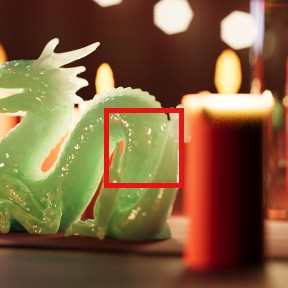}}{s1, f8, 32\,spp}\qualsep
\qualcell{\includegraphics[width=\qualw]{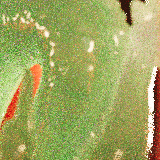}}{20.48}\qualsep
\qualcell{\includegraphics[width=\qualw]{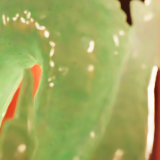}}{32.37}\qualsep
\qualcell{\includegraphics[width=\qualw]{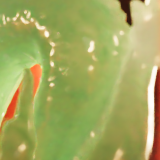}}{30.71}\qualsep
\qualcell{\includegraphics[width=\qualw]{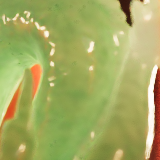}}{30.60}\qualsep
\qualcell{\includegraphics[width=\qualw]{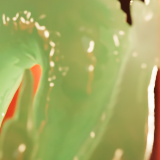}}{\textbf{33.86}}\qualsep
\qualcell{\includegraphics[width=\qualw]{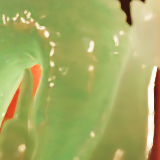}}{29.85}\qualsep
\qualcell{\includegraphics[width=\qualw]{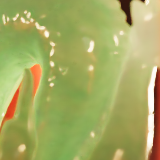}}{29.77}\qualsep
\qualcell{\includegraphics[width=\qualw]{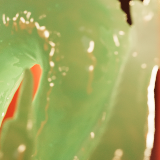}}{PSNR}\par\vspace{1pt}
\qualbegin{ctx,noisy,oidn,optixt,nppd,rm,scratch,deyes,ref}%
\qualcell{\includegraphics[width=\qualw]{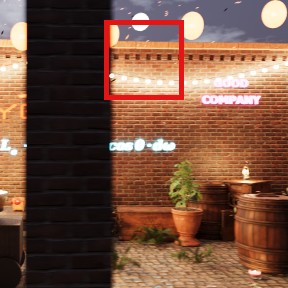}}{s5, f56, 32\,spp}\qualsep
\qualcell{\includegraphics[width=\qualw]{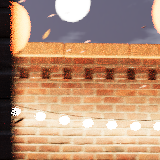}}{27.35}\qualsep
\qualcell{\includegraphics[width=\qualw]{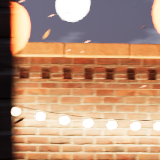}}{34.83}\qualsep
\qualcell{\includegraphics[width=\qualw]{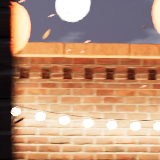}}{34.46}\qualsep
\qualcell{\includegraphics[width=\qualw]{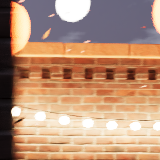}}{33.41}\qualsep
\qualcell{\includegraphics[width=\qualw]{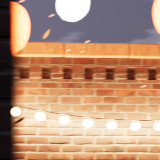}}{\textbf{38.30}}\qualsep
\qualcell{\includegraphics[width=\qualw]{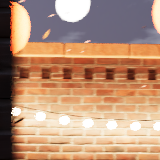}}{32.51}\qualsep
\qualcell{\includegraphics[width=\qualw]{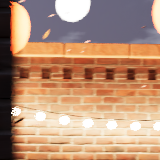}}{32.53}\qualsep
\qualcell{\includegraphics[width=\qualw]{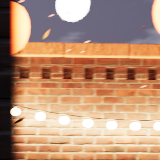}}{PSNR}\par
\qualsetlabel{scratch}{\textsc{DEYES-}\textit{scratch}}\qualsetlabel{deyes}{\textsc{DEYES-}\textit{FT}}%
\caption{\textbf{Failure cases on RenderMan with temporal history (\rmw{}):} for each scene, the window where the best baseline beats \method{} by the largest visible margin, two scenes each at 2, 4, 8 and 32\,spp (top to bottom). Row~1 (s2, 2\,spp): \method{} does not blur the noise inside the bokeh highlight. Row~2 (s3, 2\,spp): \method{} fails to blur the noisy indirect lighting on the table. Crop PSNR under each crop, best method in bold.}\label{fig:failures_rm}\end{figure}

Figures~\ref{fig:failures} and~\ref{fig:failures_rm} show the windows where the best baseline beats \method{} by the largest visible margin, at most one per scene; Figure~\ref{fig:errred} counts the losses over all metrics. On \mits{} and Noisebase the visible losses are mostly at 1--8\,spp: \method{} softens fine structure that a baseline keeps (hair, refracted detail) or shifts the color of saturated materials. On RenderMan it can leave noise at 2\,spp, and at 8--32\,spp the RenderMan denoiser keeps texture that \method{} softens. \dScr{} loses on 14 of the 16 windows too.

\begin{table}[!htbp]\centering\scriptsize
\caption{\textbf{Fits of Figure~\ref{fig:rev_compute}}: $E + A\,x^{-\alpha}$ on the mean-squared error, nine schedules per network; in parentheses, the range when any one schedule is left out.}
\label{tab:compute_laws}
\setlength{\tabcolsep}{4pt}
\begin{tabular}{ll|ccc|c}
\toprule
protocol & init & $\alpha$ (leave-one-out) & $-10\log_{10}E$, dB (leave-one-out) & rms, dB & measured at 240k, dB \\
\midrule
\mits{} & \textit{FT} & 0.75 (0.72--0.79) & 39.34 (39.33--39.36) & 0.019 & 39.28 \\
 & \textit{scratch} & 0.55 (0.51--0.57) & 39.32 (39.27--39.44) & 0.044 & 38.96 \\
\nbw{} & \textit{FT} & 0.52 (0.48--0.61) & 32.24 (32.16--32.31) & 0.030 & 32.01 \\
 & \textit{scratch} & 0.50 (0.47--0.54) & 32.27 (32.18--32.41) & 0.044 & 31.80 \\
\nbc{} & \textit{FT} & 0.48 (0.42--0.60) & 30.59 (30.49--30.74) & 0.042 & 30.33 \\
 & \textit{scratch} & 0.41 (0.33--0.45) & 30.91 (30.78--31.66) & 0.085 & 30.11 \\
\bottomrule
\end{tabular}

\end{table}

\begin{table}[!t]\centering\scriptsize
\caption{\textbf{Frozen trunk (LoRA)} beside the full fine-tune and scratch at the same schedules (one seed): mean PSNR, best in bold. The full fine-tune leads at every schedule, by up to \revLoraGapMitHi\,dB on \mits{}; one \nbc{} cell is within 0.01\,dB.}
\label{tab:lora_acl}
\setlength{\tabcolsep}{4pt}
\begin{tabular}{r|ccc|ccc|ccc}
\toprule
 & \multicolumn{3}{c|}{\mits{}} & \multicolumn{3}{c|}{\nbw{}} & \multicolumn{3}{c}{\nbc{}} \\
steps & \textit{FT} & \textit{LoRA} & \textit{scratch} & \textit{FT} & \textit{LoRA} & \textit{scratch} & \textit{FT} & \textit{LoRA} & \textit{scratch} \\
\midrule
1,875 & \best{38.24} & 38.17 & 36.34 & \best{30.40} & 30.30 & 28.95 & \best{29.01} & 28.95 & 27.51 \\
3,750 & \best{38.67} & 38.56 & 37.16 & \best{30.83} & 30.81 & 29.74 & 29.34 & \best{29.35} & 28.14 \\
7,500 & \best{38.90} & 38.80 & 37.62 & \best{31.18} & 31.16 & 30.34 & \best{29.62} & 29.59 & 28.58 \\
30,000 & \best{39.21} & 39.02 & 38.45 & \best{31.76} & 31.52 & 31.18 & \best{30.14} & 29.92 & 29.51 \\
\bottomrule
\end{tabular}

\end{table}

\section{Scaling laws in detail}
\label{app:scaling}
\begin{figure}[!htbp]\centering\includegraphics[width=\textwidth]{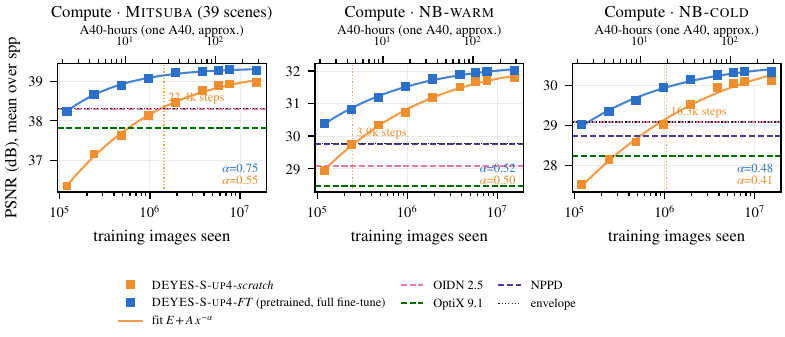}
\caption{\textbf{Compute scaling}: mean PSNR against training images seen, for schedules of 1,875 to 240,000 steps on all 973 sequences; the top axis gives the training time on one A40; one seed each. Curves: $E + A\,x^{-\alpha}$ fitted to the mean-squared error (Table~\ref{tab:compute_laws}). Dashed: baselines; dotted: their envelope; dotted vertical: where scratch crosses it (the fine-tune is above it from 3,750 steps).}
\label{fig:rev_compute}
\end{figure}

\begin{figure}[!tbp]
\centering
\includegraphics[width=\textwidth]{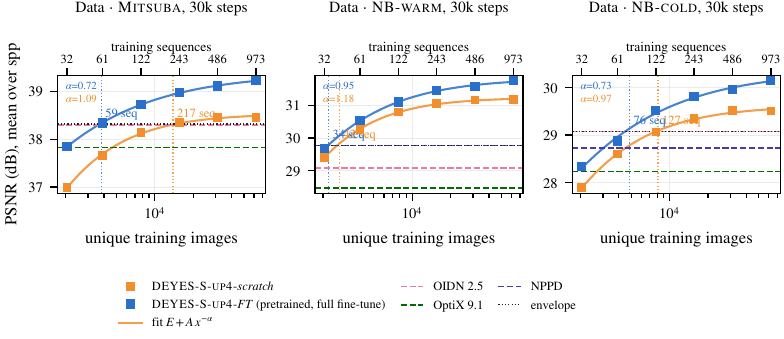}
\caption{\textbf{Data scaling}: mean PSNR against unique training images (upper ticks: sequences), for nested subsets of 32 to 973 sequences, all trained for 30,000 steps. Curves and lines as in Figure~\ref{fig:rev_compute}; dotted verticals: where each network crosses the envelope. The fine-tune leads at every subset.}
\label{fig:scaling}
\end{figure}

Every point in Figures~\ref{fig:rev_compute} and~\ref{fig:scaling} is a finished training run with a complete learning-rate schedule (one seed). The compute axis counts training images seen (steps $\times$ batch 64), the data axis unique training images (sequences $\times$ \framesPerSeq{} frames).

\paragraph{Compute.} The fine-tune is ahead at every schedule. To match its quality, the from-scratch network needs \revMultMitLo--\revMultMitHi{} times the training steps on \mits{}, \revMultWarmLo--\revMultWarmHi{} times on \nbw{} and \revMultColdLo--\revMultColdHi{} times on \nbc{}; on \mits{} it never reaches the quality the fine-tune has from 15,000 steps on. The gap at equal steps on \mits{} (\revEqGapMitLast\,dB at 240,000 steps, and larger at every shorter schedule) exceeds the run-to-run noise of 0.13\,dB. Would scratch catch up with unlimited training? The fits (Table~\ref{tab:compute_laws}) cannot say. Their asymptotes for the two networks overlap or place scratch above, but the measured curves flatten sooner than the fits: from 120,000 to 240,000 steps scratch gains only \revLongScrGainOneTwentyToTwoFortyMit, \revLongScrGainOneTwentyToTwoFortyWarm{} and \revLongScrGainOneTwentyToTwoFortyCold\,dB on \mits{}, \nbw{} and \nbc{}, respectively. We therefore report measured gaps only, from one seed per schedule.

\paragraph{Data.} Every run on the data axis takes the same 30,000 steps, so more data means fewer passes over each sequence. At this budget scratch stops improving at about 486 sequences on \mits{}, and its fitted limit there (38.53\,dB) lies 0.84\,dB below the fine-tune's (39.37\,dB).

\paragraph{Other metrics.} Over all nine schedules, the fine-tune beats the from-scratch network at every sample count of all three protocols on PSNR, $\mathcal{L}_1$ and SSIM. On LPIPS it wins 157 of 162 comparisons: at 240,000 steps scratch is 1--3\% better on \mits{} at 1--8\,spp, and at 120,000 steps the two are level on \nbw{} at 2\,spp.

\begin{table}[!htbp]\centering\scriptsize
\caption{\textbf{Training time on one A40} (approximate): seconds per step at batch 64, the share spent waiting for data (2--11\% on our shared machine), and the resulting time for 30,000 steps, without and with that wait. \dScr{} costs the same as \dS{}.}
\label{tab:a40_train}
\setlength{\tabcolsep}{4pt}
\begin{tabular}{lcccc}
\toprule
model & s/step & data wait & A40-hours, 30k steps & incl.\ data wait \\
\midrule
\deyes{T}{1}{FT} & 1.92 & 11\% & 14.2 & 16.0 \\
\dT & 2.21 & 10\% & 16.6 & 18.4 \\
\dS{} (and \dScr) & 4.48 & 4\% & 35.8 & 37.4 \\
\deyes{B}{4}{FT} & 5.22 & 3\% & 42.0 & 43.5 \\
\deyes{L}{4}{FT} & 7.36 & 2\% & 59.8 & 61.3 \\
\bottomrule
\end{tabular}

\end{table}

\section{Why \method{} beats NPPD}
\label{app:whynppd}
NPPD and \method{} filter with the same kind of pyramid and train on the same corpus. They differ in the network that predicts the kernels. NPPD trains four U-Nets from scratch, one per sample count, on per-sample inputs. \method{} trains one network for all sample counts, on per-pixel means, with a pretrained encoder, an input upsampler and an auxiliary tower (Table~\ref{tab:inputs}). Its pyramid has 6 levels instead of 5, a $7{\times}7$ instead of a $5{\times}5$ finest kernel, and a gate for very bright regions; the up4 models add the $\pm$3-frame window.

To see where the gain comes from, we retrain the interactive model \dT{}, which needs slightly fewer GMACs than NPPD's small networks (1,230 against 1,366--1,375), and the default model with one part removed at a time (Table~\ref{tab:whynppd}; one seed each). Differences up to about 0.13\,dB are run-to-run noise. \dT{} leads NPPD, taken at its best checkpoint, by 2.4/0.7/0.8\,dB on \mits{}/\nbw{}/\nbc{}. This lead splits into three parts:
\begin{itemize}[leftmargin=1.2em,itemsep=1pt,topsep=2pt]
\item \textbf{Pretraining: 0.6/0.4/0.5\,dB.}
\item \textbf{Data pipeline: 0.4/$-$0.1/$-$0.1\,dB.} Our augmentations, synthetic high-spp data and extra loss term help on the unseen renderer, not on the training one. We measured this on the network without pretraining, so the split depends on the order of removal.
\item \textbf{Architecture and training optimization: 1.4/0.4/0.4\,dB}, which we do not separate further.
\end{itemize}
For the default model, the $\pm$3-frame window with its temporal kernels and noise cue is worth 0.53\,dB on \nbw{} and 0.13\,dB on \mits{}, and nothing on \nbc{}. Evaluating a running average of the weights instead of the last training step (EMA, Table~\ref{tab:recipe}) does not explain the gap: it changes \mits{} by at most 0.01\,dB.

NPPD's training also differs in ways we did not ablate. NPPD uses batches of 8 sequences, two-step backpropagation through time, Adam at $10^{-4}$ and a temporal loss. We use batches of 64 rows, no backpropagation through time, AdamW at $1.4{\times}10^{-3}$ with warm-up, cosine decay and gradient clipping, and no temporal loss.

\begin{table}[!htbp]\centering\scriptsize
\caption{\textbf{Why \method{} beats NPPD} (one seed each, 30,000 steps). Mean PSNR per protocol; $\Delta$: the model minus the one it is derived from (negative: the removed part helped).}
\label{tab:whynppd}
\begin{adjustbox}{max width=\textwidth}\setlength{\tabcolsep}{3pt}
\begin{tabular}{llcccccc}
\toprule
model & removed (from which model) & \mits{} & $\Delta$ & \nbw{} & $\Delta$ & \nbc{} & $\Delta$ \\
\midrule
NPPD (best of 4 / matched) & -- & 36.15 &  & 29.77 &  & 28.73 &  \\
\dT & -- & 38.53 &  & 30.44 &  & 29.51 &  \\
\deyes{T}{2}{scratch} & pretraining (from \dT) & 37.91 & -0.62 & 30.04 & -0.40 & 28.97 & -0.54 \\
\deyes{T}{2}{scratch}, no data pipeline & data pipeline (from \deyes{T}{2}{scratch}) & 37.54 & -0.37 & 30.16 & +0.11 & 29.09 & +0.12 \\
\midrule
\dS{} (two seeds) & -- & 39.20 &  & 31.75 &  & 30.14 &  \\
\dScr{} (120,000 steps) & pretraining (from \dS) & 38.93 & -0.27 & 31.72 & -0.03 & 30.10 & -0.05 \\
\dS{}, no window & window, temporal kernels, cue (from \dS{}, same seed) & 39.08 & -0.13 & 31.22 & -0.53 & 30.16 & +0.02 \\
\bottomrule
\end{tabular}
\end{adjustbox}
\end{table}

\begin{figure}[!htbp]
\centering
\qualsetlabel{noisy}{Input}\qualsetlabel{optixt}{OptiX~9.1 (temp.)}%
\definecolor{nofixred}{RGB}{176,32,32}\definecolor{fixgreen}{RGB}{34,128,58}%
\qualsetlabel{nolock}{{\fontsize{5.2}{6}\selectfont\color{nofixred}\shortstack{\deyes{S}{4}{FT}\\without the fix}}}%
\qualsetlabel{small}{{\fontsize{5.2}{6}\selectfont\color{fixgreen}\shortstack{\deyes{S}{4}{FT}\\with the fix}}}%
\qualheader{ctx,noisy,ref,oidn,optixt,nppd,tiny_up2,nolock,small}\par
\qualsetlabel{small}{\deyesstack{S}{4}{FT}}%
\qualbegin{ctx,noisy,ref,oidn,optixt,nppd,tiny_up2,nolock,small}%
\qualcell{\includegraphics[width=\qualw]{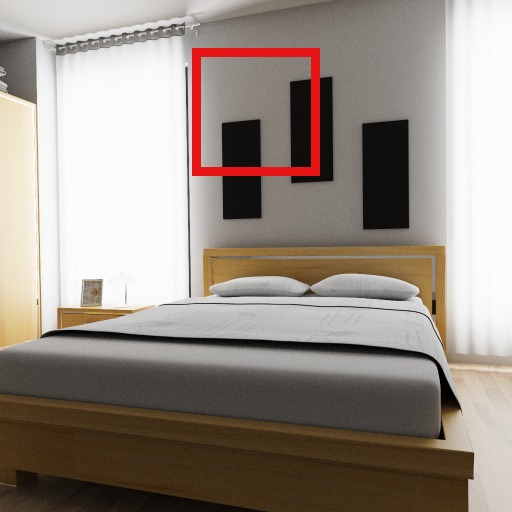}}{Bedroom, f26, 8\,spp}\qualsep
\qualcell{\includegraphics[width=\qualw]{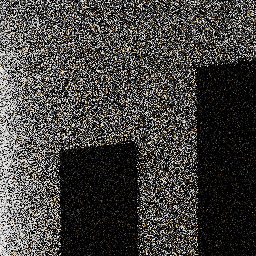}}{9.92}\qualsep
\qualcell{\includegraphics[width=\qualw]{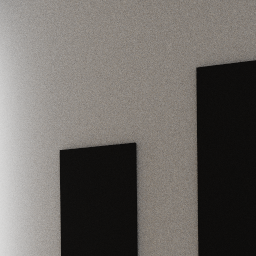}}{PSNR}\qualsep
\qualcell{\includegraphics[width=\qualw]{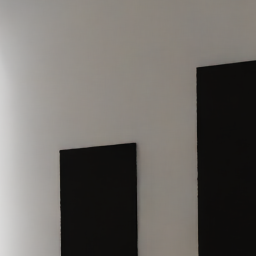}}{34.24}\qualsep
\qualcell{\includegraphics[width=\qualw]{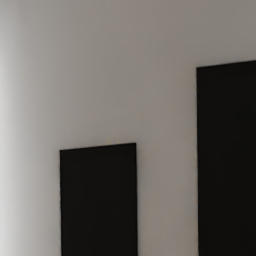}}{34.55}\qualsep
\qualcell{\includegraphics[width=\qualw]{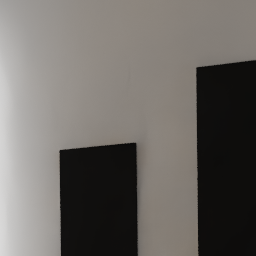}}{34.63}\qualsep
\qualcell{\includegraphics[width=\qualw]{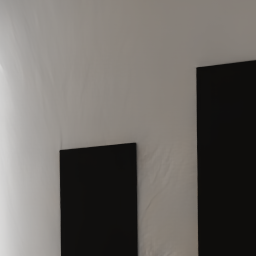}}{\textbf{34.72}}\qualsep
\qualcell{\includegraphics[width=\qualw]{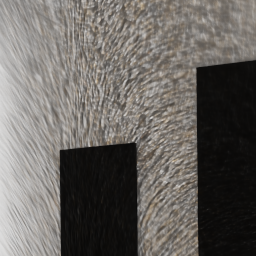}}{23.55}\qualsep
\qualcell{\includegraphics[width=\qualw]{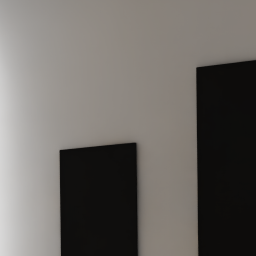}}{34.50}\par\vspace{1pt}
\qualbegin{ctx,noisy,ref,oidn,optixt,nppd,tiny_up2,nolock,small}%
\qualcell{\includegraphics[width=\qualw]{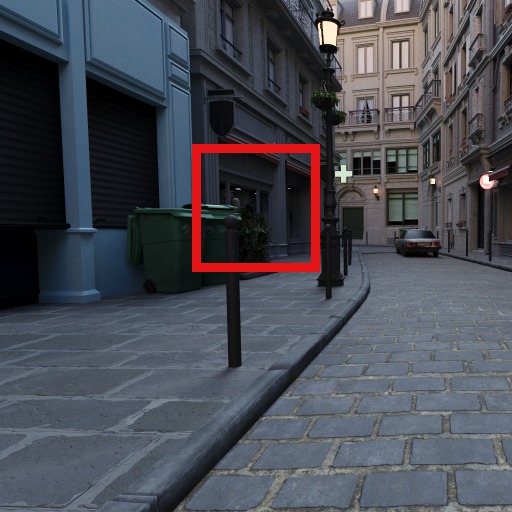}}{Bistro 1 day, f155, 8\,spp}\qualsep
\qualcell{\includegraphics[width=\qualw]{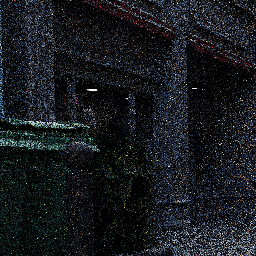}}{18.24}\qualsep
\qualcell{\includegraphics[width=\qualw]{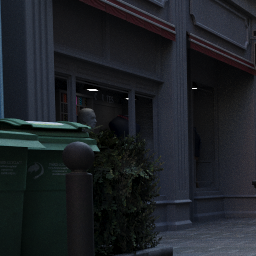}}{PSNR}\qualsep
\qualcell{\includegraphics[width=\qualw]{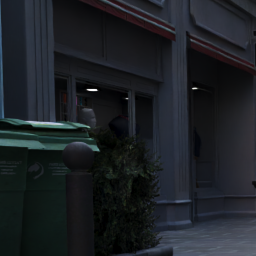}}{34.02}\qualsep
\qualcell{\includegraphics[width=\qualw]{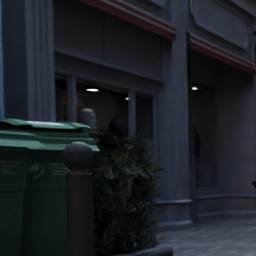}}{32.92}\qualsep
\qualcell{\includegraphics[width=\qualw]{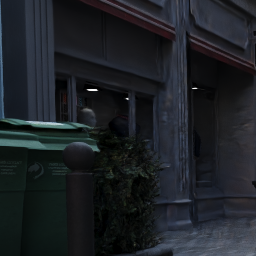}}{32.93}\qualsep
\qualcell{\includegraphics[width=\qualw]{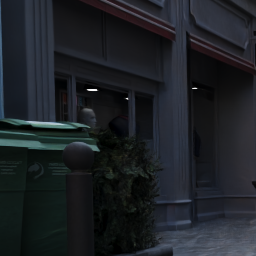}}{34.76}\qualsep
\qualcell{\includegraphics[width=\qualw]{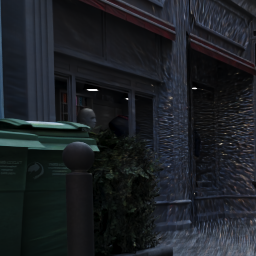}}{30.77}\qualsep
\qualcell{\includegraphics[width=\qualw]{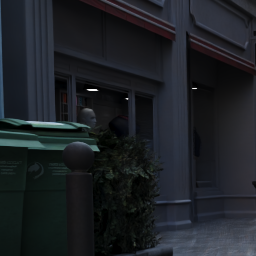}}{\textbf{36.12}}\par\vspace{1pt}
\qualbegin{ctx,noisy,ref,oidn,optixt,nppd,tiny_up2,nolock,small}%
\qualcell{\includegraphics[width=\qualw]{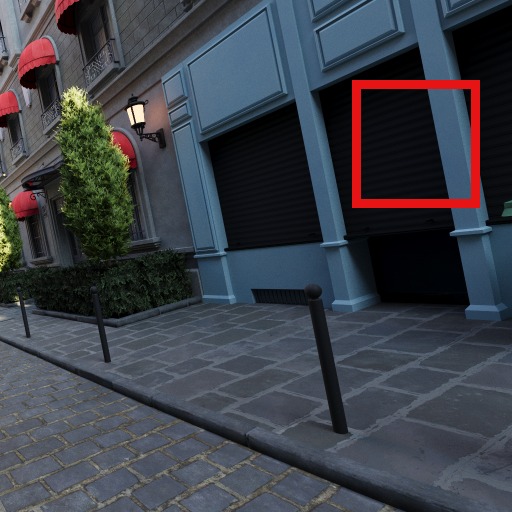}}{Bistro 2 day, f120, 8\,spp}\qualsep
\qualcell{\includegraphics[width=\qualw]{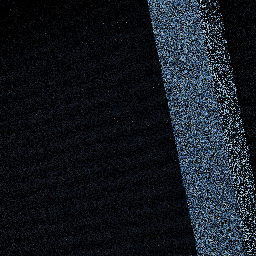}}{17.32}\qualsep
\qualcell{\includegraphics[width=\qualw]{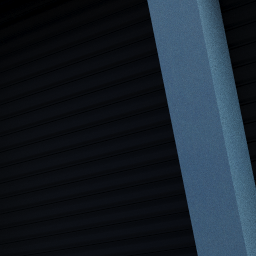}}{PSNR}\qualsep
\qualcell{\includegraphics[width=\qualw]{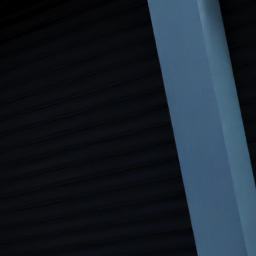}}{38.98}\qualsep
\qualcell{\includegraphics[width=\qualw]{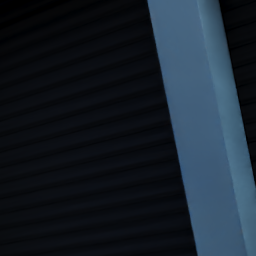}}{38.96}\qualsep
\qualcell{\includegraphics[width=\qualw]{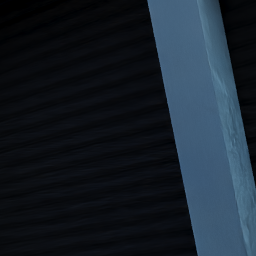}}{38.46}\qualsep
\qualcell{\includegraphics[width=\qualw]{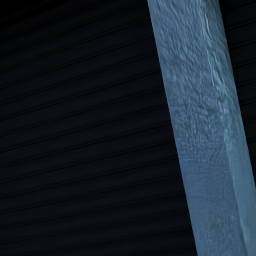}}{34.39}\qualsep
\qualcell{\includegraphics[width=\qualw]{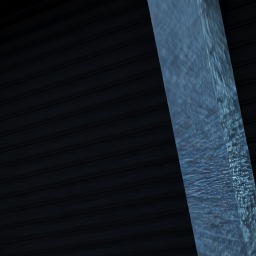}}{30.56}\qualsep
\qualcell{\includegraphics[width=\qualw]{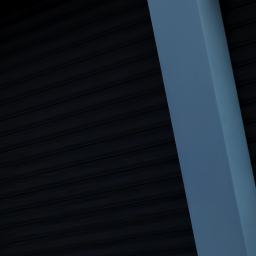}}{\textbf{40.55}}\par
\caption{\textbf{Slow-motion streaks on \nbw{}} at 8\,spp. The Noisebase test sequences repeat part of their noise on screen from frame to frame, and a denoiser with history can smear it into streaks. The second-to-last column, \dS{} trained without the noise lock and its loss term, shows such streaks; the last column, the default model trained with them, does not. Rows: the three sequences with the worst streaks.}
\label{fig:streak_fix}
\end{figure}

\paragraph{Individual ingredients.} Table~\ref{tab:aug_loo} removes one ingredient at a time from \dS{}. \textbf{Streaks:} without the noise lock and its loss term, slow-motion streaks return (score 139, against under 1.3; Figure~\ref{fig:streak_fix}). Removing the loss term alone does not bring them back, so the noise lock is what prevents them; the loss term adds 0.05--0.09\,dB on \nbw{} and RenderMan. \textbf{Temporal window:} worth 0.57\,dB on \nbw{} and 0.3\,dB on \rmw{}, of which the temporal kernels and noise cue give 0.2\,dB. \textbf{Appearance augmentations:} they hardly change \mits{} and Noisebase (at most 0.06\,dB) but help on RenderMan, by 0.69\,dB on \rmc{} and 0.53\,dB on \rmw{}. Albedo noise (0.07--0.13\,dB on three seeds) and CutMix (0.10\,dB) also help on \rmc{}. \textbf{Synthetic high-spp data:} worth 0.54\,dB on \mits{} at 512\,spp and 0.11\,dB on its mean, with no effect elsewhere.

\begin{table}[!htbp]\centering\scriptsize
\caption{\textbf{One ingredient removed at a time} from \dS{}, as the change against the default model at the same seed (first three rows: absolute values). PSNR in dB, averaged over sample counts; tPSNR at 8\,spp with fresh noise; streak: worst streak score on \nbw{} (per 1000 windows; bold: above 10). $^a$Tint, sun disks, normal flip, thin lens, participating media.}
\label{tab:aug_loo}
\begin{adjustbox}{max width=\textwidth}\setlength{\tabcolsep}{3pt}
\begin{tabular}{@{}llrrrrrrrr@{}}
\toprule
removed & seed & \mits{} & \nbc{} & \nbw{} & \nbw{} 8 & \rmc{} & \rmw{} & tPSNR & streak \\
\midrule
\dS{} (ship) & 7 & 39.21 & 30.14 & 31.76 & 31.81 & 31.36 & 31.99 & 29.47 & 0.8 \\
\dS{} (ship) & 11 & 39.19 & 30.14 & 31.74 & 31.80 & 31.31 & 31.94 & 29.44 & 0.9 \\
\dS{} (ship) & 13 & 39.20 & 30.11 & 31.72 & 31.77 & 31.29 & 31.95 & 29.42 & 1.1 \\
\midrule
window, temporal kernels, cue & 7 & -0.09 & 0.00 & -0.57 & -0.57 & -0.05 & -0.30 & -0.55 & 0.4 \\
temporal kernels, cue (window kept) & 7 & -0.12 & -0.04 & -0.22 & -0.21 & -0.10 & -0.16 & -0.15 & 0.7 \\
noise lock and slow-band loss & 7 & +0.01 & -0.03 & -0.13 & -0.17 & -0.07 & -0.09 & -0.06 & \textbf{139.2} \\
slow-band loss (noise lock kept) & 7 & -0.02 & -0.01 & -0.08 & -0.08 & -0.08 & -0.09 & -0.06 & 0.7 \\
color-correlated albedo noise & 7 & -0.04 & -0.02 & -0.03 & -0.03 & -0.07 & -0.05 & -0.02 & 0.7 \\
CutMix & 7 & -0.05 & -0.03 & -0.05 & -0.05 & -0.10 & -0.05 & -0.03 & 0.6 \\
appearance augs.$^a$ & 7 & -0.06 & +0.02 & -0.01 & 0.00 & -0.69 & -0.53 & +0.01 & 0.4 \\
synthetic high spp & 7 & -0.11 & +0.03 & +0.02 & +0.02 & -0.03 & +0.01 & +0.04 & 0.6 \\
slow-band loss (noise lock kept) & 11 & +0.02 & +0.02 & -0.05 & -0.05 & -0.03 & -0.05 & -0.04 & 1.2 \\
color-correlated albedo noise & 11 & +0.02 & -0.02 & -0.02 & -0.02 & -0.08 & -0.02 & +0.01 & 0.6 \\
color-correlated albedo noise & 13 & 0.00 & -0.02 & -0.01 & 0.00 & -0.13 & -0.10 & 0.00 & 0.4 \\
\bottomrule
\end{tabular}
\end{adjustbox}
\end{table}

\begin{figure}[!tbp]\centering
\includegraphics[width=\textwidth]{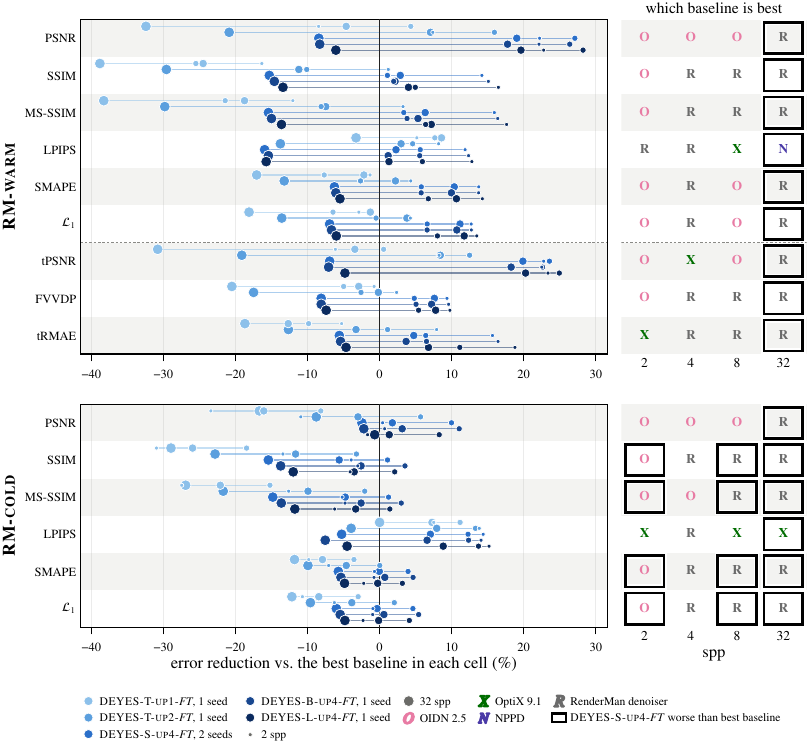}
\caption{\textbf{Figure~\ref{fig:errred} on RenderMan}, with the RenderMan denoiser (R) added to the baselines. Top: with history; bottom: single frame, where NPPD was not run. Right of zero, \method{} is better; a black frame marks a cell that \dS{} loses.}
\label{fig:errred_rm}
\end{figure}

\begin{table}[!htbp]\centering\scriptsize
\caption{\textbf{RenderMan with temporal history (\rmw{})}, mean over 8 scenes $\times$ 96 frames. Bold best, underlined second. $^\dagger$NPPD: the checkpoint matched to the sample count, on per-sample renders. $^\ast$\dScr{}: 120,000 steps.}
\label{tab:rm_rev}
\setlength{\tabcolsep}{3pt}
\begin{tabular}{l|cccc|cccc}
\toprule
 & \multicolumn{4}{c|}{PSNR $\uparrow$} & \multicolumn{4}{c}{LPIPS $\downarrow$} \\
spp & 2 & 4 & 8 & 32 & 2 & 4 & 8 & 32 \\
\midrule
OIDN 2.5 & 27.26 & 28.14 & 29.80 & 32.31 & 0.259 & 0.252 & 0.228 & 0.203 \\
OptiX 9.1 (temporal) & 26.85 & 28.11 & 29.20 & 31.31 & 0.240 & 0.209 & 0.187 & \second{0.157} \\
NPPD$^\dagger$ & 25.25 & 26.75 & 27.36 & 30.44 & 0.296 & 0.251 & 0.242 & \best{0.155} \\
RenderMan denoiser (cross-frame) & 25.56 & 27.93 & 29.20 & \best{33.12} & 0.236 & 0.204 & 0.204 & 0.189 \\
\midrule
\deyes{T}{1}{FT} & 26.90 & 28.33 & 29.61 & 31.90 & 0.224 & \best{0.189} & \best{0.171} & 0.160 \\
\dT & 27.59 & 28.89 & 30.12 & 32.30 & 0.216 & 0.195 & 0.181 & 0.176 \\
\dS{} (two seeds) & \second{28.35} & \second{29.51} & \second{30.72} & 32.77 & 0.208 & 0.193 & 0.183 & 0.179 \\
\dScr{} (120,000 steps)$^\ast$ & 28.14 & 29.33 & 30.48 & 32.54 & 0.209 & \second{0.190} & \second{0.178} & 0.170 \\
\deyes{B}{4}{FT} & 28.34 & 29.47 & 30.65 & 32.78 & \second{0.207} & 0.193 & 0.185 & 0.178 \\
\deyes{L}{4}{FT} & \best{28.38} & \best{29.58} & \best{30.75} & \second{32.87} & \best{0.206} & 0.192 & 0.184 & 0.179 \\
\bottomrule
\end{tabular}

\end{table}

\section{A third renderer: RenderMan}
\label{app:renderman}
We also test on eight scenes that we authored and rendered with RenderMan (XPU), 96 frames each; no model was trained on them. \rmw{} carries temporal history (Table~\ref{tab:rm_rev}), and \rmc{} denoises every frame alone (Table~\ref{tab:rm_cold}). Pixar's RenderMan denoiser runs in its cross-frame mode over 7 frames, the same temporal support as our window. NPPD runs as its authors intended, on per-sample inputs. Pixel-mean inputs and its best checkpoint would add 0.2--1.1\,dB on \rmw{} at 4--32\,spp, still below OIDN.

\begin{figure}[!tbp]
\centering
\qualsetlabel{noisy}{Noisy}\qualsetlabel{optixt}{OptiX~9.1 (temp.)}\qualsetlabel{rm}{RenderMan}
\qualheader{ctx,noisy,oidn,optixt,nppd,rm,small,ref}\par
\qualbegin{ctx,noisy,oidn,optixt,nppd,rm,small,ref}%
\qualcell{\includegraphics[width=\qualw]{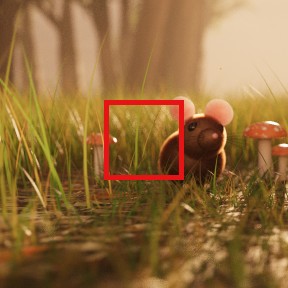}}{s6, f40, 2\,spp}\qualsep
\qualcell{\includegraphics[width=\qualw]{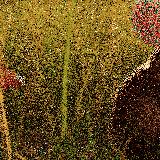}}{13.39}\qualsep
\qualcell{\includegraphics[width=\qualw]{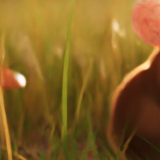}}{26.37}\qualsep
\qualcell{\includegraphics[width=\qualw]{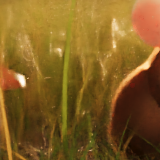}}{25.43}\qualsep
\qualcell{\includegraphics[width=\qualw]{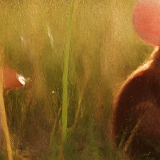}}{26.16}\qualsep
\qualcell{\includegraphics[width=\qualw]{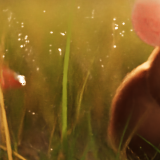}}{25.38}\qualsep
\qualcell{\includegraphics[width=\qualw]{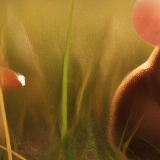}}{\textbf{27.26}}\qualsep
\qualcell{\includegraphics[width=\qualw]{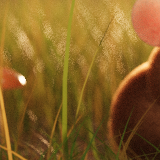}}{PSNR}\par\vspace{1pt}
\qualbegin{ctx,noisy,oidn,optixt,nppd,rm,small,ref}%
\qualcell{\includegraphics[width=\qualw]{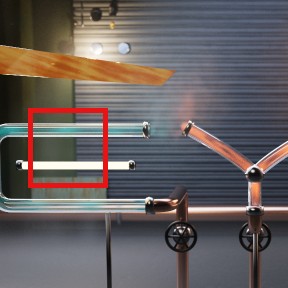}}{s8, f48, 2\,spp}\qualsep
\qualcell{\includegraphics[width=\qualw]{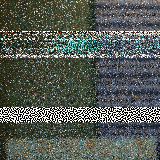}}{10.91}\qualsep
\qualcell{\includegraphics[width=\qualw]{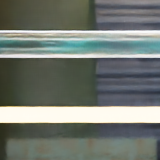}}{25.65}\qualsep
\qualcell{\includegraphics[width=\qualw]{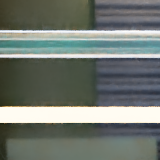}}{26.04}\qualsep
\qualcell{\includegraphics[width=\qualw]{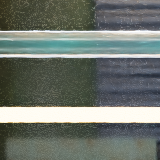}}{25.99}\qualsep
\qualcell{\includegraphics[width=\qualw]{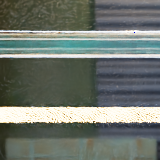}}{25.93}\qualsep
\qualcell{\includegraphics[width=\qualw]{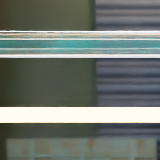}}{\textbf{31.94}}\qualsep
\qualcell{\includegraphics[width=\qualw]{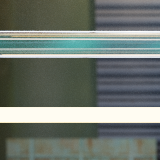}}{PSNR}\par\vspace{1pt}
\qualbegin{ctx,noisy,oidn,optixt,nppd,rm,small,ref}%
\qualcell{\includegraphics[width=\qualw]{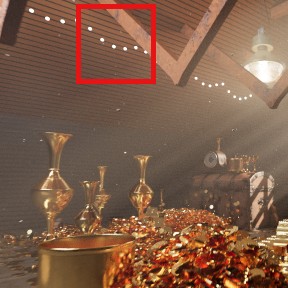}}{s2, f34, 4\,spp}\qualsep
\qualcell{\includegraphics[width=\qualw]{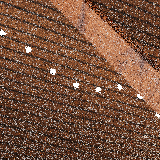}}{14.76}\qualsep
\qualcell{\includegraphics[width=\qualw]{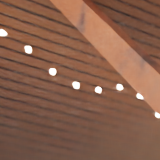}}{30.15}\qualsep
\qualcell{\includegraphics[width=\qualw]{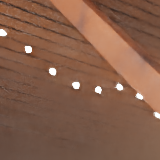}}{28.30}\qualsep
\qualcell{\includegraphics[width=\qualw]{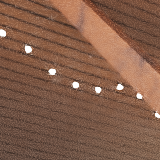}}{26.60}\qualsep
\qualcell{\includegraphics[width=\qualw]{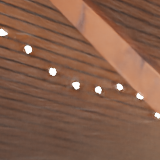}}{28.86}\qualsep
\qualcell{\includegraphics[width=\qualw]{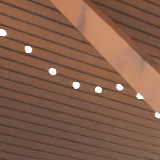}}{\textbf{31.11}}\qualsep
\qualcell{\includegraphics[width=\qualw]{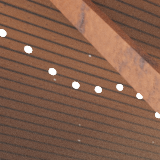}}{PSNR}\par\vspace{1pt}
\qualbegin{ctx,noisy,oidn,optixt,nppd,rm,small,ref}%
\qualcell{\includegraphics[width=\qualw]{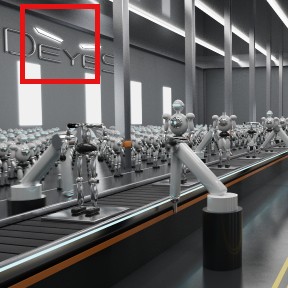}}{s7, f48, 4\,spp}\qualsep
\qualcell{\includegraphics[width=\qualw]{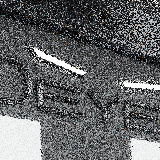}}{12.37}\qualsep
\qualcell{\includegraphics[width=\qualw]{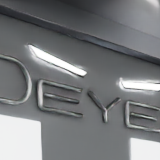}}{25.51}\qualsep
\qualcell{\includegraphics[width=\qualw]{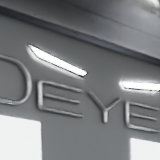}}{26.26}\qualsep
\qualcell{\includegraphics[width=\qualw]{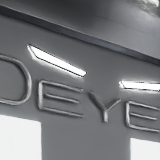}}{26.94}\qualsep
\qualcell{\includegraphics[width=\qualw]{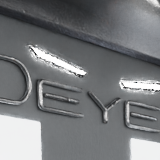}}{26.84}\qualsep
\qualcell{\includegraphics[width=\qualw]{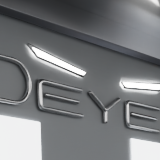}}{\textbf{30.79}}\qualsep
\qualcell{\includegraphics[width=\qualw]{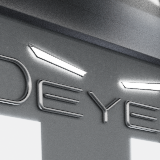}}{PSNR}\par\vspace{1pt}
\qualbegin{ctx,noisy,oidn,optixt,nppd,rm,small,ref}%
\qualcell{\includegraphics[width=\qualw]{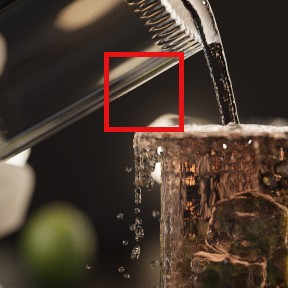}}{s3, f59, 8\,spp}\qualsep
\qualcell{\includegraphics[width=\qualw]{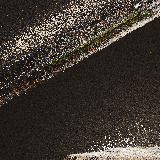}}{14.24}\qualsep
\qualcell{\includegraphics[width=\qualw]{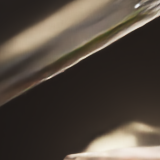}}{25.95}\qualsep
\qualcell{\includegraphics[width=\qualw]{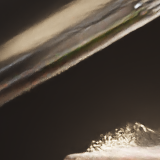}}{24.51}\qualsep
\qualcell{\includegraphics[width=\qualw]{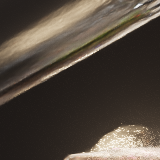}}{24.88}\qualsep
\qualcell{\includegraphics[width=\qualw]{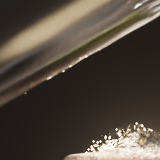}}{23.11}\qualsep
\qualcell{\includegraphics[width=\qualw]{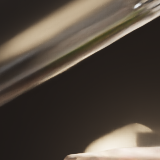}}{\textbf{27.62}}\qualsep
\qualcell{\includegraphics[width=\qualw]{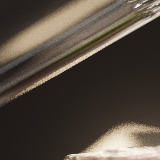}}{PSNR}\par\vspace{1pt}
\qualbegin{ctx,noisy,oidn,optixt,nppd,rm,small,ref}%
\qualcell{\includegraphics[width=\qualw]{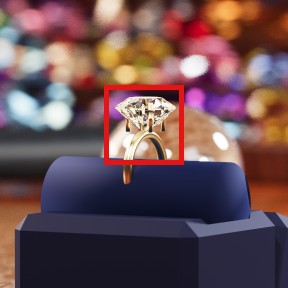}}{s4, f94, 8\,spp}\qualsep
\qualcell{\includegraphics[width=\qualw]{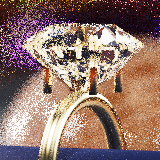}}{15.15}\qualsep
\qualcell{\includegraphics[width=\qualw]{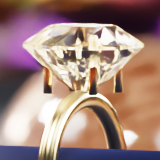}}{24.68}\qualsep
\qualcell{\includegraphics[width=\qualw]{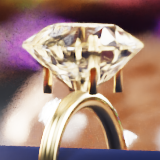}}{23.86}\qualsep
\qualcell{\includegraphics[width=\qualw]{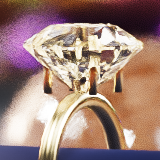}}{23.90}\qualsep
\qualcell{\includegraphics[width=\qualw]{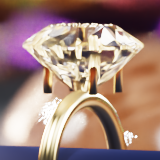}}{24.48}\qualsep
\qualcell{\includegraphics[width=\qualw]{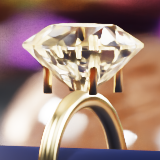}}{\textbf{25.49}}\qualsep
\qualcell{\includegraphics[width=\qualw]{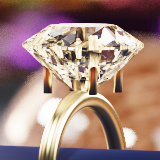}}{PSNR}\par\vspace{1pt}
\qualbegin{ctx,noisy,oidn,optixt,nppd,rm,small,ref}%
\qualcell{\includegraphics[width=\qualw]{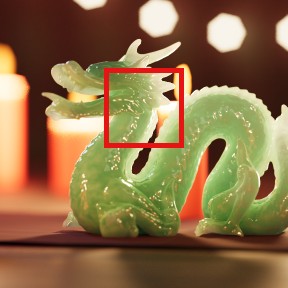}}{s1, f28, 32\,spp}\qualsep
\qualcell{\includegraphics[width=\qualw]{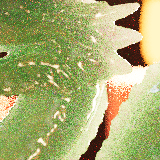}}{20.28}\qualsep
\qualcell{\includegraphics[width=\qualw]{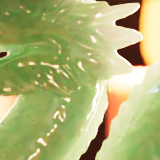}}{29.63}\qualsep
\qualcell{\includegraphics[width=\qualw]{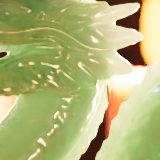}}{26.04}\qualsep
\qualcell{\includegraphics[width=\qualw]{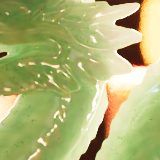}}{29.26}\qualsep
\qualcell{\includegraphics[width=\qualw]{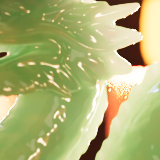}}{30.04}\qualsep
\qualcell{\includegraphics[width=\qualw]{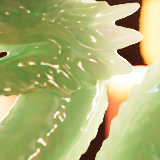}}{\textbf{31.80}}\qualsep
\qualcell{\includegraphics[width=\qualw]{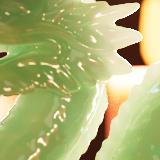}}{PSNR}\par\vspace{1pt}
\qualbegin{ctx,noisy,oidn,optixt,nppd,rm,small,ref}%
\qualcell{\includegraphics[width=\qualw]{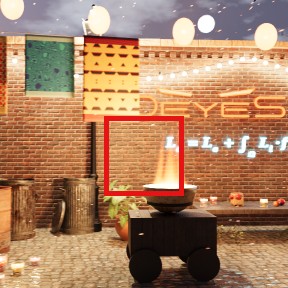}}{s5, f23, 32\,spp}\qualsep
\qualcell{\includegraphics[width=\qualw]{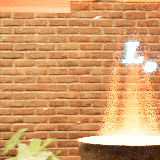}}{28.20}\qualsep
\qualcell{\includegraphics[width=\qualw]{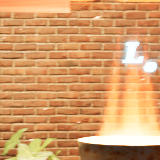}}{35.31}\qualsep
\qualcell{\includegraphics[width=\qualw]{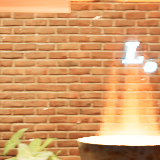}}{33.11}\qualsep
\qualcell{\includegraphics[width=\qualw]{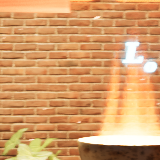}}{34.74}\qualsep
\qualcell{\includegraphics[width=\qualw]{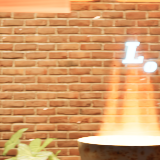}}{35.51}\qualsep
\qualcell{\includegraphics[width=\qualw]{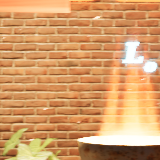}}{\textbf{36.57}}\qualsep
\qualcell{\includegraphics[width=\qualw]{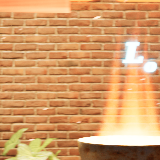}}{PSNR}\par
\caption{\textbf{RenderMan with temporal history (\rmw{})}, one crop per scene, two scenes each at 2, 4, 8 and 32\,spp (top to bottom). \emph{The crops are selected in \method{}'s favor}, by its margin over the best baseline among in-focus windows (one is centered by hand), so they show where it gains most; Table~\ref{tab:rm_rev} reports the averages. Crop PSNR under each crop, best in bold. Images rendered with RenderMan (Pixar, non-commercial license).}
\label{fig:rm_qual}
\end{figure}

\textbf{With history,} \dS{} leads at 2--8\,spp and the RenderMan denoiser at 32\,spp (Figure~\ref{fig:errred_rm}). \textbf{Single frame,} the margins are narrow: \dS{} wins \errRmColdSWon{} of \errRmColdCells{} cells, and at 32\,spp the RenderMan denoiser is up to \errRmColdSWorstHigh\% better. In PSNR, \dS{} leads OIDN by 0.5--1.4\,dB with history; single frame, it leads by 0.5\,dB at 4\,spp and the two are within 0.1\,dB at the other sample counts. Tables~\ref{tab:rm_rev_more}, \ref{tab:rm_rev_struct} and~\ref{tab:rm_cold_struct} list the other metrics, and Figure~\ref{fig:rm_qual} shows one crop per scene.

\begin{table}[!htbp]\centering\scriptsize
\caption{\textbf{\rmw{}: error and temporal metrics} for the rows of Table~\ref{tab:rm_rev}.\revRmFvvdpNote}
\label{tab:rm_rev_more}
\resizebox{\textwidth}{!}{\setlength{\tabcolsep}{2.5pt}
\begin{tabular}{l|cccc|cccc|cccc|cccc}
\toprule
 & \multicolumn{4}{c|}{$\mathcal{L}_1$ $\downarrow$} & \multicolumn{4}{c|}{tPSNR $\uparrow$} & \multicolumn{4}{c|}{tRMAE $\downarrow$} & \multicolumn{4}{c}{FVVDP $\uparrow$} \\
spp & 2 & 4 & 8 & 32 & 2 & 4 & 8 & 32 & 2 & 4 & 8 & 32 & 2 & 4 & 8 & 32 \\
\midrule
OIDN 2.5 & 0.0253 & 0.0231 & 0.0189 & 0.0146 & 25.22 & 25.89 & 27.36 & 29.61 & 0.260 & 0.259 & 0.213 & 0.171 & 6.79 & 7.21 & 7.61 & 8.34 \\
OptiX 9.1 (temporal) & 0.0268 & 0.0234 & 0.0210 & 0.0168 & 25.02 & 26.12 & 27.10 & 29.01 & 0.248 & 0.224 & 0.209 & 0.177 & 6.78 & 7.16 & 7.49 & 8.11 \\
NPPD$^\dagger$ & 0.0335 & 0.0284 & 0.0273 & 0.0195 & 23.46 & 24.62 & 25.03 & 27.82 & 0.363 & 0.327 & 0.340 & 0.256 & 6.53 & 7.05 & 7.44 & 8.28 \\
RenderMan denoiser (cross-frame) & 0.0274 & 0.0207 & 0.0195 & \best{0.0127} & 24.14 & 26.03 & 27.21 & \best{30.40} & 0.269 & 0.208 & 0.183 & \best{0.143} & 6.69 & 7.36 & 7.69 & \best{8.61} \\
\midrule
\deyes{T}{1}{FT} & 0.0260 & 0.0221 & 0.0192 & 0.0150 & 24.97 & 26.14 & 27.22 & 29.23 & 0.261 & 0.229 & 0.206 & 0.170 & 6.76 & 7.23 & 7.62 & 8.32 \\
\dT & 0.0242 & 0.0208 & 0.0182 & 0.0144 & 25.60 & 26.70 & 27.75 & 29.64 & 0.228 & 0.206 & 0.189 & 0.161 & 6.86 & 7.29 & 7.69 & 8.36 \\
\dS{} (two seeds) & 0.0221 & \second{0.0193} & \second{0.0168} & 0.0136 & \second{26.35} & \second{27.28} & \second{28.33} & 30.11 & 0.209 & 0.195 & \second{0.174} & 0.151 & 7.09 & 7.49 & \second{7.87} & 8.49 \\
\dScr{} (120,000 steps)$^\ast$ & 0.0227 & 0.0199 & 0.0173 & 0.0139 & 26.19 & 27.17 & 28.13 & 29.90 & 0.212 & 0.195 & 0.178 & 0.152 & 7.07 & 7.46 & 7.82 & 8.46 \\
\deyes{B}{4}{FT} & \second{0.0221} & 0.0193 & 0.0169 & 0.0135 & 26.33 & 27.23 & 28.24 & 30.10 & \second{0.207} & \second{0.195} & 0.176 & 0.151 & \second{7.09} & \second{7.50} & 7.86 & 8.49 \\
\deyes{L}{4}{FT} & \best{0.0219} & \best{0.0191} & \best{0.0167} & \second{0.0134} & \best{26.38} & \best{27.36} & \best{28.35} & \second{30.19} & \best{0.201} & \best{0.185} & \best{0.170} & \second{0.150} & \best{7.10} & \best{7.50} & \best{7.87} & \second{8.50} \\
\bottomrule
\end{tabular}
}
\end{table}

\begin{table}[!htbp]\centering\scriptsize
\caption{\textbf{\rmw{}: SSIM, MS-SSIM and SMAPE} for the rows of Table~\ref{tab:rm_rev}.}
\label{tab:rm_rev_struct}
\resizebox{\textwidth}{!}{\setlength{\tabcolsep}{2.5pt}
\begin{tabular}{l|cccc|cccc|cccc}
\toprule
 & \multicolumn{4}{c|}{SSIM $\uparrow$} & \multicolumn{4}{c|}{MS-SSIM $\uparrow$} & \multicolumn{4}{c}{SMAPE $\downarrow$} \\
spp & 2 & 4 & 8 & 32 & 2 & 4 & 8 & 32 & 2 & 4 & 8 & 32 \\
\midrule
OIDN 2.5 & 0.892 & 0.908 & 0.930 & 0.956 & 0.929 & 0.942 & 0.958 & 0.975 & 0.0621 & 0.0565 & 0.0470 & 0.0364 \\
OptiX 9.1 (temporal) & 0.879 & 0.901 & 0.915 & 0.943 & 0.922 & 0.938 & 0.949 & 0.967 & 0.0656 & 0.0575 & 0.0517 & 0.0417 \\
NPPD$^\dagger$ & 0.826 & 0.863 & 0.874 & 0.927 & 0.891 & 0.918 & 0.927 & 0.959 & 0.0800 & 0.0684 & 0.0659 & 0.0476 \\
RenderMan denoiser (cross-frame) & 0.884 & 0.922 & 0.938 & \best{0.965} & 0.923 & 0.951 & 0.962 & \best{0.980} & 0.0660 & 0.0505 & 0.0471 & \best{0.0318} \\
\midrule
\deyes{T}{1}{FT} & 0.872 & 0.902 & 0.922 & 0.951 & 0.919 & 0.940 & 0.954 & 0.973 & 0.0636 & 0.0544 & 0.0475 & 0.0373 \\
\dT & 0.891 & 0.914 & 0.931 & 0.954 & 0.930 & 0.947 & 0.959 & 0.974 & 0.0601 & 0.0518 & 0.0455 & 0.0360 \\
\dS{} (two seeds) & 0.906 & 0.923 & \second{0.940} & 0.959 & 0.939 & 0.953 & \second{0.964} & 0.977 & \second{0.0542} & \second{0.0476} & \second{0.0417} & 0.0338 \\
\dScr{} (120,000 steps)$^\ast$ & 0.902 & 0.920 & 0.936 & 0.958 & 0.937 & 0.951 & 0.962 & 0.976 & 0.0556 & 0.0488 & 0.0429 & 0.0345 \\
\deyes{B}{4}{FT} & \second{0.907} & \second{0.924} & 0.939 & 0.960 & \second{0.940} & \second{0.953} & 0.964 & 0.977 & 0.0542 & 0.0476 & 0.0419 & 0.0338 \\
\deyes{L}{4}{FT} & \best{0.908} & \best{0.926} & \best{0.940} & \second{0.960} & \best{0.940} & \best{0.954} & \best{0.964} & \second{0.977} & \best{0.0538} & \best{0.0471} & \best{0.0416} & \second{0.0336} \\
\bottomrule
\end{tabular}
}
\end{table}

\begin{table}[!htbp]\centering\scriptsize
\caption{\textbf{RenderMan, single frame (\rmc{})}: no history and no neighboring frames, mean over 8 scenes $\times$ 96 frames. Bold best, underlined second. $^\ast$\dScr{}: 120,000 steps.}
\label{tab:rm_cold}
\resizebox{\textwidth}{!}{\setlength{\tabcolsep}{2.5pt}
\begin{tabular}{l|cccc|cccc|cccc}
\toprule
 & \multicolumn{4}{c|}{PSNR $\uparrow$} & \multicolumn{4}{c|}{$\mathcal{L}_1$ $\downarrow$} & \multicolumn{4}{c}{LPIPS $\downarrow$} \\
spp & 2 & 4 & 8 & 32 & 2 & 4 & 8 & 32 & 2 & 4 & 8 & 32 \\
\midrule
OIDN 2.5 (single frame) & 27.26 & 28.14 & 29.80 & 32.31 & \best{0.0253} & 0.0231 & 0.0189 & 0.0146 & 0.259 & 0.252 & 0.228 & 0.203 \\
RenderMan denoiser (single frame) & 24.59 & 27.16 & 28.98 & \best{32.35} & 0.0339 & 0.0229 & \second{0.0187} & \best{0.0137} & 0.259 & 0.227 & 0.213 & 0.193 \\
\midrule
\deyes{T}{1}{FT} & 26.34 & 27.80 & 29.16 & 31.68 & 0.0280 & 0.0236 & 0.0203 & 0.0154 & 0.236 & 0.201 & 0.184 & \best{0.165} \\
\dT & 26.80 & 28.39 & 29.67 & 31.99 & 0.0269 & 0.0224 & 0.0194 & 0.0150 & 0.220 & \second{0.197} & \second{0.183} & 0.171 \\
\dS{} (two seeds) & \second{27.27} & \second{28.60} & \second{29.88} & 32.25 & \second{0.0255} & \second{0.0218} & 0.0188 & 0.0145 & \second{0.219} & 0.199 & 0.185 & 0.174 \\
\dScr{} (120,000 steps)$^\ast$ & 26.83 & 28.19 & 29.43 & 31.87 & 0.0272 & 0.0231 & 0.0199 & 0.0150 & 0.228 & 0.202 & 0.185 & \second{0.170} \\
\deyes{B}{4}{FT} & \best{27.29} & \best{28.65} & \best{29.94} & 32.26 & 0.0255 & \best{0.0217} & \best{0.0186} & 0.0144 & 0.220 & 0.199 & 0.186 & 0.177 \\
\deyes{L}{4}{FT} & 27.18 & 28.52 & 29.86 & \second{32.32} & 0.0259 & 0.0219 & 0.0187 & \second{0.0143} & \best{0.217} & \best{0.196} & \best{0.181} & 0.172 \\
\bottomrule
\end{tabular}
}
\end{table}

\begin{table}[!htbp]\centering\scriptsize
\caption{\textbf{\rmc{}: SSIM, MS-SSIM and SMAPE} for the rows of Table~\ref{tab:rm_cold}.}
\label{tab:rm_cold_struct}
\resizebox{\textwidth}{!}{\setlength{\tabcolsep}{2.5pt}
\begin{tabular}{l|cccc|cccc|cccc}
\toprule
 & \multicolumn{4}{c|}{SSIM $\uparrow$} & \multicolumn{4}{c|}{MS-SSIM $\uparrow$} & \multicolumn{4}{c}{SMAPE $\downarrow$} \\
spp & 2 & 4 & 8 & 32 & 2 & 4 & 8 & 32 & 2 & 4 & 8 & 32 \\
\midrule
OIDN 2.5 (single frame) & \best{0.892} & 0.908 & 0.930 & \second{0.956} & \best{0.929} & 0.942 & \second{0.958} & \second{0.975} & \best{0.0621} & 0.0565 & 0.0470 & 0.0364 \\
RenderMan denoiser (single frame) & 0.855 & 0.909 & \best{0.932} & \best{0.961} & 0.904 & 0.941 & \best{0.959} & \best{0.977} & 0.0825 & 0.0559 & \second{0.0464} & \best{0.0341} \\
\midrule
\deyes{T}{1}{FT} & 0.859 & 0.892 & 0.915 & 0.949 & 0.909 & 0.934 & 0.950 & 0.971 & 0.0683 & 0.0579 & 0.0501 & 0.0382 \\
\dT & 0.878 & 0.906 & 0.925 & 0.952 & 0.920 & 0.941 & 0.955 & 0.973 & 0.0665 & 0.0559 & 0.0485 & 0.0375 \\
\dS{} (two seeds) & 0.888 & 0.910 & 0.929 & 0.955 & 0.925 & 0.943 & 0.957 & 0.974 & \second{0.0626} & \second{0.0537} & 0.0464 & 0.0361 \\
\dScr{} (120,000 steps)$^\ast$ & 0.876 & 0.902 & 0.922 & 0.952 & 0.917 & 0.938 & 0.953 & 0.972 & 0.0661 & 0.0567 & 0.0490 & 0.0374 \\
\deyes{B}{4}{FT} & \second{0.889} & \best{0.912} & \second{0.931} & 0.955 & \second{0.925} & \best{0.944} & 0.958 & 0.974 & 0.0626 & \best{0.0533} & \best{0.0460} & 0.0360 \\
\deyes{L}{4}{FT} & 0.888 & \second{0.911} & 0.930 & 0.956 & 0.924 & \second{0.943} & 0.957 & 0.975 & 0.0635 & 0.0542 & 0.0465 & \second{0.0358} \\
\bottomrule
\end{tabular}
}
\end{table}

\section{Full per-metric tables}
\label{app:tables}
Tables~\ref{tab:supp_nb_warm}, \ref{tab:supp_mitsuba} and~\ref{tab:supp_nb_cold} list every method on every metric and sample count, one table per protocol. Table~\ref{tab:main} condenses them.

\begin{table}[!htbp]
\centering
\caption{\textbf{All models, condensed.} The \mits{} mean is over all ten sample counts. Bold best, underlined second. $^\ast$\dScr{} trains for 120,000 steps, all other \method{} models for 30,000. $^\dagger$NPPD: best of its four checkpoints on \mits{} (pixel-mean inputs), matched checkpoint on Noisebase. $^\ddagger$StatER and $^\S$DMRD (author-supplied checkpoint) have no temporal state, and \mits{} lacks the per-sample statistics StatER needs. \textit{LoRA} models: Table~\ref{tab:lora_acl}.}
\label{tab:main}
\resizebox{\textwidth}{!}{\setlength{\tabcolsep}{3.5pt}
\begin{tabular}{lccccccccc|cc|ccccc}
\toprule
 & \multicolumn{9}{c|}{\nbw{} (Falcor, $1920{\times}1024$, temporal)} & \multicolumn{2}{c|}{\nbc{}} & \multicolumn{5}{c}{\mits{}, 39 scenes, PSNR $\uparrow$} \\
 & \multicolumn{3}{c}{PSNR $\uparrow$} & \multicolumn{3}{c}{SSIM $\uparrow$} & \multicolumn{3}{c|}{LPIPS $\downarrow$} & \multicolumn{2}{c|}{PSNR $\uparrow$} & \multicolumn{5}{c}{} \\
spp & 2 & 8 & 32 & 2 & 8 & 32 & 2 & 8 & 32 & 2 & 32 & 1 & 8 & 64 & 512 & mean$_{10}$ \\
\midrule
OIDN 2.5 & 26.95 & 29.23 & 32.00 & 0.918 & 0.955 & 0.978 & 0.320 & 0.278 & 0.275 & 26.95 & 32.00 & 32.14 & 36.29 & 40.34 & 44.29 & 38.29 \\
OptiX 9.1 & 26.71 & 28.48 & 31.05 & 0.919 & 0.955 & 0.978 & 0.360 & 0.310 & 0.294 & 25.99 & 31.51 & 31.21 & 35.58 & 39.98 & 44.52 & 37.82 \\
NPPD$^\dagger$ & 27.90 & 29.79 & 32.58 & 0.938 & 0.963 & 0.981 & 0.291 & 0.257 & \second{0.253} & 26.60 & 31.96 & 30.77 & 34.66 & 37.83 & 41.29 & 36.15 \\
StatER$^\ddagger$ & -- & -- & -- & -- & -- & -- & -- & -- & -- & 21.22 & 28.39 & -- & -- & -- & -- & -- \\
NRD (ReLAX) & 23.62 & 24.56 & 24.85 & 0.879 & 0.903 & 0.914 & 0.419 & 0.382 & 0.386 & 22.05 & 23.26 & 25.16 & 27.43 & 27.94 & 28.07 & 27.35 \\
DMRD$^\S$ & -- & -- & -- & -- & -- & -- & -- & -- & -- & 23.84 & 29.31 & 28.81 & 33.49 & 36.07 & 37.09 & 34.16 \\
\midrule
\deyes{T}{1}{FT} & 28.20 & 30.19 & 32.83 & 0.938 & 0.964 & 0.982 & 0.301 & 0.273 & 0.276 & 27.09 & 32.19 & 31.43 & 35.93 & 40.37 & 44.52 & 38.09 \\
\dT{} (interactive) & 28.61 & 30.48 & 33.11 & 0.947 & 0.968 & 0.984 & 0.291 & 0.266 & 0.272 & 27.44 & 32.50 & 31.73 & 36.31 & 40.89 & 45.04 & 38.53 \\
\dS & 30.01 & 31.81 & 34.23 & 0.961 & 0.977 & 0.988 & 0.268 & 0.246 & 0.257 & 28.09 & 33.09 & 32.51 & 37.06 & 41.49 & 45.56 & 39.20 \\
\dScr$^\ast$ & 29.96 & 31.77 & 34.23 & \second{0.962} & \second{0.977} & 0.988 & \best{0.262} & \best{0.241} & \best{0.252} & 28.01 & 33.07 & 32.25 & 36.80 & 41.19 & 45.29 & 38.93 \\
\deyes{B}{4}{FT} & \second{30.10} & \second{31.93} & \second{34.38} & 0.962 & 0.977 & \second{0.988} & \second{0.265} & \second{0.243} & 0.254 & \second{28.21} & \second{33.26} & \second{32.57} & \second{37.20} & \second{41.57} & \second{45.66} & \second{39.30} \\
\deyes{L}{4}{FT} & \best{30.15} & \best{31.96} & \best{34.41} & \best{0.962} & \best{0.977} & \best{0.988} & 0.265 & 0.243 & 0.255 & \best{28.25} & \best{33.27} & \best{32.65} & \best{37.24} & \best{41.63} & \best{45.71} & \best{39.35} \\
\bottomrule
\end{tabular}
}
\end{table}

\begin{table}[!htbp]\centering\scriptsize
\caption{\textbf{Every \nbw{} cell} (recurrent state carried; 1200 frames at 2/4/8\,spp, 280 at 32), per metric and sample count, as Table~\ref{tab:supp_mitsuba}.}
\label{tab:supp_nb_warm}
\begin{subtable}{0.45\textwidth}\centering
\adjustbox{max width=\linewidth}{\setlength{\tabcolsep}{2.2pt}
\begin{tabular}{lccccc}
\toprule
\nbw{} PSNR $\uparrow$ & 2 & 4 & 8 & 32 & mean \\
\midrule
OIDN 2.5 & 26.95 & 28.13 & 29.23 & 32.00 & 29.08 \\
OptiX 9.1 & 26.71 & 27.62 & 28.48 & 31.05 & 28.46 \\
NPPD$^\dagger$ & 27.90 & 28.79 & 29.79 & 32.58 & 29.77 \\
NRD (ReLAX) & 23.62 & 24.17 & 24.56 & 24.85 & 24.30 \\
\midrule
\deyes{T}{1}{FT} & 28.20 & 29.21 & 30.19 & 32.83 & 30.11 \\
\dT & 28.61 & 29.57 & 30.48 & 33.11 & 30.44 \\
\dS & 30.01 & 30.95 & 31.81 & 34.23 & 31.75 \\[-2pt]
 & {\tiny\textcolor{gray}{$\pm$0.01}} & {\tiny\textcolor{gray}{$\pm$0.01}} & {\tiny\textcolor{gray}{$\pm$0.01}} & {\tiny\textcolor{gray}{$\pm$0.01}} &  \\
\dScr$^\ast$ & 29.96 & 30.91 & 31.77 & 34.23 & 31.72 \\
\deyes{B}{4}{FT} & \second{30.10} & \second{31.06} & \second{31.93} & \second{34.38} & \second{31.87} \\
\deyes{L}{4}{FT} & \best{30.15} & \best{31.10} & \best{31.96} & \best{34.41} & \best{31.91} \\
\bottomrule
\end{tabular}
}\caption{}\label{tab:supp_nb_warm_PSNR}
\end{subtable}
\hfill
\begin{subtable}{0.45\textwidth}\centering
\adjustbox{max width=\linewidth}{\setlength{\tabcolsep}{2.2pt}
\begin{tabular}{lccccc}
\toprule
\nbw{} SSIM $\uparrow$ & 2 & 4 & 8 & 32 & err. \\
\midrule
OIDN 2.5 & 0.918 & 0.939 & 0.955 & 0.978 & 0.047 \\
OptiX 9.1 & 0.919 & 0.941 & 0.955 & 0.978 & 0.046 \\
NPPD$^\dagger$ & 0.938 & 0.951 & 0.963 & 0.981 & 0.038 \\
NRD (ReLAX) & 0.879 & 0.893 & 0.903 & 0.914 & 0.102 \\
\midrule
\deyes{T}{1}{FT} & 0.938 & 0.952 & 0.964 & 0.982 & 0.038 \\
\dT & 0.947 & 0.959 & 0.968 & 0.984 & 0.033 \\
\dS & 0.961 & 0.970 & 0.977 & 0.988 & 0.024 \\[-2pt]
 & {\tiny\textcolor{gray}{$\pm$0.000}} & {\tiny\textcolor{gray}{$\pm$0.000}} & {\tiny\textcolor{gray}{$\pm$0.000}} & {\tiny\textcolor{gray}{$\pm$0.000}} &  \\
\dScr$^\ast$ & \second{0.962} & \second{0.971} & \second{0.977} & 0.988 & \second{0.023} \\
\deyes{B}{4}{FT} & 0.962 & 0.970 & 0.977 & \second{0.988} & 0.024 \\
\deyes{L}{4}{FT} & \best{0.962} & \best{0.971} & \best{0.977} & \best{0.988} & \best{0.023} \\
\bottomrule
\end{tabular}
}\caption{}\label{tab:supp_nb_warm_SSIM}
\end{subtable}
\par\medskip
\begin{subtable}{0.45\textwidth}\centering
\adjustbox{max width=\linewidth}{\setlength{\tabcolsep}{2.2pt}
\begin{tabular}{lccccc}
\toprule
\nbw{} MS-SSIM $\uparrow$ & 2 & 4 & 8 & 32 & err. \\
\midrule
OIDN 2.5 & 0.917 & 0.935 & 0.949 & 0.970 & 0.054 \\
OptiX 9.1 & 0.915 & 0.935 & 0.948 & 0.969 & 0.054 \\
NPPD$^\dagger$ & 0.934 & 0.945 & 0.955 & 0.972 & 0.046 \\
NRD (ReLAX) & 0.880 & 0.893 & 0.902 & 0.912 & 0.102 \\
\midrule
\deyes{T}{1}{FT} & 0.934 & 0.946 & 0.956 & 0.973 & 0.045 \\
\dT & 0.942 & 0.952 & 0.961 & 0.975 & 0.041 \\
\dS & 0.955 & 0.963 & 0.969 & 0.980 & 0.032 \\[-2pt]
 & {\tiny\textcolor{gray}{$\pm$0.000}} & {\tiny\textcolor{gray}{$\pm$0.000}} & {\tiny\textcolor{gray}{$\pm$0.000}} & {\tiny\textcolor{gray}{$\pm$0.000}} &  \\
\dScr$^\ast$ & \second{0.957} & \second{0.964} & \second{0.970} & \second{0.981} & \second{0.031} \\
\deyes{B}{4}{FT} & 0.956 & 0.964 & 0.970 & 0.981 & 0.031 \\
\deyes{L}{4}{FT} & \best{0.957} & \best{0.965} & \best{0.970} & \best{0.981} & \best{0.031} \\
\bottomrule
\end{tabular}
}\caption{}\label{tab:supp_nb_warm_MSSSIM}
\end{subtable}
\hfill
\begin{subtable}{0.45\textwidth}\centering
\adjustbox{max width=\linewidth}{\setlength{\tabcolsep}{2.2pt}
\begin{tabular}{lccccc}
\toprule
\nbw{} LPIPS $\downarrow$ & 2 & 4 & 8 & 32 & err. \\
\midrule
OIDN 2.5 & 0.320 & 0.297 & 0.278 & 0.275 & 0.292 \\
OptiX 9.1 & 0.360 & 0.334 & 0.310 & 0.294 & 0.324 \\
NPPD$^\dagger$ & 0.291 & 0.276 & 0.257 & \second{0.253} & 0.269 \\
NRD (ReLAX) & 0.419 & 0.397 & 0.382 & 0.386 & 0.396 \\
\midrule
\deyes{T}{1}{FT} & 0.301 & 0.287 & 0.273 & 0.276 & 0.284 \\
\dT & 0.291 & 0.278 & 0.266 & 0.272 & 0.277 \\
\dS & 0.268 & 0.256 & 0.246 & 0.257 & 0.257 \\[-2pt]
 & {\tiny\textcolor{gray}{$\pm$0.001}} & {\tiny\textcolor{gray}{$\pm$0.001}} & {\tiny\textcolor{gray}{$\pm$0.001}} & {\tiny\textcolor{gray}{$\pm$0.000}} &  \\
\dScr$^\ast$ & \best{0.262} & \best{0.251} & \best{0.241} & \best{0.252} & \best{0.251} \\
\deyes{B}{4}{FT} & \second{0.265} & \second{0.253} & \second{0.243} & 0.254 & \second{0.253} \\
\deyes{L}{4}{FT} & 0.265 & 0.254 & 0.243 & 0.255 & 0.254 \\
\bottomrule
\end{tabular}
}\caption{}\label{tab:supp_nb_warm_LPIPS}
\end{subtable}
\par\medskip
\begin{subtable}{0.45\textwidth}\centering
\adjustbox{max width=\linewidth}{\setlength{\tabcolsep}{1.6pt}
\begin{tabular}{lccccc}
\toprule
\nbw{} SMAPE $\downarrow$ & 2 & 4 & 8 & 32 & err. \\
\midrule
OIDN 2.5 & 0.0799 & 0.0697 & 0.0618 & 0.0489 & 0.0641 \\
OptiX 9.1 & 0.0789 & 0.0715 & 0.0653 & 0.0530 & 0.0665 \\
NPPD$^\dagger$ & 0.0721 & 0.0656 & 0.0600 & 0.0488 & 0.0610 \\
NRD (ReLAX) & 0.1038 & 0.0978 & 0.0936 & 0.0871 & 0.0954 \\
\midrule
\deyes{T}{1}{FT} & 0.0691 & 0.0622 & 0.0564 & 0.0462 & 0.0579 \\
\dT & 0.0664 & 0.0601 & 0.0549 & 0.0456 & 0.0562 \\
\dS & 0.0581 & 0.0525 & 0.0481 & 0.0404 & 0.0494 \\[-2pt]
 & {\tiny\textcolor{gray}{$\pm$0.0002}} & {\tiny\textcolor{gray}{$\pm$0.0001}} & {\tiny\textcolor{gray}{$\pm$0.0001}} & {\tiny\textcolor{gray}{$\pm$0.0001}} &  \\
\dScr$^\ast$ & 0.0586 & 0.0529 & 0.0484 & 0.0404 & 0.0496 \\
\deyes{B}{4}{FT} & \second{0.0580} & \second{0.0524} & \second{0.0479} & \second{0.0400} & \second{0.0491} \\
\deyes{L}{4}{FT} & \best{0.0577} & \best{0.0521} & \best{0.0477} & \best{0.0399} & \best{0.0489} \\
\bottomrule
\end{tabular}
}\caption{}\label{tab:supp_nb_warm_SMAPE}
\end{subtable}
\hfill
\begin{subtable}{0.45\textwidth}\centering
\adjustbox{max width=\linewidth}{\setlength{\tabcolsep}{1.6pt}
\begin{tabular}{lccccc}
\toprule
\nbw{} $\mathcal{L}_1$ $\downarrow$ & 2 & 4 & 8 & 32 & err. \\
\midrule
OIDN 2.5 & 0.1072 & 0.0930 & 0.0819 & 0.0718 & 0.0875 \\
OptiX 9.1 & 0.1683 & 0.1604 & 0.1527 & 0.4419 & 0.2066 \\
NPPD$^\dagger$ & 0.0637 & 0.0550 & 0.0518 & 0.0401 & 0.0519 \\
NRD (ReLAX) & 0.2349 & 0.2289 & 0.2246 & 0.5563 & 0.2863 \\
\midrule
\deyes{T}{1}{FT} & 0.0631 & 0.0544 & 0.0474 & 0.0373 & 0.0496 \\
\dT & 0.0602 & 0.0524 & 0.0460 & 0.0342 & 0.0472 \\
\dS & 0.0490 & 0.0433 & 0.0385 & \best{0.0304} & 0.0397 \\[-2pt]
 & {\tiny\textcolor{gray}{$\pm$0.0002}} & {\tiny\textcolor{gray}{$\pm$0.0001}} & {\tiny\textcolor{gray}{$\pm$0.0000}} & {\tiny\textcolor{gray}{$\pm$0.0000}} &  \\
\dScr$^\ast$ & 0.0495 & 0.0438 & 0.0393 & 0.0316 & 0.0405 \\
\deyes{B}{4}{FT} & \second{0.0488} & \second{0.0431} & \best{0.0383} & \second{0.0307} & \best{0.0396} \\
\deyes{L}{4}{FT} & \best{0.0486} & \best{0.0430} & \second{0.0383} & 0.0308 & \second{0.0396} \\
\bottomrule
\end{tabular}
}\caption{}\label{tab:supp_nb_warm_L1}
\end{subtable}
\par\medskip
\end{table}
\begin{table}[p]\centering\scriptsize
\caption{\textbf{Every \mits{} cell} (39 scenes, single frame), per metric and sample count. \method{} rows (30{,}000 steps, EMA weights): \dS{} the mean of two seeds with half the seed range in gray beneath, the other sizes one seed. Last column: mean over sample counts for PSNR, geometric mean of the error (1$-$SSIM, 1$-$MS-SSIM, LPIPS, SMAPE, $\mathcal{L}_1$) otherwise. Bold best, underline second over all rows; \dScr$^\ast$ (120{,}000 steps, four times the fine-tune's steps, one seed) sits beside \dS{}, the same network fine-tuned from DINOv3. $^\dagger$NPPD: best of its four checkpoints per sample count on \mits{} (pixel-mean inputs), matched checkpoint on Noisebase; $^\ddagger$StatER: cold only; $^\S$DMRD: no temporal state, cold only.}
\label{tab:supp_mitsuba}
\begin{subtable}{\textwidth}\centering
\adjustbox{max width=\linewidth}{\setlength{\tabcolsep}{3.5pt}
\begin{tabular}{lccccccccccc}
\toprule
\mits{} PSNR $\uparrow$ & 1 & 2 & 4 & 8 & 16 & 32 & 64 & 128 & 256 & 512 & mean \\
\midrule
OIDN 2.5 & 32.14 & 33.60 & 34.93 & 36.29 & 37.64 & 39.00 & 40.34 & 41.68 & 43.01 & 44.29 & 38.29 \\
OptiX 9.1 & 31.21 & 32.77 & 34.14 & 35.58 & 37.02 & 38.48 & 39.98 & 41.52 & 43.03 & 44.52 & 37.82 \\
NPPD$^\dagger$ & 30.77 & 32.25 & 33.51 & 34.66 & 35.98 & 37.04 & 37.83 & 38.57 & 39.61 & 41.29 & 36.15 \\
NRD (ReLAX) & 25.16 & 26.29 & 26.99 & 27.43 & 27.69 & 27.85 & 27.94 & 28.01 & 28.05 & 28.07 & 27.35 \\
DMRD$^\S$ & 28.81 & 30.59 & 32.15 & 33.49 & 34.57 & 35.45 & 36.07 & 36.52 & 36.85 & 37.09 & 34.16 \\
\midrule
\deyes{T}{1}{FT} & 31.43 & 32.98 & 34.38 & 35.93 & 37.44 & 38.94 & 40.37 & 41.77 & 43.18 & 44.52 & 38.09 \\
\dT & 31.73 & 33.25 & 34.69 & 36.31 & 37.88 & 39.43 & 40.89 & 42.34 & 43.73 & 45.04 & 38.53 \\
\dS & 32.51 & 34.11 & 35.51 & 37.06 & 38.57 & 40.05 & 41.49 & 42.90 & 44.28 & 45.56 & 39.20 \\[-2pt]
 & {\tiny\textcolor{gray}{$\pm$0.02}} & {\tiny\textcolor{gray}{$\pm$0.01}} & {\tiny\textcolor{gray}{$\pm$0.00}} & {\tiny\textcolor{gray}{$\pm$0.01}} & {\tiny\textcolor{gray}{$\pm$0.01}} & {\tiny\textcolor{gray}{$\pm$0.01}} & {\tiny\textcolor{gray}{$\pm$0.01}} & {\tiny\textcolor{gray}{$\pm$0.02}} & {\tiny\textcolor{gray}{$\pm$0.01}} & {\tiny\textcolor{gray}{$\pm$0.00}} &  \\
\dScr$^\ast$ & 32.25 & 33.84 & 35.23 & 36.80 & 38.30 & 39.75 & 41.19 & 42.62 & 44.01 & 45.29 & 38.93 \\
\deyes{B}{4}{FT} & \second{32.57} & \second{34.18} & \second{35.62} & \second{37.20} & \second{38.68} & \second{40.15} & \second{41.57} & \second{42.99} & \second{44.36} & \second{45.66} & \second{39.30} \\
\deyes{L}{4}{FT} & \best{32.65} & \best{34.25} & \best{35.65} & \best{37.24} & \best{38.71} & \best{40.18} & \best{41.63} & \best{43.03} & \best{44.42} & \best{45.71} & \best{39.35} \\
\bottomrule
\end{tabular}
}\caption{}\label{tab:supp_mitsuba_PSNR}
\end{subtable}
\par\medskip
\begin{subtable}{\textwidth}\centering
\adjustbox{max width=\linewidth}{\setlength{\tabcolsep}{3.5pt}
\begin{tabular}{lccccccccccc}
\toprule
\mits{} SSIM $\uparrow$ & 1 & 2 & 4 & 8 & 16 & 32 & 64 & 128 & 256 & 512 & err. \\
\midrule
OIDN 2.5 & 0.957 & 0.968 & 0.976 & 0.982 & 0.987 & 0.990 & 0.993 & 0.995 & 0.996 & 0.997 & 0.011 \\
OptiX 9.1 & 0.952 & 0.964 & 0.973 & 0.980 & 0.985 & 0.989 & 0.992 & 0.994 & 0.996 & 0.997 & 0.013 \\
NPPD$^\dagger$ & 0.945 & 0.958 & 0.968 & 0.975 & 0.980 & 0.985 & 0.988 & 0.990 & 0.992 & 0.993 & 0.018 \\
NRD (ReLAX) & 0.788 & 0.827 & 0.854 & 0.874 & 0.888 & 0.898 & 0.904 & 0.908 & 0.911 & 0.912 & 0.118 \\
DMRD$^\S$ & 0.889 & 0.912 & 0.928 & 0.937 & 0.941 & 0.946 & 0.949 & 0.951 & 0.952 & 0.953 & 0.062 \\
\midrule
\deyes{T}{1}{FT} & 0.953 & 0.965 & 0.974 & 0.981 & 0.986 & 0.990 & 0.993 & 0.994 & 0.996 & 0.997 & 0.012 \\
\dT & 0.957 & 0.968 & 0.976 & 0.982 & 0.987 & 0.991 & 0.993 & 0.995 & 0.996 & 0.997 & 0.011 \\
\dS & 0.961 & 0.971 & 0.978 & 0.984 & 0.989 & 0.992 & 0.994 & 0.995 & 0.997 & 0.997 & 0.010 \\[-2pt]
 & {\tiny\textcolor{gray}{$\pm$0.000}} & {\tiny\textcolor{gray}{$\pm$0.000}} & {\tiny\textcolor{gray}{$\pm$0.000}} & {\tiny\textcolor{gray}{$\pm$0.000}} & {\tiny\textcolor{gray}{$\pm$0.000}} & {\tiny\textcolor{gray}{$\pm$0.000}} & {\tiny\textcolor{gray}{$\pm$0.000}} & {\tiny\textcolor{gray}{$\pm$0.000}} & {\tiny\textcolor{gray}{$\pm$0.000}} & {\tiny\textcolor{gray}{$\pm$0.000}} &  \\
\dScr$^\ast$ & 0.959 & 0.970 & 0.977 & 0.984 & 0.988 & 0.991 & 0.994 & 0.995 & 0.996 & 0.997 & 0.010 \\
\deyes{B}{4}{FT} & \second{0.962} & \second{0.972} & \best{0.979} & \second{0.985} & \second{0.989} & \second{0.992} & \second{0.994} & \second{0.995} & \second{0.997} & \second{0.997} & \second{0.010} \\
\deyes{L}{4}{FT} & \best{0.963} & \best{0.972} & \second{0.979} & \best{0.985} & \best{0.989} & \best{0.992} & \best{0.994} & \best{0.996} & \best{0.997} & \best{0.997} & \best{0.010} \\
\bottomrule
\end{tabular}
}\caption{}\label{tab:supp_mitsuba_SSIM}
\end{subtable}
\par\medskip
\begin{subtable}{\textwidth}\centering
\adjustbox{max width=\linewidth}{\setlength{\tabcolsep}{3.5pt}
\begin{tabular}{lccccccccccc}
\toprule
\mits{} MS-SSIM $\uparrow$ & 1 & 2 & 4 & 8 & 16 & 32 & 64 & 128 & 256 & 512 & err. \\
\midrule
OIDN 2.5 & 0.963 & 0.972 & 0.978 & 0.983 & 0.987 & 0.990 & 0.992 & 0.994 & 0.995 & 0.996 & 0.012 \\
OptiX 9.1 & 0.958 & 0.968 & 0.976 & 0.981 & 0.986 & 0.989 & 0.992 & 0.994 & 0.995 & 0.996 & 0.012 \\
NPPD$^\dagger$ & 0.953 & 0.964 & 0.971 & 0.977 & 0.981 & 0.985 & 0.988 & 0.990 & 0.991 & 0.993 & 0.017 \\
NRD (ReLAX) & 0.825 & 0.857 & 0.880 & 0.896 & 0.907 & 0.915 & 0.920 & 0.923 & 0.925 & 0.926 & 0.098 \\
DMRD$^\S$ & 0.931 & 0.948 & 0.961 & 0.970 & 0.975 & 0.980 & 0.983 & 0.985 & 0.986 & 0.988 & 0.025 \\
\midrule
\deyes{T}{1}{FT} & 0.959 & 0.969 & 0.976 & 0.982 & 0.987 & 0.990 & 0.992 & 0.994 & 0.995 & 0.996 & 0.012 \\
\dT & 0.962 & 0.971 & 0.978 & 0.983 & 0.988 & 0.991 & 0.993 & 0.994 & 0.996 & 0.996 & 0.011 \\
\dS & 0.965 & 0.974 & 0.980 & 0.985 & 0.989 & 0.991 & 0.993 & 0.995 & 0.996 & 0.997 & 0.010 \\[-2pt]
 & {\tiny\textcolor{gray}{$\pm$0.000}} & {\tiny\textcolor{gray}{$\pm$0.000}} & {\tiny\textcolor{gray}{$\pm$0.000}} & {\tiny\textcolor{gray}{$\pm$0.000}} & {\tiny\textcolor{gray}{$\pm$0.000}} & {\tiny\textcolor{gray}{$\pm$0.000}} & {\tiny\textcolor{gray}{$\pm$0.000}} & {\tiny\textcolor{gray}{$\pm$0.000}} & {\tiny\textcolor{gray}{$\pm$0.000}} & {\tiny\textcolor{gray}{$\pm$0.000}} &  \\
\dScr$^\ast$ & 0.964 & 0.973 & 0.979 & 0.984 & 0.988 & 0.991 & 0.993 & 0.995 & 0.996 & 0.997 & 0.011 \\
\deyes{B}{4}{FT} & \second{0.966} & \second{0.975} & \best{0.981} & \best{0.985} & \best{0.989} & \second{0.992} & \second{0.993} & \second{0.995} & \second{0.996} & \second{0.997} & \second{0.010} \\
\deyes{L}{4}{FT} & \best{0.967} & \best{0.975} & \second{0.981} & \second{0.985} & \second{0.989} & \best{0.992} & \best{0.993} & \best{0.995} & \best{0.996} & \best{0.997} & \best{0.010} \\
\bottomrule
\end{tabular}
}\caption{}\label{tab:supp_mitsuba_MSSSIM}
\end{subtable}
\par\medskip
\end{table}
\begin{table}[p]\centering\scriptsize
\ContinuedFloat
\caption{Every \mits{} cell (continued).}
\begin{subtable}{\textwidth}\centering
\adjustbox{max width=\linewidth}{\setlength{\tabcolsep}{3.5pt}
\begin{tabular}{lccccccccccc}
\toprule
\mits{} LPIPS $\downarrow$ & 1 & 2 & 4 & 8 & 16 & 32 & 64 & 128 & 256 & 512 & err. \\
\midrule
OIDN 2.5 & 0.191 & 0.173 & 0.160 & 0.150 & 0.140 & 0.132 & 0.126 & 0.121 & 0.116 & 0.112 & 0.140 \\
OptiX 9.1 & 0.214 & 0.189 & 0.171 & 0.157 & 0.145 & 0.134 & 0.126 & 0.120 & 0.115 & 0.111 & 0.145 \\
NPPD$^\dagger$ & 0.212 & 0.196 & 0.182 & 0.169 & 0.154 & 0.146 & 0.142 & 0.132 & 0.125 & 0.113 & 0.154 \\
NRD (ReLAX) & 0.429 & 0.389 & 0.352 & 0.318 & 0.290 & 0.268 & 0.253 & 0.244 & 0.239 & 0.237 & 0.296 \\
DMRD$^\S$ & 0.258 & 0.233 & 0.211 & 0.196 & 0.185 & 0.175 & 0.168 & 0.163 & 0.159 & 0.158 & 0.188 \\
\midrule
\deyes{T}{1}{FT} & 0.185 & 0.169 & 0.155 & 0.144 & 0.135 & 0.127 & 0.121 & 0.116 & 0.111 & 0.107 & 0.135 \\
\dT & 0.172 & 0.159 & 0.148 & 0.138 & 0.129 & 0.122 & 0.116 & 0.112 & 0.108 & 0.105 & 0.129 \\
\dS & 0.163 & \second{0.151} & 0.142 & 0.133 & 0.126 & 0.119 & 0.113 & 0.109 & 0.105 & 0.103 & 0.125 \\[-2pt]
 & {\tiny\textcolor{gray}{$\pm$0.000}} & {\tiny\textcolor{gray}{$\pm$0.000}} & {\tiny\textcolor{gray}{$\pm$0.000}} & {\tiny\textcolor{gray}{$\pm$0.000}} & {\tiny\textcolor{gray}{$\pm$0.000}} & {\tiny\textcolor{gray}{$\pm$0.000}} & {\tiny\textcolor{gray}{$\pm$0.000}} & {\tiny\textcolor{gray}{$\pm$0.000}} & {\tiny\textcolor{gray}{$\pm$0.000}} & {\tiny\textcolor{gray}{$\pm$0.000}} &  \\
\dScr$^\ast$ & 0.168 & 0.155 & 0.144 & 0.136 & 0.128 & 0.121 & 0.116 & 0.111 & 0.107 & 0.105 & 0.128 \\
\deyes{B}{4}{FT} & \best{0.161} & \best{0.149} & \best{0.140} & \second{0.132} & \best{0.124} & \best{0.117} & \second{0.112} & \second{0.108} & \second{0.104} & \second{0.101} & \best{0.123} \\
\deyes{L}{4}{FT} & \second{0.163} & 0.152 & \second{0.140} & \best{0.132} & \second{0.124} & \second{0.118} & \best{0.112} & \best{0.107} & \best{0.104} & \best{0.101} & \second{0.124} \\
\bottomrule
\end{tabular}
}\caption{}\label{tab:supp_mitsuba_LPIPS}
\end{subtable}
\par\medskip
\begin{subtable}{\textwidth}\centering
\adjustbox{max width=\linewidth}{\setlength{\tabcolsep}{2.1pt}
\begin{tabular}{lccccccccccc}
\toprule
\mits{} SMAPE $\downarrow$ & 1 & 2 & 4 & 8 & 16 & 32 & 64 & 128 & 256 & 512 & err. \\
\midrule
OIDN 2.5 & 0.0374 & 0.0315 & 0.0269 & 0.0233 & 0.0203 & 0.0177 & 0.0156 & 0.0138 & 0.0124 & 0.0111 & 0.0195 \\
OptiX 9.1 & 0.0421 & 0.0359 & 0.0309 & 0.0273 & 0.0240 & 0.0208 & 0.0179 & 0.0154 & 0.0134 & 0.0116 & 0.0221 \\
NPPD$^\dagger$ & 0.0413 & 0.0353 & 0.0307 & 0.0272 & 0.0240 & 0.0213 & 0.0195 & 0.0181 & 0.0169 & 0.0156 & 0.0238 \\
NRD (ReLAX) & 0.0860 & 0.0722 & 0.0632 & 0.0575 & 0.0537 & 0.0510 & 0.0492 & 0.0480 & 0.0472 & 0.0467 & 0.0563 \\
DMRD$^\S$ & 0.0960 & 0.0837 & 0.0736 & 0.0669 & 0.0634 & 0.0609 & 0.0593 & 0.0582 & 0.0574 & 0.0569 & 0.0666 \\
\midrule
\deyes{T}{1}{FT} & 0.0378 & 0.0320 & 0.0274 & 0.0236 & 0.0203 & 0.0177 & 0.0155 & 0.0137 & 0.0122 & 0.0108 & 0.0195 \\
\dT & 0.0366 & 0.0308 & 0.0263 & 0.0225 & 0.0194 & 0.0168 & 0.0147 & 0.0129 & 0.0115 & 0.0103 & 0.0186 \\
\dS & 0.0338 & 0.0286 & 0.0244 & 0.0210 & 0.0181 & 0.0158 & 0.0139 & 0.0123 & 0.0109 & 0.0098 & 0.0174 \\[-2pt]
 & {\tiny\textcolor{gray}{$\pm$0.0000}} & {\tiny\textcolor{gray}{$\pm$0.0001}} & {\tiny\textcolor{gray}{$\pm$0.0000}} & {\tiny\textcolor{gray}{$\pm$0.0000}} & {\tiny\textcolor{gray}{$\pm$0.0000}} & {\tiny\textcolor{gray}{$\pm$0.0000}} & {\tiny\textcolor{gray}{$\pm$0.0000}} & {\tiny\textcolor{gray}{$\pm$0.0000}} & {\tiny\textcolor{gray}{$\pm$0.0000}} & {\tiny\textcolor{gray}{$\pm$0.0000}} &  \\
\dScr$^\ast$ & 0.0350 & 0.0295 & 0.0252 & 0.0216 & 0.0186 & 0.0162 & 0.0143 & 0.0126 & 0.0113 & 0.0101 & 0.0180 \\
\deyes{B}{4}{FT} & \second{0.0336} & \second{0.0283} & \second{0.0241} & \second{0.0207} & \second{0.0179} & \best{0.0156} & \second{0.0138} & \second{0.0122} & \second{0.0109} & \second{0.0098} & \second{0.0173} \\
\deyes{L}{4}{FT} & \best{0.0331} & \best{0.0282} & \best{0.0240} & \best{0.0206} & \best{0.0179} & \second{0.0156} & \best{0.0137} & \best{0.0121} & \best{0.0108} & \best{0.0097} & \best{0.0172} \\
\bottomrule
\end{tabular}
}\caption{}\label{tab:supp_mitsuba_SMAPE}
\end{subtable}
\par\medskip
\begin{subtable}{\textwidth}\centering
\adjustbox{max width=\linewidth}{\setlength{\tabcolsep}{2.1pt}
\begin{tabular}{lccccccccccc}
\toprule
\mits{} $\mathcal{L}_1$ $\downarrow$ & 1 & 2 & 4 & 8 & 16 & 32 & 64 & 128 & 256 & 512 & err. \\
\midrule
OIDN 2.5 & 0.0397 & 0.0313 & 0.0255 & 0.0206 & 0.0174 & 0.0146 & 0.0123 & 0.0104 & 0.0089 & 0.0077 & 0.0165 \\
OptiX 9.1 & 0.0365 & 0.0298 & 0.0243 & 0.0200 & 0.0167 & 0.0139 & 0.0116 & 0.0096 & 0.0080 & 0.0066 & 0.0153 \\
NPPD$^\dagger$ & 0.0368 & 0.0299 & 0.0251 & 0.0212 & 0.0182 & 0.0158 & 0.0141 & 0.0128 & 0.0109 & 0.0099 & 0.0178 \\
NRD (ReLAX) & 0.1067 & 0.0995 & 0.0942 & 0.0907 & 0.0882 & 0.0865 & 0.0854 & 0.0846 & 0.0842 & 0.0839 & 0.0901 \\
DMRD$^\S$ & 0.2030 & 0.1874 & 0.1793 & 0.1739 & 0.1704 & 0.1679 & 0.1663 & 0.1652 & 0.1643 & 0.1637 & 0.1737 \\
\midrule
\deyes{T}{1}{FT} & 0.0329 & 0.0264 & 0.0219 & 0.0180 & 0.0150 & 0.0125 & 0.0107 & 0.0092 & 0.0080 & 0.0070 & 0.0143 \\
\dT & 0.0291 & 0.0236 & 0.0195 & 0.0161 & 0.0132 & 0.0111 & 0.0094 & 0.0080 & 0.0069 & 0.0061 & 0.0126 \\
\dS & 0.0261 & 0.0211 & 0.0175 & 0.0147 & 0.0123 & 0.0104 & 0.0089 & 0.0076 & 0.0066 & \second{0.0058} & 0.0116 \\[-2pt]
 & {\tiny\textcolor{gray}{$\pm$0.0000}} & {\tiny\textcolor{gray}{$\pm$0.0001}} & {\tiny\textcolor{gray}{$\pm$0.0000}} & {\tiny\textcolor{gray}{$\pm$0.0000}} & {\tiny\textcolor{gray}{$\pm$0.0000}} & {\tiny\textcolor{gray}{$\pm$0.0000}} & {\tiny\textcolor{gray}{$\pm$0.0000}} & {\tiny\textcolor{gray}{$\pm$0.0000}} & {\tiny\textcolor{gray}{$\pm$0.0000}} & {\tiny\textcolor{gray}{$\pm$0.0000}} &  \\
\dScr$^\ast$ & 0.0270 & 0.0218 & 0.0182 & 0.0151 & 0.0126 & 0.0107 & 0.0093 & 0.0080 & 0.0070 & 0.0062 & 0.0121 \\
\deyes{B}{4}{FT} & \second{0.0255} & \second{0.0206} & \second{0.0171} & \second{0.0143} & \second{0.0121} & \second{0.0102} & \second{0.0088} & \second{0.0075} & \second{0.0066} & 0.0058 & \second{0.0115} \\
\deyes{L}{4}{FT} & \best{0.0248} & \best{0.0204} & \best{0.0170} & \best{0.0143} & \best{0.0120} & \best{0.0102} & \best{0.0087} & \best{0.0075} & \best{0.0065} & \best{0.0057} & \best{0.0114} \\
\bottomrule
\end{tabular}
}\caption{}\label{tab:supp_mitsuba_L1}
\end{subtable}
\par\medskip
\end{table}
\begin{table}[p]\centering\scriptsize
\caption{\textbf{Every \nbc{} cell}, per metric and sample count, as Table~\ref{tab:supp_mitsuba}. Single-frame protocol: the recurrent state is reset before every frame \emph{and} no neighboring frame conditions the result, so every method sees only the current frame's inputs. For the models the previous output, the previous frame's buffers and the whole $\pm$3-frame window, past and future (with the temporal kernels that splat its neighbors), are empty, as in training's cold rows; a sequence's first frame in \nbw{} still sees frames $t{+}1$ to $t{+}3$.}
\label{tab:supp_nb_cold}
\begin{subtable}{0.495\textwidth}\centering
\adjustbox{max width=\linewidth}{\setlength{\tabcolsep}{2.2pt}
\begin{tabular}{lccccc}
\toprule
\nbc{} PSNR $\uparrow$ & 2 & 4 & 8 & 32 & mean \\
\midrule
OIDN 2.5 & 26.95 & 28.13 & 29.23 & 32.00 & 29.08 \\
OptiX 9.1 & 25.99 & 27.15 & 28.29 & 31.51 & 28.23 \\
NPPD$^\dagger$ & 26.60 & 27.61 & 28.74 & 31.96 & 28.73 \\
StatER$^\ddagger$ & 21.22 & 22.56 & 24.39 & 28.39 & 24.14 \\
NRD (ReLAX) & 22.05 & 22.63 & 22.97 & 23.26 & 22.73 \\
DMRD$^\S$ & 23.84 & 25.37 & 26.72 & 29.31 & 26.31 \\
\midrule
\deyes{T}{1}{FT} & 27.09 & 28.19 & 29.26 & 32.19 & 29.18 \\
\dT & 27.44 & 28.52 & 29.58 & 32.50 & 29.51 \\
\dS & 28.09 & 29.17 & 30.21 & 33.09 & 30.14 \\[-2pt]
 & {\tiny\textcolor{gray}{$\pm$0.00}} & {\tiny\textcolor{gray}{$\pm$0.00}} & {\tiny\textcolor{gray}{$\pm$0.00}} & {\tiny\textcolor{gray}{$\pm$0.00}} &  \\
\dScr$^\ast$ & 28.01 & 29.12 & 30.19 & 33.07 & 30.10 \\
\deyes{B}{4}{FT} & \second{28.21} & \second{29.30} & \second{30.35} & \second{33.26} & \second{30.28} \\
\deyes{L}{4}{FT} & \best{28.25} & \best{29.35} & \best{30.39} & \best{33.27} & \best{30.32} \\
\bottomrule
\end{tabular}
}\caption{}\label{tab:supp_nb_cold_PSNR}
\end{subtable}
\hfill
\begin{subtable}{0.495\textwidth}\centering
\adjustbox{max width=\linewidth}{\setlength{\tabcolsep}{2.2pt}
\begin{tabular}{lccccc}
\toprule
\nbc{} SSIM $\uparrow$ & 2 & 4 & 8 & 32 & err. \\
\midrule
OIDN 2.5 & 0.918 & 0.939 & 0.955 & 0.978 & 0.047 \\
OptiX 9.1 & 0.891 & 0.919 & 0.941 & 0.973 & 0.061 \\
NPPD$^\dagger$ & 0.906 & 0.925 & 0.946 & 0.974 & 0.056 \\
StatER$^\ddagger$ & 0.825 & 0.870 & 0.908 & 0.957 & 0.097 \\
NRD (ReLAX) & 0.784 & 0.801 & 0.812 & 0.839 & 0.190 \\
DMRD$^\S$ & 0.831 & 0.873 & 0.906 & 0.954 & 0.098 \\
\midrule
\deyes{T}{1}{FT} & 0.918 & 0.937 & 0.952 & 0.976 & 0.049 \\
\dT & 0.924 & 0.941 & 0.955 & 0.978 & 0.046 \\
\dS & 0.934 & 0.950 & 0.962 & 0.981 & 0.039 \\[-2pt]
 & {\tiny\textcolor{gray}{$\pm$0.000}} & {\tiny\textcolor{gray}{$\pm$0.000}} & {\tiny\textcolor{gray}{$\pm$0.000}} & {\tiny\textcolor{gray}{$\pm$0.000}} &  \\
\dScr$^\ast$ & 0.935 & \second{0.951} & \second{0.963} & 0.981 & 0.039 \\
\deyes{B}{4}{FT} & \second{0.935} & 0.951 & 0.962 & \second{0.982} & \second{0.039} \\
\deyes{L}{4}{FT} & \best{0.936} & \best{0.951} & \best{0.963} & \best{0.982} & \best{0.038} \\
\bottomrule
\end{tabular}
}\caption{}\label{tab:supp_nb_cold_SSIM}
\end{subtable}
\par\medskip
\begin{subtable}{0.495\textwidth}\centering
\adjustbox{max width=\linewidth}{\setlength{\tabcolsep}{2.2pt}
\begin{tabular}{lccccc}
\toprule
\nbc{} MS-SSIM $\uparrow$ & 2 & 4 & 8 & 32 & err. \\
\midrule
OIDN 2.5 & 0.917 & 0.935 & 0.949 & 0.970 & 0.054 \\
OptiX 9.1 & 0.892 & 0.916 & 0.935 & 0.965 & 0.067 \\
NPPD$^\dagger$ & 0.905 & 0.922 & 0.940 & 0.966 & 0.063 \\
StatER$^\ddagger$ & 0.821 & 0.858 & 0.898 & 0.949 & 0.107 \\
NRD (ReLAX) & 0.799 & 0.816 & 0.826 & 0.849 & 0.177 \\
DMRD$^\S$ & 0.849 & 0.884 & 0.911 & 0.950 & 0.094 \\
\midrule
\deyes{T}{1}{FT} & 0.916 & 0.932 & 0.946 & 0.968 & 0.056 \\
\dT & 0.922 & 0.937 & 0.949 & 0.970 & 0.052 \\
\dS & 0.931 & 0.945 & 0.956 & 0.973 & 0.046 \\[-2pt]
 & {\tiny\textcolor{gray}{$\pm$0.000}} & {\tiny\textcolor{gray}{$\pm$0.000}} & {\tiny\textcolor{gray}{$\pm$0.000}} & {\tiny\textcolor{gray}{$\pm$0.000}} &  \\
\dScr$^\ast$ & 0.932 & \second{0.946} & \second{0.957} & 0.974 & 0.045 \\
\deyes{B}{4}{FT} & \second{0.933} & 0.946 & 0.957 & \second{0.974} & \second{0.045} \\
\deyes{L}{4}{FT} & \best{0.933} & \best{0.947} & \best{0.957} & \best{0.974} & \best{0.044} \\
\bottomrule
\end{tabular}
}\caption{}\label{tab:supp_nb_cold_MSSSIM}
\end{subtable}
\hfill
\begin{subtable}{0.495\textwidth}\centering
\adjustbox{max width=\linewidth}{\setlength{\tabcolsep}{2.2pt}
\begin{tabular}{lccccc}
\toprule
\nbc{} LPIPS $\downarrow$ & 2 & 4 & 8 & 32 & err. \\
\midrule
OIDN 2.5 & 0.320 & 0.297 & 0.278 & 0.275 & 0.292 \\
OptiX 9.1 & 0.374 & 0.344 & 0.316 & 0.297 & 0.331 \\
NPPD$^\dagger$ & 0.322 & 0.304 & 0.287 & 0.272 & 0.296 \\
StatER$^\ddagger$ & 0.449 & 0.392 & 0.343 & 0.296 & 0.366 \\
NRD (ReLAX) & 0.487 & 0.471 & 0.460 & 0.451 & 0.467 \\
DMRD$^\S$ & 0.447 & 0.414 & 0.383 & 0.345 & 0.395 \\
\midrule
\deyes{T}{1}{FT} & 0.318 & 0.300 & 0.283 & 0.282 & 0.295 \\
\dT & 0.306 & 0.290 & 0.276 & 0.279 & 0.288 \\
\dS & 0.290 & 0.275 & 0.261 & 0.267 & 0.273 \\[-2pt]
 & {\tiny\textcolor{gray}{$\pm$0.000}} & {\tiny\textcolor{gray}{$\pm$0.000}} & {\tiny\textcolor{gray}{$\pm$0.000}} & {\tiny\textcolor{gray}{$\pm$0.000}} &  \\
\dScr$^\ast$ & \best{0.286} & \best{0.271} & \best{0.258} & \best{0.265} & \best{0.270} \\
\deyes{B}{4}{FT} & 0.288 & 0.273 & 0.260 & 0.266 & 0.271 \\
\deyes{L}{4}{FT} & \second{0.287} & \second{0.272} & \second{0.259} & \second{0.266} & \second{0.271} \\
\bottomrule
\end{tabular}
}\caption{}\label{tab:supp_nb_cold_LPIPS}
\end{subtable}
\par\medskip
\begin{subtable}{0.495\textwidth}\centering
\adjustbox{max width=\linewidth}{\setlength{\tabcolsep}{1.6pt}
\begin{tabular}{lccccc}
\toprule
\nbc{} SMAPE $\downarrow$ & 2 & 4 & 8 & 32 & err. \\
\midrule
OIDN 2.5 & 0.0799 & 0.0697 & 0.0618 & 0.0489 & 0.0641 \\
OptiX 9.1 & 0.0880 & 0.0774 & 0.0687 & 0.0525 & 0.0704 \\
NPPD$^\dagger$ & 0.0833 & 0.0750 & 0.0668 & 0.0522 & 0.0683 \\
StatER$^\ddagger$ & 0.1325 & 0.1134 & 0.0918 & 0.0627 & 0.0964 \\
NRD (ReLAX) & 0.1207 & 0.1108 & 0.1045 & 0.0931 & 0.1068 \\
DMRD$^\S$ & 0.1363 & 0.1156 & 0.1005 & 0.0872 & 0.1084 \\
\midrule
\deyes{T}{1}{FT} & 0.0778 & 0.0694 & 0.0622 & 0.0496 & 0.0639 \\
\dT & 0.0755 & 0.0674 & 0.0605 & 0.0487 & 0.0622 \\
\dS & 0.0707 & 0.0629 & 0.0564 & 0.0454 & 0.0581 \\[-2pt]
 & {\tiny\textcolor{gray}{$\pm$0.0001}} & {\tiny\textcolor{gray}{$\pm$0.0001}} & {\tiny\textcolor{gray}{$\pm$0.0001}} & {\tiny\textcolor{gray}{$\pm$0.0001}} &  \\
\dScr$^\ast$ & 0.0714 & 0.0633 & 0.0567 & 0.0456 & 0.0585 \\
\deyes{B}{4}{FT} & \second{0.0703} & \second{0.0625} & \second{0.0560} & \second{0.0449} & \second{0.0576} \\
\deyes{L}{4}{FT} & \best{0.0699} & \best{0.0622} & \best{0.0557} & \best{0.0449} & \best{0.0574} \\
\bottomrule
\end{tabular}
}\caption{}\label{tab:supp_nb_cold_SMAPE}
\end{subtable}
\hfill
\begin{subtable}{0.495\textwidth}\centering
\adjustbox{max width=\linewidth}{\setlength{\tabcolsep}{1.6pt}
\begin{tabular}{lccccc}
\toprule
\nbc{} $\mathcal{L}_1$ $\downarrow$ & 2 & 4 & 8 & 32 & err. \\
\midrule
OIDN 2.5 & 0.1072 & 0.0930 & 0.0819 & 0.0718 & 0.0875 \\
OptiX 9.1 & 0.1687 & 0.1573 & 0.1466 & 0.4167 & 0.2007 \\
NPPD$^\dagger$ & 0.0715 & 0.0610 & 0.0562 & 0.0447 & 0.0576 \\
StatER$^\ddagger$ & 0.1209 & 0.0958 & 0.0761 & 0.0477 & 0.0805 \\
NRD (ReLAX) & 0.2910 & 0.2846 & 0.2806 & 0.6105 & 0.3451 \\
DMRD$^\S$ & 0.8793 & 0.8479 & 0.8310 & 1.3740 & 0.9605 \\
\midrule
\deyes{T}{1}{FT} & 0.0713 & 0.0603 & 0.0516 & 0.0389 & 0.0542 \\
\dT & 0.0637 & 0.0546 & 0.0471 & 0.0349 & 0.0489 \\
\dS & 0.0592 & 0.0509 & 0.0439 & 0.0332 & 0.0458 \\[-2pt]
 & {\tiny\textcolor{gray}{$\pm$0.0001}} & {\tiny\textcolor{gray}{$\pm$0.0001}} & {\tiny\textcolor{gray}{$\pm$0.0000}} & {\tiny\textcolor{gray}{$\pm$0.0000}} &  \\
\dScr$^\ast$ & 0.0589 & 0.0507 & 0.0439 & 0.0335 & 0.0458 \\
\deyes{B}{4}{FT} & \second{0.0584} & \second{0.0502} & \best{0.0433} & \best{0.0331} & \second{0.0453} \\
\deyes{L}{4}{FT} & \best{0.0581} & \best{0.0501} & \second{0.0433} & \second{0.0331} & \best{0.0452} \\
\bottomrule
\end{tabular}
}\caption{}\label{tab:supp_nb_cold_L1}
\end{subtable}
\par\medskip
\end{table}

\FloatBarrier
\section{Qualitative gallery}
\label{app:gallery}
\paragraph{Crop selection.} The crops in Figures~\ref{fig:teaser} and~\ref{fig:qual} and in this appendix are chosen in \method{}'s favor: an automatic search over all scored frames ranks detailed windows by how much error \method{} removes relative to the best baseline. Appendix~\ref{app:failures} shows where it loses.

\begin{figure}[!htbp]\centering
\qualheader{ctx,input,oidn,nppd,tiny_up2,small,base,large,ref}\par
\qualbegin{ctx,input,oidn,nppd,tiny_up2,small,base,large,ref}%
\qualcell{\includegraphics[width=\qualw]{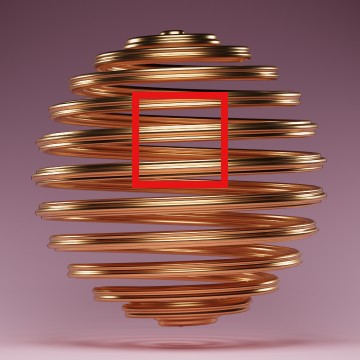}}{banner\_02, 1\,spp}\qualsep
\qualcell{\includegraphics[width=\qualw]{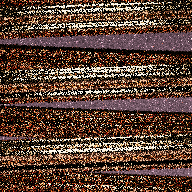}}{8.73}\qualsep
\qualcell{\includegraphics[width=\qualw]{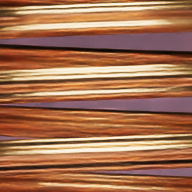}}{21.05}\qualsep
\qualcell{\includegraphics[width=\qualw]{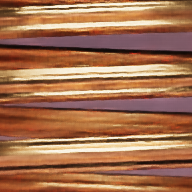}}{19.58}\qualsep
\qualcell{\includegraphics[width=\qualw]{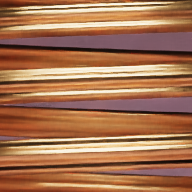}}{21.09}\qualsep
\qualcell{\includegraphics[width=\qualw]{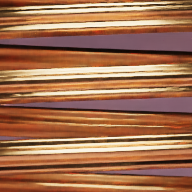}}{22.23}\qualsep
\qualcell{\includegraphics[width=\qualw]{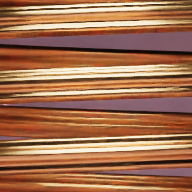}}{\textbf{22.95}}\qualsep
\qualcell{\includegraphics[width=\qualw]{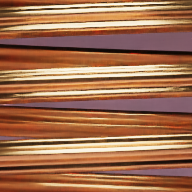}}{22.91}\qualsep
\qualcell{\includegraphics[width=\qualw]{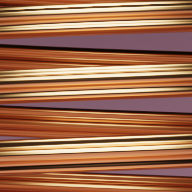}}{PSNR}\par\vspace{1pt}
\qualbegin{ctx,input,oidn,nppd,tiny_up2,small,base,large,ref}%
\qualcell{\includegraphics[width=\qualw]{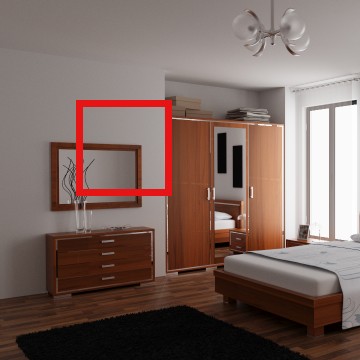}}{bedroom, 1\,spp}\qualsep
\qualcell{\includegraphics[width=\qualw]{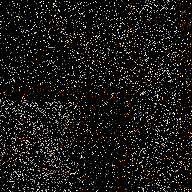}}{6.17}\qualsep
\qualcell{\includegraphics[width=\qualw]{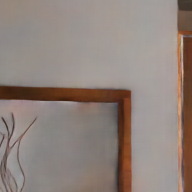}}{25.18}\qualsep
\qualcell{\includegraphics[width=\qualw]{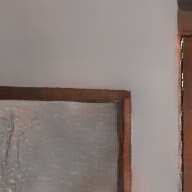}}{23.55}\qualsep
\qualcell{\includegraphics[width=\qualw]{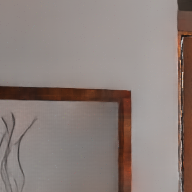}}{24.86}\qualsep
\qualcell{\includegraphics[width=\qualw]{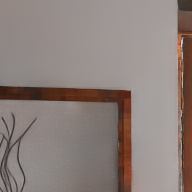}}{26.64}\qualsep
\qualcell{\includegraphics[width=\qualw]{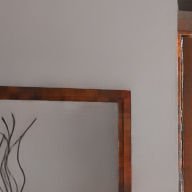}}{26.88}\qualsep
\qualcell{\includegraphics[width=\qualw]{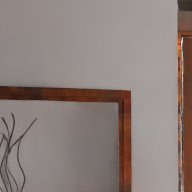}}{\textbf{27.32}}\qualsep
\qualcell{\includegraphics[width=\qualw]{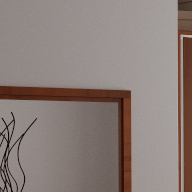}}{PSNR}\par\vspace{1pt}
\qualbegin{ctx,input,oidn,nppd,tiny_up2,small,base,large,ref}%
\qualcell{\includegraphics[width=\qualw]{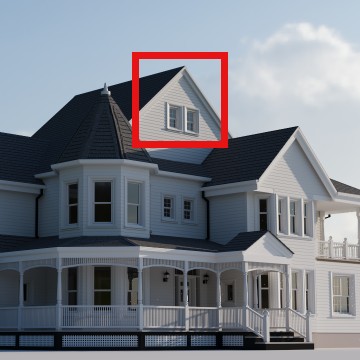}}{house, 1\,spp}\qualsep
\qualcell{\includegraphics[width=\qualw]{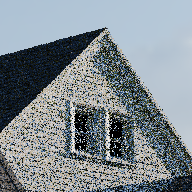}}{14.45}\qualsep
\qualcell{\includegraphics[width=\qualw]{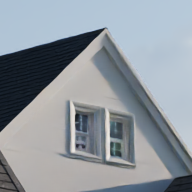}}{27.98}\qualsep
\qualcell{\includegraphics[width=\qualw]{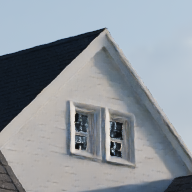}}{26.45}\qualsep
\qualcell{\includegraphics[width=\qualw]{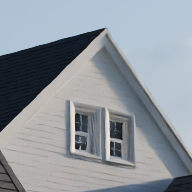}}{27.66}\qualsep
\qualcell{\includegraphics[width=\qualw]{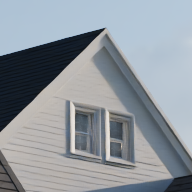}}{29.70}\qualsep
\qualcell{\includegraphics[width=\qualw]{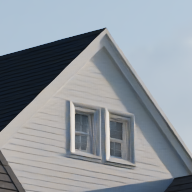}}{\textbf{30.13}}\qualsep
\qualcell{\includegraphics[width=\qualw]{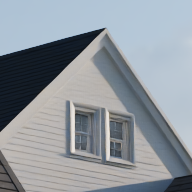}}{30.05}\qualsep
\qualcell{\includegraphics[width=\qualw]{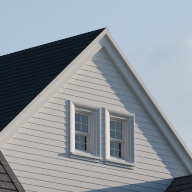}}{PSNR}\par\vspace{1pt}
\qualbegin{ctx,input,oidn,nppd,tiny_up2,small,base,large,ref}%
\qualcell{\includegraphics[width=\qualw]{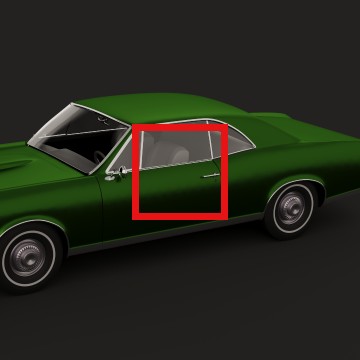}}{car2, 2\,spp}\qualsep
\qualcell{\includegraphics[width=\qualw]{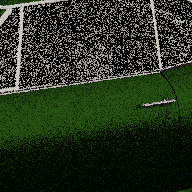}}{13.82}\qualsep
\qualcell{\includegraphics[width=\qualw]{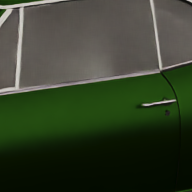}}{29.51}\qualsep
\qualcell{\includegraphics[width=\qualw]{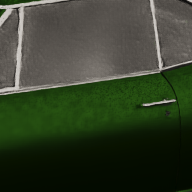}}{29.60}\qualsep
\qualcell{\includegraphics[width=\qualw]{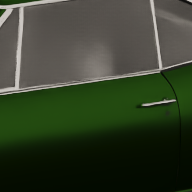}}{32.10}\qualsep
\qualcell{\includegraphics[width=\qualw]{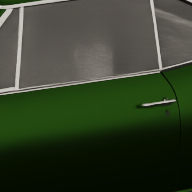}}{33.18}\qualsep
\qualcell{\includegraphics[width=\qualw]{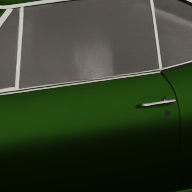}}{34.20}\qualsep
\qualcell{\includegraphics[width=\qualw]{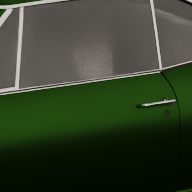}}{\textbf{34.45}}\qualsep
\qualcell{\includegraphics[width=\qualw]{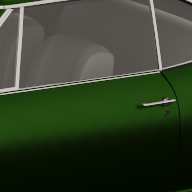}}{PSNR}\par\vspace{1pt}
\qualbegin{ctx,input,oidn,nppd,tiny_up2,small,base,large,ref}%
\qualcell{\includegraphics[width=\qualw]{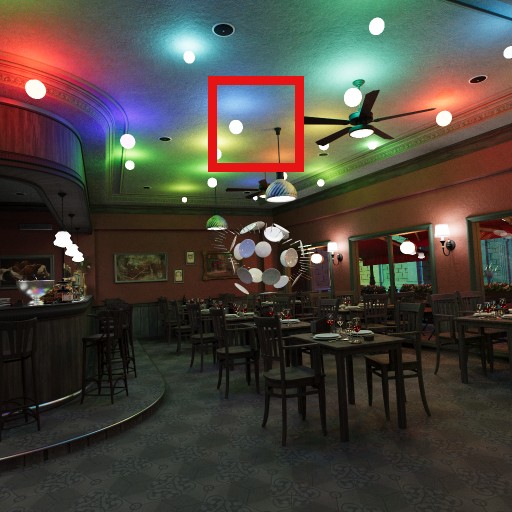}}{bistro3$^\dagger$, 2\,spp}\qualsep
\qualcell{\includegraphics[width=\qualw]{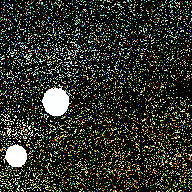}}{6.00}\qualsep
\qualcell{\includegraphics[width=\qualw]{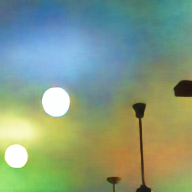}}{24.67}\qualsep
\qualcell{\includegraphics[width=\qualw]{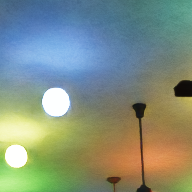}}{25.94}\qualsep
\qualcell{\includegraphics[width=\qualw]{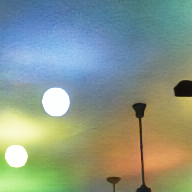}}{28.04}\qualsep
\qualcell{\includegraphics[width=\qualw]{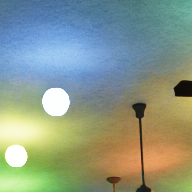}}{29.70}\qualsep
\qualcell{\includegraphics[width=\qualw]{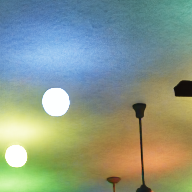}}{29.69}\qualsep
\qualcell{\includegraphics[width=\qualw]{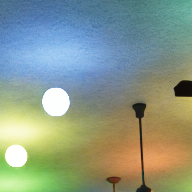}}{\textbf{29.79}}\qualsep
\qualcell{\includegraphics[width=\qualw]{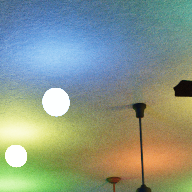}}{PSNR}\par\vspace{1pt}
\qualbegin{ctx,input,oidn,nppd,tiny_up2,small,base,large,ref}%
\qualcell{\includegraphics[width=\qualw]{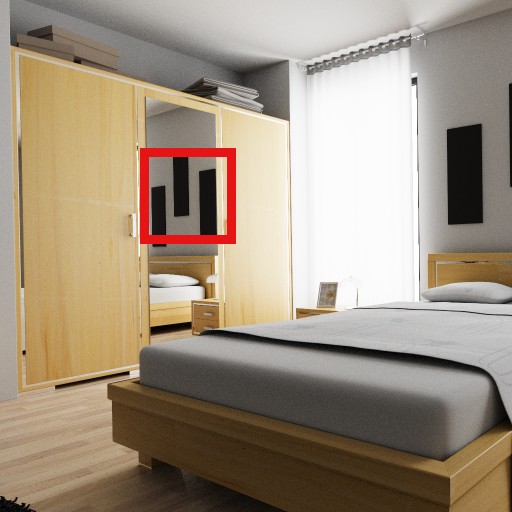}}{bedroom$^\dagger$, 2\,spp}\qualsep
\qualcell{\includegraphics[width=\qualw]{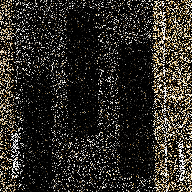}}{7.13}\qualsep
\qualcell{\includegraphics[width=\qualw]{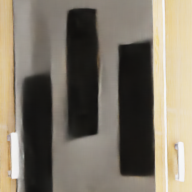}}{25.24}\qualsep
\qualcell{\includegraphics[width=\qualw]{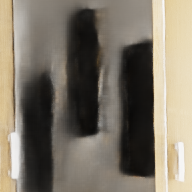}}{22.68}\qualsep
\qualcell{\includegraphics[width=\qualw]{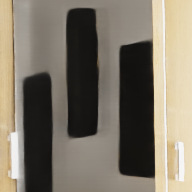}}{25.09}\qualsep
\qualcell{\includegraphics[width=\qualw]{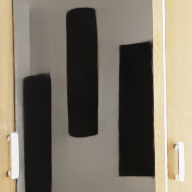}}{26.56}\qualsep
\qualcell{\includegraphics[width=\qualw]{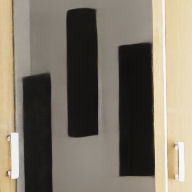}}{27.41}\qualsep
\qualcell{\includegraphics[width=\qualw]{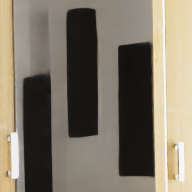}}{\textbf{27.64}}\qualsep
\qualcell{\includegraphics[width=\qualw]{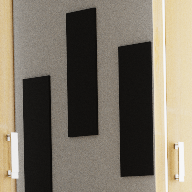}}{PSNR}\par\vspace{1pt}
\qualbegin{ctx,input,oidn,nppd,tiny_up2,small,base,large,ref}%
\qualcell{\includegraphics[width=\qualw]{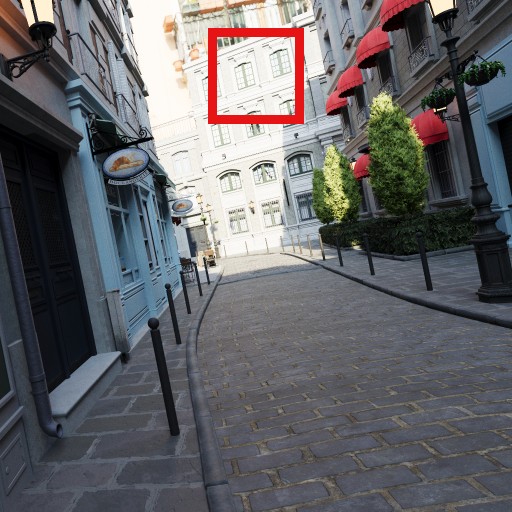}}{bistro2-day$^\dagger$, 2\,spp}\qualsep
\qualcell{\includegraphics[width=\qualw]{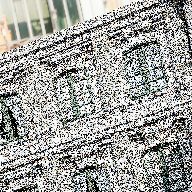}}{6.96}\qualsep
\qualcell{\includegraphics[width=\qualw]{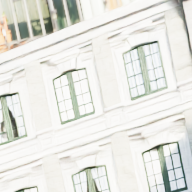}}{22.78}\qualsep
\qualcell{\includegraphics[width=\qualw]{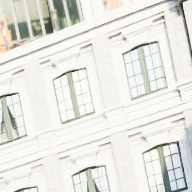}}{24.14}\qualsep
\qualcell{\includegraphics[width=\qualw]{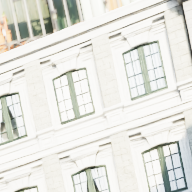}}{24.78}\qualsep
\qualcell{\includegraphics[width=\qualw]{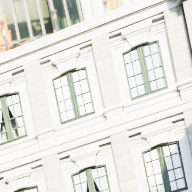}}{27.79}\qualsep
\qualcell{\includegraphics[width=\qualw]{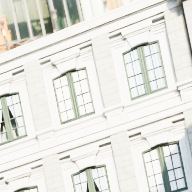}}{\textbf{28.13}}\qualsep
\qualcell{\includegraphics[width=\qualw]{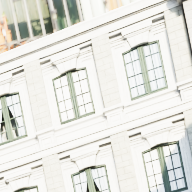}}{28.07}\qualsep
\qualcell{\includegraphics[width=\qualw]{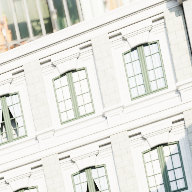}}{PSNR}\par\vspace{1pt}
\qualbegin{ctx,input,oidn,nppd,tiny_up2,small,base,large,ref}%
\qualcell{\includegraphics[width=\qualw]{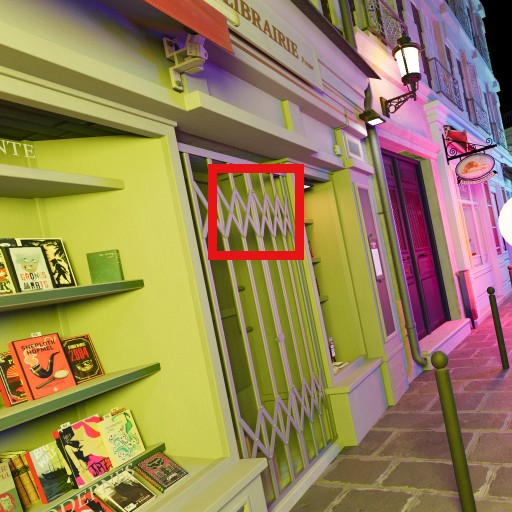}}{bistro2$^\dagger$, 4\,spp}\qualsep
\qualcell{\includegraphics[width=\qualw]{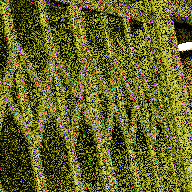}}{10.44}\qualsep
\qualcell{\includegraphics[width=\qualw]{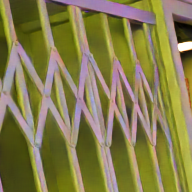}}{22.86}\qualsep
\qualcell{\includegraphics[width=\qualw]{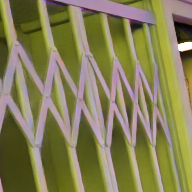}}{23.50}\qualsep
\qualcell{\includegraphics[width=\qualw]{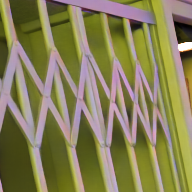}}{23.84}\qualsep
\qualcell{\includegraphics[width=\qualw]{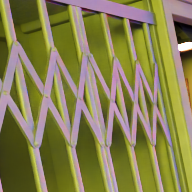}}{27.09}\qualsep
\qualcell{\includegraphics[width=\qualw]{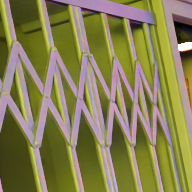}}{27.12}\qualsep
\qualcell{\includegraphics[width=\qualw]{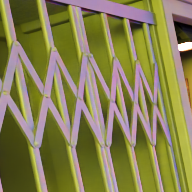}}{\textbf{27.55}}\qualsep
\qualcell{\includegraphics[width=\qualw]{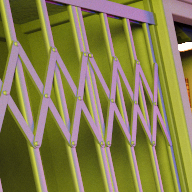}}{PSNR}\par\vspace{1pt}
\caption{\textbf{Model sizes}, from \dT{} to \deyes{L}{4}{FT}, beside OIDN~2.5 and NPPD. Crop PSNR under each crop, best in bold; $^\dagger$~Noisebase with temporal history.}\label{fig:sizes_qual}\end{figure}

\begin{figure}[!tbp]\centering
\qualheader{ctx,input,oidn,optix,nppd,dmrd,scratch,deyes,ref}\par
\qualbegin{ctx,input,oidn,optix,nppd,dmrd,scratch,deyes,ref}%
\qualcell{\includegraphics[width=\qualw]{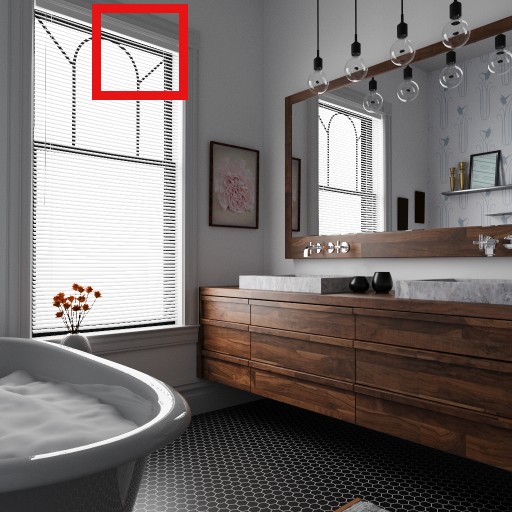}}{bathroom, 1\,spp}\qualsep
\qualcell{\includegraphics[width=\qualw]{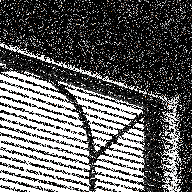}}{6.68}\qualsep
\qualcell{\includegraphics[width=\qualw]{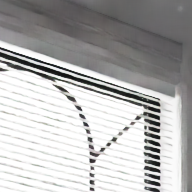}}{22.56}\qualsep
\qualcell{\includegraphics[width=\qualw]{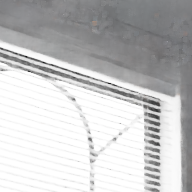}}{16.31}\qualsep
\qualcell{\includegraphics[width=\qualw]{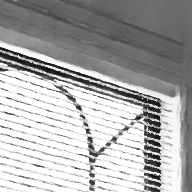}}{18.96}\qualsep
\qualcell{\includegraphics[width=\qualw]{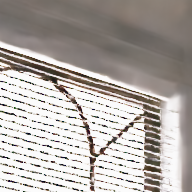}}{15.34}\qualsep
\qualcell{\includegraphics[width=\qualw]{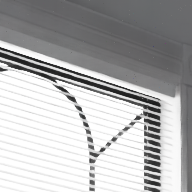}}{23.25}\qualsep
\qualcell{\includegraphics[width=\qualw]{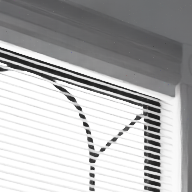}}{\textbf{23.57}}\qualsep
\qualcell{\includegraphics[width=\qualw]{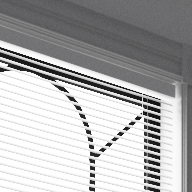}}{PSNR}\par\vspace{1pt}
\qualbegin{ctx,input,oidn,optix,nppd,dmrd,scratch,deyes,ref}%
\qualcell{\includegraphics[width=\qualw]{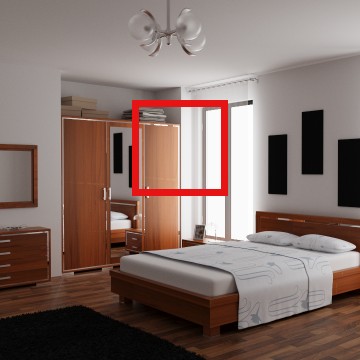}}{bedroom, 1\,spp}\qualsep
\qualcell{\includegraphics[width=\qualw]{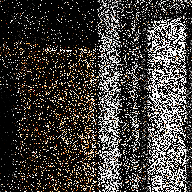}}{4.67}\qualsep
\qualcell{\includegraphics[width=\qualw]{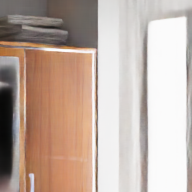}}{22.44}\qualsep
\qualcell{\includegraphics[width=\qualw]{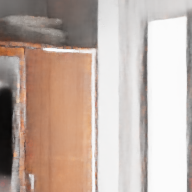}}{22.07}\qualsep
\qualcell{\includegraphics[width=\qualw]{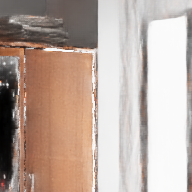}}{20.61}\qualsep
\qualcell{\includegraphics[width=\qualw]{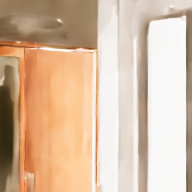}}{17.75}\qualsep
\qualcell{\includegraphics[width=\qualw]{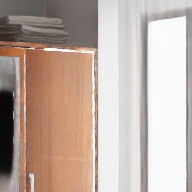}}{24.39}\qualsep
\qualcell{\includegraphics[width=\qualw]{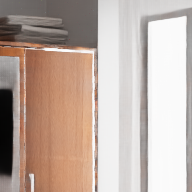}}{\textbf{24.49}}\qualsep
\qualcell{\includegraphics[width=\qualw]{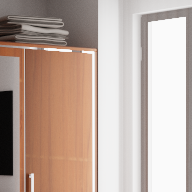}}{PSNR}\par\vspace{1pt}
\qualbegin{ctx,input,oidn,optix,nppd,dmrd,scratch,deyes,ref}%
\qualcell{\includegraphics[width=\qualw]{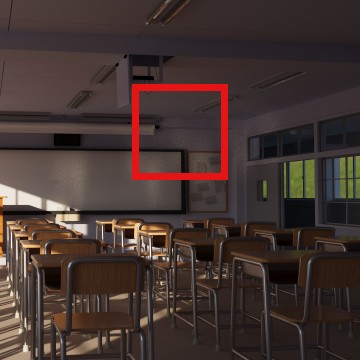}}{classroom, 1\,spp}\qualsep
\qualcell{\includegraphics[width=\qualw]{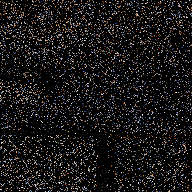}}{12.09}\qualsep
\qualcell{\includegraphics[width=\qualw]{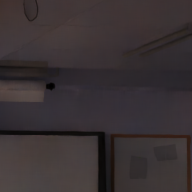}}{27.94}\qualsep
\qualcell{\includegraphics[width=\qualw]{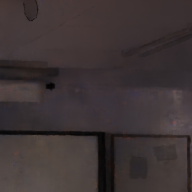}}{27.89}\qualsep
\qualcell{\includegraphics[width=\qualw]{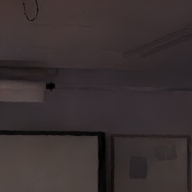}}{27.50}\qualsep
\qualcell{\includegraphics[width=\qualw]{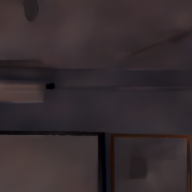}}{25.42}\qualsep
\qualcell{\includegraphics[width=\qualw]{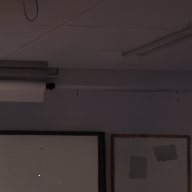}}{28.89}\qualsep
\qualcell{\includegraphics[width=\qualw]{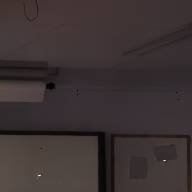}}{\textbf{29.07}}\qualsep
\qualcell{\includegraphics[width=\qualw]{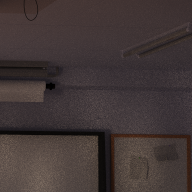}}{PSNR}\par\vspace{1pt}
\qualbegin{ctx,input,oidn,optix,nppd,dmrd,scratch,deyes,ref}%
\qualcell{\includegraphics[width=\qualw]{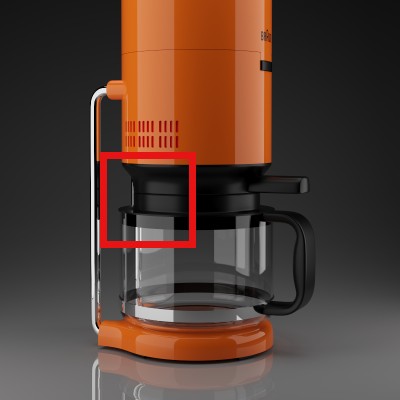}}{coffee, 1\,spp}\qualsep
\qualcell{\includegraphics[width=\qualw]{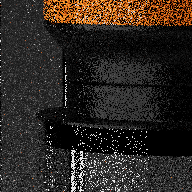}}{14.46}\qualsep
\qualcell{\includegraphics[width=\qualw]{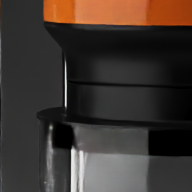}}{29.61}\qualsep
\qualcell{\includegraphics[width=\qualw]{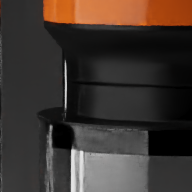}}{29.15}\qualsep
\qualcell{\includegraphics[width=\qualw]{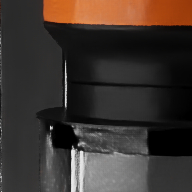}}{27.04}\qualsep
\qualcell{\includegraphics[width=\qualw]{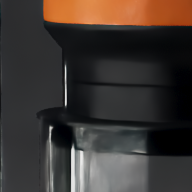}}{26.65}\qualsep
\qualcell{\includegraphics[width=\qualw]{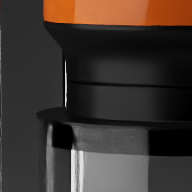}}{30.59}\qualsep
\qualcell{\includegraphics[width=\qualw]{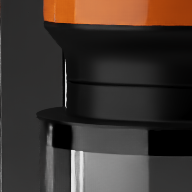}}{\textbf{31.40}}\qualsep
\qualcell{\includegraphics[width=\qualw]{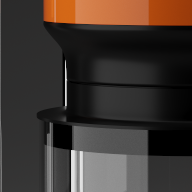}}{PSNR}\par\vspace{1pt}
\qualbegin{ctx,input,oidn,optix,nppd,dmrd,scratch,deyes,ref}%
\qualcell{\includegraphics[width=\qualw]{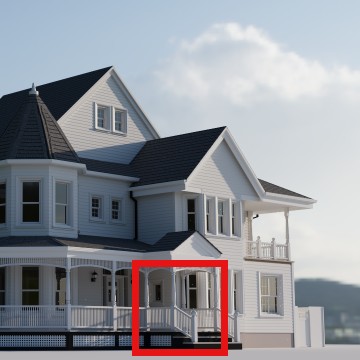}}{house, 1\,spp}\qualsep
\qualcell{\includegraphics[width=\qualw]{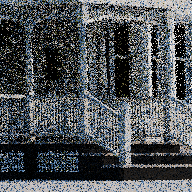}}{12.02}\qualsep
\qualcell{\includegraphics[width=\qualw]{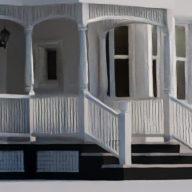}}{25.34}\qualsep
\qualcell{\includegraphics[width=\qualw]{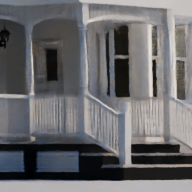}}{24.41}\qualsep
\qualcell{\includegraphics[width=\qualw]{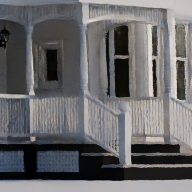}}{23.82}\qualsep
\qualcell{\includegraphics[width=\qualw]{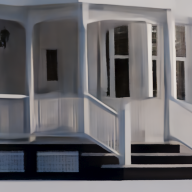}}{23.54}\qualsep
\qualcell{\includegraphics[width=\qualw]{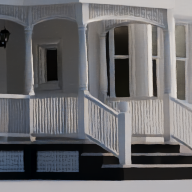}}{25.49}\qualsep
\qualcell{\includegraphics[width=\qualw]{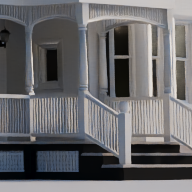}}{\textbf{25.96}}\qualsep
\qualcell{\includegraphics[width=\qualw]{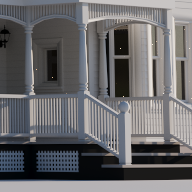}}{PSNR}\par\vspace{1pt}
\qualbegin{ctx,input,oidn,optix,nppd,dmrd,scratch,deyes,ref}%
\qualcell{\includegraphics[width=\qualw]{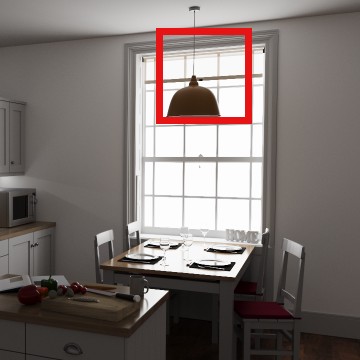}}{kitchen, 1\,spp}\qualsep
\qualcell{\includegraphics[width=\qualw]{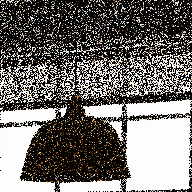}}{6.56}\qualsep
\qualcell{\includegraphics[width=\qualw]{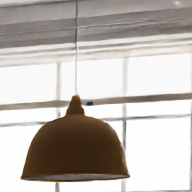}}{24.56}\qualsep
\qualcell{\includegraphics[width=\qualw]{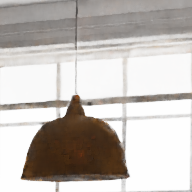}}{22.51}\qualsep
\qualcell{\includegraphics[width=\qualw]{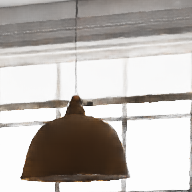}}{22.85}\qualsep
\qualcell{\includegraphics[width=\qualw]{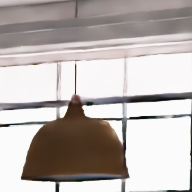}}{19.97}\qualsep
\qualcell{\includegraphics[width=\qualw]{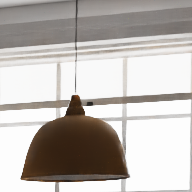}}{25.91}\qualsep
\qualcell{\includegraphics[width=\qualw]{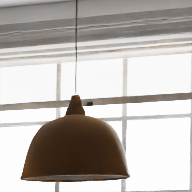}}{\textbf{26.30}}\qualsep
\qualcell{\includegraphics[width=\qualw]{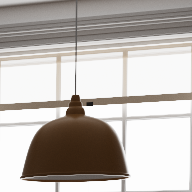}}{PSNR}\par\vspace{1pt}
\qualbegin{ctx,input,oidn,optix,nppd,dmrd,scratch,deyes,ref}%
\qualcell{\includegraphics[width=\qualw]{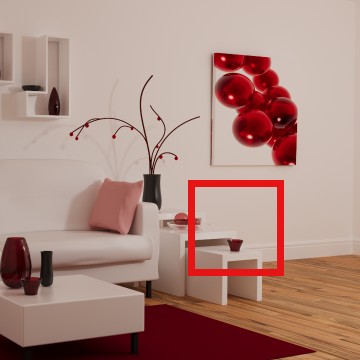}}{living-room-3, 1\,spp}\qualsep
\qualcell{\includegraphics[width=\qualw]{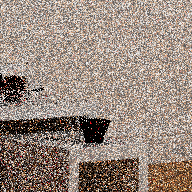}}{12.48}\qualsep
\qualcell{\includegraphics[width=\qualw]{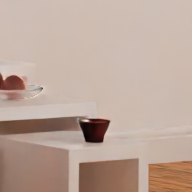}}{\textbf{31.53}}\qualsep
\qualcell{\includegraphics[width=\qualw]{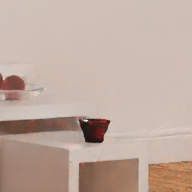}}{29.74}\qualsep
\qualcell{\includegraphics[width=\qualw]{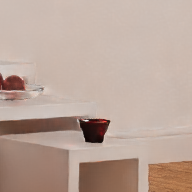}}{30.60}\qualsep
\qualcell{\includegraphics[width=\qualw]{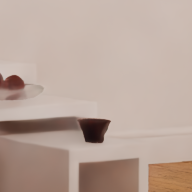}}{30.29}\qualsep
\qualcell{\includegraphics[width=\qualw]{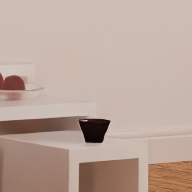}}{31.07}\qualsep
\qualcell{\includegraphics[width=\qualw]{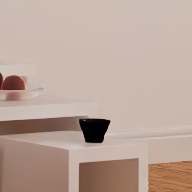}}{29.20}\qualsep
\qualcell{\includegraphics[width=\qualw]{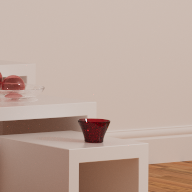}}{PSNR}\par\vspace{1pt}
\qualbegin{ctx,input,oidn,optix,nppd,dmrd,scratch,deyes,ref}%
\qualcell{\includegraphics[width=\qualw]{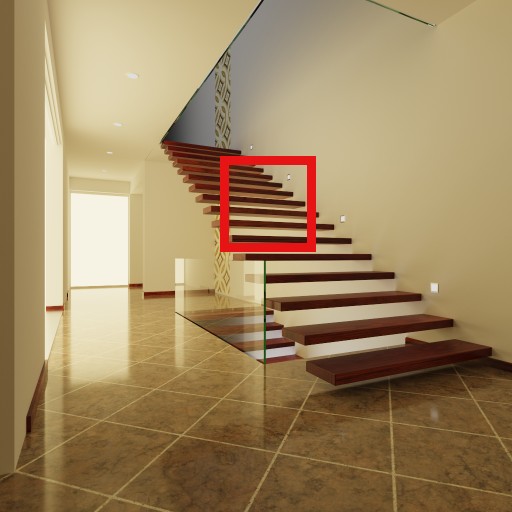}}{staircase2, 1\,spp}\qualsep
\qualcell{\includegraphics[width=\qualw]{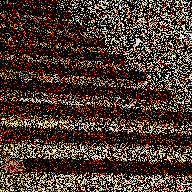}}{7.99}\qualsep
\qualcell{\includegraphics[width=\qualw]{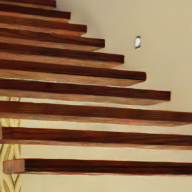}}{29.10}\qualsep
\qualcell{\includegraphics[width=\qualw]{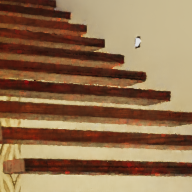}}{26.63}\qualsep
\qualcell{\includegraphics[width=\qualw]{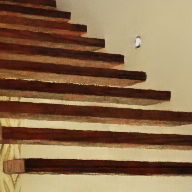}}{27.14}\qualsep
\qualcell{\includegraphics[width=\qualw]{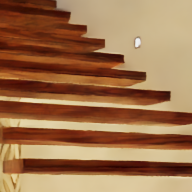}}{22.81}\qualsep
\qualcell{\includegraphics[width=\qualw]{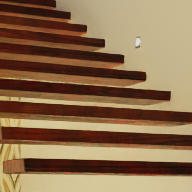}}{30.00}\qualsep
\qualcell{\includegraphics[width=\qualw]{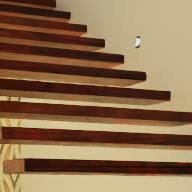}}{\textbf{30.92}}\qualsep
\qualcell{\includegraphics[width=\qualw]{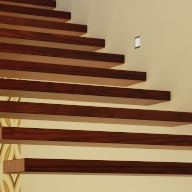}}{PSNR}\par\vspace{1pt}
\caption{\textbf{Qualitative gallery (1/3):} \mits{} at 1\,spp. Crop PSNR under each crop, best method in bold.}\label{fig:gallery_p1}
\end{figure}

\begin{figure}[!tbp]\centering
\qualheader{ctx,input,oidn,optix,nppd,dmrd,scratch,deyes,ref}\par
\qualbegin{ctx,input,oidn,optix,nppd,dmrd,scratch,deyes,ref}%
\qualcell{\includegraphics[width=\qualw]{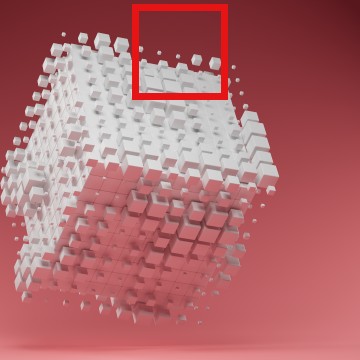}}{banner\_04, 1\,spp}\qualsep
\qualcell{\includegraphics[width=\qualw]{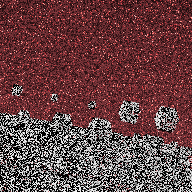}}{9.50}\qualsep
\qualcell{\includegraphics[width=\qualw]{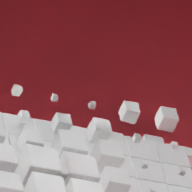}}{31.77}\qualsep
\qualcell{\includegraphics[width=\qualw]{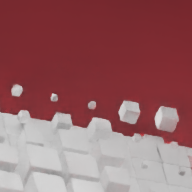}}{31.51}\qualsep
\qualcell{\includegraphics[width=\qualw]{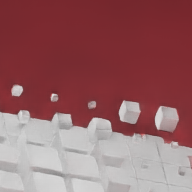}}{30.42}\qualsep
\qualcell{\includegraphics[width=\qualw]{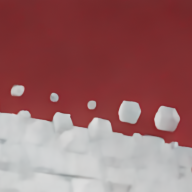}}{27.93}\qualsep
\qualcell{\includegraphics[width=\qualw]{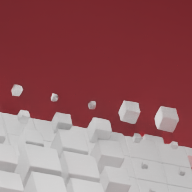}}{32.39}\qualsep
\qualcell{\includegraphics[width=\qualw]{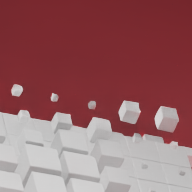}}{\textbf{32.81}}\qualsep
\qualcell{\includegraphics[width=\qualw]{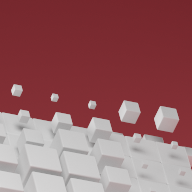}}{PSNR}\par\vspace{1pt}
\qualbegin{ctx,input,oidn,optix,nppd,dmrd,scratch,deyes,ref}%
\qualcell{\includegraphics[width=\qualw]{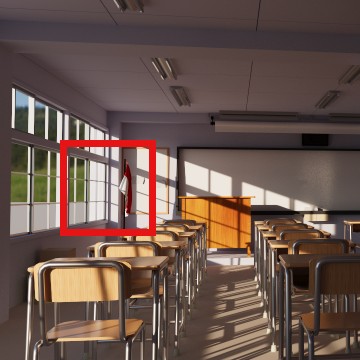}}{classroom, 1\,spp}\qualsep
\qualcell{\includegraphics[width=\qualw]{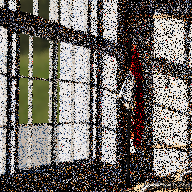}}{9.81}\qualsep
\qualcell{\includegraphics[width=\qualw]{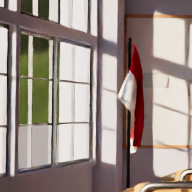}}{24.86}\qualsep
\qualcell{\includegraphics[width=\qualw]{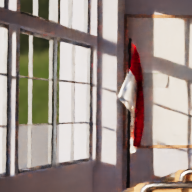}}{24.65}\qualsep
\qualcell{\includegraphics[width=\qualw]{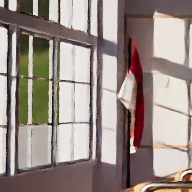}}{23.60}\qualsep
\qualcell{\includegraphics[width=\qualw]{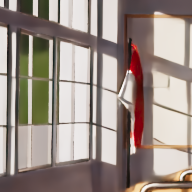}}{23.56}\qualsep
\qualcell{\includegraphics[width=\qualw]{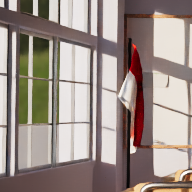}}{26.02}\qualsep
\qualcell{\includegraphics[width=\qualw]{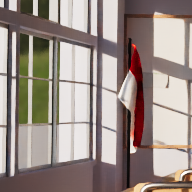}}{\textbf{26.14}}\qualsep
\qualcell{\includegraphics[width=\qualw]{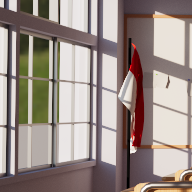}}{PSNR}\par\vspace{1pt}
\qualbegin{ctx,input,oidn,optix,nppd,dmrd,scratch,deyes,ref}%
\qualcell{\includegraphics[width=\qualw]{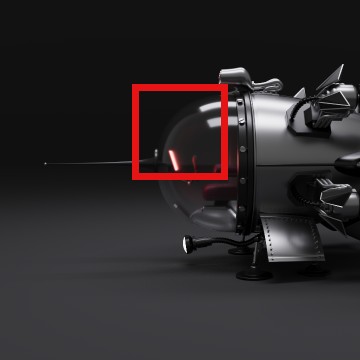}}{spaceship, 1\,spp}\qualsep
\qualcell{\includegraphics[width=\qualw]{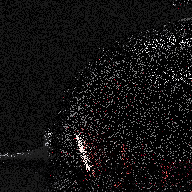}}{14.24}\qualsep
\qualcell{\includegraphics[width=\qualw]{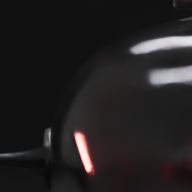}}{28.52}\qualsep
\qualcell{\includegraphics[width=\qualw]{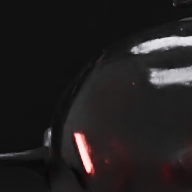}}{27.04}\qualsep
\qualcell{\includegraphics[width=\qualw]{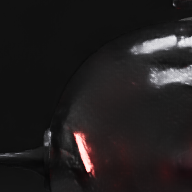}}{26.11}\qualsep
\qualcell{\includegraphics[width=\qualw]{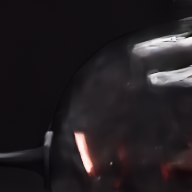}}{26.09}\qualsep
\qualcell{\includegraphics[width=\qualw]{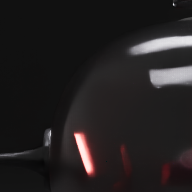}}{\textbf{29.18}}\qualsep
\qualcell{\includegraphics[width=\qualw]{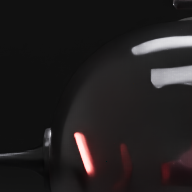}}{29.00}\qualsep
\qualcell{\includegraphics[width=\qualw]{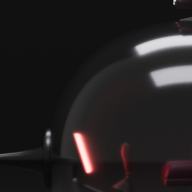}}{PSNR}\par\vspace{1pt}
\qualbegin{ctx,input,oidn,optix,nppd,dmrd,scratch,deyes,ref}%
\qualcell{\includegraphics[width=\qualw]{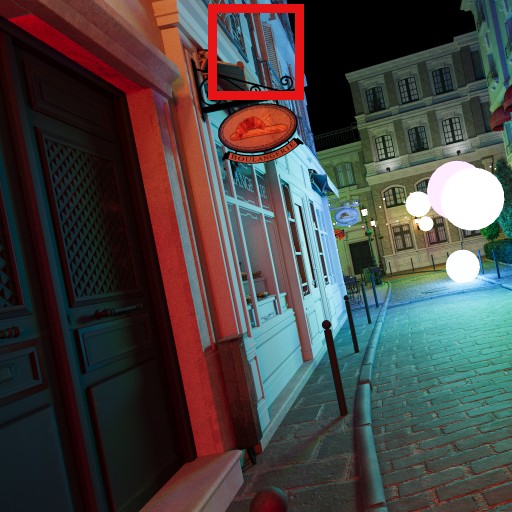}}{bistro2$^\dagger$, 2\,spp}\qualsep
\qualcell{\includegraphics[width=\qualw]{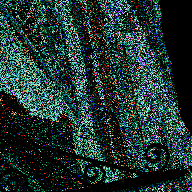}}{10.38}\qualsep
\qualcell{\includegraphics[width=\qualw]{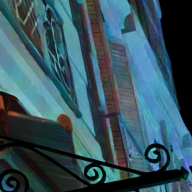}}{22.61}\qualsep
\qualcell{\includegraphics[width=\qualw]{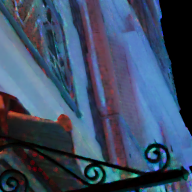}}{21.63}\qualsep
\qualcell{\includegraphics[width=\qualw]{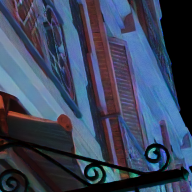}}{22.43}\qualsep
\qualcell{\includegraphics[width=\qualw]{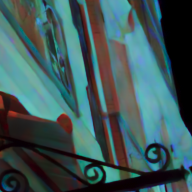}}{21.04}\qualsep
\qualcell{\includegraphics[width=\qualw]{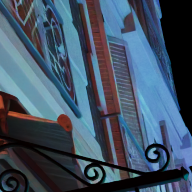}}{25.81}\qualsep
\qualcell{\includegraphics[width=\qualw]{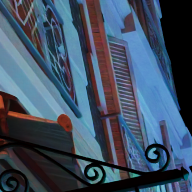}}{\textbf{26.03}}\qualsep
\qualcell{\includegraphics[width=\qualw]{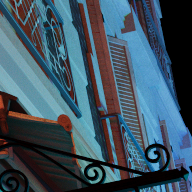}}{PSNR}\par\vspace{1pt}
\qualbegin{ctx,input,oidn,optix,nppd,dmrd,scratch,deyes,ref}%
\qualcell{\includegraphics[width=\qualw]{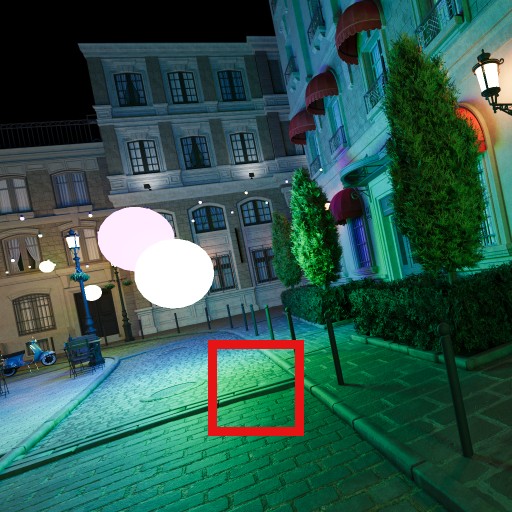}}{bistro2$^\dagger$, 2\,spp}\qualsep
\qualcell{\includegraphics[width=\qualw]{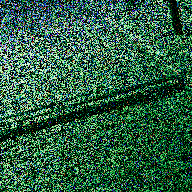}}{9.31}\qualsep
\qualcell{\includegraphics[width=\qualw]{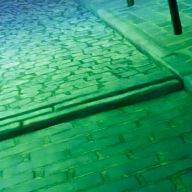}}{24.29}\qualsep
\qualcell{\includegraphics[width=\qualw]{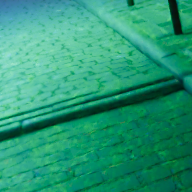}}{22.45}\qualsep
\qualcell{\includegraphics[width=\qualw]{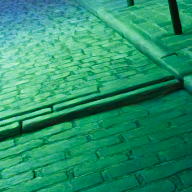}}{23.55}\qualsep
\qualcell{\includegraphics[width=\qualw]{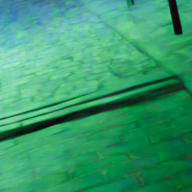}}{22.14}\qualsep
\qualcell{\includegraphics[width=\qualw]{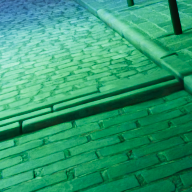}}{\textbf{27.80}}\qualsep
\qualcell{\includegraphics[width=\qualw]{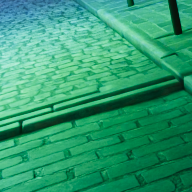}}{27.21}\qualsep
\qualcell{\includegraphics[width=\qualw]{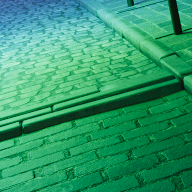}}{PSNR}\par\vspace{1pt}
\qualbegin{ctx,input,oidn,optix,nppd,dmrd,scratch,deyes,ref}%
\qualcell{\includegraphics[width=\qualw]{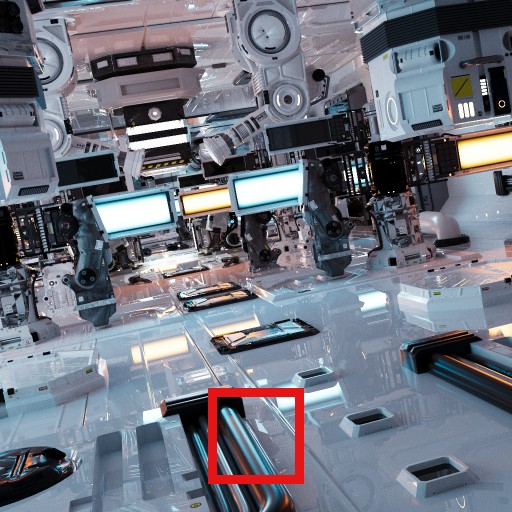}}{measure7$^\dagger$, 2\,spp}\qualsep
\qualcell{\includegraphics[width=\qualw]{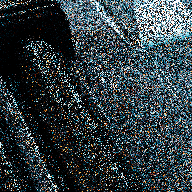}}{8.37}\qualsep
\qualcell{\includegraphics[width=\qualw]{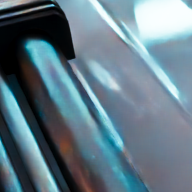}}{20.52}\qualsep
\qualcell{\includegraphics[width=\qualw]{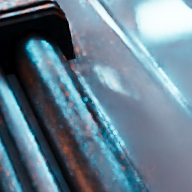}}{20.07}\qualsep
\qualcell{\includegraphics[width=\qualw]{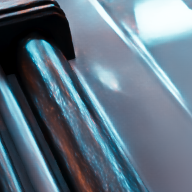}}{21.40}\qualsep
\qualcell{\includegraphics[width=\qualw]{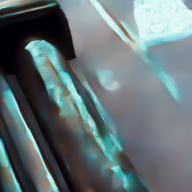}}{19.06}\qualsep
\qualcell{\includegraphics[width=\qualw]{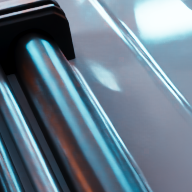}}{23.80}\qualsep
\qualcell{\includegraphics[width=\qualw]{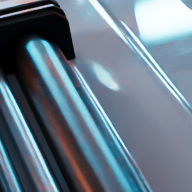}}{\textbf{24.23}}\qualsep
\qualcell{\includegraphics[width=\qualw]{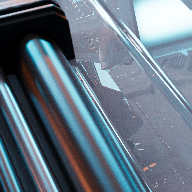}}{PSNR}\par\vspace{1pt}
\qualbegin{ctx,input,oidn,optix,nppd,dmrd,scratch,deyes,ref}%
\qualcell{\includegraphics[width=\qualw]{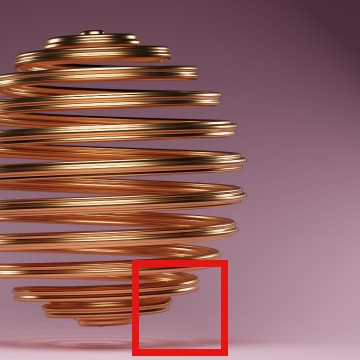}}{banner\_02, 4\,spp}\qualsep
\qualcell{\includegraphics[width=\qualw]{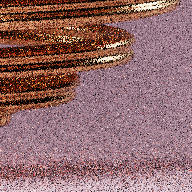}}{16.06}\qualsep
\qualcell{\includegraphics[width=\qualw]{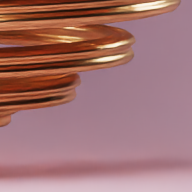}}{30.82}\qualsep
\qualcell{\includegraphics[width=\qualw]{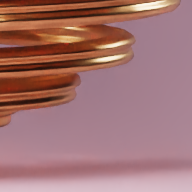}}{30.41}\qualsep
\qualcell{\includegraphics[width=\qualw]{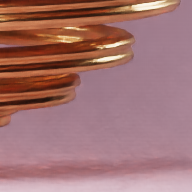}}{29.33}\qualsep
\qualcell{\includegraphics[width=\qualw]{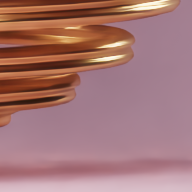}}{27.27}\qualsep
\qualcell{\includegraphics[width=\qualw]{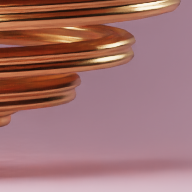}}{\textbf{31.49}}\qualsep
\qualcell{\includegraphics[width=\qualw]{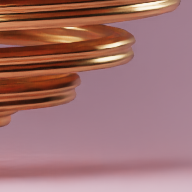}}{31.42}\qualsep
\qualcell{\includegraphics[width=\qualw]{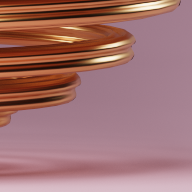}}{PSNR}\par\vspace{1pt}
\qualbegin{ctx,input,oidn,optix,nppd,dmrd,scratch,deyes,ref}%
\qualcell{\includegraphics[width=\qualw]{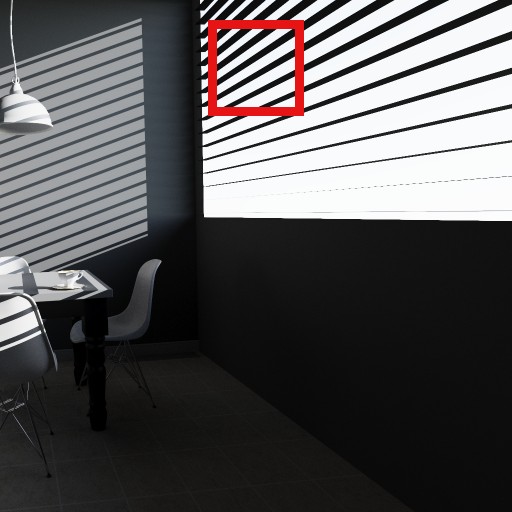}}{dining-room$^\dagger$, 8\,spp}\qualsep
\qualcell{\includegraphics[width=\qualw]{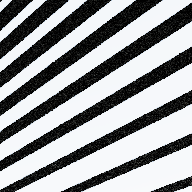}}{22.95}\qualsep
\qualcell{\includegraphics[width=\qualw]{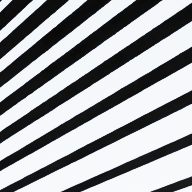}}{28.41}\qualsep
\qualcell{\includegraphics[width=\qualw]{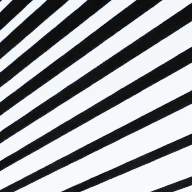}}{26.27}\qualsep
\qualcell{\includegraphics[width=\qualw]{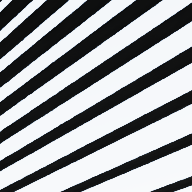}}{28.84}\qualsep
\qualcell{\includegraphics[width=\qualw]{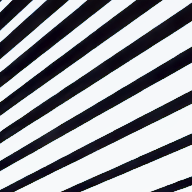}}{28.68}\qualsep
\qualcell{\includegraphics[width=\qualw]{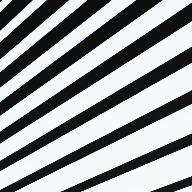}}{\textbf{34.93}}\qualsep
\qualcell{\includegraphics[width=\qualw]{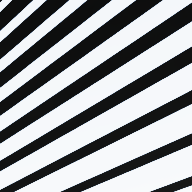}}{34.23}\qualsep
\qualcell{\includegraphics[width=\qualw]{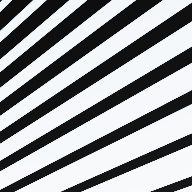}}{PSNR}\par\vspace{1pt}
\caption{\textbf{Qualitative gallery (2/3):} 1--8\,spp, \mits{} and Noisebase ($^\dagger$, with temporal history). Crop PSNR under each crop, best method in bold.}\label{fig:gallery_p2}
\end{figure}

\begin{figure}[!tbp]\centering
\qualheader{ctx,input,oidn,optix,nppd,dmrd,scratch,deyes,ref}\par
\qualbegin{ctx,input,oidn,optix,nppd,dmrd,scratch,deyes,ref}%
\qualcell{\includegraphics[width=\qualw]{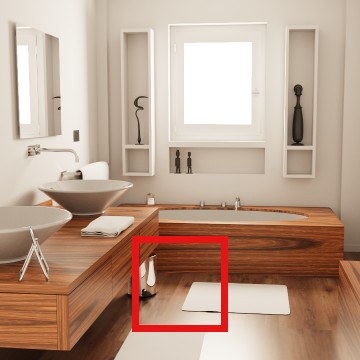}}{bathroom2, 8\,spp}\qualsep
\qualcell{\includegraphics[width=\qualw]{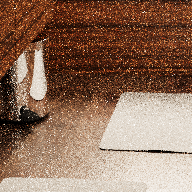}}{18.60}\qualsep
\qualcell{\includegraphics[width=\qualw]{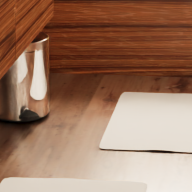}}{32.26}\qualsep
\qualcell{\includegraphics[width=\qualw]{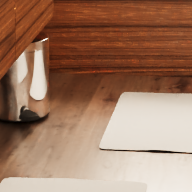}}{31.31}\qualsep
\qualcell{\includegraphics[width=\qualw]{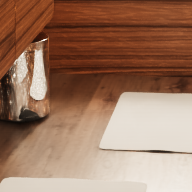}}{30.26}\qualsep
\qualcell{\includegraphics[width=\qualw]{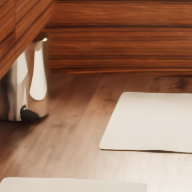}}{30.10}\qualsep
\qualcell{\includegraphics[width=\qualw]{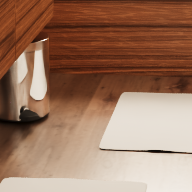}}{\textbf{34.29}}\qualsep
\qualcell{\includegraphics[width=\qualw]{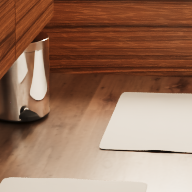}}{34.25}\qualsep
\qualcell{\includegraphics[width=\qualw]{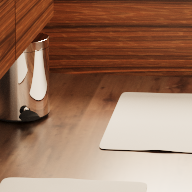}}{PSNR}\par\vspace{1pt}
\qualbegin{ctx,input,oidn,optix,nppd,dmrd,scratch,deyes,ref}%
\qualcell{\includegraphics[width=\qualw]{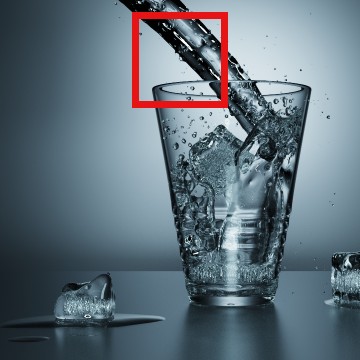}}{glass-of-water, 8\,spp}\qualsep
\qualcell{\includegraphics[width=\qualw]{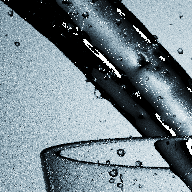}}{17.77}\qualsep
\qualcell{\includegraphics[width=\qualw]{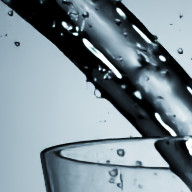}}{21.94}\qualsep
\qualcell{\includegraphics[width=\qualw]{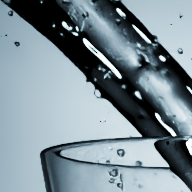}}{22.04}\qualsep
\qualcell{\includegraphics[width=\qualw]{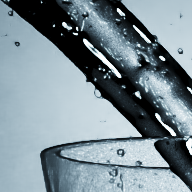}}{21.61}\qualsep
\qualcell{\includegraphics[width=\qualw]{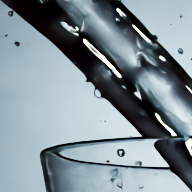}}{21.13}\qualsep
\qualcell{\includegraphics[width=\qualw]{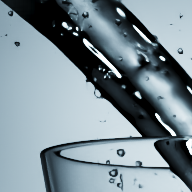}}{22.66}\qualsep
\qualcell{\includegraphics[width=\qualw]{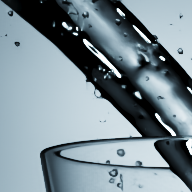}}{\textbf{23.02}}\qualsep
\qualcell{\includegraphics[width=\qualw]{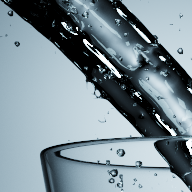}}{PSNR}\par\vspace{1pt}
\qualbegin{ctx,input,oidn,optix,nppd,dmrd,scratch,deyes,ref}%
\qualcell{\includegraphics[width=\qualw]{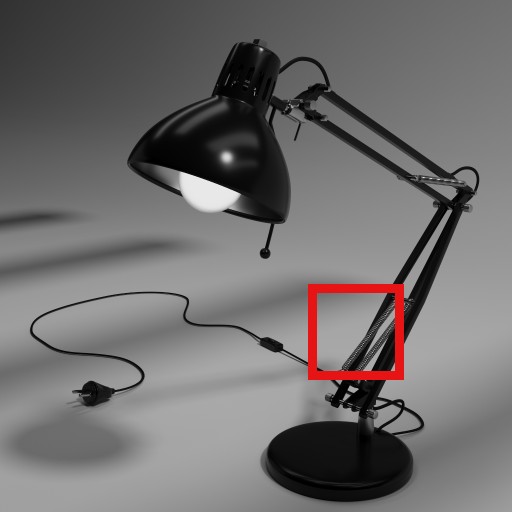}}{lamp, 8\,spp}\qualsep
\qualcell{\includegraphics[width=\qualw]{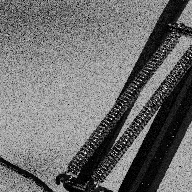}}{19.69}\qualsep
\qualcell{\includegraphics[width=\qualw]{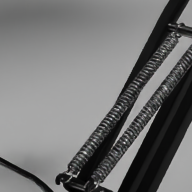}}{27.40}\qualsep
\qualcell{\includegraphics[width=\qualw]{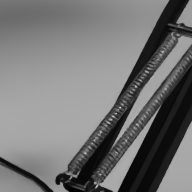}}{25.85}\qualsep
\qualcell{\includegraphics[width=\qualw]{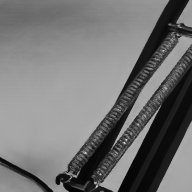}}{26.58}\qualsep
\qualcell{\includegraphics[width=\qualw]{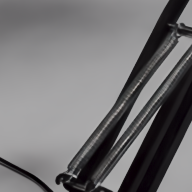}}{25.22}\qualsep
\qualcell{\includegraphics[width=\qualw]{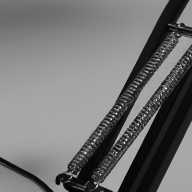}}{27.58}\qualsep
\qualcell{\includegraphics[width=\qualw]{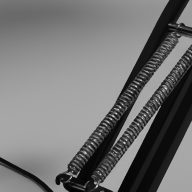}}{\textbf{28.00}}\qualsep
\qualcell{\includegraphics[width=\qualw]{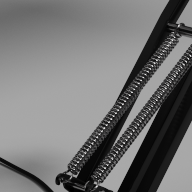}}{PSNR}\par\vspace{1pt}
\qualbegin{ctx,input,oidn,optix,nppd,dmrd,scratch,deyes,ref}%
\qualcell{\includegraphics[width=\qualw]{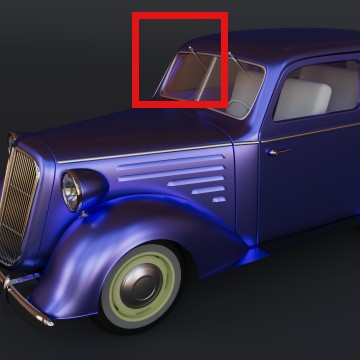}}{car, 16\,spp}\qualsep
\qualcell{\includegraphics[width=\qualw]{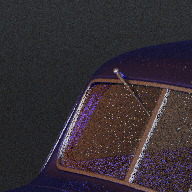}}{23.65}\qualsep
\qualcell{\includegraphics[width=\qualw]{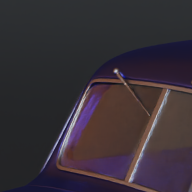}}{34.55}\qualsep
\qualcell{\includegraphics[width=\qualw]{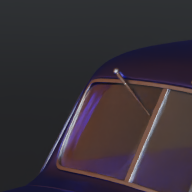}}{34.98}\qualsep
\qualcell{\includegraphics[width=\qualw]{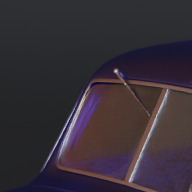}}{34.27}\qualsep
\qualcell{\includegraphics[width=\qualw]{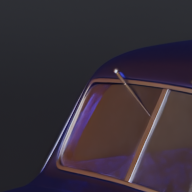}}{33.80}\qualsep
\qualcell{\includegraphics[width=\qualw]{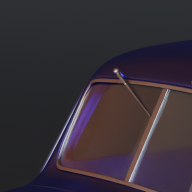}}{36.51}\qualsep
\qualcell{\includegraphics[width=\qualw]{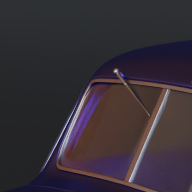}}{\textbf{36.94}}\qualsep
\qualcell{\includegraphics[width=\qualw]{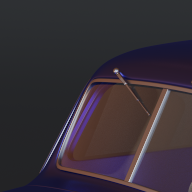}}{PSNR}\par\vspace{1pt}
\qualbegin{ctx,input,oidn,optix,nppd,dmrd,scratch,deyes,ref}%
\qualcell{\includegraphics[width=\qualw]{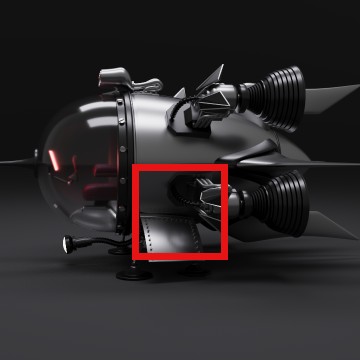}}{spaceship, 16\,spp}\qualsep
\qualcell{\includegraphics[width=\qualw]{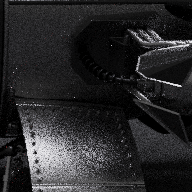}}{24.09}\qualsep
\qualcell{\includegraphics[width=\qualw]{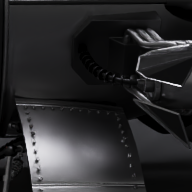}}{33.78}\qualsep
\qualcell{\includegraphics[width=\qualw]{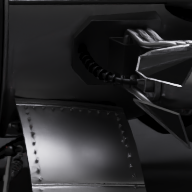}}{33.53}\qualsep
\qualcell{\includegraphics[width=\qualw]{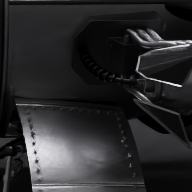}}{33.20}\qualsep
\qualcell{\includegraphics[width=\qualw]{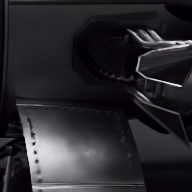}}{30.42}\qualsep
\qualcell{\includegraphics[width=\qualw]{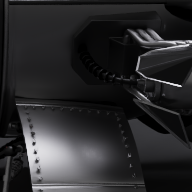}}{34.38}\qualsep
\qualcell{\includegraphics[width=\qualw]{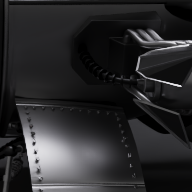}}{\textbf{34.56}}\qualsep
\qualcell{\includegraphics[width=\qualw]{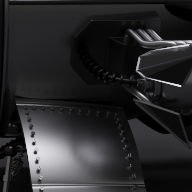}}{PSNR}\par\vspace{1pt}
\qualbegin{ctx,input,oidn,optix,nppd,dmrd,scratch,deyes,ref}%
\qualcell{\includegraphics[width=\qualw]{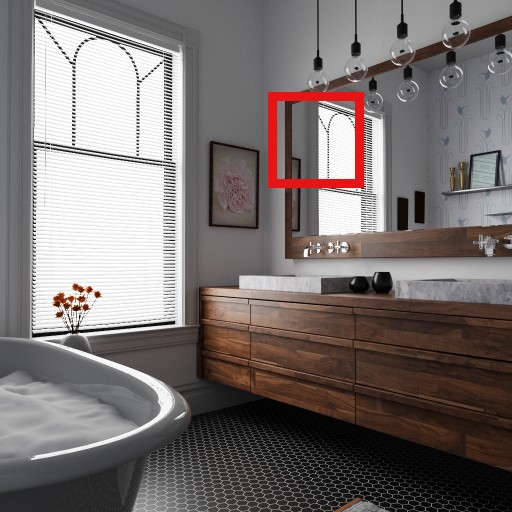}}{bathroom, 32\,spp}\qualsep
\qualcell{\includegraphics[width=\qualw]{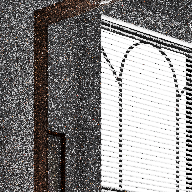}}{15.20}\qualsep
\qualcell{\includegraphics[width=\qualw]{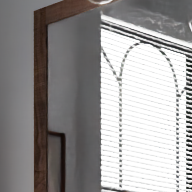}}{24.10}\qualsep
\qualcell{\includegraphics[width=\qualw]{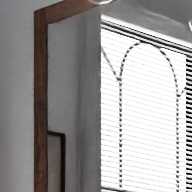}}{23.55}\qualsep
\qualcell{\includegraphics[width=\qualw]{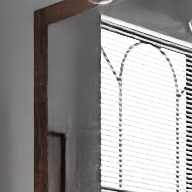}}{24.26}\qualsep
\qualcell{\includegraphics[width=\qualw]{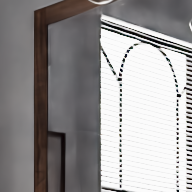}}{22.94}\qualsep
\qualcell{\includegraphics[width=\qualw]{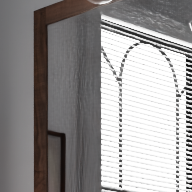}}{\textbf{26.27}}\qualsep
\qualcell{\includegraphics[width=\qualw]{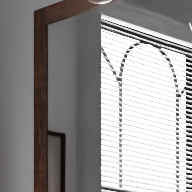}}{26.19}\qualsep
\qualcell{\includegraphics[width=\qualw]{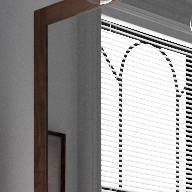}}{PSNR}\par\vspace{1pt}
\qualbegin{ctx,input,oidn,optix,nppd,dmrd,scratch,deyes,ref}%
\qualcell{\includegraphics[width=\qualw]{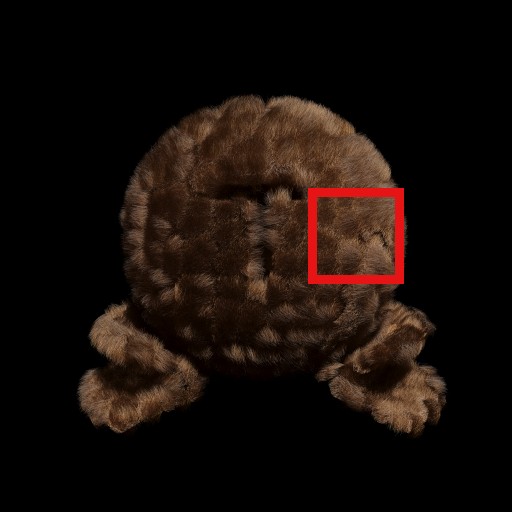}}{furball, 64\,spp}\qualsep
\qualcell{\includegraphics[width=\qualw]{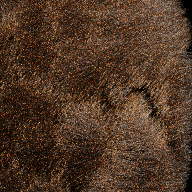}}{20.64}\qualsep
\qualcell{\includegraphics[width=\qualw]{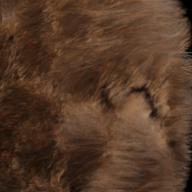}}{25.84}\qualsep
\qualcell{\includegraphics[width=\qualw]{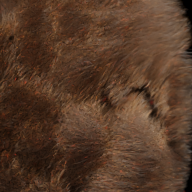}}{26.22}\qualsep
\qualcell{\includegraphics[width=\qualw]{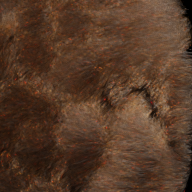}}{25.88}\qualsep
\qualcell{\includegraphics[width=\qualw]{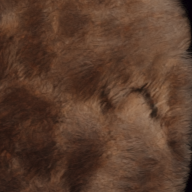}}{25.30}\qualsep
\qualcell{\includegraphics[width=\qualw]{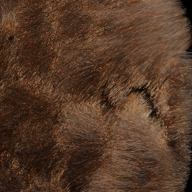}}{26.59}\qualsep
\qualcell{\includegraphics[width=\qualw]{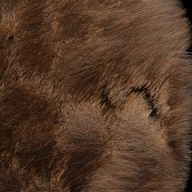}}{\textbf{26.95}}\qualsep
\qualcell{\includegraphics[width=\qualw]{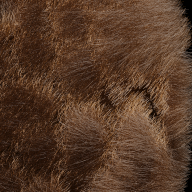}}{PSNR}\par\vspace{1pt}
\qualbegin{ctx,input,oidn,optix,nppd,dmrd,scratch,deyes,ref}%
\qualcell{\includegraphics[width=\qualw]{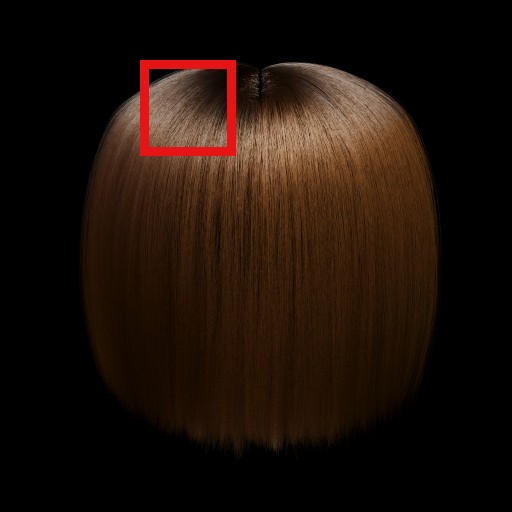}}{straight-hair, 64\,spp}\qualsep
\qualcell{\includegraphics[width=\qualw]{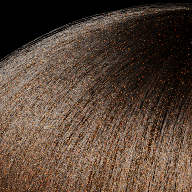}}{22.21}\qualsep
\qualcell{\includegraphics[width=\qualw]{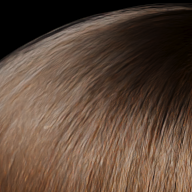}}{26.61}\qualsep
\qualcell{\includegraphics[width=\qualw]{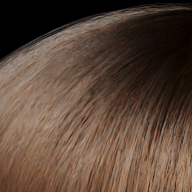}}{27.03}\qualsep
\qualcell{\includegraphics[width=\qualw]{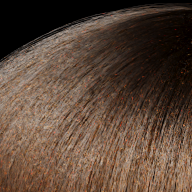}}{26.57}\qualsep
\qualcell{\includegraphics[width=\qualw]{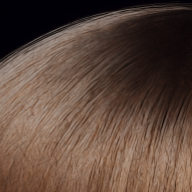}}{25.90}\qualsep
\qualcell{\includegraphics[width=\qualw]{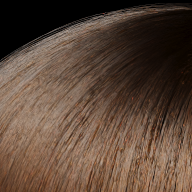}}{27.60}\qualsep
\qualcell{\includegraphics[width=\qualw]{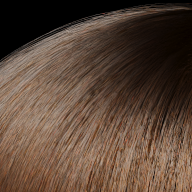}}{\textbf{27.84}}\qualsep
\qualcell{\includegraphics[width=\qualw]{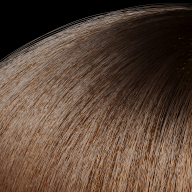}}{PSNR}\par\vspace{1pt}
\caption{\textbf{Qualitative gallery (3/3):} \mits{} at 8--64\,spp. Crop PSNR under each crop, best method in bold.}\label{fig:gallery_p3}
\end{figure}

Figure~\ref{fig:sizes_qual} compares model sizes on crops where the large model improves most over the tiny one. Figures~\ref{fig:gallery_p1}--\ref{fig:gallery_p3} compare the default model with all baselines on 24 more crops.

\end{document}